\documentclass{article}
\usepackage{arxiv}
\newcommand{\arxivstyle}{}

\usepackage[utf8]{inputenc}
\usepackage[T1]{fontenc}
\usepackage{type1cm} % scale Computer Modern to the odd sizes used in figures (no "size not available" warnings)
\usepackage{amsmath,amssymb,amsfonts,bm}
\usepackage{graphicx}
\usepackage{booktabs,multirow,makecell,array,tabularx}
\usepackage[table]{xcolor}
\usepackage{pifont}
\usepackage{siunitx}
\usepackage{microtype}
\usepackage{subcaption}
\usepackage{algorithm}
\usepackage[noend]{algpseudocode}
\usepackage{placeins}
\usepackage{enumitem}
\setlist{topsep=3pt,itemsep=1.5pt,parsep=0pt}
\usepackage[numbers,sort&compress]{natbib}
\usepackage{hyperref}
\usepackage[capitalise,noabbrev]{cleveref}
\usepackage{tikz}
\usepackage{pgfplots}
\usepackage{pgfplotstable}
\usetikzlibrary{positioning,arrows.meta,fit,backgrounds,calc,shapes.geometric,decorations.pathreplacing}
\usepgfplotslibrary{statistics,colormaps,groupplots}
\pgfplotsset{compat=1.18}

\definecolor{cEMR}{HTML}{C0392B}     % EMR, SOMA / HM
\definecolor{cEMRx}{HTML}{E67E22}    % EMR, SMPL-X / KP
\definecolor{cOmni}{HTML}{117A65}    % OmniRetarget (both tasks)
\definecolor{cUMR}{HTML}{2471A3}
\definecolor{cGMR}{HTML}{1E8449}
\definecolor{cProto}{HTML}{7D3C98}
\definecolor{cPHC}{HTML}{5D6D7E}
\definecolor{cSOMA}{HTML}{9A7D0A}
\definecolor{cCARD}{HTML}{2C3E50}
\definecolor{cDexP}{HTML}{1F618D}
\definecolor{cAnyK}{HTML}{2E86C1}
\definecolor{cAnyP}{HTML}{2874A6}
\definecolor{cGeoRT}{HTML}{616A6B}
\definecolor{cTopo}{HTML}{884EA0}
\definecolor{cHOIR}{HTML}{2E4053}
\definecolor{cRoboKit}{HTML}{B7950B}
\definecolor{cOTR}{HTML}{6C3483}
\definecolor{cGrid}{HTML}{E5E5E5}

\pgfplotsset{
  emrbase/.style={
    tick label style={font=\scriptsize}, label style={font=\footnotesize},
    title style={font=\footnotesize\bfseries, yshift=-3pt},
    legend style={font=\scriptsize, draw=none, fill=none},
    grid=major, major grid style={cGrid, line width=0.3pt},
    axis line style={black!60}, tick style={black!60},
  },
}

\definecolor{geoBody}{HTML}{4D4D4D}\definecolor{geoBodyF}{HTML}{E6E6E6}
\definecolor{geoAlt}{HTML}{2F6DB5}
\definecolor{geoAct}{HTML}{C0392B}

\newcommand{\GeoSelfBudget}{32}
\newcommand{\GeoSelfPairs}{545}

\definecolor{badred}{HTML}{C62828}\definecolor{badorange}{HTML}{E08A00}\definecolor{goodgreen}{HTML}{2E7D32}
\expandafter\def\csname bad-armsback-emr\endcsname{\textcolor{goodgreen}{no violation}}
\expandafter\def\csname bad-armsback-gmr\endcsname{\textcolor{badorange}{float 81\,mm}\\ \textcolor{badred}{self 16\,mm}}
\expandafter\def\csname bad-armsback-omni\endcsname{\textcolor{badred}{self 24\,mm}}
\expandafter\def\csname bad-armsback-phc\endcsname{\textcolor{badorange}{float 85\,mm}\\ \textcolor{badred}{self 16\,mm}}
\expandafter\def\csname bad-armsback-proto\endcsname{\textcolor{badorange}{float 70\,mm}\\ \textcolor{badred}{self 39\,mm}}
\expandafter\def\csname bad-armsback-somart\endcsname{\textcolor{badred}{self 22\,mm}}
\expandafter\def\csname bad-armsback-umr\endcsname{\textcolor{badred}{self 12\,mm}}
\expandafter\def\csname bad-carry-emr\endcsname{\textcolor{goodgreen}{no violation}}
\expandafter\def\csname bad-carry-gmr\endcsname{\textcolor{badred}{floor $-43$\,mm}\\ \textcolor{badred}{self 11\,mm}}
\expandafter\def\csname bad-carry-omni\endcsname{\textcolor{badred}{self 44\,mm}}
\expandafter\def\csname bad-carry-phc\endcsname{\textcolor{badred}{self 71\,mm}}
\expandafter\def\csname bad-carry-proto\endcsname{\textcolor{badred}{floor $-99$\,mm}\\ \textcolor{badred}{self 12\,mm}}
\expandafter\def\csname bad-carry-somart\endcsname{\textcolor{badred}{floor $-116$\,mm}}
\expandafter\def\csname bad-carry-umr\endcsname{\textcolor{badred}{floor $-3$\,mm}\\ \textcolor{badred}{self 72\,mm}}
\expandafter\def\csname bad-crouch-emr\endcsname{\textcolor{goodgreen}{no violation}}
\expandafter\def\csname bad-crouch-gmr\endcsname{\textcolor{badred}{self 12\,mm}}
\expandafter\def\csname bad-crouch-omni\endcsname{\textcolor{badred}{self 38\,mm}}
\expandafter\def\csname bad-crouch-phc\endcsname{\textcolor{badorange}{float 126\,mm}\\ \textcolor{badred}{self 64\,mm}}
\expandafter\def\csname bad-crouch-proto\endcsname{\textcolor{badred}{floor $-75$\,mm}\\ \textcolor{badred}{self 14\,mm}}
\expandafter\def\csname bad-crouch-somart\endcsname{\textcolor{badred}{floor $-19$\,mm}\\ \textcolor{badred}{self 40\,mm}}
\expandafter\def\csname bad-crouch-umr\endcsname{\textcolor{badred}{self 10\,mm}}
\expandafter\def\csname bad-fall-emr\endcsname{\textcolor{goodgreen}{no violation}}
\expandafter\def\csname bad-fall-gmr\endcsname{\textcolor{badred}{floor $-49$\,mm}}
\expandafter\def\csname bad-fall-omni\endcsname{\textcolor{badorange}{float 44\,mm}\\ \textcolor{badred}{self 13\,mm}}
\expandafter\def\csname bad-fall-phc\endcsname{\textcolor{badorange}{float 108\,mm}}
\expandafter\def\csname bad-fall-proto\endcsname{\textcolor{badred}{floor $-77$\,mm}}
\expandafter\def\csname bad-fall-somart\endcsname{\textcolor{badred}{floor $-78$\,mm}\\ \textcolor{badred}{self 54\,mm}}
\expandafter\def\csname bad-fall-umr\endcsname{\textcolor{goodgreen}{no violation}}
\expandafter\def\csname bad-jump-emr\endcsname{\textcolor{goodgreen}{no violation}}
\expandafter\def\csname bad-jump-gmr\endcsname{\textcolor{badred}{floor $-37$\,mm}\\ \textcolor{badorange}{float 94\,mm}}
\expandafter\def\csname bad-jump-omni\endcsname{\textcolor{badorange}{float 41\,mm}}
\expandafter\def\csname bad-jump-phc\endcsname{\textcolor{badorange}{float 387\,mm}}
\expandafter\def\csname bad-jump-proto\endcsname{\textcolor{badorange}{float 114\,mm}}
\expandafter\def\csname bad-jump-somart\endcsname{\textcolor{badred}{floor $-21$\,mm}\\ \textcolor{badorange}{float 83\,mm}\\ \textcolor{badred}{self 12\,mm}}
\expandafter\def\csname bad-jump-umr\endcsname{\textcolor{badorange}{float 55\,mm}}
\expandafter\def\csname bad-sit-emr\endcsname{\textcolor{goodgreen}{no violation}}
\expandafter\def\csname bad-sit-gmr\endcsname{\textcolor{badred}{floor $-32$\,mm}\\ \textcolor{badred}{self 14\,mm}}
\expandafter\def\csname bad-sit-omni\endcsname{\textcolor{badred}{self 62\,mm}}
\expandafter\def\csname bad-sit-phc\endcsname{\textcolor{badred}{floor $-7$\,mm}\\ \textcolor{badorange}{float 65\,mm}\\ \textcolor{badred}{self 53\,mm}}
\expandafter\def\csname bad-sit-proto\endcsname{\textcolor{badred}{floor $-42$\,mm}\\ \textcolor{badred}{self 35\,mm}}
\expandafter\def\csname bad-sit-somart\endcsname{\textcolor{badred}{floor $-37$\,mm}\\ \textcolor{badred}{self 26\,mm}}
\expandafter\def\csname bad-sit-umr\endcsname{\textcolor{badred}{self 33\,mm}}
\expandafter\def\csname bad-sprint-emr\endcsname{\textcolor{goodgreen}{no violation}}
\expandafter\def\csname bad-sprint-gmr\endcsname{\textcolor{badred}{floor $-31$\,mm}}
\expandafter\def\csname bad-sprint-omni\endcsname{\textcolor{goodgreen}{no violation}}
\expandafter\def\csname bad-sprint-phc\endcsname{\textcolor{badorange}{float 240\,mm}}
\expandafter\def\csname bad-sprint-proto\endcsname{\textcolor{badred}{floor $-46$\,mm}}
\expandafter\def\csname bad-sprint-somart\endcsname{\textcolor{badred}{floor $-49$\,mm}}
\expandafter\def\csname bad-sprint-umr\endcsname{\textcolor{goodgreen}{no violation}}
\expandafter\def\csname bad-strut-emr\endcsname{\textcolor{goodgreen}{no violation}}
\expandafter\def\csname bad-strut-gmr\endcsname{\textcolor{badorange}{float 54\,mm}\\ \textcolor{badred}{self 11\,mm}}
\expandafter\def\csname bad-strut-omni\endcsname{\textcolor{badred}{self 16\,mm}}
\expandafter\def\csname bad-strut-phc\endcsname{\textcolor{badorange}{float 73\,mm}\\ \textcolor{badred}{self 19\,mm}}
\expandafter\def\csname bad-strut-proto\endcsname{\textcolor{badorange}{float 53\,mm}\\ \textcolor{badred}{self 40\,mm}}
\expandafter\def\csname bad-strut-somart\endcsname{\textcolor{badred}{floor $-12$\,mm}}
\expandafter\def\csname bad-strut-umr\endcsname{\textcolor{goodgreen}{no violation}}
\expandafter\def\csname bad-style-emr\endcsname{\textcolor{goodgreen}{no violation}}
\expandafter\def\csname bad-style-gmr\endcsname{\textcolor{badorange}{float 62\,mm}}
\expandafter\def\csname bad-style-omni\endcsname{\textcolor{badred}{self 51\,mm}}
\expandafter\def\csname bad-style-phc\endcsname{\textcolor{badorange}{float 49\,mm}}
\expandafter\def\csname bad-style-proto\endcsname{\textcolor{badorange}{float 44\,mm}\\ \textcolor{badred}{self 46\,mm}}
\expandafter\def\csname bad-style-somart\endcsname{\textcolor{badred}{floor $-23$\,mm}}
\expandafter\def\csname bad-style-umr\endcsname{\textcolor{badred}{self 24\,mm}}
\expandafter\def\csname bad-walk-emr\endcsname{\textcolor{goodgreen}{no violation}}
\expandafter\def\csname bad-walk-gmr\endcsname{\textcolor{badred}{floor $-15$\,mm}\\ \textcolor{badorange}{float 62\,mm}}
\expandafter\def\csname bad-walk-omni\endcsname{\textcolor{badorange}{float 56\,mm}}
\expandafter\def\csname bad-walk-phc\endcsname{\textcolor{badorange}{float 233\,mm}}
\expandafter\def\csname bad-walk-proto\endcsname{\textcolor{badorange}{float 86\,mm}}
\expandafter\def\csname bad-walk-somart\endcsname{\textcolor{badred}{floor $-52$\,mm}\\ \textcolor{badorange}{float 58\,mm}}
\expandafter\def\csname bad-walk-umr\endcsname{\textcolor{badred}{floor $-3$\,mm}\\ \textcolor{badorange}{float 42\,mm}}

\newcommand{\badlab}[2]{\parbox[t]{\linewidth}{\centering\scriptsize\csname bad-#1-#2\endcsname}}

\newcommand{\badheader}{%
  \footnotesize Source & \footnotesize\textbf{EMR} & \footnotesize GMR & \footnotesize ProtoMotions &
    \footnotesize SOMA-Retargeter & \footnotesize PHC & \footnotesize OmniRetarget & \footnotesize UMR \\[2pt]}

\newcommand{\FailHandstandVisual}{96}

\newcommand{\FailScaselfDepth}{46}

\newcommand{\FailTiptoeGap}{52}

\hypersetup{colorlinks=true, linkcolor=black!70!blue, citecolor=black!60!green, urlcolor=black!70!blue,
  pdftitle={EMR: Efficient and High-Fidelity Motion Retargeting for Humanoids and Dexterous Hands},
  pdfauthor={Zuxing Lu, Jinyi Sun, Han Zhou, Changyin Sun, Xingxing Zuo}}
\renewcommand{\topfraction}{0.92}
\renewcommand{\bottomfraction}{0.88}
\renewcommand{\textfraction}{0.05}
\renewcommand{\floatpagefraction}{0.85}
\definecolor{emrrow}{HTML}{FBEFEC}
\newcolumntype{C}[1]{>{\centering\arraybackslash}p{#1}}
\newcommand{\hd}[2]{\makecell{\makebox[1.2cm][c]{\footnotesize #1}\\\footnotesize #2}}
\newcommand{\cmark}{\ding{51}}

\DeclareRobustCommand{\hardc}{\tikz[baseline=-0.6ex]\fill[black] (0,0) circle (0.09);}
\DeclareRobustCommand{\softc}{\tikz[baseline=-0.6ex]{\draw[black, line width=0.5pt] (0,0) circle (0.09); \fill[black] (0,-0.09) arc (-90:90:0.09) -- cycle;}}
\DeclareRobustCommand{\nonec}{\tikz[baseline=-0.6ex]\draw[black, line width=0.5pt] (0,0) circle (0.09);}
\newcommand{\na}{--}
\newcommand{\yes}{\textcolor{black!85}{\ding{51}}}
\newcommand{\no}{\textcolor{black!30}{\ding{55}}}

\newcommand{\q}{\mathbf q}
\newcommand{\dq}{\Delta\mathbf q}
\newcommand{\methodname}{Efficient and High-Fidelity Motion Retargeting}
\newcommand{\shortname}{EMR}
\DeclareMathOperator*{\argmin}{arg\,min}
\DeclareMathOperator*{\argmax}{arg\,max}

\title{EMR: Efficient and High-Fidelity Motion Retargeting\\ for Humanoids and Dexterous Hands}
\author{Zuxing Lu$^{1,2}$ \quad Jinyi Sun$^{2}$ \quad Han Zhou$^{2}$ \quad
  Changyin Sun$^{1,}$\thanks{Corresponding authors: \texttt{cysun@seu.edu.cn};
  \texttt{xingxing.zuo@mbzuai.ac.ae}} \quad Xingxing Zuo$^{2,*}$\\
  \normalfont $^{1}$Southeast University \quad $^{2}$Mohamed bin Zayed University of Artificial Intelligence (MBZUAI)}
\ifdefined\arxivstyle
\renewcommand{\headeright}{}
\renewcommand{\undertitle}{Preprint}
\renewcommand{\shorttitle}{Efficient and High-Fidelity Motion Retargeting}
\fi

\begin{document}
\maketitle

\begin{center}
\providecolor{cLo}{HTML}{3E8E1F}\providecolor{cDx}{HTML}{7B2FA6}\providecolor{cHo}{HTML}{B03A48}
\setlength{\fboxsep}{0pt}
\noindent{\color{cLo}\rule[-1pt]{3pt}{9pt}}\hspace{3pt}{\small\bfseries\color{cLo}Locomotion}\hfill{\scriptsize\color{black!60}Unitree G1 and H2 \textperiodcentered\ 1{,}302--1{,}823 FPS on one thread}\\[1pt]
\noindent\includegraphics[page=1]{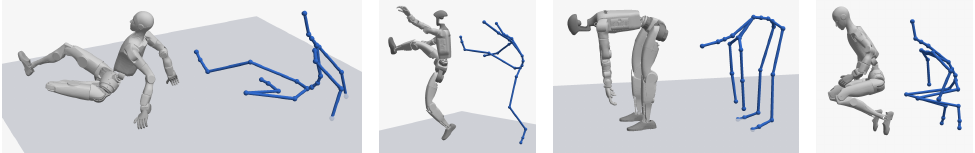}\\[2pt]
\noindent\raisebox{-0.06993pt}{\includegraphics[page=2]{figures/main/fig_teaser.pdf}}\par\vfill
\noindent{\color{cDx}\rule[-1pt]{3pt}{9pt}}\hspace{3pt}{\small\bfseries\color{cDx}Dexterous manipulation}\hfill{\scriptsize\color{black!60}SHARPA Wave and Unitree Dex5-1 \textperiodcentered\ 68--1{,}342 FPS on one thread}\\[1pt]
\noindent\includegraphics[page=3]{figures/main/fig_teaser.pdf}\\[2pt]
\noindent\raisebox{-1.25294pt}{\includegraphics[page=4]{figures/main/fig_teaser.pdf}}\par\vfill
\noindent{\color{cHo}\rule[-1pt]{3pt}{9pt}}\hspace{3pt}{\small\bfseries\color{cHo}Whole-body human-object interaction}\hfill{\scriptsize\color{black!60}G1 and H2 \textperiodcentered\ highest Contact@5/P2 on 32 GRAB clips \textperiodcentered\ 120--141 FPS}\\[1pt]
\noindent\includegraphics[page=5]{figures/main/fig_teaser.pdf}\\[2pt]
\noindent\raisebox{-1.51544pt}{\includegraphics[page=6]{figures/main/fig_teaser.pdf}}\par\vfill

  \captionsetup{hypcap=false} % \captionof is not a float: hypcap would be ignored (warning)
  \captionof{figure}{{\shortname} retargets human motion on CPU across locomotion (Unitree G1 and H2; blue: scaled
  human skeleton), dexterous manipulation (SHARPA Wave and Unitree Dex5-1; red: human contacts, blue: robot finger
  pads), and whole-body HOI with real-size GRAB objects.}
  \label{fig:teaser}
\end{center}
\clearpage

\begin{abstract}
Large-scale human motion datasets offer a scalable path toward general-purpose humanoid robots, but transferring human demonstrations to robot embodiments requires kinematic retargeting for locomotion, dexterous manipulation, and whole-body human-object interaction (HOI).
Most existing methods address a single domain and face a trade-off between speed and physical fidelity: fast retargeters ignore contact and collision geometry, whereas contact-aware optimizers run at a few frames per second.
We present {\methodname} ({\shortname}), a unified kinematic retargeting framework that efficiently solves all three tasks on a CPU.
To avoid costly online mesh collision queries, {\shortname} precomputes lightweight geometric proxies to construct compact linearized constraints and prunes them to maintain a fixed computational budget.
Across six datasets, two humanoids, and two dexterous hands, {\shortname} runs 8--600$\times$ faster than contact-aware baselines on a single CPU thread, cuts foot-penetration frames by 2.5--9.5 percentage points to zero, and, for dexterous manipulation, improves penetration-gated contact rates by 18--30 percentage points over the best contact-agnostic baseline, providing substantially higher-quality references for robot policy learning.
Project page: \url{https://rcl-robotics.github.io/emr-project/}.
\end{abstract}

\section{Introduction}
\label{sec:intro}

Human motion provides a rich and scalable source of data for teaching humanoid robots to walk, grasp objects with
dexterous hands, and interact with everyday scenes \citep{bonesseed,deepmimic,h2o,omnih2o,humanplus,exbody,asap,beyondmimic,twist}.
Because humans and humanoid robots differ in limb proportions, hand morphology, joint kinematics, and velocity limits,
human demonstrations must first be mapped to robot trajectories through kinematic retargeting before they can be used
for robot policy learning. Downstream policies track these retargeted references directly, so geometric artifacts introduced
during retargeting propagate into training: when stance feet penetrate the ground, hover in mid-air, or slide, when
limbs self-intersect, or when fingers pierce a manipulated object, the reference commands physically inconsistent motion
that degrades policy learning and training stability \citep{gmr,phuma}.

Existing kinematic retargeting pipelines face three primary limitations. First, locomotion, dexterous manipulation,
and whole-body human-object interaction (HOI) share a common optimization structure that balances motion fidelity
against kinematic and contact feasibility under morphological mismatch, differing mainly in their task objectives and
active collision constraints. However, most approaches solve flat-ground whole-body tracking
\citep{phc,gmr,maskedmimic,umr,somaretargeter} and floating-hand manipulation
\citep{dexpilot,anyteleop,geort,card,toporetarget} independently, without unifying them within a common formulation.
Second, existing retargeting methods face a trade-off between computational efficiency and geometric fidelity. Fast unconstrained or contact-agnostic trackers
\citep{gmr,maskedmimic,phc,dexpilot,anyteleop,geort} frequently incur foot penetration, floating feet, self-collisions,
or missed grasps, whereas contact-aware optimizers \citep{omniretarget,toporetarget,card} improve geometric fidelity
at the expense of costly online mesh queries or sampling, limiting their ability to scale to tens of millions of frames
on standard hardware. Third, inconsistent evaluation practices obscure comparisons across methods, and commonly used
metrics can be misleading: mean penetration depth may obscure brief but severe penetrations \citep{reactor},
unfiltered contact counts may inadvertently reward excessive penetration \citep{card}, and clearances measured on
simplified geometric proxies may introduce method-dependent biases.

\begin{figure}[tbp]
  \centering
  \includegraphics{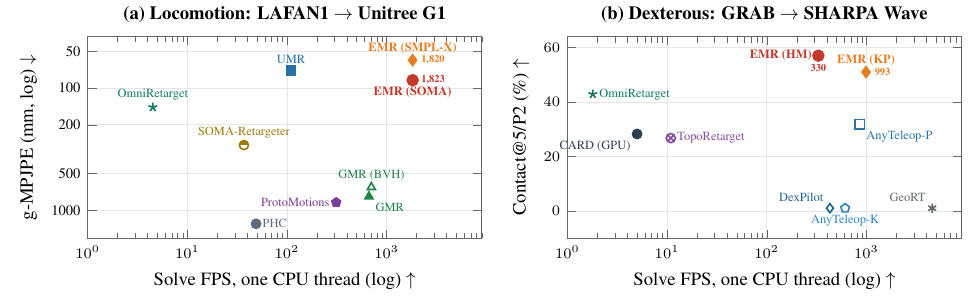}
  \caption{Solve speed (single-thread CPU FPS, except CARD on GPU) vs.\ retargeting quality across benchmarks; upper
  right is better. Labels denote input formats: SOMA/SMPL-X skeletons, MANO hand mesh (HM), and 3D hand keypoints
  (KP); numbers give {\shortname}'s FPS. {\shortname} locomotion includes capsule self-collision avoidance.
  {\shortname} attains top quality at high efficiency.}
  \label{fig:perf}
\end{figure}

To address these limitations together, we present \emph{\methodname} ({\shortname}), a unified constrained kinematic
retargeting framework spanning locomotion, dexterous manipulation, and whole-body HOI, as illustrated in \cref{fig:teaser}.
{\shortname} formulates all three tasks within a common framework that solves a sequence of quadratic subproblems
subject to linearized geometric constraints: per-frame elastic quadratic programs (QPs), complemented where needed by
damped Gauss--Newton refinements on an object signed distance field or across a whole clip. Soft least-squares
objectives capture pose tracking, stance foot planting, contact anchors, and interaction meshes so morphological
mismatches trade off smoothly, while joint limits together with floor, self-collision, and object non-penetration enter
as elastic inequality constraints that keep every subproblem feasible. To eliminate online mesh collision queries,
{\shortname} precomputes compact geometric proxies using support points, bounding capsules, enclosing convex-part
planes, and signed distance fields, and prunes each constraint family to a fixed-size active set retaining the
candidates closest to violation. This fixed-size design eliminates dynamic array shapes, enabling each clip to compile
into a single static CPU loop \citep{jax,frax,elastiqp} that achieves both high throughput and geometric fidelity,
as shown in \cref{fig:perf}. Finally, we establish a unified evaluation protocol scored directly on original robot and watertight
object meshes across six shared kinematic properties.

We summarize our contributions as follows:
\begin{itemize}
  \item A unified constrained-kinematics framework that accommodates locomotion, rigid and articulated dexterous
        manipulation, and whole-body HOI through sequential elastic QPs and least-squares refinements over linearized
        geometric constraints.
  \item A scalable and highly efficient contact-aware optimization design that pairs precomputed lightweight collision proxies (hull support
        points, link-pair bounding capsules, plane-reduced convex object parts, and signed distance fields) with
        fixed-size constraint pruning for static CPU compilation.
  \item A unified mesh-level evaluation protocol spanning six shared kinematic properties, measuring violation frame
        rates and penetration-gated contact directly on full robot and object meshes rather than solver proxies.
  \item Extensive experiments across six datasets, four robot embodiments, and downstream SuperMimic policy learning,
        demonstrating 8--600$\times$ speedups over contact-aware baselines, foot-penetration frames reduced by
        2.5--9.5 percentage points to zero, and, for dexterous manipulation, 18--30 percentage-point gains in
        penetration-gated contact rates over the best contact-agnostic baseline.
\end{itemize}

\section{Related Work}
\label{sec:related}

\begin{table}[tbp]
  \centering
  \caption{Capabilities and single-thread solve speed of kinematic retargeting methods (\yes{} supported, \no{} not
  supported). \emph{Foot contact} excludes clip-wide vertical shifts; \emph{Dexterous hands} denotes finger-level HOI;
  \emph{Interaction mesh} uses a body-object or hand-object Laplacian mesh \citep{interactionmesh}. \emph{FPS} lists
  representative locomotion / dexterous manipulation / whole-body HOI speeds on LAFAN1 G1 (input formats as in
  \cref{tab:loco_g1}, {\shortname} with SOMA input; GMR reaches
  703\,FPS on BVH), GRAB single-hand SHARPA Wave ({\shortname} in KP mode; 330\,FPS in HM), and GRAB G1+SHARPA Wave
  ($^\dagger$\,GPU; OTRetarget via Eden \citep{eden}).}
  \label{tab:capabilities}
  \footnotesize
  \renewcommand{\arraystretch}{1.15}
  \setlength{\tabcolsep}{2.0pt}
  \begin{tabular}{@{}l ccc cccc cc c@{}}
    \toprule
    & \multicolumn{3}{c}{Locomotion} & \multicolumn{4}{c}{Dexterous} & \multicolumn{2}{c}{Human-object interaction} & \\
    \cmidrule(lr){2-4}\cmidrule(lr){5-8}\cmidrule(lr){9-10}
    Method & \makecell{Loco-\\motion} & \makecell{Foot\\contact} & \makecell{Self-\\collision} & \makecell{Bi-\\manual} & \makecell{Hand\\contact} &
      \makecell{Object\\mesh} & \makecell{Articu-\\lated} & \makecell{Dexterous\\hands} & \makecell{Interaction\\mesh} & FPS \\
    \midrule
    \multicolumn{11}{@{}l}{\textit{Locomotion only}} \\
    GMR \citep{gmr} & \yes & \no & \no & \no & \no & \no & \no & \no & \no & 665 \\
    ProtoMotions \citep{protomotions,maskedmimic,mink} & \yes & \no & \no & \no & \no & \no & \no & \no & \no & 312 \\
    PHC \citep{phc,asap} & \yes & \no & \no & \no & \no & \no & \no & \no & \no & 49 \\
    SOMA-Retargeter \citep{somaretargeter} & \yes & \no & \no & \no & \no & \no & \no & \no & \no & 37 \\
    \midrule
    \multicolumn{11}{@{}l}{\textit{Dexterous only}} \\
    DexPilot \citep{dexpilot} & \no & \no & \no & \yes & \no & \no & \no & \no & \no & 431 \\
    AnyTeleop \citep{anyteleop} & \no & \no & \no & \yes & \no & \no & \no & \no & \no & 612--860 \\
    GeoRT \citep{geort} & \no & \no & \no & \yes & \no & \no & \no & \no & \no & 4{,}578 \\
    CARD \citep{card} & \no & \no & \no & \yes & \yes & \yes & \yes & \no & \no & 5$^\dagger$ \\
    TopoRetarget \citep{toporetarget} & \no & \no & \no & \yes & \yes & \yes & \yes & \no & \no & 11 \\
    \midrule
    \multicolumn{11}{@{}l}{\textit{Human-object interaction}} \\
    UMR \citep{umr} & \yes & \no & \yes & \no & \no & \yes & \no & \no & \no & 110 \\
    OmniRetarget \citep{omniretarget} & \yes & \yes & \yes & \no & \yes & \yes & \no & \no & \yes & 4.5/2/0.6 \\
    HOI-Retarget \citep{hoiretarget} & \yes & \no & \no & \no & \yes & \yes & \no & \no & \no & 14.8 \\
    RoboKit \citep{robokit} & \yes & \no & \no & \yes & \yes & \yes & \no & \yes & \no & 2.2 \\
    OTRetarget \citep{otretarget} & \yes & \no & \yes & \yes & \yes & \yes & \no & \yes & \no & 0.9 \\
    \midrule
    \rowcolor{emrrow}
    \textbf{{\shortname} (ours)} & \yes & \yes & \yes & \yes & \yes & \yes & \yes & \yes & \yes & 1{,}823/993/124 \\
    \bottomrule
  \end{tabular}
\end{table}

\paragraph{Whole-Body and Humanoid Retargeting.}
Early character animation formulated motion retargeting through space-time constraints \citep{gleicher}, Laplacian
interaction meshes \citep{interactionmesh}, or neural skeletal transfer \citep{villegas2018,aberman2020,villegas2021}
for virtual avatars without actuator or collision limits. Modern humanoid learning pipelines instead convert human
motion datasets such as AMASS \citep{amass} from parametric body models including SMPL, SMPL-X, and SOMA
\citep{smpl,smplx,soma} into robot references for policy learning
\citep{deepmimic,h2o,omnih2o,humanplus,exbody,asap,beyondmimic,twist}. As summarized in \cref{tab:capabilities}, most
large-scale pipelines prioritize throughput via unconstrained or heuristically grounded per-frame fitting: gradient
fitting in PHC \citep{phc}, differential IK in ProtoMotions and GMR \citep{protomotions,maskedmimic,mink,gmr}, learned
surface correspondences with a per-frame QP in UMR \citep{umr}, and Newton IK in SOMA-Retargeter
\citep{somaretargeter}. Without explicit mesh-grounded floor and self-collision constraints, these methods remain prone
to ground penetration, stance floating, and limb intersections. PyRoki provides a modular kinematic optimization
toolkit \citep{pyroki}, while PHUMA applies post-hoc filtering to improve physical plausibility \citep{phuma}. Beyond
locomotion, whole-body HOI datasets \citep{grab,omomo,arctic,oakink2} require preserving hand-object contacts while
avoiding body and finger penetration \citep{intermimic,dexweave}. Existing HOI retargeters address this through palm-centric or
multi-stage pipelines \citep{hoiretarget,robokit} or explicit geometric and optimal-transport constraints
\citep{omniretarget,otretarget}, trading substantial computational cost for contact quality.

\paragraph{Dexterous Hand-Object Retargeting.}
Teleoperation-oriented hand retargeters prioritize low latency via nonlinear keypoint or vector optimization
\citep{dexpilot,anyteleop,dexmv,dexretargeting} or learned per-finger networks \citep{geort}, alongside systematic
studies of kinematic retargeting objectives \citep{keyobjectives}. Because matching fingertips or relative vectors
does not account for object geometry under differing hand morphologies, retargeted fingers frequently miss narrow
contact features or penetrate the object. Object-aware kinematic methods model interaction explicitly through GPU
cross-entropy sampling over hand-mesh contact anchors in CARD \citep{card}, Laplacian interaction meshes with QP
collision constraints in TopoRetarget \citep{toporetarget}, or morphology-aware contact objectives \citep{morphometric},
yet their reliance on online mesh queries or sampling limits throughput. Physics-based refinement pipelines correct
trajectories in simulation \citep{maniptrans,dexmachina,spider,regrind}, relying on kinematic retargeters for
initialization.

\paragraph{Constrained Kinematic Optimization.}
Differential IK casts inverse kinematics as local optimization with task objectives and linear velocity constraints.
Control barrier functions (CBFs) enforce set invariance through linear velocity inequalities \citep{cbf_tac,cbf},
while sequential quadratic programming (SQP) solves nonlinear constrained problems through successive quadratic
subproblems \citep{nocedal}. Operator-splitting and active-set solvers handle small elastic QPs efficiently
\citep{osqp,elastiqp}, enabling fast differential IK in toolkits such as \texttt{frax} \citep{frax}. However, online
collision detection and variable-size constraint assembly remain computational bottlenecks when many contact pairs may
become active. {\shortname} overcomes both bottlenecks by pairing precomputed lightweight collision proxies with
fixed-size constraint pruning across locomotion, dexterous manipulation, and whole-body HOI.

\section{Method}
\label{sec:method}

\begin{figure}[tbp]
  \centering
  \includegraphics{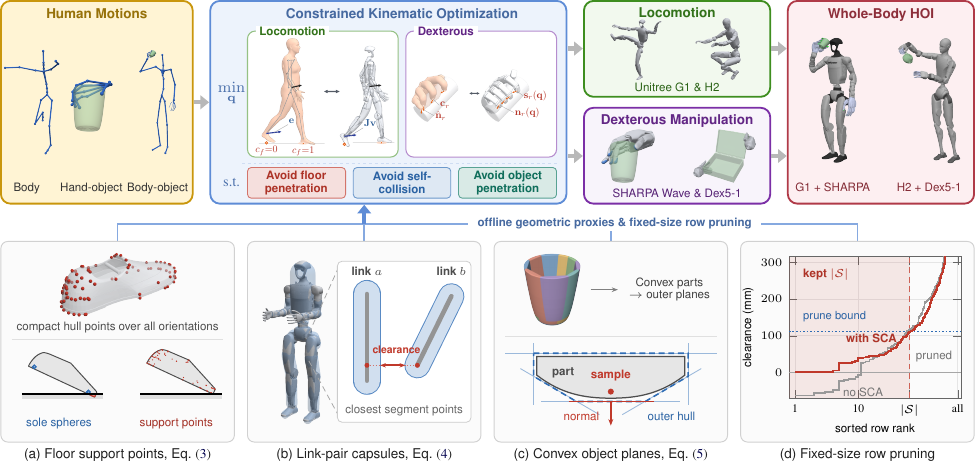}
  \caption{Overview of {\shortname}. Top: locomotion and dexterous manipulation share one constrained kinematic
  optimization and compose into whole-body HOI. Bottom: offline proxies replace online mesh queries, namely
  (a)~orientation-bounded foot support points, (b)~the closest capsule pair per link pair,
  and (c)~half-space planes on convex object parts. (d)~Candidate constraints
  are pruned to a fixed size, allowing each clip to compile into one static CPU loop; curves show sorted self-collision
  clearances with and without self-collision avoidance (SCA).}
  \label{fig:framework}
\end{figure}

As illustrated in \cref{fig:framework}, {\shortname} formulates locomotion, dexterous manipulation, and whole-body HOI
within a unified constrained kinematic optimization framework. We introduce the problem setup and manifold notation in
\cref{sec:problem}, the unified elastic QP formulation in \cref{sec:formulation}, the offline collision proxies and
fixed-size constraint pruning in \cref{sec:constraints}, the three task-specific formulations in
\cref{sec:loco,sec:dex,sec:hoi}, and static CPU compilation details in \cref{sec:impl}. \Cref{tab:notation} in
\cref{app:notation} summarizes all mathematical symbols used throughout the paper, while secondary regularizers,
schedules, and solver hyperparameters are detailed in \cref{app:params}. Throughout this section, $\lVert\cdot\rVert$
denotes the Euclidean $\ell_2$ norm on vectors (and the Frobenius norm on vertex matrices),
$\lVert\mathbf z\rVert_{\mathbf M}^2=\mathbf z^{\top}\mathbf M\mathbf z$ for any positive semidefinite matrix
$\mathbf M\succeq\mathbf 0$, and vector inequalities apply componentwise.

\subsection{Problem Setup}
\label{sec:problem}
Given a $T$-frame human demonstration $\mathbf x_{1:T}=(\mathbf x_1,\dots,\mathbf x_T)$ sampled at frame period
$\Delta t$ (whole-body poses for locomotion, a hand mesh or 3D keypoints with rigid or articulated object poses for
dexterous manipulation, or both for whole-body HOI), {\shortname} sequentially optimizes robot configurations
$\q_{1:T}=(\q_1,\dots,\q_T)$. At frame $t\in\{1,\dots,T\}$, the robot configuration
$\q_t\in\mathrm{SE}(3)\times\mathbb R^n$ (written $\q$ when the frame index is clear from context) comprises a 6-DoF
root pose in $\mathrm{SE}(3)$ (floating pelvis in the world frame for humanoids, or wrist pose in the object frame for
standalone hands) and actuated joint angles $\q_{\text{act}}\in\mathbb R^n$ across $n$ actuated degrees of freedom.
Local updates lie in the tangent space $\mathbb R^{n_v}$ of dimension $n_v=6+n$: a tangent step $\dq\in\mathbb R^{n_v}$
(stacking a 6D root twist and joint increments $\dq_{\text{act}}\in\mathbb R^n$) acts via manifold retraction
$\q\leftarrow\q\oplus\dq$, with inverse local difference $\q\ominus\q'\in\mathbb R^{n_v}$, using the $\mathrm{SO}(3)$
exponential and logarithmic maps on root orientation and vector addition on root translation and actuated joints.

A configuration $\q_t$ is kinematically valid when $\q_{\text{act}}$ respects hardware position and velocity bounds
relative to $\q_{t-1}$ and robot links avoid penetrating the ground plane ($z=0$), non-adjacent links, and object
trajectories within prescribed tolerances. Locomotion and dexterous manipulation solve frames sequentially, maintaining
temporal coherence through warm-starting, velocity bounds, joint damping, and post-solve hand filtering so that every
numerical subproblem remains small and fixed in dimension; whole-body HOI additionally inserts a banded whole-clip
Gauss--Newton smoother between per-frame QP passes (\cref{sec:hoi}).

\subsection{Unified Constrained Kinematic Formulation}
\label{sec:formulation}
Across all tasks, optimizing frame $t$ is cast as the constrained nonlinear least-squares problem
\begin{equation}
  \min_{\q\in\mathrm{SE}(3)\times\mathbb R^n}\
  f_t(\q)=\tfrac12\lVert\mathbf r_t(\q)\rVert^2
  \quad\text{s.t.}\quad
  \mathbf g(\q)\ge\boldsymbol\mu,\qquad
  \q\in\mathcal Q_t,
  \label{eq:retargeting}
\end{equation}
where $\mathbf r_t(\q)\in\mathbb R^{m_r}$ stacks $m_r$ weighted task residuals defining the scalar objective $f_t(\q)$,
$\mathcal C$ indexes all $|\mathcal C|$ candidate collision-avoidance rows (floor, self-collision, and object
non-penetration), $\mathbf g(\q)\in\mathbb R^{|\mathcal C|}$ stacks signed clearances $g_j(\q)$ ($j\in\mathcal C$,
positive when separated) with safety margins $\boldsymbol\mu\in\mathbb R^{|\mathcal C|}$, and
$\mathcal Q_t\subseteq\mathrm{SE}(3)\times\mathbb R^n$ enforces actuated joint position limits
$\q_{\min}\le\q_{\text{act}}\le\q_{\max}$ together with finite-difference velocity bounds relative to $\q_{t-1}$
(per-step box scaling is detailed in \cref{app:qp}). Linearizing $\mathbf r_t$ and $\mathbf g$ around the current
iterate $\q$ on a pruned active subset $\mathcal S\subseteq\mathcal C$ of fixed cardinality $|\mathcal S|$ yields the
elastic quadratic program
\begin{equation}
  \min_{\dq\in\mathbb R^{n_v},\ \boldsymbol\xi\in\mathbb R_{\ge 0}^{|\mathcal S|}}\
  \tfrac12\lVert\mathbf A\dq-\mathbf y\rVert^2
  + \tfrac12\lVert\dq\rVert_{\boldsymbol\Lambda}^2
  + \boldsymbol\rho^{\top}\boldsymbol\xi
  \quad\text{s.t.}\quad
  \mathbf J_{\mathcal S}\dq\ge\boldsymbol\mu_{\mathcal S}-\mathbf g_{\mathcal S}(\q)-\boldsymbol\xi,\qquad
  \mathbf l\le\dq\le\mathbf u.
  \label{eq:qp}
\end{equation}
Here $\mathbf A=\partial\mathbf r_t(\q)/\partial\q\in\mathbb R^{m_r\times n_v}$ is the task-residual tangent Jacobian,
$\mathbf y=-\mathbf r_t(\q)\in\mathbb R^{m_r}$, and $\boldsymbol\Lambda\in\mathbb R^{n_v\times n_v}$
($\boldsymbol\Lambda\succeq\mathbf 0$) is a diagonal damping matrix on tangent steps; on the active set $\mathcal S$,
$\mathbf g_{\mathcal S}(\q),\boldsymbol\mu_{\mathcal S}\in\mathbb R^{|\mathcal S|}$ and
$\mathbf J_{\mathcal S}=\partial\mathbf g_{\mathcal S}(\q)/\partial\q\in\mathbb R^{|\mathcal S|\times n_v}$ stack the
retained clearances, margins, and clearance Jacobians; $\boldsymbol\xi\in\mathbb R_{\ge 0}^{|\mathcal S|}$ is a
non-negative slack vector weighted by per-row $\ell_1$ penalties $\boldsymbol\rho\in\mathbb R_{>0}^{|\mathcal S|}$; and
$\mathbf l,\mathbf u\in\mathbb R^{n_v}$ are lower and upper tangent box bounds intersecting $\mathcal Q_t$ and optional
trust-region limits (\cref{app:qp}). Each subproblem is warm-started and solved with \texttt{ElastiQP} \citep{elastiqp}.

Placing motion tracking and contact targets inside the least-squares objective allows noisy demonstrations and
morphological mismatches to trade off smoothly without infeasibility, while the penalized slacks $\boldsymbol\xi$
\citep{nocedal} (\cref{tab:rho} in \cref{app:qp}) vanish whenever a feasible update exists and keep \cref{eq:qp}
solvable when linearized constraints conflict. As summarized in \cref{tab:tasks}, this single formulation supports
fixed-step velocity QPs for locomotion \citep{frax}, iterative trust-region SQP for hand-mesh (HM) and keypoint (KP)
dexterous manipulation \citep{toporetarget}, and multi-stage whole-body HOI (\cref{sec:hoi}). Two refinements reuse the
same linearized residual structure outside \cref{eq:qp}: damped Gauss--Newton surface polishing on a precomputed object
signed distance field (SDF) in HM mode and banded whole-clip smoothing in HOI.

\begin{table}[tbp]
  \centering
  \caption{Task instantiations of \cref{eq:retargeting,eq:qp} for Unitree G1 and SHARPA Wave (Unitree H2 and Dex5-1 in
  parentheses where different). Constraint entries report active budget $|\mathcal S|$ out of candidate count
  $|\mathcal C|$. Whole-body HOI retains the tuned sphere proxy on the body with a $-3$\,mm hand-pair margin so two
  hands can grasp small objects closely; mesh overlap is evaluated on original meshes.}
  \label{tab:tasks}
  \small
  \renewcommand{\arraystretch}{1.12}
  \setlength{\tabcolsep}{1.9pt}
  \begin{tabular}{@{}l c cc c@{}}
    \toprule
    & & \multicolumn{2}{c}{Dexterous manipulation} & \\
    \cmidrule(lr){3-4}
    Component & Locomotion & Hand mesh (HM) & Keypoints (KP) & Whole-body HOI \\
    \midrule
    Input & Body joints & Hand mesh + object & 21 keypoints + object & Body + hands + object \\
    Tangent variables $n_v$ & 35 (H2: 37, 2 head locked) & 28 (Dex5-1: 26) & 28 (Dex5-1: 26) & Body 35, hands $2\times28$ \\
    Objective $f_t$ & \makecell{Link tracking,\\foot stance} & \makecell{Contact anchors,\\keypoint \& style reg.} &
      Interaction mesh & \makecell{Hands: as KP;\\body: links, palms} \\
    \addlinespace[4pt]
    Floor rows & \makecell{170 foot + 112 body pts\\(H2: 191 + 120)} & \na & \na & 170 foot pts + 16 spheres \\
    Self-collision rows & \makecell{32 of 545 capsule pairs\\(H2: 32 of 615)} & Penalty in $f_{\text{HM}}$ &
      24 of 90 capsule pairs & \makecell{64 + 12 sphere pairs;\\hands: as KP} \\
    Object rows & \na & 32 deepest hand pts & 96 of 288 & Hands: as KP \\
    Margin $\mu$ & 1\,mm (floor), 2\,mm (self) & $-3$\,mm & $-1$\,mm & \makecell{1--2\,mm (body), $-1$\,mm (KP),\\$-3$\,mm (hand pairs)} \\
    \addlinespace[4pt]
    Solver schedule & 2 QP steps / frame & SQP ($\le 40$) + SDF polish & SQP ($\le 10$) & \makecell{KP hands + 3 body QP passes\\+ whole-clip smoothing} \\
    \bottomrule
  \end{tabular}
\end{table}

\subsection{Offline Collision Proxies and Fixed-Size Pruning}
\label{sec:constraints}
\suppressfloats[t]

\begin{figure}[!htbp]
  \centering
  \begin{subfigure}[t]{0.322\linewidth}\centering
  \includegraphics[page=1]{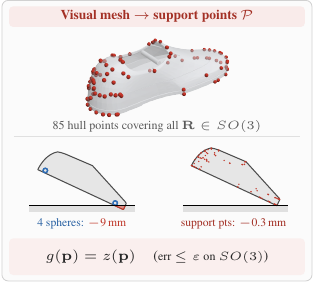}
  \caption{Floor support points (\cref{eq:support}).}
  \label{fig:geom_foot}
\end{subfigure}\hfill
\begin{subfigure}[t]{0.322\linewidth}\centering
  \includegraphics[page=2]{figures/main/fig_geometry.pdf}
  \caption{Link-pair capsules (\cref{eq:capsules}).}
  \label{fig:geom_capsules}
\end{subfigure}\hfill
\begin{subfigure}[t]{0.322\linewidth}\centering
  \includegraphics[page=3]{figures/main/fig_geometry.pdf}
  \caption{Convex object planes (\cref{eq:planes}).}
  \label{fig:geom_cup}
\end{subfigure}

\vspace{4pt}

\begin{subfigure}[t]{\linewidth}\centering
  \includegraphics[page=4]{figures/main/fig_geometry.pdf}
  \caption{Fixed-size active-row pruning and static compilation, illustrated with all \GeoSelfPairs{} G1 capsule-pair
  clearances ($|\mathcal S|=\GeoSelfBudget$).}
  \label{fig:geom_prune}
\end{subfigure}
  \caption{Offline collision proxies and fixed-size constraint pruning: (a)~orientation-bounded support points,
  (b)~link-pair bounding capsules with closed-form closest segment points, (c)~plane-reduced convex object parts, and
  (d)~fixed-size active-set pruning compiled into one static CPU loop.}
  \label{fig:geometry}
\end{figure}

To avoid expensive online mesh collision queries and dynamic active-set shapes, {\shortname} precomputes lightweight
geometric proxies once per robot or object, as illustrated in \cref{fig:geometry}, reducing clearance and Jacobian evaluations to
vectorized closed-form operations (construction details in \cref{app:proxies}).

\paragraph{Floor support points.}
Approximating feet with capsules or a few sole spheres leaves toes, heels, and lateral edges exposed during ankle
pitch and roll, as shown in \cref{fig:geom_foot}, whereas constraining all visual-mesh vertices is needlessly costly. Let
$\mathcal V\subset\mathbb R^3$ denote the convex-hull vertices of a link mesh in its local frame and
$\mathbf e_z=(0,0,1)^{\top}$ the world upward unit normal. Because ground clearance under link orientation
$\mathbf R\in\mathrm{SO}(3)$ depends only on the extreme vertex along the local downward direction
$\mathbf d=-\mathbf R^{\top}\mathbf e_z\in\mathbb S^2$ on the unit sphere $\mathbb S^2\subset\mathbb R^3$, we select
offline a compact subset $\mathcal P\subseteq\mathcal V$ via greedy set cover over densely sampled directions on
$\mathbb S^2$ (\cref{app:proxies}) such that
\begin{equation}
  \max_{\mathbf R\in\mathrm{SO}(3)}
  \left[
    \min\limits_{\mathbf p\in\mathcal P}(\mathbf R\mathbf p)_z
    -
    \min\limits_{\tilde{\mathbf v}\in\mathcal V}(\mathbf R\tilde{\mathbf v})_z
  \right]
  \le \varepsilon,
  \label{eq:support}
\end{equation}
where $(\cdot)_z$ extracts the vertical coordinate and $\varepsilon>0$ is the height-approximation tolerance. At
$\varepsilon\approx 1$\,mm, greedy selection compresses over $1{,}000$ foot hull vertices to 85 empirically verified
support points per foot on G1 (96 and 95 on H2); at configuration $\q$, each retained point $\mathbf p\in\mathcal P$
with world position $\mathbf x_{\mathbf p}(\q)\in\mathbb R^3$ contributes a scalar floor clearance
$g_{\mathbf p}(\q)=(\mathbf x_{\mathbf p}(\q))_z$ in \cref{eq:qp}. The same construction is applied to every non-foot
visual link mesh (capturing features omitted by collision spheres, such as G1's rubber hands and H2's knee shells),
retaining each non-foot link's 4 lowest support points per step during crawling, kneeling, and getting-up motions.

\paragraph{Link-pair bounding capsules.}
For self-collision avoidance (SCA) on humanoids and dexterous hands, each link $a$ is enclosed offline by a small index
set $\mathcal I_a$ of fitted capsules (one capsule on standard links, two on flat hands and feet;
\cref{fig:geom_capsules,app:proxies}), where capsule $i\in\mathcal I_a$ has world-frame centerline segment
$[\mathbf p_i^0(\q),\mathbf p_i^1(\q)]\subset\mathbb R^3$ and radius $r_i>0$. On humanoid links, capsule radii are
shrunk by 5\,mm relative to the visual hull so fast close limb passes are not deflected prematurely. Excluding adjacent
links and pairs that cannot collide within joint limits yields 545 candidate capsule pairs across 36 capsules on G1 and
615 pairs across 38 capsules on H2 (90 pairs across 15 finger capsules in KP mode). The signed clearance between
non-adjacent links $a$ and $b$ is
\begin{equation}
  g^{\text{self}}_{ab}(\q)=
  \min\limits_{i\in\mathcal I_a,\ j\in\mathcal I_b}
  \left(
    \lVert\mathbf x_{ij}(\q)-\mathbf x_{ji}(\q)\rVert - r_i - r_j
  \right),
  \label{eq:capsules}
\end{equation}
where $\mathbf x_{ij}(\q)\in[\mathbf p_i^0(\q),\mathbf p_i^1(\q)]$ and
$\mathbf x_{ji}(\q)\in[\mathbf p_j^0(\q),\mathbf p_j^1(\q)]$ are the closest segment points computed in closed form.
Whenever the centerline segments do not intersect, $\mathbf x_{ij}-\mathbf x_{ji}$ provides a well-defined contact
normal and analytic Jacobian even under shallow penetration, requiring a single distance evaluation per capsule pair
rather than an all-pairs sphere block.

\paragraph{Plane-reduced convex object parts.}
Manipulated objects are decomposed offline into convex parts \citep{coacd}, and each convex part $P$ is
outer-approximated by at most $N_{\text{pl}}=32$ hull facet planes $(\mathbf m_k,\beta_k)$
($k\in\{1,\dots,N_{\text{pl}}\}$), with outward unit normal $\mathbf m_k\in\mathbb S^2$ and scalar offset
$\beta_k\in\mathbb R$, chosen via normal coverage and minimax outer-error refinement (\cref{fig:geom_cup,app:proxies}).
For a robot hand surface sample $\mathbf h(\q)\in\mathbb R^3$ expressed in the object frame, the plane-based clearance
against part $P$ is
\begin{equation}
  g^{\text{obj}}_P(\mathbf h(\q))=
  \max\limits_{1\le k\le N_{\text{pl}}}
  \big(\mathbf m_k^{\top}\mathbf h(\q)-\beta_k\big),
  \label{eq:planes}
\end{equation}
which lower-bounds the true signed distance to $P$ because the half-spaces
$\{\mathbf x\in\mathbb R^3:\mathbf m_k^{\top}\mathbf x\le\beta_k\}$ enclose $P$. Each sample linearizes $g^{\text{obj}}_P$ on its
maximizing plane $k^{\star}=\argmax_{1\le k\le N_{\text{pl}}}(\mathbf m_k^{\top}\mathbf h(\q)-\beta_k)$, enforcing
conservative non-penetration via inner products at a millimeter-scale outer standoff.

\paragraph{Fixed-size constraint pruning.}
As shown in \cref{fig:geom_prune}, if each proxy surface point moves by at most $\delta>0$ within a solver step, any
pairwise self-collision clearance shrinks by at most $2\delta$, so candidates $j\in\mathcal C$ satisfying
$g_j(\q)>\mu_j+2\delta$ cannot violate their safety margins within the step and are safely discarded; constraints
against a static floor or stationary object require only $\delta$ (kinematic ancestor-axis bounds are derived in
\cref{app:qp}). For static compilation, foot support points enter in full, each non-foot link keeps its 4 lowest floor
points, humanoid SCA keeps $|\mathcal S|=32$ smallest-clearance capsule pairs, KP mode keeps 96 of 288 object rows and
24 of 90 finger-capsule rows, and HM mode keeps the 32 deepest hand samples across the four nearest convex parts.
Across 51{,}409 frame transitions on our eight-clip LAFAN1 stress subset, the 33rd capsule pair stays at least 41.4\,mm
above its margin on G1 (median 107.9\,mm, zero next-frame margin entries) and 45.7\,mm on H2 (median 126.9\,mm, two
entries at most 0.4\,mm inside the margin); in KP mode on 10 GRAB clips, 75.1\% of frames prune object rows with a
15.6\,mm median first-pruned clearance and zero pruned penetrations (\cref{app:qp}). Where floating-base or object
motion is not a priori bounded, iterative updates refresh $\mathcal S$ at every step.

\subsection{Humanoid Locomotion Retargeting}
\label{sec:loco}
{\shortname} adapts human skeletons to robot morphology via a uniform chain-length scale $s>0$ (summed leg plus
upper-body chain length), rest-pose ankle height alignment, and zero-pose orientation offsets
(\cref{app:loco_obj,app:smplx_rest}); on H2, the untracked head pitch and yaw joints are locked at zero so floor and
self-collision rows displace the arms rather than twisting the head. During human foot stance, each ankle's horizontal
position target holds the contact segment's mean horizontal position with smooth entry and exit ramps
(\cref{app:loco_obj}). Parameterizing each step by configuration tangent velocity
$\mathbf v=\dq/\Delta t\in\mathbb R^{n_v}$, {\shortname} minimizes
\begin{equation}
  f_{\text{loco}}(\mathbf v)=
  \tfrac12\lVert\mathbf J(\q)\mathbf v-\kappa\,\mathbf e_t(\q)\rVert_{\mathbf W}^2
  +\tfrac12\sum_{f\in\{\mathrm L,\mathrm R\}} c_f(t)\big(E_{\text{ns},f}(\mathbf v)+E_{\text{pl},f}(\mathbf v)\big)
  +f_{\text{reg}}^{\text{loco}}(\mathbf v)
  +\tfrac12\lVert\mathbf v\rVert_{\boldsymbol\Lambda_v}^2.
  \label{eq:loco}
\end{equation}
Across $N_{\text{link}}$ tracked body links, $\mathbf J(\q)\in\mathbb R^{6N_{\text{link}}\times n_v}$ stacks spatial
link Jacobians, $\mathbf e_t(\q)\in\mathbb R^{6N_{\text{link}}}$ stacks $\mathrm{SE}(3)$ position and $\mathrm{SO}(3)$
log-orientation residuals to the scaled human link targets, $\mathbf W\succeq\mathbf 0$ is a diagonal task-weight
matrix, $\kappa>0$ is the proportional tracking gain, and $\boldsymbol\Lambda_v\succeq\mathbf 0$ damps joint velocities.
For each foot $f\in\{\mathrm L,\mathrm R\}$, the stance weight $c_f(t)\in[0,1]$ (inferred from human foot height and
speed and cosine-ramped over four frames at touch-down and lift-off) gates two quadratic stance terms:
$E_{\text{ns},f}(\mathbf v)$, which damps horizontal slip of the lowest-edge weighted sole centroid, and
$E_{\text{pl},f}(\mathbf v)$, which pulls low sole support points vertically toward the floor margin; meanwhile,
$f_{\text{reg}}^{\text{loco}}(\mathbf v)$ matches pelvis linear velocity to the target root velocity and damps joint
accelerations locally on self-colliding limbs (\cref{app:loco_obj,tab:params}). Enforcing the discrete control barrier
function (CBF) inequality
$\mathbf J_{\mathcal S}\mathbf v\ge -\gamma\big(\mathbf g_{\mathcal S}(\q)-\boldsymbol\mu_{\mathcal S}\big)-\gamma\boldsymbol\xi$
with barrier rate $\gamma>0$ recovers \cref{eq:qp} under $\dq=\Delta t\,\mathbf v$ at $\gamma\Delta t=1$ (with velocity-form slack $\gamma\boldsymbol\xi$ in m/s; \cref{app:qp}). After converging
frame~0, {\shortname} executes two re-linearized QP steps per frame under whole-body floor support-point and capsule
self-collision constraints.

\subsection{Dexterous Hand-Object Retargeting}
\label{sec:dex}
{\shortname} supports both MANO hand meshes \citep{mano,grab,arctic,oakink2} and 3D hand keypoints under the shared
plane-reduced convex-part constraint layer summarized in \cref{tab:tasks}. Bimanual sequences mirror the left hand to a canonical
right hand, solve each hand in the object frame for configuration $\q\in\mathrm{SE}(3)\times\mathbb R^n$, and mirror
back in closed form; in HM mode, two alternating rounds then re-solve each hand against the other hand's capsules on the
frames where the hands come within a 2\,mm inter-hand margin (\cref{app:dex_obj}).

\paragraph{Hand-mesh (HM) mode.}
Following contact-anchor correspondence \citep{card}, each active contacting human hand region $r\in\mathcal R_t$ at
frame $t$ defines an object-frame surface anchor $(\mathbf c_{r,t},\hat{\mathbf n}_{r,t})\in\mathbb R^3\times\mathbb S^2$
(target contact position and unit normal) paired with a robot finger pad. Denoting the selected robot pad point and
outward unit normal by $\mathbf s_r(\q)\in\mathbb R^3$ and $\mathbf n_r(\q)\in\mathbb S^2$, {\shortname} minimizes
\begin{equation}
  f_{\text{HM}}(\q)=
  \tfrac12\sum_{r\in\mathcal R_t} \omega_r^2\Big(
    w_c^2\lVert\mathbf s_r(\q)-\mathbf c_{r,t}\rVert^2
    + w_c^2\lambda\ell^2\big(1-\mathbf n_r(\q)^{\top}\hat{\mathbf n}_{r,t}\big)
    + w_{\text{fix}}^2\lVert\mathbf s_r(\q)-\mathbf s_r(\q_{t-1})\rVert^2
  \Big)
  + f_{\text{reg}}^{\text{HM}}(\q),
  \label{eq:hm}
\end{equation}
where $\omega_r\in[1,1.5]$ prioritizes fingertips and higher-force contacts, $w_c>0$ weights contact-point attraction,
dimensionless weight $\lambda>0$ and characteristic length scale $\ell>0$ scale normal alignment (noting that
$1-\mathbf n_r^{\top}\hat{\mathbf n}_{r,t}=\tfrac12\lVert\mathbf n_r-\hat{\mathbf n}_{r,t}\rVert^2$ for unit normals,
which preserves the least-squares form of \cref{eq:retargeting}), $w_{\text{fix}}\ge 0$ damps frame-to-frame anchor slip
relative to $\mathbf s_r(\q_{t-1})$, and $f_{\text{reg}}^{\text{HM}}(\q)$ collects keypoint-prior, posture-style,
temporal-smoothness, soft capsule self-clearance, and soft object-penetration regularizers (explicit formulas in
\cref{app:dex_obj,tab:params_dex}). Warm-starting from KP mode and filling open container cavities outside the grasp
region (\cref{app:proxies,app:fail_dex}), HM runs up to 40 trust-region SQP iterations. To compensate for conservative
outer-plane standoff while curbing penetration, HM moves anchors deeper than $1.0$\,mm inside the object out to $1.0$\,mm
along the object SDF gradient, filters contact-proximate wrist poses in a denoised object frame on rigid objects (in the world frame on articulated
ones), and applies four
damped Gauss--Newton surface-polish steps on a precomputed $2$\,mm object SDF grid (one SDF grid per rigid part on
articulated objects) with information-weighted temporal smoothing (\cref{app:dex_obj}).

\paragraph{Keypoint (KP) mode.}
When only 21 hand keypoints are available, {\shortname} constructs a per-frame Delaunay tetrahedralization over $N_v$
interaction vertices (21 hand keypoints plus sampled object surface points) and minimizes the Laplacian interaction-mesh
energy \citep{omniretarget,toporetarget}
\begin{equation}
  f_{\text{KP}}(\q)=
  \tfrac12\lVert\mathbf L(\mathbf P(\q))-\mathbf L(\hat{\mathbf P}_t)\rVert^2
  + f_{\text{reg}}^{\text{KP}}(\q),\qquad
  \mathbf L_i(\mathbf P)=\mathbf p_i-\sum_{j\in\mathcal N(i)} w_{ij}\,\mathbf p_j,
  \label{eq:lap}
\end{equation}
where $\mathbf P(\q),\hat{\mathbf P}_t\in\mathbb R^{N_v\times 3}$ stack the robot-object and scaled human-object
vertices (with $i$-th row $\mathbf p_i\in\mathbb R^3$), $\mathbf L(\mathbf P)\in\mathbb R^{N_v\times 3}$ stacks the
Laplacian coordinates over each vertex's Delaunay 1-ring neighborhood $\mathcal N(i)$ with normalized distance-decaying
weights $w_{ij}>0$ ($\sum_{j\in\mathcal N(i)}w_{ij}=1$), and $f_{\text{reg}}^{\text{KP}}(\q)$ gathers bone-direction and
temporal-smoothness regularizers (\cref{app:dex_obj,tab:params_dex}). KP runs up to 10 SQP iterations per frame under
plane-reduced object and finger-capsule self-collision constraints.

\subsection{Whole-Body Human-Object Interaction}
\label{sec:hoi}
For SMPL-X demonstrations with real-size objects \citep{smplx}, uniformly scaling the scene by the human-to-robot
chain-length ratio $s>0$ leaves arm-reach and head-clearance mismatches. {\shortname} therefore composes its dexterous
and locomotion solvers across three decoupled stages (detailed component definitions and weights are given in
\cref{app:hoi_components,tab:params_hoi}).

\paragraph{Object-frame grasping and body-relative object placement.}
First, each hand is retargeted in the object frame via the KP objective in \cref{eq:lap} under plane and finger-capsule
constraints (solving both hands jointly when they overlap), fixing finger trajectories and yielding object-frame palm
targets. Resting objects remain stationary on the scaled support surface, whereas lifted objects receive a body-relative
translation offset $\mathbf t\in\mathbb R^3$ by minimizing the body-object Laplacian energy
\begin{equation}
  \min_{\mathbf t\in\mathbb R^3}\
  \big\lVert\mathbf L\big(\mathbf B_t,\ \mathbf O_t+\mathbf 1\mathbf t^{\top}\big)
  - s\,\mathbf L\big(\hat{\mathbf B}_t,\ \hat{\mathbf O}_t\big)\big\rVert^2,
  \label{eq:objplace}
\end{equation}
where $\hat{\mathbf B}_t,\mathbf B_t\in\mathbb R^{N_b\times 3}$ stack $N_b$ human and palm-free robot body, head, and
support-table points, $\hat{\mathbf O}_t,\mathbf O_t\in\mathbb R^{N_o\times 3}$ stack $N_o$ human and scene-placed
object surface samples, $\mathbf 1\in\mathbb R^{N_o}$ is the all-ones vector shifting every row of $\mathbf O_t$ by
$\mathbf t$, and $\mathbf L(\cdot,\cdot)$ evaluates the Laplacian operator of \cref{eq:lap} on the concatenated point
set. Because $\mathbf L$ is linear in vertex coordinates, \cref{eq:objplace} solves in closed form and is temporally
smoothed; head-proximate interactions instead place the object relative to the robot eyes under six-slab head-clearance
constraints (\cref{app:hoi_components}), while object orientation follows the demonstration.

\paragraph{Whole-body tracking and clip smoothing.}
Second, a two-pass locomotion QP extending \cref{eq:loco} tracks the scaled body links and world-space palm targets
(first identifying active body and hand-body collision pairs, then enforcing them), blending each palm target smoothly
by hand-to-object distance between the object-relative grasp palm near contact and the scaled human palm in free space.
Third, a banded whole-clip Gauss--Newton smoother penalizes joint accelerations across $t=1,\dots,T$ while preserving
palm poses, stance feet, limb directions, pelvis trajectory, and palm-free trunk orientations (preventing trunk tilt
during reaching), followed by a final per-frame collision-enforced QP pass and single-part rigid-grasp alignment
(\cref{app:hoi_components}).

\subsection{Implementation Details}
\label{sec:impl}
{\shortname} is implemented in JAX \citep{jax} on top of \texttt{frax} \citep{frax} and \texttt{ElastiQP}
\citep{elastiqp}, using \texttt{float64} precision for millimeter-scale QP conditioning. Because active constraint
budgets $|\mathcal S|$ are fixed, the entire per-clip optimization and analytic Jacobians compile into one static
\texttt{lax.scan} loop on CPU. Clips of arbitrary length $T$ and subject proportions share a single compiled kernel and
can be batched across CPU processes, while all benchmark speeds are measured on a single performance core of an Intel
Core Ultra 7 265K CPU (\cref{app:timing}).

\section{Unified Evaluation Protocol}
\label{sec:metrics}

Prior retargeting studies lack a standardized benchmark protocol, reporting incompatible error definitions, thresholds,
and proxy-dependent clearances. \Cref{tab:metrics} organizes our evaluation around six kinematic properties shared
across locomotion, dexterous manipulation, and whole-body HOI that downstream policies inherit directly, paired with
single-thread solve speed (\cref{app:metrics}).

\begin{table}[!htbp]
  \centering
  \caption{Core evaluation metrics across six shared kinematic properties and solve speed for all three tasks.
  Threshold suffixes (@$k$, /P$m$) are in millimeters; formal definitions appear in \cref{app:metrics}.}
  \label{tab:metrics}
  \small
  \renewcommand{\arraystretch}{1.15}
  \setlength{\tabcolsep}{0pt}
  \begin{tabular*}{\linewidth}{@{\extracolsep{\fill}} l l l l @{}}
    \toprule
    Property & Locomotion & Dexterous & Whole-body HOI \\
    \midrule
    Pose shape & MPJPE \citep{h2o}, Fidelity \citep{phuma} &
      \makecell[tl]{$E_\text{dir}$, $E_\text{key}$, $E_\text{dist}$ \citep{teleopit},\\motion pres.\ \citep{geort}} & Limb dir. \\
    Placement & g-MPJPE \citep{h2o}, pelvis rot. & Wrist rot., wrist pos. & Obj.\ drift \\
    Contact & Float, Slide &
      \makecell[tl]{C@2/P3 \citep{card},\\C@5/P2, F1@5 \citep{morphometric}} & C@2/P3, C@5/P2 \\
    Penetration & Foot@2 \citep{reactor} & Max pen.\ \citep{card}, Pen@2 \citep{toporetarget} & Pen@2, Max pen. \\
    Self-penetration & Self@10 \citep{reactor} & Self@2, hand overlap & Self pen., inter-hand pen. \\
    Smoothness & Joint jerk & Joint and wrist acc. & Body joint acc. \\
    \midrule
    Speed & \multicolumn{3}{c@{}}{Solve-only FPS (single CPU thread)} \\
    \bottomrule
  \end{tabular*}
\end{table}

Five principles govern this protocol:
\begin{enumerate}
  \item \emph{Violation frame shares rather than mean depths.} Because clip-averaged depth conceals brief severe spikes,
        penetration metrics report the percentage of frames exceeding physically meaningful thresholds \citep{reactor},
        namely Foot@2 ($>2$\,mm floor penetration), Self@10 ($>10$\,mm body self-penetration), Pen@2 ($>2$\,mm
        hand-object penetration), and Self@2 ($>2$\,mm finger self-penetration).
  \item \emph{Evaluation on original meshes.} All clearances are evaluated on full robot visual/collision meshes and
        watertight object meshes rather than optimization proxies, avoiding self-serving simplifications. Thin-walled
        open containers use filled volumes in dexterous evaluation \citep{card}, while whole-body HOI excludes the
        human-occupied interior pocket so valid in-rim grasps are not penalized (\cref{app:metrics,app:fail_dex}).
  \item \emph{Contact conditioned on human contact.} Foot floating ($>30$\,mm) and horizontal sliding are scored only
        during human stance, and hand contact recall only at ground-truth human contact anchors, preventing false
        rewards when the demonstrator releases an object.
  \item \emph{Scale-invariant pose fidelity.} Whole-body tracking compares against a uniformly scaled human skeleton and
        hand keypoint errors are normalized by palm length in the local palm frame, isolating posture accuracy from
        overall size mismatch.
  \item \emph{Coupled reporting of competing goals.} Smoothness is never ranked in isolation because an immobile robot
        incurs zero jerk or acceleration, and penetration-gated contact recall C@$k$/P$m$ credits a human anchor at
        distance threshold $k$\,mm only when the contacting robot link penetrates the object by at most $m$\,mm.
\end{enumerate}

All metrics above are kinematic; downstream closed-loop physics policy learning is evaluated on BONES-SEED in
\cref{sec:loco_downstream}.

\section{Experiments: Humanoid Locomotion}
\label{sec:exp_loco}

We first evaluate {\shortname} on whole-body humanoid locomotion to test whether its hull support-point floor
constraints and bounding-capsule self-collision constraints suppress contact and collision artifacts while maintaining
high single-thread CPU speed.

\subsection{Experimental Setup}
\label{sec:loco_setup}
\paragraph{Datasets and robots.} We evaluate across three flat-floor motion-capture benchmarks at 30\,FPS (with
100STYLE and BONES-SEED downsampled to 30\,FPS): LAFAN1 \citep{lafan1}, 100STYLE \citep{style100}, and a stratified
1{,}200-move benchmark from BONES-SEED \citep{bonesseed}, retargeting onto the 29-DoF Unitree G1 and 31-DoF Unitree H2
humanoids. {\shortname} runs with whole-body floor support points and capsule self-collision avoidance enabled by
default from either SOMA skeletal input \citep{soma} or SMPL-X body meshes \citep{smplx}, and all methods are scored
against a shared SMPL-X reference.

\paragraph{Baselines.} We compare against six baselines run unmodified from their official releases: GMR \citep{gmr}
(evaluated on both BVH and SMPL-X where supported), UMR \citep{umr}, ProtoMotions \citep{protomotions,maskedmimic,mink},
PHC \citep{phc,asap}, OmniRetarget \citep{omniretarget,holosoma}, and SOMA-Retargeter \citep{somaretargeter}. Split
statistics and H2 kinematic ports appear in \cref{app:datasets}, and the uniform single-thread timing protocol appears
in \cref{app:timing}.

\paragraph{Metrics.} Following \cref{tab:metrics}, tracking quality is evaluated via root-relative MPJPE and global
g-MPJPE across 12 limb joints \citep{h2o}, pelvis orientation error, and PHUMA motion fidelity \citep{phuma}. Physical
plausibility is scored on original robot meshes in MuJoCo \citep{mujoco} via Foot@2, stance Float ($>30$\,mm) and
horizontal Slide, Self@10 \citep{reactor}, and RMS joint jerk; supplementary metrics covering limb directions,
end-effector errors, whole-body floor penetration, joint jumps, and limit violations are reported in \cref{app:loco}.

\subsection{Main Quantitative Results}
\label{sec:loco_results}

\begin{table}[tbp]
  \centering
  \caption{Locomotion retargeting on \textbf{Unitree G1}, best per block in bold (Jerk is not ranked alone,
  \cref{sec:metrics}). {\shortname} runs with default floor support points and capsule SCA. Unlabeled baselines use
  SMPL-X input; non-SMPL-X input modalities are indicated in parentheses (on LAFAN1, SOMA-Retargeter uses SOMA inverted
  from SMPL-X). $^\dagger$\,Evaluated on every fourth clip.}
  \label{tab:loco_g1}
  \small
  \renewcommand{\arraystretch}{0.92}
  \setlength{\tabcolsep}{0.7pt}
  \begin{tabular}{@{}l *{10}{C{1.25cm}}@{}}
    \toprule
    & \multicolumn{4}{c}{Tracking} & \multicolumn{5}{c}{Physical plausibility} & \\
    \cmidrule(lr){2-5}\cmidrule(lr){6-10}
    Method & \hd{MPJPE}{(mm) $\downarrow$} & \hd{g-MPJPE}{(mm) $\downarrow$} & \hd{Pelvis}{(deg) $\downarrow$} &
      \hd{Fidelity}{(\%) $\uparrow$} & \hd{Foot@2}{(\%) $\downarrow$} & \hd{Float}{(\%) $\downarrow$} &
      \hd{Slide}{(cm/s) $\downarrow$} & \hd{Self@10}{(\%) $\downarrow$} & \hd{Jerk}{(rad/s$^3$) $\downarrow$} &
      \hd{FPS}{$\uparrow$} \\
    \midrule
\multicolumn{11}{l}{\textit{LAFAN1 (Unitree-40, 40 clips, 0.26\,M frames)}} \\
\rowcolor{emrrow} {\shortname} (SOMA) & 63.2 & 86.4 & \textbf{0.94} & 94.4 & \textbf{0} & 0.01 & \textbf{4.7} & \textbf{0} & 428 & \textbf{1{,}823} \\
\rowcolor{emrrow} {\shortname} (SMPL-X) & \textbf{53.1} & \textbf{59.1} & 1.00 & \textbf{98.6} & \textbf{0} & \textbf{${<}0.01$} & 5.5 & \textbf{0} & 449 & 1{,}820 \\
GMR (BVH) & 69.5 & 646.9 & 7.60 & 37.7 & 8.98 & 13.6 & 6.0 & 5.85 & 1{,}698 & 703 \\
GMR & 96.7 & 770.5 & 14.1 & 0.8 & 19.3 & 29.8 & 10.3 & 3.41 & 1{,}470 & 665 \\
UMR & 60.8 & 71.6 & 9.87 & 35.7 & 1.04 & 0.09 & 12.2 & 1.25 & 604 & 110 \\
ProtoMotions & 74.9 & 862.4 & 26.8 & 7.0 & 31.5 & 25.4 & 17.7 & 9.42 & 259 & 312 \\
PHC (SMPL) & 108.6 & 1288.7 & 11.3 & 2.1 & ${<}0.01$ & 99.8 & 53.9 & 1.24 & 5 & 49 \\
OmniRetarget (BVH) & 57.9 & 143.8 & 14.6 & 29.3 & 2.49 & 1.58 & 10.8 & 6.09 & 644 & 4.5 \\
SOMA-Retargeter (SOMA) & 58.7 & 292.9 & 6.20 & 79.1 & 65.9 & 0.03 & 5.5 & 6.18 & 1{,}411 & 37 \\
\midrule
\multicolumn{11}{l}{\textit{100STYLE (bench800, 800 clips, 0.24\,M frames)}} \\
\rowcolor{emrrow} {\shortname} (SOMA) & 64.6 & \textbf{58.0} & \textbf{0.56} & 98.8 & \textbf{0} & 0.47 & 6.3 & \textbf{0} & 274 & \textbf{1{,}661} \\
\rowcolor{emrrow} {\shortname} (SMPL-X) & 62.7 & 68.7 & 0.66 & 98.4 & \textbf{0} & 0.42 & 9.3 & \textbf{0} & 327 & 1{,}612 \\
GMR & 93.3 & 294.3 & 10.1 & 37.6 & ${<}0.01$ & 97.8 & 12.4 & 8.72 & 1{,}196 & 641 \\
UMR & 67.5 & 76.1 & 5.10 & 89.9 & 0.02 & \textbf{${<}0.01$} & 14.8 & 2.47 & 449 & 147 \\
ProtoMotions & 85.9 & 308.7 & 24.7 & 0.1 & 1.23 & 79.3 & 26.8 & 38.8 & 130 & 234 \\
PHC (SMPL) & 72.0 & 407.1 & 11.4 & 71.5 & 14.8 & 34.5 & 25.7 & 7.09 & 59 & 30 \\
OmniRetarget$^{\dagger}$ & \textbf{55.7} & 87.0 & 12.3 & 79.6 & 3.11 & 0.06 & \textbf{3.7} & 47.6 & 576 & 3.8 \\
SOMA-Retargeter (SOMA) & 68.9 & 101.5 & 0.71 & \textbf{99.1} & 21.4 & 0.09 & 4.7 & 19.9 & 837 & 35 \\
\midrule
\multicolumn{11}{l}{\textit{BONES-SEED (bench1200, 1{,}200 moves, 0.27\,M frames)}} \\
\rowcolor{emrrow} {\shortname} (SOMA) & \textbf{72.3} & \textbf{71.8} & 2.57 & \textbf{96.1} & \textbf{0} & \textbf{0.10} & 2.9 & \textbf{0} & 225 & 1{,}474 \\
\rowcolor{emrrow} {\shortname} (SMPL-X) & 75.5 & 77.0 & \textbf{0.55} & 95.6 & \textbf{0} & 0.12 & 3.5 & \textbf{0} & 212 & \textbf{1{,}478} \\
GMR & 101.1 & 184.6 & 13.1 & 69.4 & 5.05 & 64.6 & 4.6 & 11.1 & 953 & 722 \\
UMR & 74.0 & 76.3 & 7.93 & 91.4 & 1.53 & 1.29 & 7.0 & 2.50 & 327 & 143 \\
ProtoMotions & 79.8 & 266.6 & 18.8 & 8.8 & 16.1 & 36.3 & 12.4 & 33.1 & 105 & 211 \\
PHC (SMPL) & 73.4 & 297.0 & 16.4 & 64.6 & 12.0 & 43.8 & 11.2 & 7.96 & 68 & 25 \\
OmniRetarget$^{\dagger}$ & 74.1 & 121.6 & 27.9 & 34.8 & 2.65 & 1.19 & 3.1 & 40.0 & 533 & 2.3 \\
SOMA-Retargeter (SOMA) & 73.8 & 88.5 & 2.81 & 93.2 & 71.2 & 0.44 & \textbf{1.3} & 7.93 & 794 & 35 \\
    \bottomrule
  \end{tabular}
\end{table}

\begin{table}[tbp]
  \centering
  \caption{Locomotion retargeting on \textbf{Unitree H2}; layout and input-modality notation follow \cref{tab:loco_g1}.
  $^*$\,Kinematic parameters supplied by us.}
  \label{tab:loco_h2}
  \small
  \renewcommand{\arraystretch}{0.92}
  \setlength{\tabcolsep}{0.7pt}
  \begin{tabular}{@{}l *{10}{C{1.25cm}}@{}}
    \toprule
    & \multicolumn{4}{c}{Tracking} & \multicolumn{5}{c}{Physical plausibility} & \\
    \cmidrule(lr){2-5}\cmidrule(lr){6-10}
    Method & \hd{MPJPE}{(mm) $\downarrow$} & \hd{g-MPJPE}{(mm) $\downarrow$} & \hd{Pelvis}{(deg) $\downarrow$} &
      \hd{Fidelity}{(\%) $\uparrow$} & \hd{Foot@2}{(\%) $\downarrow$} & \hd{Float}{(\%) $\downarrow$} &
      \hd{Slide}{(cm/s) $\downarrow$} & \hd{Self@10}{(\%) $\downarrow$} & \hd{Jerk}{(rad/s$^3$) $\downarrow$} &
      \hd{FPS}{$\uparrow$} \\
    \midrule
\multicolumn{11}{l}{\textit{LAFAN1 (Unitree-40, 40 clips, 0.26\,M frames)}} \\
\rowcolor{emrrow} {\shortname} (SOMA) & 74.0 & 121.1 & \textbf{0.93} & 83.5 & \textbf{0} & \textbf{0.02} & \textbf{5.0} & \textbf{0} & 451 & 1{,}600 \\
\rowcolor{emrrow} {\shortname} (SMPL-X) & \textbf{65.0} & \textbf{95.5} & 1.00 & \textbf{96.4} & \textbf{0} & \textbf{0.02} & 5.3 & \textbf{0} & 442 & \textbf{1{,}642} \\
GMR (BVH) & 93.2 & 456.6 & 2.38 & 14.5 & 71.6 & 0.54 & 8.0 & 10.7 & 1{,}664 & 720 \\
GMR$^{*}$ & 109.7 & 549.8 & 3.32 & 0.0 & 45.9 & 6.85 & 10.0 & 4.33 & 1{,}402 & 661 \\
UMR & 86.4 & 139.2 & 9.95 & 0.0 & 4.55 & 0.08 & 17.9 & 1.67 & 591 & 110 \\
ProtoMotions$^{*}$ & 80.0 & 180.8 & 20.8 & 29.7 & 60.4 & 3.55 & 18.6 & 13.3 & 314 & 287 \\
OmniRetarget (BVH)$^{*}$ & 75.8 & 275.3 & 14.5 & 13.9 & 2.47 & 2.44 & 17.6 & 6.19 & 754 & 5.4 \\
SOMA-Retargeter (SOMA) & 87.1 & 251.2 & 6.12 & 7.7 & 65.7 & 0.39 & 7.9 & 15.4 & 1{,}592 & 35 \\
\midrule
\multicolumn{11}{l}{\textit{100STYLE (bench800, 800 clips, 0.24\,M frames)}} \\
\rowcolor{emrrow} {\shortname} (SOMA) & 79.9 & \textbf{83.0} & 0.57 & \textbf{97.0} & \textbf{0} & 0.52 & 5.3 & \textbf{0} & 318 & \textbf{1{,}458} \\
\rowcolor{emrrow} {\shortname} (SMPL-X) & \textbf{75.6} & 97.8 & 0.66 & 96.6 & \textbf{0} & 0.82 & 7.3 & ${<}0.01$ & 340 & 1{,}456 \\
GMR$^{*}$ & 101.0 & 234.1 & 2.37 & 34.8 & 0.13 & 77.6 & 11.8 & 10.1 & 1{,}074 & 632 \\
UMR & 78.6 & 88.8 & 6.51 & 58.8 & 3.35 & \textbf{${<}0.01$} & 25.0 & 5.39 & 495 & 150 \\
ProtoMotions$^{*}$ & 76.4 & 99.1 & 18.1 & 46.1 & 9.75 & 32.6 & 28.0 & 51.9 & 152 & 221 \\
OmniRetarget$^{\dagger*}$ & 76.0 & 87.5 & 16.8 & 81.0 & 9.53 & 0.34 & \textbf{4.8} & 30.3 & 644 & 4.6 \\
SOMA-Retargeter (SOMA) & 93.2 & 107.3 & \textbf{0.18} & 62.5 & 43.7 & 0.72 & 6.2 & 16.5 & 868 & 34 \\
\midrule
\multicolumn{11}{l}{\textit{BONES-SEED (bench1200, 1{,}200 moves, 0.27\,M frames)}} \\
\rowcolor{emrrow} {\shortname} (SOMA) & 89.9 & 100.8 & 2.56 & \textbf{79.9} & \textbf{0} & \textbf{0.13} & 3.0 & \textbf{0} & 249 & 1{,}302 \\
\rowcolor{emrrow} {\shortname} (SMPL-X) & 90.4 & 99.0 & \textbf{0.55} & 79.2 & \textbf{0} & 0.21 & 3.2 & \textbf{0} & 229 & \textbf{1{,}307} \\
GMR$^{*}$ & 94.8 & 129.1 & 2.21 & 75.9 & 8.27 & 3.94 & 3.5 & 23.3 & 770 & 775 \\
UMR & \textbf{85.2} & \textbf{95.2} & 9.10 & 53.3 & 4.96 & 0.55 & 10.6 & 3.34 & 339 & 145 \\
ProtoMotions$^{*}$ & 96.8 & 130.4 & 12.2 & 29.5 & 36.2 & 7.15 & 12.0 & 46.0 & 125 & 202 \\
OmniRetarget$^{\dagger*}$ & 119.8 & 127.3 & 29.4 & 34.5 & 8.11 & 1.47 & 3.9 & 32.4 & 661 & 3.1 \\
SOMA-Retargeter (SOMA) & 95.7 & 103.1 & 3.13 & 70.2 & 89.2 & 1.26 & \textbf{2.0} & 15.2 & 826 & 33 \\
    \bottomrule
  \end{tabular}
\end{table}

\paragraph{Ground contact and self-collision.} Across all six dataset-robot pairs in \cref{tab:loco_g1,tab:loco_h2},
{\shortname} eliminates Foot@2 violations completely under both SOMA and SMPL-X inputs (0\% across all twelve rows),
while keeping stance Float at most 0.52\% under SOMA (at most 0.82\% under SMPL-X) and stance Slide within
2.9--6.3\,cm/s under SOMA (3.2--9.3\,cm/s under SMPL-X). By contrast, heuristic vertical shifting or link-origin
grounding causes severe stance floating (up to 99.8\% for PHC and 79.3\% for ProtoMotions), whereas unconstrained IK
solvers submerge the feet deeply into the floor (up to 71.6\% Foot@2 for GMR and 89.2\% for SOMA-Retargeter). Compared
with OmniRetarget, which explicitly optimizes foot contact, {\shortname} achieves lower Foot@2 on all six pairs (versus
2.47--9.53\%) and lower Float and Slide on four, whereas OmniRetarget peaks at 5.4\,FPS on H2 LAFAN1. Simultaneously,
default capsule SCA keeps Self@10 at 0\% on eleven of twelve rows (${<}0.01\%$ on H2 100STYLE SMPL-X), reducing Self@10
by 1.25--5.39 percentage points relative to self-collision-aware UMR and avoiding the 3.4--51.9\% self-intersection
rates of unconstrained baselines.

\paragraph{Pose fidelity, global tracking, and smoothness.} Uniform chain-length scaling preserves stride proportions
and root trajectories with minimal tracking compromise. {\shortname} achieves the lowest pelvis orientation error on
five of six dataset-robot pairs, the lowest g-MPJPE on five of six pairs, and the highest PHUMA fidelity on five of six
pairs (94.4--98.8\% on G1 and 79.9--97.0\% on H2 under SOMA, and up to 98.6\% on LAFAN1 G1 under SMPL-X with
per-subject arm rest calibration, \cref{app:smplx_rest}). Baselines lead on isolated tracking columns only by relaxing
contact feasibility: UMR edges out {\shortname} on H2 BONES-SEED MPJPE (85.2 versus 89.9\,mm) and g-MPJPE (95.2 versus
99.0\,mm) at 4.96\% Foot@2, while OmniRetarget on G1 100STYLE MPJPE (55.7 versus 62.7\,mm) and SOMA-Retargeter on G1
100STYLE Fidelity, H2 100STYLE Pelvis, and BONES-SEED Slide incur 3.1--89.2\% Foot@2. Against unconstrained GMR and
SOMA-Retargeter, {\shortname} outperforms them on nearly every tracking and plausibility metric while reducing RMS joint
jerk by 68--78\% and 61--73\%, respectively; excluding under-tracking PHC and ProtoMotions, {\shortname} attains the
lowest jerk on all six dataset-robot pairs (212--451\,rad/s$^3$).

\begin{figure}[!htbp]
  \centering
  \includegraphics{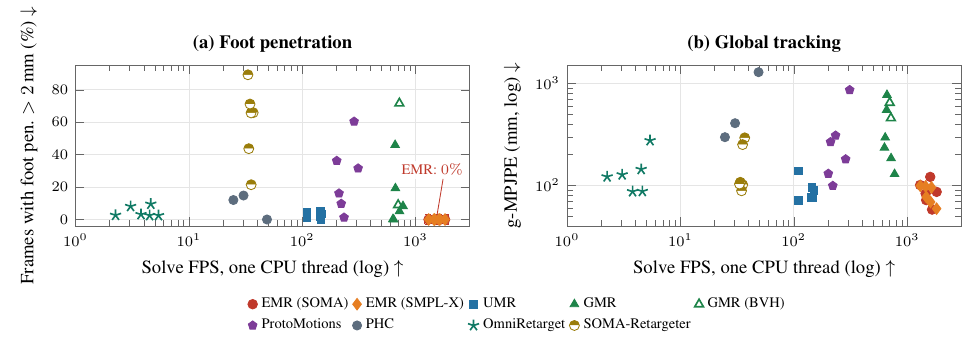}
  \caption{Single-thread solve speed versus floor penetration and global tracking error across all six dataset-robot
  pairs ({\shortname} with default capsule SCA); hollow triangles denote GMR on LAFAN1 BVH.}
  \label{fig:speed}
\end{figure}

\paragraph{Single-thread throughput and 30M-frame scaling.}\label{sec:scale} As shown in \cref{fig:speed}, with floor support points and capsule SCA
enabled, {\shortname} runs at 1{,}302--1{,}823\,FPS on a single CPU thread, achieving the highest
solve speed on every dataset and robot: 1.7--2.7$\times$ faster than unconstrained GMR, 5.6--7.1$\times$ faster than
ProtoMotions, 9.0--16.6$\times$ faster than UMR, 37--60$\times$ faster than PHC, 39--49$\times$ faster than
SOMA-Retargeter, and 296--655$\times$ faster than OmniRetarget. Including compilation, loading, and process start-up,
{\shortname} remains the fastest end-to-end method across all six dataset-robot pairs, as reported in \cref{tab:e2e} (\cref{app:timing}).
As shown in \cref{fig:hours}, extrapolated on one CPU thread with default capsule SCA, retargeting all 30.0\,M flat-floor frames of BONES-SEED takes
5.7\,h on G1 and 6.4\,h on H2, compared with 11.5\,h for GMR, 58\,h for UMR, and roughly five months for OmniRetarget;
in our released 16-process run without SCA, all 30.0\,M frames completed in 1.4\,h on G1
(6{,}095\,FPS) and 2.0\,h on H2 (4{,}209\,FPS) with zero joint jumps and 0.08\% floating.

\begin{figure}[!htbp]
  \centering
  \includegraphics{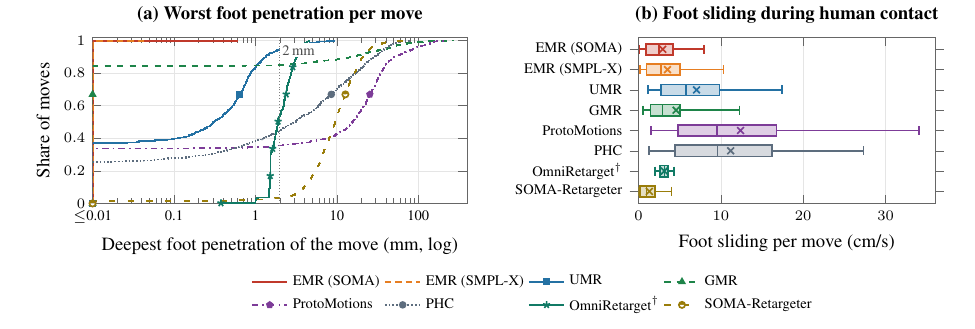}
  \caption{Per-move distributions on BONES-SEED bench1200 for G1: (a)~CDF of per-move maximum foot penetration, and
  (b)~stance sliding with 25--75th percentile boxes, 5--95th whiskers, and $\times$ means.}
  \label{fig:distributions}
\end{figure}

\paragraph{Tail behavior across clips and categories.} Dataset averages can conceal severe worst-case violations on
agile clips. In \cref{fig:distributions}, {\shortname} (SOMA) bounds worst-case foot penetration below 0.6\,mm on every
single BONES-SEED benchmark move across all motion categories, as shown in \cref{fig:heat}, whereas worst-case penetration exceeds
10\,mm on 12--57\% of moves for GMR, PHC, SOMA-Retargeter, and ProtoMotions, particularly in dynamic locomotion and
sports.

\subsection{Ablation Studies}
\label{sec:ablation}

\begin{figure}[tbp]
  \centering
  \raisebox{-53.77162pt}{\includegraphics{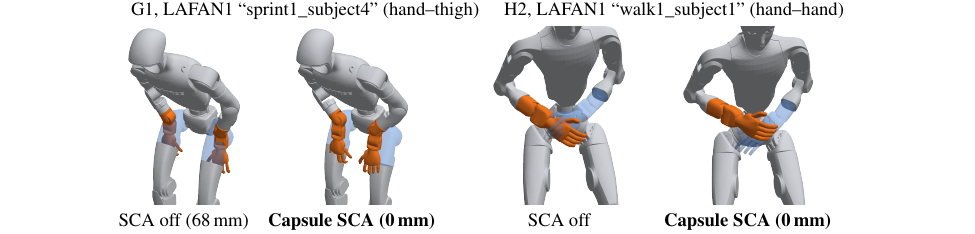}}
  \caption{Effect of capsule self-collision avoidance (SCA). Enabling SCA removes hand-thigh intersections during G1
  sprinting (left) and palm-palm intersections during H2 walking (right) while preserving the posture.}
  \label{fig:sca_qual}
\end{figure}

We evaluate our locomotion collision proxies and fixed-size constraint pruning in two complementary studies: first across
all three full locomotion benchmarks on both humanoids in \cref{tab:sca} and \cref{fig:sca_qual}, and second in a controlled
single-commit ablation of components (a), (b), and (d) of \cref{fig:geometry} in \cref{tab:ablations_loco} (object-proxy
and dexterous pruning ablations appear in \cref{tab:ablations_dex}, \cref{sec:dex_ablation}).

\begin{table}[!htbp]
  \centering
  \caption{Self-collision proxy comparison for {\shortname} (SOMA input) across all three locomotion benchmarks,
  reporting self-collision violations, local and global tracking error, and floor penetration (matched solve speeds are
  reported in \cref{tab:ablations_loco} and \cref{fig:sca}b).}
  \label{tab:sca}
  \small
  \setlength{\tabcolsep}{2.2pt}
  \begin{tabular}{@{}l l *{8}{C{1.28cm}}@{}}
    \toprule
    & & \multicolumn{4}{c}{Unitree G1} & \multicolumn{4}{c}{Unitree H2} \\
    \cmidrule(lr){3-6}\cmidrule(lr){7-10}
    Dataset & Variant &
      \hd{Self@10}{(\%) $\downarrow$} & \hd{MPJPE}{(mm) $\downarrow$} & \hd{g-MPJPE}{(mm) $\downarrow$} &
      \hd{Foot@2}{(\%) $\downarrow$} &
      \hd{Self@10}{(\%) $\downarrow$} & \hd{MPJPE}{(mm) $\downarrow$} & \hd{g-MPJPE}{(mm) $\downarrow$} &
      \hd{Foot@2}{(\%) $\downarrow$} \\
    \midrule
     & SCA off & 2.44 & 63.0 & 86.3 & 0 & 4.55 & 73.8 & 120.8 & 0 \\
 & Sphere SCA & ${<}0.01$ & 63.1 & 86.5 & 0 & 0 & 73.8 & 122.0 & 0 \\
\rowcolor{emrrow} \cellcolor{white}\multirow{-3}{*}{LAFAN1} & Capsule SCA & 0 & 63.2 & 86.4 & 0 & 0 & 74.0 & 121.1 & 0 \\
\midrule
 & SCA off & 15.1 & 63.6 & 57.3 & 0 & 18.3 & 78.4 & 81.3 & 0 \\
 & Sphere SCA & 0 & 64.5 & 58.4 & 0 & ${<}0.01$ & 79.5 & 83.4 & 0 \\
\rowcolor{emrrow} \cellcolor{white}\multirow{-3}{*}{100STYLE} & Capsule SCA & 0 & 64.6 & 58.0 & 0 & 0 & 79.9 & 83.0 & 0 \\
\midrule
 & SCA off & 5.10 & 71.9 & 71.4 & 0 & 11.0 & 89.4 & 100.3 & 0 \\
 & Sphere SCA & ${<}0.01$ & 72.1 & 71.7 & 0 & ${<}0.01$ & 89.5 & 100.7 & 0 \\
\rowcolor{emrrow} \cellcolor{white}\multirow{-3}{*}{BONES-SEED} & Capsule SCA & 0 & 72.3 & 71.8 & 0 & 0 & 89.9 & 100.8 & 0 \\
    \bottomrule
  \end{tabular}
\end{table}

\paragraph{Capsule versus sphere self-collision across benchmarks.} As reported in \cref{tab:sca} and illustrated in
\cref{fig:sca_qual,fig:sca}, disabling self-collision constraints leaves 2.44--15.1\% Self@10 on G1 and 4.55--18.3\% on
H2 during arm swings, cross-over steps, and floor transitions. Both fitted-sphere SCA (64+12 rows over 248 G1 spheres)
and our default bounding-capsule SCA (32 rows over 36 G1 or 38 H2 capsules) eliminate self-penetration beyond 10\,mm
(0\% across all six pairs with capsules; at most ${<}0.01\%$ with spheres), shifting MPJPE by at most 0.2--1.5\,mm and
preserving 0\% Foot@2 everywhere. Because each capsule pair requires one closed-form segment distance rather than an
all-pairs sphere block, capsule SCA runs 2.5--3.1$\times$ faster than sphere SCA, as shown in \cref{tab:ablations_loco} and \cref{fig:sca}b,
while retaining over 70\% of unconstrained single-thread speed.

\begin{table}[tbp]
  \centering
  \caption{Locomotion collision-proxy and constraint-pruning ablation on the 8-clip LAFAN1 stress subset (51{,}417
  frames, SOMA input), labeled by components (a), (b), and (d) of \cref{fig:geometry}. $^\dagger$\,G1: 4 MJCF sole
  spheres; H2: 16 fitted spheres per foot.}
  \label{tab:ablations_loco}
  \renewcommand{\hd}[2]{\makecell{\footnotesize #1\\\footnotesize #2}}
  \small
  \renewcommand{\arraystretch}{0.95}
  \setlength{\tabcolsep}{1.3pt}
  \begin{tabular}{@{}c l *{10}{C{1.12cm}}@{}}
    \toprule
    & & \multicolumn{5}{c}{Unitree G1} & \multicolumn{5}{c}{Unitree H2} \\
    \cmidrule(lr){3-7}\cmidrule(lr){8-12}
    \multicolumn{2}{@{}l}{Variant} &
      \hd{Foot@2}{(\%) $\downarrow$} & \hd{Max}{(mm) $\downarrow$} & \hd{Self@10}{(\%) $\downarrow$} &
      \hd{MPJPE}{(mm) $\downarrow$} & \hd{FPS}{$\uparrow$} &
      \hd{Foot@2}{(\%) $\downarrow$} & \hd{Max}{(mm) $\downarrow$} & \hd{Self@10}{(\%) $\downarrow$} &
      \hd{MPJPE}{(mm) $\downarrow$} & \hd{FPS}{$\uparrow$} \\
    \midrule
    (a) & Foot spheres\smash{$^\dagger$} & 19.0 & 17.7 & 0 & 64.3 & 2{,}738 & 0.47 & 4.1 & 0 & 77.2 & 1{,}989 \\
\addlinespace[2pt]
(b) & SCA off & 0 & 0.3 & 6.81 & 64.2 & 2{,}489 & 0 & 0.2 & 9.11 & 76.7 & 2{,}204 \\
 & Sphere SCA & 0 & 0.6 & 0 & 64.5 & 660 & 0 & 0.2 & 0 & 77.0 & 640 \\
\addlinespace[2pt]
(d) & 32 lowest floor rows & 0.01 & 6.8 & 0 & 64.5 & 2{,}182 & 0.04 & 37.9 & 0 & 77.2 & 1{,}975 \\
 & 8 capsule rows & 0 & 0.3 & 0 & 64.5 & 1{,}889 & 0 & 0.2 & 0 & 77.2 & 1{,}688 \\
 & All capsule rows & 0 & 0.3 & 0 & 64.5 & 1{,}025 & 0 & 0.2 & 0 & 77.2 & 892 \\
\addlinespace[2pt]
\rowcolor{emrrow} \multicolumn{2}{@{}l}{{\shortname} (default)} & 0 & 0.3 & 0 & 64.5 & 1{,}805 & 0 & 0.2 & 0 & 77.2 & 1{,}620 \\
    \bottomrule
  \end{tabular}
\end{table}

\paragraph{Locomotion proxy and pruning ablations.} \Cref{tab:ablations_loco} varies one component of
\cref{fig:geometry} at a time on an 8-clip LAFAN1 stress subset (51{,}417 frames covering sprints, fights, falls,
dances, and walks):
\begin{itemize}
  \item \textbf{(a) Floor proxy.} Replacing visual-mesh support points with default foot spheres exposes toes and heels
        during ankle pitch, causing 19.0\% Foot@2 (17.7\,mm max depth) on G1 and 0.47\% (4.1\,mm) on H2; hull support
        points eliminate Foot@2 violations on both robots with nearly unchanged MPJPE at a 1.2--1.5$\times$ speed
        trade-off. On non-foot links, replacing spheres with the 4 lowest visual-mesh support points per link reduces
        worst-case visual floor penetration on G1 hands from 127\,mm to $\le 2.8$\,mm and on H2 knees from 32\,mm to
        0\,mm across the full benchmarks (\cref{app:fail_loco}).
  \item \textbf{(b) Self-collision proxy.} Disabling SCA incurs 6.81\% and 9.11\% Self@10 on G1 and H2, whereas
        bounding capsules achieve 0\% Self@10 on both robots at 2.5--2.7$\times$ the speed of fitted spheres
        (1{,}805 and 1{,}620 versus 660 and 640\,FPS).
  \item \textbf{(d) Fixed-size pruning.} Retaining all 545 G1 or 615 H2 capsule pairs yields identical tracking and
        zero-violation metrics to our $|\mathcal S|=32$ budget at 1.8$\times$ lower speed (1{,}025 and 892\,FPS).
        Pruning too aggressively compromises safety: reducing capsule rows from 32 to 8 allows pruned pairs to breach
        their 2\,mm margin 16 times (up to 2.3\,mm inside) versus twice (at most 0.4\,mm) across 51{,}409 H2
        transitions (\cref{app:qp}), while keeping only the 32 lowest floor rows leaves the landing foot unconstrained
        when stance points fill the budget (up to 6.8 and 37.9\,mm depth on G1 and H2), motivating full foot-point
        retention. Complementing these spatial proxies, taking two CBF QP steps per frame removes single-step
        linearization sink, and the stance no-slip objective cuts foot sliding from 6.2 to 4.7\,cm/s on G1 and from 8.5
        to 5.0\,cm/s on H2 on LAFAN1.
\end{itemize}

\subsection{Qualitative Analysis}
\label{sec:qualitative}

\begin{figure}[!htbp]
  \centering
  \raisebox{-259.22589pt}{\includegraphics{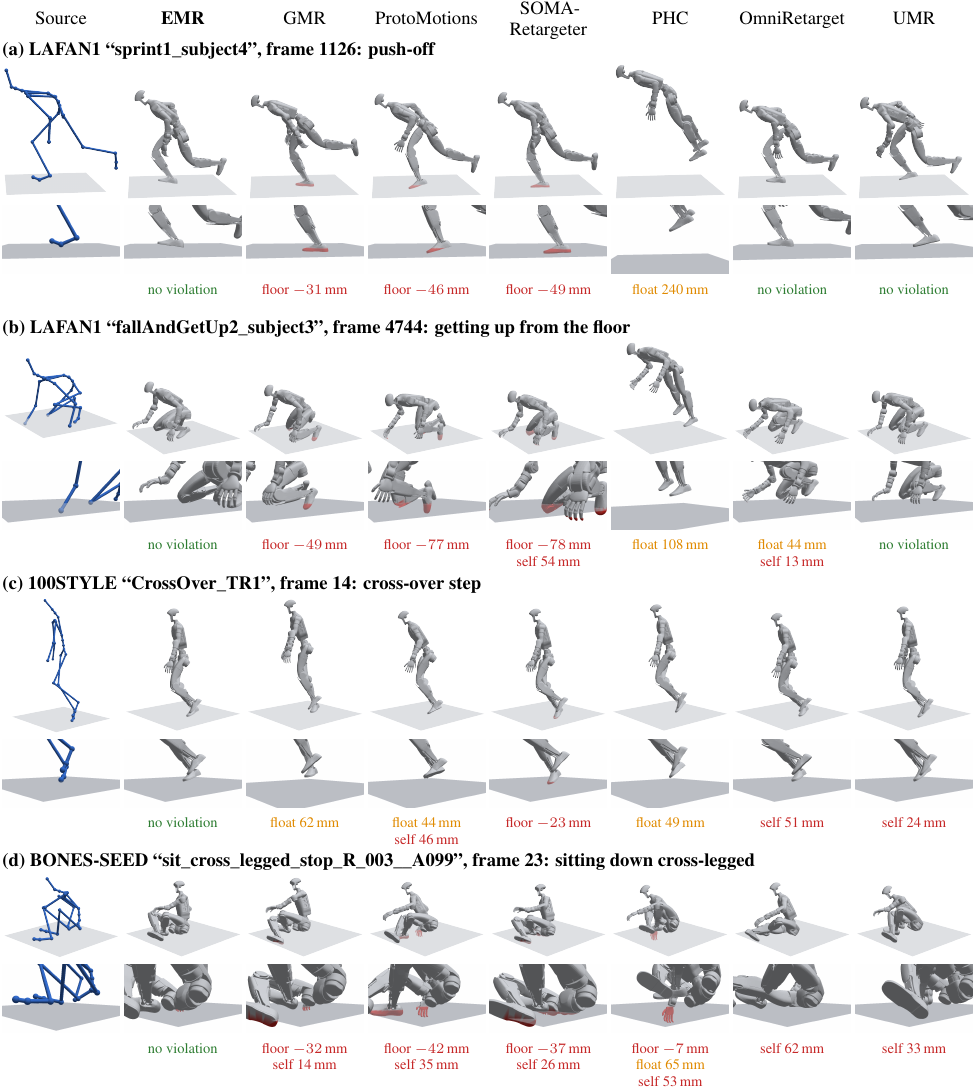}}
  \caption{Representative baseline failure modes on Unitree G1 alongside the SOMA source. Red highlights robot geometry
  more than 2\,mm below the floor, with contact close-ups underneath; six further cases appear in \cref{app:qual}.}
  \label{fig:badcases}
\end{figure}

\Cref{fig:badcases} connects the quantitative gaps in \cref{tab:loco_g1,tab:loco_h2} to each baseline's kinematic
assumptions:
\begin{itemize}
  \item \textbf{GMR} applies a constant ground offset without floor or velocity bounds, causing pitched feet to sink
        (19.3\% Foot@2 on G1 LAFAN1 and 45.9\% on H2), IK branch switches to trigger joint jumps on 1.5--1.9\% of
        LAFAN1 frames (\cref{tab:loco_supp_g1,tab:loco_supp_h2}), and a fixed 1.75\,m BVH height assumption to induce
        large global drift (646.9\,mm g-MPJPE on G1).
  \item \textbf{ProtoMotions} rescales axes independently and grounds the lowest link origin above the sole, producing
        simultaneous sinking (31.5\% on G1 LAFAN1, 60.4\% on H2) and stance floating (25.4\% on G1).
  \item \textbf{PHC} leaves root height unscaled and shifts each clip by its deepest frame, suspending G1 mid-air on
        99.8\% of LAFAN1 stance frames whenever a clip contains crouching or lying poses.
  \item \textbf{SOMA-Retargeter} applies a fixed 0.785 scale without floor constraints, submerging the feet on
        21.4--89.2\% of frames across benchmarks and artificially depressing measured slip on deep penetrations.
  \item \textbf{OmniRetarget} tracks limb postures closely yet leaves 2.47--9.53\% Foot@2 and up to 47.6\% Self@10 at
        2.3--5.4\,FPS, whereas \textbf{UMR} suppresses self-penetration better than unconstrained solvers but slides at
        7.0--25.0\,cm/s during stance.
\end{itemize}

\subsection{Downstream Policy Learning}
\label{sec:loco_downstream}

We evaluate closed-loop physical trackability by training whole-body Unitree G1 policies with SuperMimic
\citep{supermimic} (\texttt{SuperMimic-GenCoord-G1} on \texttt{mjlab}) directly on the retargeted BONES-SEED bench1200
trajectories of {\shortname} (SMPL-X), GMR (SMPL-X), UMR, and SOMA-Retargeter (9:1 stratified split of 1{,}080 training
and 120 held-out test moves resampled to 50\,FPS; 4{,}096 parallel environments, 20k iterations, 3 seeds). Every 2k
iterations, deterministic rollouts from frame~0 are evaluated across all 120 test moves without external pushes under
BeyondMimic termination criteria \citep{beyondmimic,supermimic} (pelvis or end-effector height error $>0.25$\,m, or vertical
gravity-projection pelvis error $>0.8$).

\begin{figure}[!htbp]
  \centering
  \includegraphics{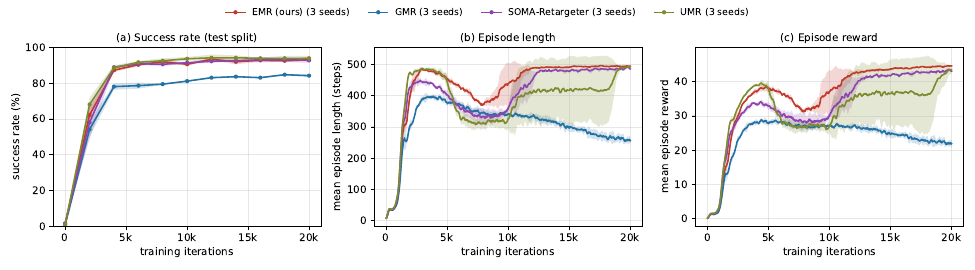}
  \caption{SuperMimic policy training on Unitree G1 using BONES-SEED bench1200 trajectories from different retargeting
  methods over 3 seeds: held-out test success rate, training episode length, and episode reward; solid curves show the
  mean and shaded regions denote one standard deviation. {\shortname} reaches test success comparable to the best
  method and the highest final mean reward with the smallest cross-seed spread.}
  \label{fig:downstream}
\end{figure}

As shown in \cref{fig:downstream}a, GMR stalls at $84.2\pm0.7\%$ test completion because its 64.6\% stance floating on
G1 BONES-SEED creates persistent ground-contact conflicts in simulation. While {\shortname} ($93.1\pm1.7\%$), UMR
($93.9\pm1.4\%$), and SOMA-Retargeter ($92.8\pm0.4\%$) all exceed 92\% test completion, contact-feasible {\shortname}
references yield markedly superior training stability and return, as shown in \cref{fig:downstream}b,c: following the curriculum
dip around 5k--8k iterations, {\shortname} recovers earliest toward the 500-step horizon and converges to the longest
episode length ($494.7\pm0.5$ steps) and highest mean reward ($44.57\pm0.20$) with the smallest cross-seed variance,
ahead of SOMA-Retargeter ($485.8\pm3.5$, $43.03\pm0.22$), high-variance UMR ($492.4\pm2.8$, $43.46\pm1.07$), and GMR
($256.4\pm13.4$, $21.90\pm1.16$).

\section{Experiments: Dexterous Manipulation}
\label{sec:exp_dex}

Having validated {\shortname} on whole-body floor and self-collision constraints, we next evaluate whether the same
constrained kinematic framework transfers to dexterous manipulation of rigid and articulated objects.

\subsection{Experimental Setup}
\label{sec:dex_setup}
\paragraph{Datasets and robots.} We retarget MANO hand demonstrations \citep{mano} and interacting object trajectories
onto the 22-DoF SHARPA Wave and 20-DoF Unitree Dex5-1 hands across six splits from GRAB \citep{grab}, ARCTIC
\citep{arctic}, and OakInk2 \citep{oakink2}, covering single-hand and bimanual manipulation of rigid and two-part
articulated objects across twelve benchmark sets.

\paragraph{Baselines.} We compare the hand-mesh (HM) and keypoint (KP) modes of {\shortname} against seven baselines
spanning three method families (\cref{tab:dex_baselines}, \cref{app:datasets}): contact-agnostic pose retargeters
DexPilot \citep{dexpilot}, AnyTeleop-K and AnyTeleop-P \citep{anyteleop}, and GeoRT \citep{geort}; GPU contact-anchor
sampling in CARD \citep{card} (evaluated via our reproduction on single-hand SHARPA GRAB); and object-aware
interaction-mesh optimizers TopoRetarget \citep{toporetarget} and OmniRetarget \citep{omniretarget,holosoma}. Dataset
splits, URDF configurations, and uniform single-thread timing details appear in \cref{app:datasets,app:timing}.

\paragraph{Metrics.} \Cref{tab:dex_sharpa,tab:dex_dex5} report hand-shape, penetration-gated contact, penetration, and
smoothness metrics on the three bimanual sets per hand together with single-thread solve FPS per trajectory frame
(counting each bimanual time step as one frame); single-hand sets appear in \cref{tab:dex_single_sharpa,tab:dex_single_dex5}
and supplementary metrics in \cref{app:dex}. The discussion below spans all twelve benchmark sets.

\subsection{Main Quantitative Results}
\label{sec:dex_results}

\begin{table}[tbp]
  \centering
  \caption{Bimanual dexterous retargeting on \textbf{SHARPA Wave}, best per block in bold (Joint acc.\ is not ranked
  alone, \cref{sec:metrics}). HM: MANO hand mesh input; KP: 3D hand keypoint input; \emph{Contact aware} marks methods
  that model hand-object contact. FPS counts trajectory frames, treating both hands of a bimanual step as one frame;
  single-hand sets appear in \cref{tab:dex_single_sharpa}.}
  \label{tab:dex_sharpa}
  \small
  \renewcommand{\arraystretch}{0.94}
  \setlength{\tabcolsep}{0.9pt}
  \begin{tabular}{@{}l c *{10}{C{1.25cm}}@{}}
    \toprule
    & & \multicolumn{2}{c}{Hand shape} & \multicolumn{3}{c}{Contact} & \multicolumn{3}{c}{Penetration} & Motion & \\
    \cmidrule(lr){3-4}\cmidrule(lr){5-7}\cmidrule(lr){8-10}\cmidrule(lr){11-11}
    Method & \hd{Contact}{aware} & \hd{$E_\text{dir}$}{(deg) $\downarrow$} & \hd{$E_\text{key}$}{(\%) $\downarrow$} &
      \hd{C@2/P3}{(\%) $\uparrow$} & \hd{C@5/P2}{(\%) $\uparrow$} & \hd{F1@5}{(\%) $\uparrow$} &
      \hd{Max pen.}{(mm) $\downarrow$} & \hd{Pen@2}{(\%) $\downarrow$} & \hd{Self@2}{(\%) $\downarrow$} &
      \hd{Joint acc.}{(rad/s$^2$)\,$\downarrow$} & \hd{FPS}{$\uparrow$} \\
    \midrule
\multicolumn{12}{l}{\textit{GRAB, bimanual (89 sequences, 27{,}804 frames)}} \\
\rowcolor{emrrow} {\shortname} (HM) & \yes & 11.7 & 32.2 & \textbf{34.6} & \textbf{60.1} & \textbf{70.4} & 2.2 & 2.0 & 2.0 & 2.1 & 205 \\
\rowcolor{emrrow} {\shortname} (KP) & \yes & 11.8 & 33.4 & 17.3 & 53.5 & 61.1 & 1.7 & 0.4 & 2.4 & 2.1 & 576 \\
DexPilot & \no & 9.0 & 26.5 & 0.6 & 0.8 & 19.3 & 11.5 & 36.9 & 29.7 & 15.8 & 257 \\
AnyTeleop-K & \no & 10.2 & 26.1 & 0.7 & 1.1 & 12.9 & 9.3 & 32.1 & 9.8 & 9.4 & 338 \\
AnyTeleop-P & \no & 16.9 & 34.8 & 16.0 & 35.1 & 54.6 & 11.4 & 42.1 & 27.2 & 12.5 & 482 \\
GeoRT & \no & \textbf{8.4} & \textbf{20.4} & 0.5 & 1.0 & 18.3 & 13.5 & 42.2 & 33.8 & 12.2 & \textbf{2{,}193} \\
TopoRetarget & \yes & 10.3 & 28.4 & 8.9 & 30.5 & 48.9 & 1.2 & \textbf{0.1} & \textbf{0.0} & 5.1 & 10 \\
OmniRetarget & \yes & 12.9 & 33.0 & 14.2 & 43.8 & 52.8 & \textbf{1.0} & 1.5 & 26.9 & 4.3 & 2 \\
\midrule
\multicolumn{12}{l}{\textit{ARCTIC, bimanual (24 sequences, 15{,}506 frames)}} \\
\rowcolor{emrrow} {\shortname} (HM) & \yes & 15.4 & 36.2 & \textbf{24.4} & \textbf{44.7} & \textbf{57.5} & 5.4 & 14.2 & 4.7 & 4.4 & 97 \\
\rowcolor{emrrow} {\shortname} (KP) & \yes & 13.5 & 35.0 & 7.9 & 30.6 & 38.5 & 4.1 & 2.9 & 4.3 & 3.8 & 448 \\
DexPilot & \no & \textbf{9.3} & 19.1 & 0.6 & 0.6 & 18.5 & 16.4 & 62.2 & 23.4 & 23.6 & 182 \\
AnyTeleop-K & \no & 10.2 & 19.4 & 0.7 & 0.8 & 18.0 & 16.1 & 59.3 & 10.8 & 13.7 & 232 \\
AnyTeleop-P & \no & 19.9 & 40.3 & 11.4 & 26.4 & 37.0 & 11.6 & 55.9 & 38.3 & 16.7 & 433 \\
GeoRT & \no & 12.7 & \textbf{18.0} & 0.7 & 0.9 & 16.6 & 15.3 & 66.4 & 45.0 & 17.4 & \textbf{2{,}273} \\
TopoRetarget & \yes & 11.3 & 30.3 & 4.4 & 18.3 & 31.7 & \textbf{1.9} & \textbf{0.9} & \textbf{0.0} & 8.3 & 7 \\
\midrule
\multicolumn{12}{l}{\textit{OakInk2, bimanual (8 sequences, 1{,}582 frames)}} \\
\rowcolor{emrrow} {\shortname} (HM) & \yes & 11.7 & 31.4 & \textbf{35.8} & \textbf{51.9} & \textbf{70.4} & 2.2 & 2.8 & 5.9 & 2.4 & 160 \\
\rowcolor{emrrow} {\shortname} (KP) & \yes & 10.2 & 32.9 & 10.8 & 47.1 & 48.5 & 0.8 & 1.5 & \textbf{0.1} & 1.8 & 554 \\
DexPilot & \no & 9.0 & 28.4 & 0.4 & 0.4 & 19.6 & 8.9 & 74.1 & 25.3 & 7.5 & 327 \\
AnyTeleop-K & \no & 9.7 & 28.1 & 3.5 & 3.5 & 18.7 & 10.3 & 74.5 & 8.5 & 7.0 & 375 \\
AnyTeleop-P & \no & 15.3 & 30.3 & 16.2 & 25.3 & 44.2 & 8.6 & 70.4 & 25.7 & 10.9 & 584 \\
GeoRT & \no & \textbf{8.9} & \textbf{22.2} & 3.5 & 3.6 & 15.4 & 8.8 & 75.6 & 57.5 & 7.8 & \textbf{2{,}240} \\
TopoRetarget & \yes & 11.2 & 28.9 & 6.0 & 19.6 & 36.4 & \textbf{0.3} & 20.8 & 0.9 & 4.7 & 11 \\
OmniRetarget & \yes & 11.1 & 29.8 & 13.3 & 44.0 & 42.1 & 1.0 & \textbf{0.0} & 32.4 & 2.6 & 3 \\
    \bottomrule
  \end{tabular}
\end{table}

\begin{table}[tbp]
  \centering
  \caption{Bimanual dexterous retargeting on \textbf{Unitree Dex5-1}; layout as in \cref{tab:dex_sharpa}, with
  single-hand sets in \cref{tab:dex_single_dex5}.}
  \label{tab:dex_dex5}
  \small
  \renewcommand{\arraystretch}{0.94}
  \setlength{\tabcolsep}{0.9pt}
  \begin{tabular}{@{}l c *{10}{C{1.25cm}}@{}}
    \toprule
    & & \multicolumn{2}{c}{Hand shape} & \multicolumn{3}{c}{Contact} & \multicolumn{3}{c}{Penetration} & Motion & \\
    \cmidrule(lr){3-4}\cmidrule(lr){5-7}\cmidrule(lr){8-10}\cmidrule(lr){11-11}
    Method & \hd{Contact}{aware} & \hd{$E_\text{dir}$}{(deg) $\downarrow$} & \hd{$E_\text{key}$}{(\%) $\downarrow$} &
      \hd{C@2/P3}{(\%) $\uparrow$} & \hd{C@5/P2}{(\%) $\uparrow$} & \hd{F1@5}{(\%) $\uparrow$} &
      \hd{Max pen.}{(mm) $\downarrow$} & \hd{Pen@2}{(\%) $\downarrow$} & \hd{Self@2}{(\%) $\downarrow$} &
      \hd{Joint acc.}{(rad/s$^2$)\,$\downarrow$} & \hd{FPS}{$\uparrow$} \\
    \midrule
\multicolumn{12}{l}{\textit{GRAB, bimanual (89 sequences, 27{,}804 frames)}} \\
\rowcolor{emrrow} {\shortname} (HM) & \yes & 14.2 & 37.6 & \textbf{28.3} & \textbf{53.0} & \textbf{67.8} & 2.3 & 2.8 & 7.1 & 2.5 & 184 \\
\rowcolor{emrrow} {\shortname} (KP) & \yes & 14.0 & 37.1 & 13.5 & 43.8 & 60.9 & 2.1 & 2.5 & 9.4 & 2.5 & 612 \\
DexPilot & \no & \textbf{10.2} & \textbf{31.6} & 11.9 & 18.6 & 53.3 & 11.6 & 48.9 & 46.8 & 17.0 & 240 \\
AnyTeleop-K & \no & 11.3 & 31.8 & 14.6 & 31.7 & 58.1 & 10.4 & 47.6 & 28.5 & 10.3 & 375 \\
AnyTeleop-P & \no & 18.6 & 40.0 & 11.7 & 23.4 & 55.9 & 13.6 & 46.4 & 15.5 & 14.4 & 496 \\
GeoRT & \no & 13.4 & 34.0 & 2.9 & 5.0 & 31.2 & 17.6 & 52.3 & 17.2 & 11.7 & \textbf{2{,}223} \\
TopoRetarget & \yes & 16.8 & 39.2 & 5.9 & 21.9 & 44.0 & 1.3 & \textbf{0.1} & \textbf{0.0} & 5.1 & 3 \\
OmniRetarget & \yes & 15.9 & 38.6 & 11.1 & 38.8 & 53.1 & \textbf{1.0} & 1.6 & 25.6 & 4.5 & 2 \\
\midrule
\multicolumn{12}{l}{\textit{ARCTIC, bimanual (24 sequences, 15{,}506 frames)}} \\
\rowcolor{emrrow} {\shortname} (HM) & \yes & 16.2 & 39.0 & \textbf{23.6} & \textbf{41.7} & \textbf{54.7} & 5.9 & 16.7 & 12.3 & 5.0 & 68 \\
\rowcolor{emrrow} {\shortname} (KP) & \yes & 15.3 & 38.6 & 9.1 & 32.3 & 43.5 & 4.4 & 5.0 & 13.5 & 4.1 & 483 \\
DexPilot & \no & \textbf{11.9} & \textbf{25.8} & 3.1 & 6.6 & 23.2 & 12.0 & 59.1 & 43.2 & 27.1 & 175 \\
AnyTeleop-K & \no & 13.3 & 26.0 & 4.0 & 10.5 & 25.6 & 11.7 & 56.8 & 41.2 & 13.9 & 248 \\
AnyTeleop-P & \no & 20.5 & 43.1 & 13.2 & 24.1 & 44.8 & 11.7 & 65.7 & 22.7 & 19.6 & 443 \\
GeoRT & \no & 18.4 & 34.5 & 1.4 & 3.2 & 18.2 & 15.6 & 78.4 & 25.9 & 21.2 & \textbf{2{,}244} \\
TopoRetarget & \yes & 17.3 & 41.9 & 4.1 & 17.9 & 31.4 & \textbf{1.5} & \textbf{0.7} & \textbf{0.0} & 7.9 & 3 \\
\midrule
\multicolumn{12}{l}{\textit{OakInk2, bimanual (8 sequences, 1{,}582 frames)}} \\
\rowcolor{emrrow} {\shortname} (HM) & \yes & 14.3 & 35.6 & \textbf{34.4} & \textbf{50.3} & \textbf{68.5} & 2.1 & 3.0 & 9.8 & 2.2 & 169 \\
\rowcolor{emrrow} {\shortname} (KP) & \yes & 13.9 & 36.6 & 13.4 & 42.4 & 52.8 & 1.6 & 0.8 & 7.8 & 2.3 & 598 \\
DexPilot & \no & \textbf{9.6} & 32.0 & 14.4 & 18.3 & 50.7 & 8.0 & 69.4 & 42.6 & 8.4 & 284 \\
AnyTeleop-K & \no & 10.4 & \textbf{31.4} & 15.7 & 31.3 & 52.3 & 8.4 & 69.1 & 20.2 & 9.5 & 421 \\
AnyTeleop-P & \no & 20.3 & 39.0 & 13.5 & 18.8 & 43.3 & 9.9 & 73.3 & 27.8 & 10.5 & 607 \\
GeoRT & \no & 12.8 & 33.6 & 1.1 & 1.7 & 20.5 & 10.0 & 80.4 & 32.8 & 8.5 & \textbf{2{,}251} \\
TopoRetarget & \yes & 16.1 & 39.2 & 3.2 & 15.6 & 40.4 & \textbf{0.6} & 16.6 & \textbf{0.0} & 4.6 & 4 \\
OmniRetarget & \yes & 15.6 & 39.0 & 18.5 & 47.5 & 52.8 & 1.0 & \textbf{0.0} & 38.8 & 3.5 & 3 \\
    \bottomrule
  \end{tabular}
\end{table}

\begin{figure}[!htbp]
  \centering
  \includegraphics[page=1]{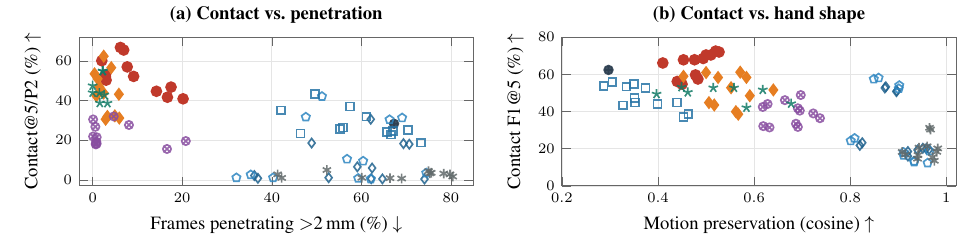}\\[2pt]
\includegraphics[page=2]{figures/main/fig_dex_analysis.pdf}
  \caption{Dexterous trade-offs across all 12 benchmark sets, one point per method and set: (a)~C@5/P2 versus object
  penetration Pen@2, and (b)~contact F1@5 versus motion preservation.}
  \label{fig:dex_analysis}
\end{figure}

\paragraph{Contact preservation versus object penetration.} Across all twelve single-hand and bimanual benchmark sets
in \cref{tab:dex_sharpa,tab:dex_dex5,tab:dex_single_sharpa,tab:dex_single_dex5} and \cref{fig:dex_analysis}a, {\shortname} (HM)
achieves the highest C@2/P3 (23.6--49.3\%), C@5/P2 (40.9--66.8\%), and F1@5 (54.7--72.5\%) in every setting, improving
C@5/P2 over the strongest contact-agnostic baseline on every set. Unfiltered contact counts
disguise deep object intersections: CARD and contact-agnostic trackers exceed 2\,mm penetration on 32.1--80.4\% of
frames across sets, whereas HM holds Pen@2 at 2.0--9.1\% across all eight rigid sets and leads CARD on single-hand
SHARPA GRAB by 28.7 points on C@5/P2 (57.0\% versus 28.3\%) while cutting Pen@2 from 67.3\% to 7.7\%. Among
contact-aware baselines, TopoRetarget attains the lowest penetration (0.1--8.1\% Pen@2 on ten sets, up to 20.8\% on
bimanual OakInk2) at the expense of hovering outside narrow geometry (15.6--32.0\% C@5/P2), while OmniRetarget reaches
competitive contact on rigid objects (38.7--54.9\% C@5/P2) but incurs 25.6--43.7\% finger self-penetration Self@2 and
does not support articulated ARCTIC objects. Meanwhile, mesh-free {\shortname} (KP) trades moderate contact density for
low penetration (0.4--5.9\% Pen@2 across all twelve sets) and outperforms TopoRetarget on C@5/P2 and F1@5 in every
setting.

\begin{figure}[!htbp]
  \centering
  \includegraphics{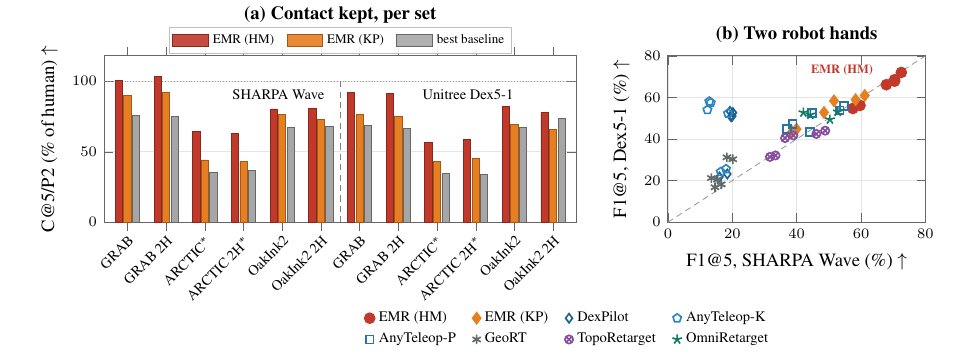}
  \caption{Contact breakdown across splits and hands: (a)~MANO-normalized C@5/P2 relative to the strongest baseline per
  split ($^*$AnyTeleop-P on ARCTIC), and (b)~SHARPA Wave versus Unitree Dex5-1 F1@5.}
  \label{fig:dex_groups}
\end{figure}

\paragraph{Posture imitation versus morphological adaptation.} \Cref{fig:dex_analysis}b highlights why pure posture
imitation fails under hand-morphology mismatch. Contact-agnostic trackers closely preserve human joint angles
(0.80--0.98 motion preservation, lowest $E_\text{dir}$ and $E_\text{key}$ for DexPilot and GeoRT), yet fixed link
proportions cause their penetration-gated contact recall to collapse (0.7--5.0\% C@5/P2 for GeoRT across all twelve
sets) or swing sharply across embodiments (DexPilot and AnyTeleop-K F1@5 dropping from 51--58\% on Dex5-1 to 12--20\%
on SHARPA Wave on GRAB and OakInk2), while freeing the wrist in AnyTeleop-P introduces 13--33$^\circ$ wrist orientation
errors (\cref{tab:dex_supp_sharpa,tab:dex_supp_dex5}). By adapting wrist and finger postures toward surface anchors
under convex-part constraints, HM achieves consistent grasps whose F1@5 varies by at most 3.5 points between SHARPA
Wave and Dex5-1 on every split, as shown in \cref{fig:dex_groups}b.

\paragraph{Rigid, articulated, and bimanual generalization.} As shown in \cref{fig:dex_groups}a, normalized by the ground-truth MANO hand's own C@5/P2,
HM retains 78--103\% of human contact across all eight rigid single-hand and bimanual sets
(compared with 67--76\% for OmniRetarget). On articulated ARCTIC sequences, where interacting hands manipulate hinged
parts simultaneously, HM widens its lead to 57--65\% of human C@5/P2 versus 34--37\% for AnyTeleop-P, while KP reaches
43--45\% with only 2.9--5.9\% Pen@2.

\paragraph{Smoothness and single-thread throughput.} KP achieves the lowest or tied-lowest joint acceleration on eleven of
the twelve sets (1.4--4.4\,rad/s$^2$; HM is lowest on bimanual OakInk2 Dex5-1, 2.2 vs.\ 2.3), with HM close behind
(2.0--5.8\,rad/s$^2$, versus 6.1--31.9\,rad/s$^2$ for contact-agnostic baselines). On a single CPU thread, HM runs at 68--373\,FPS (11.6--184$\times$ faster than
contact-aware TopoRetarget and OmniRetarget on the same set, and 66$\times$ faster than GPU CARD on SHARPA GRAB), while
KP runs at 448--1{,}342\,FPS (2.8--7.1$\times$ faster than HM and 40--554$\times$ faster than contact-aware baselines),
trailing only contact-agnostic pose trackers and learned GeoRT. Across all 189{,}760 trajectory frames of the twelve
sets in \cref{tab:dex_time} and \cref{fig:dex_time}, estimated single-thread solve time is 18.5\,min for HM and 4.4\,min for KP,
compared with 9.7\,h for TopoRetarget, 15.6\,h for GPU CARD, and 24.7\,h for OmniRetarget.

\subsection{Ablation Studies}
\label{sec:dex_ablation}

\begin{table}[!htbp]
  \centering
  \caption{Dexterous object-proxy and constraint-pruning ablation on 10 right-hand GRAB clips to SHARPA Wave (2{,}418
  frames), labeled by components (c) and (d) of \cref{fig:geometry}. $^\ddagger$\,KP: all 288 object rows; HM: all
  convex parts per frame.}
  \label{tab:ablations_dex}
  \renewcommand{\hd}[2]{\makecell{\footnotesize #1\\\footnotesize #2}}
  \small
  \renewcommand{\arraystretch}{0.94}
  \setlength{\tabcolsep}{1.2pt}
  \begin{tabular}{@{}c l *{10}{C{1.12cm}}@{}}
    \toprule
    & & \multicolumn{5}{c}{Keypoint (KP) mode} & \multicolumn{5}{c}{Hand-mesh (HM) mode} \\
    \cmidrule(lr){3-7}\cmidrule(lr){8-12}
    \multicolumn{2}{@{}l}{Variant} &
      \hd{C@5/P2}{(\%) $\uparrow$} & \hd{Pen@2}{(\%) $\downarrow$} & \hd{Max}{(mm) $\downarrow$} &
      \hd{Self@2}{(\%) $\downarrow$} & \hd{FPS}{$\uparrow$} &
      \hd{C@5/P2}{(\%) $\uparrow$} & \hd{Pen@2}{(\%) $\downarrow$} & \hd{Max}{(mm) $\downarrow$} &
      \hd{Self@2}{(\%) $\downarrow$} & \hd{FPS}{$\uparrow$} \\
    \midrule
    (c) & Single convex hull & 40.2 & 0.3 & 1.70 & 2.9 & 1{,}291 & 46.8 & 2.2 & 2.05 & 7.9 & 360 \\
 & Uncapped planes & 54.5 & 0.5 & 2.10 & 0.2 & 188 & 59.1 & 8.1 & 2.80 & 7.7 & 77 \\
\addlinespace[2pt]
(d) & 48 object rows & 53.0 & 0.7 & 2.00 & 0.4 & 1{,}052 & \na & \na & \na & \na & \na \\
 & 12 capsule rows & 53.0 & 0.7 & 2.00 & 0.4 & 1{,}023 & \na & \na & \na & \na & \na \\
 & All 90 capsule rows & 53.0 & 0.7 & 2.00 & 0.4 & 943 & \na & \na & \na & \na & \na \\
 & Unpruned objects\smash{$^\ddagger$} & 53.0 & 0.7 & 2.00 & 0.4 & 872 & 60.9 & 5.6 & 2.87 & 7.7 & 265 \\
\addlinespace[2pt]
\rowcolor{emrrow} \multicolumn{2}{@{}l}{{\shortname} (default)} & 53.0 & 0.7 & 2.00 & 0.4 & 1{,}001 & 58.6 & 6.5 & 2.54 & 7.9 & 351 \\
    \bottomrule
  \end{tabular}
\end{table}

\begin{table}[!htbp]
  \centering
  \caption{Component ablation of HM and KP objectives on single-hand GRAB to SHARPA Wave (100 clips): HM built up from
  the fast preset, leave-one-out removals from the window-9 polish baseline, and the two keypoint objectives; metrics
  follow \cref{tab:dex_sharpa}. Shaded rows mark default modes. Rows other than the shaded HM row were run on an earlier
  code version whose anchor depth band also pulled shallow anchors in to 0.5\,mm.}
  \label{tab:dex_ablation}
  \small
  \renewcommand{\arraystretch}{0.95}
  \setlength{\tabcolsep}{1.2pt}
  \begin{tabular}{@{}l *{8}{C{1.30cm}}@{}}
    \toprule
    & \multicolumn{3}{c}{Contact} & \multicolumn{3}{c}{Penetration} & \multicolumn{2}{c}{Hand pose and motion} \\
    \cmidrule(lr){2-4}\cmidrule(lr){5-7}\cmidrule(lr){8-9}
    Variant & \hd{C@2/P3}{(\%) $\uparrow$} & \hd{C@5/P2}{(\%) $\uparrow$} & \hd{F1@5}{(\%) $\uparrow$} &
      \hd{Max pen.}{(mm) $\downarrow$} & \hd{Pen@2}{(\%) $\downarrow$} & \hd{Self@2}{(\%) $\downarrow$} &
      \hd{Wrist}{(deg) $\downarrow$} & \hd{Joint acc.}{(rad/s$^2$)\,$\downarrow$} \\
    \midrule
    Fast preset & 32.0 & 41.7 & 65.3 & 5.3 & 54.7 & 5.9 & 7.4 & 5.0 \\
\quad + keypoint prior & 37.1 & 45.6 & 72.0 & 4.5 & 52.3 & 5.7 & 7.9 & 4.4 \\
\quad + cavity fill & 37.0 & 45.5 & 72.0 & 4.5 & 52.3 & 5.7 & 7.9 & 4.4 \\
\quad + anchor depth band & 36.1 & 52.0 & 71.3 & 3.9 & 38.5 & 5.5 & 7.9 & 4.3 \\
\quad + window-9 SDF polish & 33.7 & 57.3 & 68.7 & 2.8 & 8.1 & 4.4 & 8.0 & 3.0 \\
\rowcolor{emrrow} \quad + info polish \& contact filter (HM) & 31.7 & 57.0 & 67.8 & 2.4 & 7.7 & 4.4 & 7.8 & 2.5 \\
\midrule
HM without keypoint prior & 28.8 & 50.4 & 62.4 & 3.8 & 10.4 & 5.2 & 7.4 & 3.9 \\
HM without cavity fill & 34.3 & 56.5 & 69.0 & 2.8 & 10.0 & 4.4 & 8.0 & 3.0 \\
HM without anchor depth band & 31.9 & 56.9 & 68.4 & 2.7 & 7.4 & 4.0 & 8.1 & 3.1 \\
HM without SDF surface polish & 35.2 & 50.9 & 71.0 & 5.2 & 39.4 & 5.7 & 8.0 & 2.5 \\
HM, filter in the world frame & 31.8 & 54.4 & 67.0 & 3.4 & 11.2 & 4.5 & 7.8 & 3.3 \\
\midrule
Keypoint anchors, anchor obj. & 20.7 & 42.8 & 55.4 & 4.7 & 28.8 & 12.2 & 7.4 & 5.7 \\
\rowcolor{emrrow} Interaction mesh (KP) & 16.7 & 51.0 & 58.3 & 1.8 & 1.1 & 3.1 & 7.7 & 2.4 \\
    \bottomrule
  \end{tabular}
\end{table}

\paragraph{Object proxies and fixed-size pruning.} \Cref{tab:ablations_dex} ablates components (c) and (d) of
\cref{fig:geometry} on a 10-clip GRAB subset (2{,}418 frames including concave objects on SHARPA Wave). Replacing CoACD
convex parts with a single convex hull bridges concavities such as scissor rings and mug handles, dropping C@5/P2 by
12.8 points in KP and 11.8 points in HM; conversely, removing the $N_{\text{pl}}=32$ plane cap adds at most 1.5 points
of C@5/P2 at a 4.6--5.3$\times$ slowdown (188 and 77 versus 1{,}001 and 351\,FPS). Under fixed-size pruning,
retaining all 288 KP object rows or all 90 KP finger-capsule rows matches our fixed budgets (96 and 24 rows) identically
at 1.06--1.15$\times$ lower speed, while restricting HM to the four nearest convex parts per frame trades 6.5\% versus
5.6\% Pen@2 for a 1.32$\times$ speedup (351 versus 265\,FPS).

\paragraph{Objective and refinement components.} \Cref{tab:dex_ablation} isolates each algorithmic stage of HM and KP across all 100
single-hand SHARPA GRAB clips. Adding the KP warm-start and prior to the \emph{fast} preset raises C@2/P3 from 32.0\% to
37.1\% and F1@5 from 65.3\% to 72.0\%, and removing it costs 4.9 and 6.3 points. The anchor depth band (in
this ablation an earlier variant that also pulled shallow or hovering anchors in to $0.5$\,mm; the released code only
pushes anchors deeper than $1.0$\,mm out) raises C@5/P2 from 45.5\% to 52.0\% while reducing Pen@2 from 52.3\% to 38.5\%, and
post-SQP damped Gauss--Newton SDF polishing cuts Pen@2 down to 8.1\% (versus 39.4\% when omitted), with
the released settings (information-weighted polish smoothing, contact-only wrist filtering, no anchor pull-in, and a
rigid-object polish wrist prior of 10 instead of 40) further reducing Pen@2 to 7.7\%, Max pen.\ to
2.4\,mm, and joint acceleration to 2.5\,rad/s$^2$ at 330\,FPS. Smoothing wrist poses in the world frame rather than the
object frame lowers C@5/P2 by 2.9 points and raises Pen@2 to 11.2\%. In keypoint mode, replacing keypoint-derived
anchors with the Laplacian interaction mesh cuts Pen@2 from 28.8\% to 1.1\% and raises C@5/P2 from 42.8\% to 51.0\% at
993\,FPS.

\begin{figure}[!htbp]
  \centering
  \captionsetup[subfigure]{aboveskip=1pt,belowskip=0pt}
  \begin{subfigure}{\linewidth}\centering
    \includegraphics[page=1]{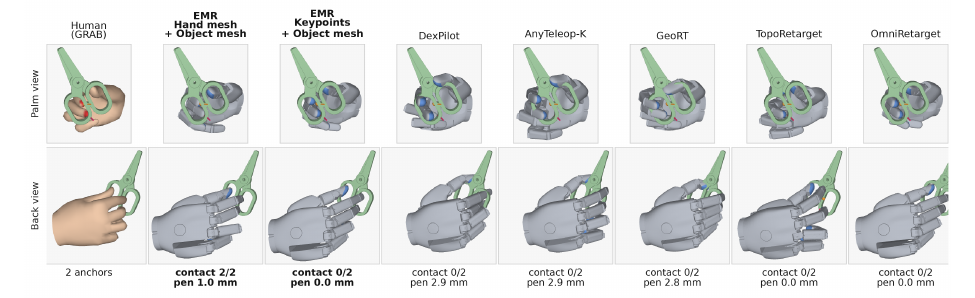}
    \caption{GRAB ``s1\_scissors\_pass\_1'', SHARPA Wave, $t=0.67$\,s: passing scissors held through the finger rings.}
  \end{subfigure}\\[1pt]
  \begin{subfigure}{\linewidth}\centering
    \includegraphics[page=2]{figures/main/fig_dex_qual.pdf}
    \caption{GRAB ``s1\_eyeglasses\_pass\_1'', Unitree Dex5-1, $t=1.17$\,s: precision pinch on a thin spectacle frame.}
  \end{subfigure}\\[1pt]
  \begin{subfigure}{\linewidth}\centering
    \includegraphics[page=3]{figures/main/fig_dex_qual.pdf}
    \caption{ARCTIC ``s01\_espressomachine\_use\_01'', bimanual SHARPA Wave, $t=2.70$\,s, rear view.}
  \end{subfigure}
  \caption{Qualitative dexterous comparisons on peak-margin frames, showing red human contact anchors and blue robot
  pads. Corner labels report C@2 anchors and max frame penetration; four further sequences appear in
  \cref{app:qual_dex}.}
  \label{fig:dex_qual}
\end{figure}

\subsection{Qualitative Analysis}
\label{sec:dex_qual}

\Cref{fig:dex_qual} illustrates why explicit contact-anchor adaptation under convex-part collision constraints is
essential on thin and articulated geometries. Directly copying human finger directions causes differently proportioned
robot fingers to pierce or miss narrow structures such as scissor rings and spectacle temples, whereas TopoRetarget,
OmniRetarget, and {\shortname} (KP) prevent deep intersections (staying within 2.4\,mm) but hover outside tight
openings. By pulling robot finger pads onto surface anchors and polishing against per-part SDFs, {\shortname} (HM)
establishes every human contact anchor on the scissors and eyeglasses and 8 of 10 on the articulated espresso machine,
where none of the baselines establishes a valid contact.

\section{Experiments: Whole-Body Human-Object Interaction}
\label{sec:exp_hoi}
\newcommand{\hh}[1]{\makecell{\footnotesize #1}}

We finally evaluate the complete whole-body task: retargeting human-object demonstrations onto humanoids equipped with
two dexterous hands interacting with real-size rigid and articulated objects.

\subsection{Experimental Setup}
\label{sec:hoi_setup}
\paragraph{Datasets and robots.} The main benchmark comprises 17 clips (6{,}432 frames at 30\,FPS): 11 GRAB rigid-object
clips \citep{grab} and 6 ARCTIC articulated-object clips \citep{arctic} (8 single-hand, 9 bimanual; 4 head-proximate),
each trimmed to the contact span plus 0.5\,s padding. A 41-clip scale set (13{,}292 frames) includes all remaining GRAB
subject-1 and ARCTIC clips with available contact anchors. We evaluate all four combinations of Unitree G1 (29 body DoF)
and H2 (31 body DoF) with SHARPA Wave (22 DoF) and Unitree Dex5-1 (20 DoF) hands, keeping objects at real physical size
(ten head landmarks are annotated once per robot head, with fitted SMPL-X head fallback; \cref{app:params}).

\paragraph{Baselines.} We compare against HOI-Retarget \citep{hoiretarget}, OmniRetarget \citep{omniretarget,holosoma},
RoboKit \citep{robokit}, and the third-party Eden implementation \citep{eden} of OTRetarget \citep{otretarget} (marked
unofficial), each run unmodified with its native finger-control formulation on the 32 rigid-object GRAB clips (7{,}294
frames: 11 main plus 21 unseen scale clips). Code versions and setup details appear in \cref{app:hoi_setup}.

\paragraph{Metrics.} Following \cref{tab:metrics}, a single mesh-level evaluator scores pooled C@2/P3, C@5/P2, Pen@2,
Max pen., hand-body Self pen., RMS body Joint acc., Limb dir., mean scaled-path Obj.\ drift, and single-thread solve FPS
(\cref{app:metrics,app:timing}).

\subsection{Main Quantitative Results}
\label{sec:hoi_results}

\begin{table}[tbp]
  \centering
  \caption{Whole-body HOI retargeting on 32 GRAB clips of subject 1 (7{,}294 frames) across four robot configurations,
  best per block in bold (Joint acc.\ is not ranked alone, \cref{sec:metrics}). OmniRetarget is excluded from bold in the
  penetration columns (and from the self-penetration comparison) because its hands rarely reach lifted objects; it solves
  20 of 32 clips on H2; OTRetarget solves
  31 of 32 clips. Separate breakdowns for the 21 unseen and 11 main clips appear in \cref{tab:hoi_grab21,tab:hoi_grab11}.}
  \label{tab:hoi}
  \small
  \renewcommand{\arraystretch}{0.94}
  \setlength{\tabcolsep}{2.6pt}
  \begin{tabular}{@{}l *{9}{c}@{}}
    \toprule
     & \multicolumn{2}{c}{Hand contact} & \multicolumn{2}{c}{Hand penetration} & \multicolumn{3}{c}{Body pose and motion} & Object & Speed \\
    \cmidrule(lr){2-3}\cmidrule(lr){4-5}\cmidrule(lr){6-8}\cmidrule(lr){9-9}\cmidrule(lr){10-10}
    Method &
      \hh{C@2/P3\\(\%) $\uparrow$} &
      \hh{C@5/P2\\(\%) $\uparrow$} &
      \hh{Pen@2\\(\%) $\downarrow$} &
      \hh{Max pen.\\(mm) $\downarrow$} &
      \hh{Self pen.\\(mm) $\downarrow$} &
      \hh{Joint acc.\\(rad/s$^2$)\\$\downarrow$} &
      \hh{Limb dir.\\(deg) $\downarrow$} &
      \hh{Obj.\ drift\\(mm) $\downarrow$} &
      \hh{FPS\\$\uparrow$} \\
    \midrule
        \multicolumn{10}{@{}l}{\textit{G1 + SHARPA Wave}} \\
    HOI-Retarget & 15.3 & 24.0 & 74.1 & 36.3 & 52.1 & 2.33 & 10.9 & 78 & 14.8 \\
    OmniRetarget & 0.0 & 0.0 & 0.0 & 0.0 & 49.4 & 6.05 & 8.7 & 200 & 0.6 \\
    RoboKit & 8.8 & 12.4 & 72.7 & 36.2 & 66.3 & 75.68 & 13.0 & 66 & 2.2 \\
    OTRetarget (unofficial) & \textbf{21.2} & 42.2 & 23.0 & \textbf{7.0} & 8.1 & 29.94 & 11.1 & 230 & 0.9 \\
    \rowcolor{emrrow} EMR & 16.6 & \textbf{48.7} & \textbf{4.5} & 12.5 & \textbf{1.3} & 1.68 & \textbf{6.4} & \textbf{52} & \textbf{124} \\
    \midrule
    \multicolumn{10}{@{}l}{\textit{G1 + Unitree Dex5-1}} \\
    HOI-Retarget & 8.7 & 12.8 & 79.1 & 31.7 & 58.7 & 2.37 & 11.2 & 79 & 13.9 \\
    OmniRetarget & 0.0 & 0.0 & 0.0 & 0.0 & 63.4 & 6.12 & 8.9 & 200 & 0.4 \\
    RoboKit & 4.9 & 7.9 & 75.6 & 23.1 & 63.9 & 17.36 & 13.9 & 74 & 1.9 \\
    OTRetarget (unofficial) & 15.5 & 38.1 & 14.5 & \textbf{7.9} & 10.0 & 28.17 & 10.9 & 227 & 0.9 \\
    \rowcolor{emrrow} EMR & \textbf{15.6} & \textbf{42.3} & \textbf{5.8} & 11.1 & \textbf{0.0} & 1.71 & \textbf{8.0} & \textbf{53} & \textbf{120} \\
    \midrule
    \multicolumn{10}{@{}l}{\textit{H2 + SHARPA Wave}} \\
    HOI-Retarget & 15.9 & 28.8 & 63.2 & 23.4 & 62.9 & 2.18 & 12.1 & \textbf{57} & 13.2 \\
    OmniRetarget (20 of 32 solved) & 1.4 & 4.9 & 0.5 & 4.7 & 0.0 & 6.53 & 7.3 & 144 & 0.6 \\
    RoboKit & 8.3 & 11.8 & 73.6 & 36.6 & 72.1 & 78.89 & 14.0 & 94 & 2.5 \\
    OTRetarget (unofficial) & \textbf{23.2} & 42.8 & 35.1 & \textbf{9.8} & 6.7 & 7.30 & 12.3 & 101 & 0.9 \\
    \rowcolor{emrrow} EMR & 16.7 & \textbf{48.2} & \textbf{6.3} & 27.6 & \textbf{0.0} & 1.86 & \textbf{5.6} & 65 & \textbf{130} \\
    \midrule
    \multicolumn{10}{@{}l}{\textit{H2 + Unitree Dex5-1}} \\
    HOI-Retarget & 15.5 & 24.1 & 72.3 & 23.8 & 63.8 & 2.43 & 12.5 & \textbf{57} & 9.6 \\
    OmniRetarget (20 of 32 solved) & 0.8 & 3.4 & 0.0 & 1.7 & 13.0 & 6.30 & 7.0 & 142 & 0.4 \\
    RoboKit & 5.0 & 8.0 & 76.2 & 27.4 & 68.0 & 18.89 & 14.5 & 93 & 1.9 \\
    OTRetarget (unofficial) & \textbf{16.4} & 39.7 & 13.7 & \textbf{9.8} & 15.2 & 8.59 & 12.6 & 95 & 0.9 \\
    \rowcolor{emrrow} EMR & 14.8 & \textbf{41.4} & \textbf{7.3} & 22.5 & \textbf{0.0} & 1.86 & \textbf{6.1} & 67 & \textbf{141} \\
    \bottomrule
  \end{tabular}
\end{table}

\paragraph{Comparison with baselines.} Across all four robot configurations in \cref{tab:hoi}, {\shortname} achieves the
highest C@5/P2 (41.4--48.7\%), the lowest Pen@2 among methods that reach the objects (4.5--7.3\% versus 13.7--79.1\%),
the lowest hand-body self-penetration among methods that reach the objects (0.0--1.3\,mm versus 6.7--72.1\,mm), the lowest body joint acceleration
(1.68--1.86\,rad/s$^2$), the smallest limb-direction error (5.6--8.0$^\circ$), and the highest single-thread speed
(120--141\,FPS). HOI-Retarget lacks finger-level collision constraints and reaches only 12.8--28.8\% C@5/P2 with
63.2--79.1\% Pen@2. OmniRetarget optimizes hands jointly with the body under fixed initial object height, rarely
reaching lifted objects (at most 4.9\% C@5/P2) and drifting them by 142--200\,mm. RoboKit trails on both contact and
body smoothness (at most 12.4\% C@5/P2, over 72\% Pen@2, and up to 78.89\,rad/s$^2$ joint acceleration). OTRetarget
reaches higher C@2/P3 on three configurations (up to 23.2\% versus 16.7\% on H2+SHARPA Wave) and lower worst-case
penetration (7.0--9.8\,mm) by jointly optimizing object poses, but incurs 1.9--5.6$\times$ higher Pen@2, 95--230\,mm
object drift, and 7.30--29.94\,rad/s$^2$ acceleration. The same ordering holds on the 21 strictly unseen GRAB clips
(\cref{tab:hoi_grab21}).

\begin{figure}[!htbp]
  \centering
  \includegraphics[page=1]{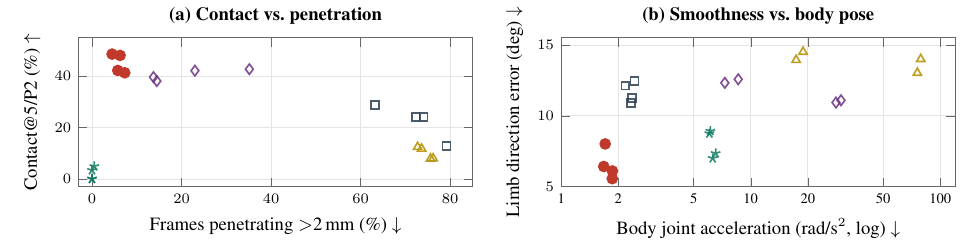}\\[2pt]
\includegraphics[page=2]{figures/main/fig_hoi_analysis.pdf}
  \caption{Whole-body HOI trade-offs on the 32 GRAB clips across all four robot configurations (\cref{tab:hoi}):
  (a)~C@5/P2 versus Pen@2, and (b)~limb direction error versus body joint acceleration.}
  \label{fig:hoi_analysis}
\end{figure}

\paragraph{Pareto trade-offs and solve speed.} \Cref{fig:hoi_analysis} shows that {\shortname} dominates both Pareto
frontiers, uniquely combining high contact recall with low object penetration (upper left of (a)) and smooth body motion
with accurate limb alignment (lower left of (b)). On a single CPU thread, {\shortname} runs 8.4--14.7$\times$ faster
than HOI-Retarget, 51--75$\times$ faster than RoboKit, and 130--317$\times$ faster than OTRetarget and OmniRetarget,
solving all 32 clips across all four robot configurations in an estimated 3.8\,min versus 38.8\,min for HOI-Retarget and
3.9--15.9\,h for the remaining baselines, as shown in \cref{fig:hoi_time}.

\begin{table}[!htbp]
  \centering
  \caption{{\shortname} on Unitree G1 + SHARPA Wave by clip category on the 17-clip main and 41-clip scale sets. Pen@5
  counts total frames $>5$\,mm inside the object; p99 is the 99th-percentile body acceleration; other metrics follow
  \cref{tab:hoi}.}
  \label{tab:hoi_split}
  \small
  \renewcommand{\arraystretch}{0.94}
  \setlength{\tabcolsep}{3pt}
  \begin{tabular}{@{}l c *{7}{c}@{}}
    \toprule
     & \multicolumn{2}{c}{Hand contact} & \multicolumn{2}{c}{Hand penetration} & \multicolumn{3}{c}{Body pose and motion} & Speed \\
    \cmidrule(lr){2-3}\cmidrule(lr){4-5}\cmidrule(lr){6-8}\cmidrule(lr){9-9}
    Clips &
      \hh{C@2/P3\\(\%) $\uparrow$} &
      \hh{C@5/P2\\(\%) $\uparrow$} &
      \hh{Pen@2\\(\%) $\downarrow$} &
      \hh{Pen@5\\(frames) $\downarrow$} &
      \hh{Joint acc.\\(rad/s$^2$)\\$\downarrow$} &
      \hh{Joint acc.\\p99\\(rad/s$^2$) $\downarrow$} &
      \hh{Limb dir.\\(deg) $\downarrow$} &
      \hh{FPS\\$\uparrow$} \\
    \midrule
    \multicolumn{9}{@{}l}{\textit{Main set}} \\
    All & 10.6 & 35.5 & 3.7 & 51 & 1.80 & 7.3 & 7.1 & 82 \\
    GRAB, rigid & 19.4 & 48.7 & 4.0 & 14 & 1.73 & 7.0 & 6.6 & 57 \\
    ARCTIC, articulated & 7.5 & 30.8 & 3.1 & 37 & 1.93 & 7.8 & 7.9 & 114 \\
    One hand & 16.0 & 42.4 & 1.8 & 0 & 1.69 & 6.9 & 6.1 & 75 \\
    Two hands & 9.4 & 34.0 & 5.3 & 51 & 1.90 & 7.6 & 7.9 & 84 \\
    Object at the head & 22.6 & 53.6 & 3.7 & 0 & 1.75 & 6.9 & 7.1 & 39 \\
    \midrule
    \multicolumn{9}{@{}l}{\textit{Scale set}} \\
    All & 11.0 & 34.7 & 3.8 & 69 & 1.79 & 7.5 & 6.9 & 89 \\
    Not in the main set & 11.5 & 34.5 & 4.0 & 18 & 1.78 & 7.6 & 6.8 & 96 \\
    \bottomrule
  \end{tabular}
\end{table}

\paragraph{Clip categories and held-out generalization.} On the 17-clip main set in \cref{tab:hoi_split}, {\shortname}
keeps hands within 10\,mm on 99.9\% of contact frames with zero hand-body self-overlap. Articulated ARCTIC objects yield
lower contact recall than rigid GRAB objects (30.8\% versus 48.7\% C@5/P2) because both hands manipulate large hinged
parts simultaneously, while head-proximate clips run at 39\,FPS (versus 110\,FPS on the 13 non-head clips) due to
multi-slab head-clearance placement. Performance generalizes cleanly to the 24 held-out scale-set clips (34.5\% C@5/P2
and 1.78\,rad/s$^2$ acceleration) as well as unseen GRAB, ARCTIC, and HUMOTO subjects (\cref{tab:hoi_unseen}).

\begin{table}[!htbp]
  \centering
  \caption{Unchanged {\shortname} settings across four robot configurations on the 6 ARCTIC clips and all 17 main clips;
  GRAB comparisons appear in \cref{tab:hoi,tab:hoi_grab11}. Inter-hand pen.\ reports peak hand-hand overlap.}
  \label{tab:hoi_robots}
  \small
  \renewcommand{\arraystretch}{0.94}
  \setlength{\tabcolsep}{3pt}
  \begin{tabular}{@{}l c *{7}{c}@{}}
    \toprule
     & \multicolumn{2}{c}{Hand contact} & \multicolumn{3}{c}{Hand penetration} & \multicolumn{2}{c}{Body pose and motion} & Speed \\
    \cmidrule(lr){2-3}\cmidrule(lr){4-6}\cmidrule(lr){7-8}\cmidrule(lr){9-9}
    Robot &
      \hh{C@2/P3\\(\%) $\uparrow$} &
      \hh{C@5/P2\\(\%) $\uparrow$} &
      \hh{Pen@2\\(\%) $\downarrow$} &
      \hh{Max pen.\\(mm) $\downarrow$} &
      \hh{Inter-hand\\pen.\\(mm) $\downarrow$} &
      \hh{Joint acc.\\(rad/s$^2$)\\$\downarrow$} &
      \hh{Limb dir.\\(deg) $\downarrow$} &
      \hh{FPS\\$\uparrow$} \\
    \midrule
    \multicolumn{9}{@{}l}{\textit{ARCTIC, 6 clips with articulated objects}} \\
    G1 + SHARPA Wave & 7.5 & 30.8 & 3.1 & 9.9 & 4.5 & 1.93 & 7.9 & 114 \\
    G1 + Unitree Dex5-1 & 9.8 & 33.8 & 3.2 & 19.6 & 8.7 & 1.97 & 8.8 & 107 \\
    H2 + SHARPA Wave & 7.3 & 25.0 & 4.9 & 19.4 & 5.5 & 1.84 & 7.3 & 111 \\
    H2 + Unitree Dex5-1 & 7.8 & 26.4 & 3.3 & 17.8 & 13.9 & 1.87 & 6.6 & 105 \\
    \midrule
    \multicolumn{9}{@{}l}{\textit{All 17 clips}} \\
    G1 + SHARPA Wave & 10.6 & 35.5 & 3.7 & 12.6 & 4.5 & 1.80 & 7.1 & 82 \\
    G1 + Unitree Dex5-1 & 11.6 & 36.7 & 4.9 & 19.6 & 8.7 & 1.85 & 8.3 & 79 \\
    H2 + SHARPA Wave & 10.5 & 31.3 & 4.0 & 19.4 & 5.5 & 1.89 & 6.5 & 76 \\
    H2 + Unitree Dex5-1 & 10.1 & 31.0 & 5.6 & 17.8 & 13.9 & 1.90 & 6.5 & 74 \\
    \bottomrule
  \end{tabular}
\end{table}

\paragraph{Cross-embodiment transfer.} As reported in \cref{tab:hoi_robots}, with identical hyperparameters, {\shortname} transfers
across all four body-hand embodiments. Unitree H2 attains slightly lower contact recall on all 17 clips (31.0--31.3\%
versus 35.5--36.7\% C@5/P2 on G1) because of its narrower wrist-pitch limits ($\pm 33^\circ$ versus $\pm 92.5^\circ$ on
G1): when wrist pitch saturates, the palm lags its floating target, trading off against local finger penetration or arm
reorientation (\cref{app:fail_hoi}). On Dex5-1, wider finger links increase peak inter-hand overlap on tight bimanual
grasps (up to 13.9\,mm on ketchup).

\subsection{Ablation Studies}
\label{sec:hoi_ablation}

\begin{table}[!htbp]
  \centering
  \caption{HOI stage and coupling ablations on the 17-clip main set for Unitree G1 + SHARPA Wave; seven additional
  ablations appear in \cref{tab:hoi_ablation_more}. Rows a--c remove single stages; rows d--e couple the fingers to the
  whole-body solve under identical smoothing, timed in one run alongside {\shortname} (73\,FPS in that run). Head offset
  reports median object-to-head distance on head-proximate frames and drops when the object enters the head.}
  \label{tab:hoi_ablation}
  \small
  \setlength{\tabcolsep}{2.6pt}
  \begin{tabular}{@{}l *{9}{c}@{}}
    \toprule
     & \multicolumn{2}{c}{Hand contact} & \multicolumn{2}{c}{Hand penetration} & \multicolumn{3}{c}{Body pose and motion} & Object & Speed \\
    \cmidrule(lr){2-3}\cmidrule(lr){4-5}\cmidrule(lr){6-8}\cmidrule(lr){9-9}\cmidrule(lr){10-10}
    Variant &
      \hh{C@2/P3\\(\%) $\uparrow$} &
      \hh{C@5/P2\\(\%) $\uparrow$} &
      \hh{Pen@2\\(\%) $\downarrow$} &
      \hh{Pen@5\\(frames) $\downarrow$} &
      \hh{Joint acc.\\(rad/s$^2$)\\$\downarrow$} &
      \hh{Upper-arm\\dir. (deg)\\$\downarrow$} &
      \hh{Foot pos.\\(mm) $\downarrow$} &
      \hh{Head\\offset\\(mm)} &
      \hh{FPS\\$\uparrow$} \\
    \midrule
    \rowcolor{emrrow} {\shortname} & 10.6 & 35.5 & 3.7 & 51 & 1.80 & 7.4 & 19.3 & 24 & 82 \\
    a.\ No trajectory smoothing & 6.4 & 15.6 & 17.6 & 828 & 18.52 & 17.3 & 27.2 & 29 & 106 \\
    b.\ No head placement & 10.3 & 35.3 & 4.1 & 51 & 1.76 & 7.9 & 19.2 & 9 & 110 \\
    c.\ No object feedback & 10.3 & 34.1 & 10.6 & 65 & 1.79 & 8.9 & 19.4 & 18 & 83 \\
    \midrule
    d.\ Fingers re-solved in the last pass & 8.3 & 31.4 & 1.6 & 54 & 1.86 & 7.4 & 19.3 & 25 & 40 \\
    e.\ Fingers in every body pass & 7.9 & 26.7 & 7.4 & 54 & 1.85 & 7.3 & 19.7 & 25 & 26 \\
    \bottomrule
  \end{tabular}
\end{table}

\paragraph{Decoupled stage and coupling ablations.} \Cref{tab:hoi_ablation} validates our three-stage decoupled HOI
pipeline:
\begin{itemize}
  \item \emph{(a--c) Stage removals.} Omitting whole-clip Gauss--Newton smoothing and the final collision pass (a)
        inflates body acceleration tenfold to 18.52\,rad/s$^2$ and raises Pen@5 frames from 51 to 828. Omitting
        eye-relative head-clearance placement (b) drops median head clearance from 24 to 9\,mm and drives the cup,
        phone, and wine glass 10.6--25.3\,mm into the robot head, as illustrated in \cref{fig:hoi_robots}b, while omitting single-part
        object-palm feedback (c) raises Pen@2 from 3.7\% to 10.6\%.
  \item \emph{(d, e) Coupled versus decoupled fingers.} Re-solving finger joints jointly with the body in the final pass
        (d) or in every body pass (e) reduces C@5/P2 from 35.5\% to 31.4\% and 26.7\%, increases finger acceleration
        from 2.3 to 11.1 and 10.1\,rad/s$^2$, and cuts solve speed from 73 to 40 and 26\,FPS. Solving object-frame
        grasps before whole-body tracking therefore improves contact recall, finger smoothness, and throughput together.
\end{itemize}

\subsection{Qualitative Analysis}
\label{sec:hoi_qual}

\begin{figure}[!htbp]
  \centering
  \setlength{\tabcolsep}{1pt}
  
  \raisebox{-2.97499pt}{\includegraphics[page=1]{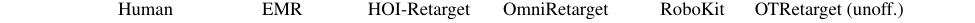}}\\[1pt]
  \begin{subfigure}{\linewidth}\centering
    \raisebox{-38.47774pt}{\includegraphics[page=2]{figures/main/fig_hoi_qual.pdf}}\\[-3pt]
    \caption{G1 + SHARPA Wave, drinking from a cup (``cup\_drink\_1'', $t=2.83$\,s).}
  \end{subfigure}\\[2pt]
  \begin{subfigure}{\linewidth}\centering
    \raisebox{-36.24173pt}{\includegraphics[page=3]{figures/main/fig_hoi_qual.pdf}}\\[-3pt]
    \caption{G1 + Unitree Dex5-1, raising a phone to make a call (``phone\_call\_1'', $t=5.00$\,s).}
  \end{subfigure}\\[2pt]
  \begin{subfigure}{\linewidth}\centering
    \raisebox{-51.01537pt}{\includegraphics[page=4]{figures/main/fig_hoi_qual.pdf}}\\[-3pt]
    \caption{H2 + SHARPA Wave, holding a teapot by its handle (``teapot\_pour\_1'', $t=2.67$\,s).}
  \end{subfigure}\\[2pt]
  \begin{subfigure}{\linewidth}\centering
    \raisebox{-44.86633pt}{\includegraphics[page=5]{figures/main/fig_hoi_qual.pdf}}\\[-3pt]
    \caption{H2 + Unitree Dex5-1, holding a wine glass up at head height (``wineglass\_offhand\_1'', $t=4.10$\,s).}
  \end{subfigure}
  \caption{Whole-body HOI comparisons on four GRAB tasks across all four embodiments, showing whole-body poses (top) and
  hand close-ups (bottom). Colored dots mark human contact anchors; objects turn yellow when untouched and red when hand
  penetration exceeds 5\,mm. Additional clips appear in \cref{fig:hoi_cmp_a,fig:hoi_cmp_b}.}
  \label{fig:hoi_qual}
\end{figure}

\Cref{fig:hoi_qual} illustrates the geometric mechanisms behind the baseline behaviors in \cref{tab:hoi}:
\begin{itemize}
  \item \textbf{OmniRetarget} retains frame-0 object height and scales only horizontal trajectories, leaving table-top
        objects 0.1--0.2\,m above the shorter G1's reach (0\% contact, yellow untouched objects).
  \item \textbf{OTRetarget} jointly optimizes object poses, inducing 95--230\,mm object drift and high-frequency arm
        oscillations at its 6-iteration cap (up to 29.94\,rad/s$^2$), despite tight local finger clearance.
  \item \textbf{RoboKit} suffers from misaligned shipped hand axes and right-arm IK branch switches (up to
        78.89\,rad/s$^2$) while pressing head-level objects into the robot visor.
  \item \textbf{HOI-Retarget} omits finger-object collision constraints, leaving fingers deeply inside the cup, phone,
        teapot, and wine glass (63.2--79.1\% Pen@2), whereas {\shortname} preserves body-object placement and clean
        finger contacts across all four embodiments.
\end{itemize}

\section{Discussion and Conclusion}
\label{sec:conclusion}

\subsection{Limitations and Future Work}
\label{sec:limitations}
\paragraph{Limitations.}
\begin{itemize}
  \item \textbf{Kinematic scope and physics validation.} {\shortname} is purely kinematic and omits balance, contact
        forces, friction cones, and actuator torque limits. Closed-loop physics policy learning is validated here for
        whole-body locomotion (\cref{sec:loco_downstream}); closed-loop grasp stability and dynamic whole-body HOI
        policy training remain future work.
  \item \textbf{Hand motion observations.} Dexterous manipulation and whole-body HOI require human hand poses (MANO
        meshes or 3D keypoints), so body-only motion captures cannot yet be retargeted directly to object manipulation.
  \item \textbf{Residual elastic violations.} Because geometric constraints are linearized over compact proxies and
        relaxed via exact $\ell_1$ slacks, fast transitions or thin-walled geometries can leave brief millimeter-scale
        penetrations (\cref{app:failures}).
  \item \textbf{Embodiment and scene assumptions.} Our experiments cover flat-ground locomotion and known object meshes
        across two humanoids (Unitree G1 and H2) and two dexterous hands (SHARPA Wave and Unitree Dex5-1).
\end{itemize}

\paragraph{Future work.}
\begin{itemize}
  \item \textbf{Non-flat terrain and 3D scene contacts.} Generalizing our offline support-point, capsule, and
        plane-reduced convex proxies to uneven terrain, stairs, and multi-surface scene contacts will extend
        {\shortname} to parkour and whole-scene loco-manipulation.
  \item \textbf{Physics-based manipulation and real-robot deployment.} Coupling {\shortname} references with
        reinforcement learning and sim-to-real deployment for bimanual dexterous manipulation and whole-body HOI is a
        natural next step.
  \item \textbf{Hand-pose completion and egocentric capture.} Pairing {\shortname} with hand-motion synthesis for
        body-only captures or 3D hand-object reconstruction from egocentric video would enable end-to-end video-to-robot
        skill acquisition.
\end{itemize}

\subsection{Conclusion}
We presented {\methodname} ({\shortname}), a unified constrained kinematic retargeting framework for humanoid
locomotion, dexterous manipulation, and whole-body HOI. By pairing lightweight precomputed geometric proxies (hull
support points, link-pair bounding capsules, plane-reduced convex object parts, and signed distance fields) with
fixed-size constraint pruning, {\shortname} compiles each motion clip into a static CPU loop and achieves scalable retargeting
with high geometric fidelity and computational efficiency. Across six motion datasets and four robot platforms, {\shortname} runs 8--600$\times$
faster than contact-aware baselines on a single CPU thread: in locomotion, it runs at 1{,}302--1{,}823\,FPS with capsule
self-collision avoidance enabled by default, eliminating Foot@2 violations (0\% across all twelve benchmark rows) and
keeping Self@10 at 0\% on eleven of twelve rows (${<}0.01\%$ on the twelfth) while improving downstream SuperMimic
policy stability and return; in dexterous manipulation and whole-body HOI, it achieves the highest penetration-gated
contact rates alongside low object penetration and smooth trajectories.

\section{Use of Large Language Models}
\label{sec:llm}

Large language models (LLMs) were used as assistive tools during manuscript preparation, specifically for polishing
English prose, improving readability and conciseness, checking notation consistency, formatting \LaTeX{} tables and
figures, and assisting with literature search. The research ideas, mathematical formulations, experimental design,
quantitative results, and scientific conclusions are the work of the authors, who reviewed and edited all assisted text
and take full responsibility for the contents of this paper.

\clearpage
\bibliographystyle{plainnat}
\bibliography{bib/refs_loco,bib/refs_dex,bib/refs_data}

\begin{thebibliography}{101}
\providecommand{\natexlab}[1]{#1}
\providecommand{\url}[1]{\texttt{#1}}
\expandafter\ifx\csname urlstyle\endcsname\relax
  \providecommand{\doi}[1]{doi: #1}\else
  \providecommand{\doi}{doi: \begingroup \urlstyle{rm}\Url}\fi

\bibitem[Aberman et~al.(2020)Aberman, Li, Lischinski, Sorkine-Hornung,
  Cohen-Or, and Chen]{aberman2020}
Kfir Aberman, Peizhuo Li, Dani Lischinski, Olga Sorkine-Hornung, Daniel
  Cohen-Or, and Baoquan Chen.
\newblock Skeleton-aware networks for deep motion retargeting.
\newblock \emph{ACM Transactions on Graphics (TOG)}, 39\penalty0 (4):\penalty0
  62:1--62:12, 2020.

\bibitem[{Amazon FAR} et~al.(2025){Amazon FAR}, Abbeel, Chen, Duan, Escontrela,
  Gandhi, Gundry, Huang, Kanazawa, Lewicki, Li, Liu, Rosenthal, Seo, Sferrazza,
  Shi, Shih, Tseng, Wu, Yang, Yi, and Zhang]{holosoma}
{Amazon FAR}, Pieter Abbeel, Juyue Chen, Rocky Duan, Alejandro Escontrela,
  Manan Gandhi, Samuel Gundry, Xiaoyu Huang, Angjoo Kanazawa, Tomasz Lewicki,
  Jiaman Li, Karen Liu, Clay Rosenthal, Younggyo Seo, Carlo Sferrazza, Guanya
  Shi, Linda Shih, Jonathan Tseng, Zhen Wu, Lujie Yang, Brent Yi, and Yuanhang
  Zhang.
\newblock Holosoma.
\newblock \url{https://github.com/amazon-far/holosoma}, 2025.

\bibitem[Ames et~al.(2017)Ames, Xu, Grizzle, and Tabuada]{cbf_tac}
Aaron~D. Ames, Xiangru Xu, Jessy~W. Grizzle, and Paulo Tabuada.
\newblock Control barrier function based quadratic programs for safety critical
  systems.
\newblock \emph{IEEE Transactions on Automatic Control (TAC)}, 62\penalty0
  (8):\penalty0 3861--3876, 2017.

\bibitem[Ames et~al.(2019)Ames, Coogan, Egerstedt, Notomista, Sreenath, and
  Tabuada]{cbf}
Aaron~D. Ames, Samuel Coogan, Magnus Egerstedt, Gennaro Notomista, Koushil
  Sreenath, and Paulo Tabuada.
\newblock Control barrier functions: Theory and applications.
\newblock In \emph{ECC}, pages 3420--3431, 2019.

\bibitem[Ara{\'u}jo et~al.(2026)Ara{\'u}jo, Ze, Xu, Wu, and Liu]{gmr}
Jo{\~a}o~Pedro Ara{\'u}jo, Yanjie Ze, Pei Xu, Jiajun Wu, and C.~Karen Liu.
\newblock Retargeting matters: General motion retargeting for humanoid motion
  tracking.
\newblock In \emph{ICRA}, pages 6097--6104, 2026.

\bibitem[Banerjee et~al.(2025)Banerjee, Shkodrani, Moulon, Hampali, Han, Zhang,
  Zhang, Fountain, Miller, Basol, Newcombe, Wang, Engel, and Hodan]{hot3d}
Prithviraj Banerjee, Sindi Shkodrani, Pierre Moulon, Shreyas Hampali, Shangchen
  Han, Fan Zhang, Linguang Zhang, Jade Fountain, Edward Miller, Selen Basol,
  Richard Newcombe, Robert Wang, Jakob~Julian Engel, and Tomas Hodan.
\newblock {HOT3D}: Hand and object tracking in {3D} from egocentric multi-view
  videos.
\newblock In \emph{CVPR}, pages 7061--7071, 2025.

\bibitem[Besset et~al.(2026)Besset, Carn, Carecchio, Tordjman-Levavasseur,
  Schramm, de~Mont-Marin, Carpentier, and Sathya]{otretarget}
Guillaume Besset, Erwann Carn, Timoth{\'e}e Carecchio, Valentin
  Tordjman-Levavasseur, Fabian Schramm, Yann de~Mont-Marin, Justin Carpentier,
  and Ajay~Suresha Sathya.
\newblock {OTRetarget}: Joint robot and object motion retargeting via optimal
  transport.
\newblock \emph{arXiv preprint arXiv:2609.36602}, 2026.

\bibitem[Bhatnagar et~al.(2022)Bhatnagar, Xie, Petrov, Sminchisescu, Theobalt,
  and Pons-Moll]{behave}
Bharat~Lal Bhatnagar, Xianghui Xie, Ilya~A. Petrov, Cristian Sminchisescu,
  Christian Theobalt, and Gerard Pons-Moll.
\newblock {BEHAVE}: Dataset and method for tracking human object interactions.
\newblock In \emph{CVPR}, pages 15935--15946, 2022.

\bibitem[{Bones Studio}(2026)]{bonesseed}
{Bones Studio}.
\newblock {BONES-SEED}: Skeletal everyday embodied dataset.
\newblock \url{https://bones.studio/datasets/seed}, 2026.
\newblock Motion Data by Bones Studio.

\bibitem[Bradbury et~al.(2018)Bradbury, Frostig, Hawkins, Johnson, Katariya,
  Leary, Maclaurin, Necula, Paszke, {VanderPlas}, {Wanderman-Milne}, and
  Zhang]{jax}
James Bradbury, Roy Frostig, Peter Hawkins, Matthew~James Johnson, Yash
  Katariya, Chris Leary, Dougal Maclaurin, George Necula, Adam Paszke, Jake
  {VanderPlas}, Skye {Wanderman-Milne}, and Qiao Zhang.
\newblock {JAX}: Composable transformations of {Python}+{NumPy} programs.
\newblock \url{https://github.com/jax-ml/jax}, 2018.

\bibitem[Brahmbhatt et~al.(2020)Brahmbhatt, Tang, Twigg, Kemp, and
  Hays]{contactpose}
Samarth Brahmbhatt, Chengcheng Tang, Christopher~D. Twigg, Charles~C. Kemp, and
  James Hays.
\newblock {ContactPose}: A dataset of grasps with object contact and hand pose.
\newblock In \emph{ECCV}, pages 361--378, 2020.

\bibitem[Cao et~al.(2026)Cao, Fang, Kwon, Yu, Ma, Tan, Zhou, Du, Gu, Gao, Dai,
  Han, and Xu]{umr}
Hanyang Cao, Yuetong Fang, Taesoo Kwon, Runyi Yu, Ji~Ma, Jing Tan, Yangchen
  Zhou, Baoze Du, Yi~Gu, Yukang Gao, Ruoli Dai, Lei Han, and Renjing Xu.
\newblock Unified motion retargeting for humanoids with learned point cloud
  correspondence.
\newblock \emph{arXiv preprint arXiv:2609.02134}, 2026.

\bibitem[{Carnegie Mellon University Graphics Lab}(2003)]{cmumocap}
{Carnegie Mellon University Graphics Lab}.
\newblock {CMU} graphics lab motion capture database.
\newblock \url{http://mocap.cs.cmu.edu}, 2003.

\bibitem[Chao et~al.(2021)Chao, Yang, Xiang, Molchanov, Handa, Tremblay,
  Narang, Van~Wyk, Iqbal, Birchfield, Kautz, and Fox]{dexycb}
Yu-Wei Chao, Wei Yang, Yu~Xiang, Pavlo Molchanov, Ankur Handa, Jonathan
  Tremblay, Yashraj~S. Narang, Karl Van~Wyk, Umar Iqbal, Stan Birchfield, Jan
  Kautz, and Dieter Fox.
\newblock {DexYCB}: A benchmark for capturing hand grasping of objects.
\newblock In \emph{CVPR}, pages 9044--9053, 2021.

\bibitem[Cheng et~al.(2024)Cheng, Ji, Chen, Yang, Yang, and Wang]{exbody}
Xuxin Cheng, Yandong Ji, Junming Chen, Ruihan Yang, Ge~Yang, and Xiaolong Wang.
\newblock Expressive whole-body control for humanoid robots.
\newblock In \emph{RSS}, 2024.

\bibitem[Cho et~al.(2024)Cho, Lee, Yi, Kim, Woo, Kim, Ha, Lee, Ryu, Woo, and
  Kim]{hograspnet}
Woojin Cho, Jihyun Lee, Minjae Yi, Minje Kim, Taeyun Woo, Donghwan Kim, Taewook
  Ha, Hyokeun Lee, Je-Hwan Ryu, Woontack Woo, and Tae-Kyun Kim.
\newblock Dense hand-object ({HO}) {GraspNet} with full grasping taxonomy and
  dynamics.
\newblock In \emph{ECCV}, pages 284--303, 2024.

\bibitem[Dai et~al.(2026)Dai, He, Hogan, Pan, Fu, Hsieh, Liu, Malik, Shi, and
  Sharma]{card}
Cunxi Dai, Botao He, Francois~R. Hogan, Wei Pan, Rao Fu, Wen-Han Hsieh, Ruoshi
  Liu, Jitendra Malik, Guanya Shi, and Akash Sharma.
\newblock {CARD}: Contact-anchored retargeting for dexterous manipulation.
\newblock \emph{arXiv preprint arXiv:2610.36539}, 2026.

\bibitem[{dexsuite}(2023)]{dexretargeting}
{dexsuite}.
\newblock {dex-retargeting}: Various retargeting optimizers to translate human
  hand motion to robot hand motion.
\newblock \url{https://github.com/dexsuite/dex-retargeting}, 2023.

\bibitem[{Embodied AI Nexus}(2026)]{eden}
{Embodied AI Nexus}.
\newblock Eden: Agent native framework for robot learning with multi-physics.
\newblock \url{https://github.com/embodied-ai-nexus/Eden}, 2026.

\bibitem[Fan et~al.(2023)Fan, Taheri, Tzionas, Kocabas, Kaufmann, Black, and
  Hilliges]{arctic}
Zicong Fan, Omid Taheri, Dimitrios Tzionas, Muhammed Kocabas, Manuel Kaufmann,
  Michael~J. Black, and Otmar Hilliges.
\newblock {ARCTIC}: A dataset for dexterous bimanual hand-object manipulation.
\newblock In \emph{CVPR}, pages 12943--12954, 2023.

\bibitem[Feng et~al.(2026)Feng, Leung, Wang, Yang, Qi, and Culbertson]{regrind}
Yunhai Feng, Natalie Leung, Jiaxuan Wang, Lujie Yang, Haozhi Qi, and Preston
  Culbertson.
\newblock A minimalist retargeting-guided reinforcement learning recipe for
  dexterous manipulation.
\newblock In \emph{CoRL}, 2026.

\bibitem[Fu et~al.(2025{\natexlab{a}})Fu, Zhang, Jiang, Fu, Funk, Ritchie, and
  Sridhar]{gigahands}
Rao Fu, Dingxi Zhang, Alex Jiang, Wanjia Fu, Austin Funk, Daniel Ritchie, and
  Srinath Sridhar.
\newblock {GigaHands}: A massive annotated dataset of bimanual hand activities.
\newblock In \emph{CVPR}, pages 17461--17474, 2025{\natexlab{a}}.

\bibitem[Fu et~al.(2025{\natexlab{b}})Fu, Zhao, Wu, Wetzstein, and
  Finn]{humanplus}
Zipeng Fu, Qingqing Zhao, Qi~Wu, Gordon Wetzstein, and Chelsea Finn.
\newblock {HumanPlus}: Humanoid shadowing and imitation from humans.
\newblock In \emph{CoRL}, pages 2828--2844, 2025{\natexlab{b}}.

\bibitem[Gleicher(1998)]{gleicher}
Michael Gleicher.
\newblock Retargetting motion to new characters.
\newblock In \emph{SIGGRAPH}, pages 33--42, 1998.

\bibitem[Guo et~al.(2022)Guo, Zou, Zuo, Wang, Ji, Li, and Cheng]{humanml3d}
Chuan Guo, Shihao Zou, Xinxin Zuo, Sen Wang, Wei Ji, Xingyu Li, and Li~Cheng.
\newblock Generating diverse and natural {3D} human motions from text.
\newblock In \emph{CVPR}, pages 5152--5161, 2022.

\bibitem[Hampali et~al.(2020)Hampali, Rad, Oberweger, and Lepetit]{ho3d}
Shreyas Hampali, Mahdi Rad, Markus Oberweger, and Vincent Lepetit.
\newblock {HOnnotate}: A method for {3D} annotation of hand and object poses.
\newblock In \emph{CVPR}, pages 3196--3206, 2020.

\bibitem[Hampali et~al.(2021)Hampali, Sarkar, and Lepetit]{ho3dv3}
Shreyas Hampali, Sayan~Deb Sarkar, and Vincent Lepetit.
\newblock {HO-3D\_v3}: Improving the accuracy of hand-object annotations of the
  {HO-3D} dataset.
\newblock \emph{arXiv preprint arXiv:2107.00887}, 2021.

\bibitem[Handa et~al.(2020)Handa, Van~Wyk, Yang, Liang, Chao, Wan, Birchfield,
  Ratliff, and Fox]{dexpilot}
Ankur Handa, Karl Van~Wyk, Wei Yang, Jacky Liang, Yu-Wei Chao, Qian Wan, Stan
  Birchfield, Nathan Ratliff, and Dieter Fox.
\newblock {DexPilot}: Vision-based teleoperation of dexterous robotic hand-arm
  system.
\newblock In \emph{ICRA}, pages 9164--9170, 2020.

\bibitem[Harvey et~al.(2020)Harvey, Yurick, Nowrouzezahrai, and Pal]{lafan1}
F{\'e}lix~G. Harvey, Mike Yurick, Derek Nowrouzezahrai, and Christopher Pal.
\newblock Robust motion in-betweening.
\newblock \emph{ACM Transactions on Graphics (TOG)}, 39\penalty0 (4):\penalty0
  60:1--60:12, 2020.

\bibitem[He et~al.(2024)He, Luo, Xiao, Zhang, Kitani, Liu, and Shi]{h2o}
Tairan He, Zhengyi Luo, Wenli Xiao, Chong Zhang, Kris Kitani, Changliu Liu, and
  Guanya Shi.
\newblock Learning human-to-humanoid real-time whole-body teleoperation.
\newblock In \emph{IROS}, pages 8944--8951, 2024.

\bibitem[He et~al.(2025{\natexlab{a}})He, Gao, Xiao, Zhang, Wang, Wang, Luo,
  He, Sobanbabu, Pan, Yi, Qu, Kitani, Hodgins, Fan, Zhu, Liu, and Shi]{asap}
Tairan He, Jiawei Gao, Wenli Xiao, Yuanhang Zhang, Zi~Wang, Jiashun Wang,
  Zhengyi Luo, Guanqi He, Nikhil Sobanbabu, Chaoyi Pan, Zeji Yi, Guannan Qu,
  Kris Kitani, Jessica Hodgins, Linxi Fan, Yuke Zhu, Changliu Liu, and Guanya
  Shi.
\newblock {ASAP}: Aligning simulation and real-world physics for learning agile
  humanoid whole-body skills.
\newblock In \emph{RSS}, 2025{\natexlab{a}}.

\bibitem[He et~al.(2025{\natexlab{b}})He, Luo, He, Xiao, Zhang, Zhang, Kitani,
  Liu, and Shi]{omnih2o}
Tairan He, Zhengyi Luo, Xialin He, Wenli Xiao, Chong Zhang, Weinan Zhang,
  Kris~M. Kitani, Changliu Liu, and Guanya Shi.
\newblock {OmniH2O}: Universal and dexterous human-to-humanoid whole-body
  teleoperation and learning.
\newblock In \emph{CoRL}, pages 1516--1540, 2025{\natexlab{b}}.

\bibitem[Ho et~al.(2010)Ho, Komura, and Tai]{interactionmesh}
Edmond S.~L. Ho, Taku Komura, and Chiew-Lan Tai.
\newblock Spatial relationship preserving character motion adaptation.
\newblock \emph{ACM Transactions on Graphics (TOG)}, 29\penalty0 (4):\penalty0
  1--8, 2010.

\bibitem[Huang et~al.(2024)Huang, Taheri, Black, and Tzionas]{intercap}
Yinghao Huang, Omid Taheri, Michael~J. Black, and Dimitrios Tzionas.
\newblock {InterCap}: Joint markerless {3D} tracking of humans and objects in
  interaction from multi-view {RGB-D} images.
\newblock \emph{International Journal of Computer Vision (IJCV)}, 132\penalty0
  (7):\penalty0 2551--2566, 2024.

\bibitem[Ionescu et~al.(2014)Ionescu, Papava, Olaru, and
  Sminchisescu]{human36m}
Catalin Ionescu, Dragos Papava, Vlad Olaru, and Cristian Sminchisescu.
\newblock {Human3.6M}: Large scale datasets and predictive methods for {3D}
  human sensing in natural environments.
\newblock \emph{IEEE Transactions on Pattern Analysis and Machine Intelligence
  (TPAMI)}, 36\penalty0 (7):\penalty0 1325--1339, 2014.

\bibitem[Jiang et~al.(2023)Jiang, Liu, Cao, Cui, Zhang, Chen, Wang, Zhu, and
  Huang]{chairs}
Nan Jiang, Tengyu Liu, Zhexuan Cao, Jieming Cui, Zhiyuan Zhang, Yixin Chen,
  He~Wang, Yixin Zhu, and Siyuan Huang.
\newblock Full-body articulated human-object interaction.
\newblock In \emph{ICCV}, pages 9365--9376, 2023.

\bibitem[Jiang et~al.(2024)Jiang, Zhang, Li, Ma, Wang, Chen, Liu, Zhu, and
  Huang]{trumans}
Nan Jiang, Zhiyuan Zhang, Hongjie Li, Xiaoxuan Ma, Zan Wang, Yixin Chen, Tengyu
  Liu, Yixin Zhu, and Siyuan Huang.
\newblock Scaling up dynamic human-scene interaction modeling.
\newblock In \emph{CVPR}, pages 1737--1747, 2024.

\bibitem[Kim et~al.(2025{\natexlab{a}})Kim, Yi, Choi, Ma, Goldberg, and
  Kanazawa]{pyroki}
Chung~Min Kim, Brent Yi, Hongsuk Choi, Yi~Ma, Ken Goldberg, and Angjoo
  Kanazawa.
\newblock {PyRoki}: A modular toolkit for robot kinematic optimization.
\newblock In \emph{IROS}, pages 1312--1319, 2025{\natexlab{a}}.

\bibitem[Kim et~al.(2025{\natexlab{b}})Kim, Kim, Na, and Joo]{parahome}
Jeonghwan Kim, Jisoo Kim, Jeonghyeon Na, and Hanbyul Joo.
\newblock {ParaHome}: Parameterizing everyday home activities towards {3D}
  generative modeling of human-object interactions.
\newblock In \emph{CVPR}, pages 1816--1828, 2025{\natexlab{b}}.

\bibitem[Kwon et~al.(2021)Kwon, Tekin, St{\"u}hmer, Bogo, and
  Pollefeys]{h2ohands}
Taein Kwon, Bugra Tekin, Jan St{\"u}hmer, Federica Bogo, and Marc Pollefeys.
\newblock {H2O}: Two hands manipulating objects for first person interaction
  recognition.
\newblock In \emph{ICCV}, pages 10138--10148, 2021.

\bibitem[Lee et~al.(2026)Lee, Kim, Lee, Park, Kim, Hwang, Kim, Lee, and
  Choo]{phuma}
Kyungmin Lee, Sibeen Kim, Youngdo Lee, Minho Park, Hyunseung Kim, Dongyoon
  Hwang, Donghu Kim, Hojoon Lee, and Jaegul Choo.
\newblock {PHUMA}: Physically reliable humanoid locomotion dataset.
\newblock In \emph{CoRL}, 2026.

\bibitem[Li et~al.(2023)Li, Wu, and Liu]{omomo}
Jiaman Li, Jiajun Wu, and C.~Karen Liu.
\newblock Object motion guided human motion synthesis.
\newblock \emph{ACM Transactions on Graphics (TOG)}, 42\penalty0 (6):\penalty0
  1--11, 2023.

\bibitem[Li et~al.(2025)Li, Li, Liu, Li, and Huang]{maniptrans}
Kailin Li, Puhao Li, Tengyu Liu, Yuyang Li, and Siyuan Huang.
\newblock {ManipTrans}: Efficient dexterous bimanual manipulation transfer via
  residual learning.
\newblock In \emph{CVPR}, pages 6991--7003, 2025.

\bibitem[Li et~al.(2021)Li, Yang, Ross, and Kanazawa]{aistpp}
Ruilong Li, Shan Yang, David~A. Ross, and Angjoo Kanazawa.
\newblock {AI} choreographer: Music conditioned {3D} dance generation with
  {AIST++}.
\newblock In \emph{ICCV}, pages 13401--13412, 2021.

\bibitem[Liao et~al.(2026{\natexlab{a}})Liao, Shao, Long, Zakka, Horowitz,
  Abbeel, and Sreenath]{supermimic}
Qiayuan Liao, Yiyang Shao, Junfeng Long, Kevin Zakka, Roberto Horowitz, Pieter
  Abbeel, and Koushil Sreenath.
\newblock {SuperMimic}: Scaling humanoid whole-body control with one
  differentiable world model.
\newblock In \emph{CoRL}, 2026{\natexlab{a}}.

\bibitem[Liao et~al.(2026{\natexlab{b}})Liao, Truong, Huang, Gao, Tevet,
  Sreenath, and Liu]{beyondmimic}
Qiayuan Liao, Takara~E. Truong, Xiaoyu Huang, Yuman Gao, Guy Tevet, Koushil
  Sreenath, and C.~Karen Liu.
\newblock {BeyondMimic}: From motion tracking to versatile humanoid control via
  guided diffusion.
\newblock \emph{Science Robotics}, 11\penalty0 (117):\penalty0 eadx8924,
  2026{\natexlab{b}}.

\bibitem[Lin et~al.(2023)Lin, Zeng, Lu, Cai, Zhang, Wang, and Zhang]{motionx}
Jing Lin, Ailing Zeng, Shunlin Lu, Yuanhao Cai, Ruimao Zhang, Haoqian Wang, and
  Lei Zhang.
\newblock {Motion-X}: A large-scale {3D} expressive whole-body human motion
  dataset.
\newblock In \emph{NeurIPS}, pages 25268--25280, 2023.

\bibitem[Liu and Yi(2024)]{geneoh}
Xueyi Liu and Li~Yi.
\newblock {GeneOH} diffusion: Towards generalizable hand-object interaction
  denoising via denoising diffusion.
\newblock In \emph{ICLR}, 2024.

\bibitem[Liu et~al.(2024)Liu, Yang, Si, Liu, Li, Zhang, Liu, and Yi]{taco}
Yun Liu, Haolin Yang, Xu~Si, Ling Liu, Zipeng Li, Yuxiang Zhang, Yebin Liu, and
  Li~Yi.
\newblock {TACO}: Benchmarking generalizable bimanual {Tool-ACtion-Object}
  understanding.
\newblock In \emph{CVPR}, pages 21740--21751, 2024.

\bibitem[Liu et~al.(2025)Liu, Zhang, Xing, Tang, Yang, and Yi]{core4d}
Yun Liu, Chengwen Zhang, Ruofan Xing, Bingda Tang, Bowen Yang, and Li~Yi.
\newblock {CORE4D}: A {4D} human-object-human interaction dataset for
  collaborative object {REarrangement}.
\newblock In \emph{CVPR}, pages 1769--1782, 2025.

\bibitem[Liu et~al.(2022)Liu, Liu, Jiang, Lyu, Wan, Shen, Liang, Fu, Wang, and
  Yi]{hoi4d}
Yunze Liu, Yun Liu, Che Jiang, Kangbo Lyu, Weikang Wan, Hao Shen, Boqiang
  Liang, Zhoujie Fu, He~Wang, and Li~Yi.
\newblock {HOI4D}: A {4D} egocentric dataset for category-level human-object
  interaction.
\newblock In \emph{CVPR}, pages 21013--21022, 2022.

\bibitem[Loper et~al.(2015)Loper, Mahmood, Romero, Pons-Moll, and Black]{smpl}
Matthew Loper, Naureen Mahmood, Javier Romero, Gerard Pons-Moll, and Michael~J.
  Black.
\newblock {SMPL}: A skinned multi-person linear model.
\newblock \emph{ACM Transactions on Graphics (TOG)}, 34\penalty0 (6):\penalty0
  1--16, 2015.

\bibitem[Lu et~al.(2025)Lu, Huang, Bhattacharya, Huang, and Zhou]{humoto}
Jiaxin Lu, Chun-Hao~Paul Huang, Uttaran Bhattacharya, Qixing Huang, and
  Yi~Zhou.
\newblock {HUMOTO}: A {4D} dataset of mocap human object interactions.
\newblock In \emph{ICCV}, pages 10886--10897, 2025.

\bibitem[Luo et~al.(2023)Luo, Cao, Winkler, Kitani, and Xu]{phc}
Zhengyi Luo, Jinkun Cao, Alexander Winkler, Kris Kitani, and Weipeng Xu.
\newblock Perpetual humanoid control for real-time simulated avatars.
\newblock In \emph{ICCV}, pages 10861--10870, 2023.

\bibitem[Lv et~al.(2024)Lv, Xu, Yan, Jin, Xu, Wu, Liu, Li, Bi, Zeng, and
  Yang]{himo}
Xintao Lv, Liang Xu, Yichao Yan, Xin Jin, Congsheng Xu, Shuwen Wu, Yifan Liu,
  Lincheng Li, Mengxiao Bi, Wenjun Zeng, and Xiaokang Yang.
\newblock {HIMO}: A new benchmark for full-body human interacting with multiple
  objects.
\newblock In \emph{ECCV}, pages 300--318, 2024.

\bibitem[Ma et~al.(2024)Ma, Ye, Hong, Guzov, Jiang, Postyeni, Pesqueira,
  Gamino, Baiyya, Kim, Bailey, Fosas, Liu, Liu, Engel, De~Nardi, and
  Newcombe]{nymeria}
Lingni Ma, Yuting Ye, Fangzhou Hong, Vladimir Guzov, Yifeng Jiang, Rowan
  Postyeni, Luis Pesqueira, Alexander Gamino, Vijay Baiyya, Hyo~Jin Kim, Kevin
  Bailey, David~S. Fosas, C.~Karen Liu, Ziwei Liu, Jakob Engel, Renzo De~Nardi,
  and Richard Newcombe.
\newblock Nymeria: A massive collection of multimodal egocentric daily motion
  in the wild.
\newblock In \emph{ECCV}, pages 445--465, 2024.

\bibitem[Mahmood et~al.(2019)Mahmood, Ghorbani, Troje, Pons-Moll, and
  Black]{amass}
Naureen Mahmood, Nima Ghorbani, Nikolaus~F. Troje, Gerard Pons-Moll, and
  Michael~J. Black.
\newblock {AMASS}: Archive of motion capture as surface shapes.
\newblock In \emph{ICCV}, pages 5441--5450, 2019.

\bibitem[Mandery et~al.(2015)Mandery, Terlemez, Do, Vahrenkamp, and
  Asfour]{kitmotion}
Christian Mandery, Omer Terlemez, Martin Do, Nikolaus Vahrenkamp, and Tamim
  Asfour.
\newblock The {KIT} whole-body human motion database.
\newblock In \emph{ICAR}, pages 329--336, 2015.

\bibitem[Mason et~al.(2022)Mason, Starke, and Komura]{style100}
Ian Mason, Sebastian Starke, and Taku Komura.
\newblock Real-time style modelling of human locomotion via feature-wise
  transformations and local motion phases.
\newblock \emph{Proceedings of the ACM on Computer Graphics and Interactive
  Techniques (PACMCGIT)}, 5\penalty0 (1):\penalty0 6:1--6:18, 2022.

\bibitem[Morton and Pavone(2026)]{frax}
Daniel Morton and Marco Pavone.
\newblock {frax}: Fast robot kinematics and dynamics in {JAX}.
\newblock \emph{arXiv preprint arXiv:2604.04310}, 2026.

\bibitem[Morton et~al.(2026)Morton, Arrizabalaga, Manchester, and
  Pavone]{elastiqp}
Daniel Morton, Jon Arrizabalaga, Zachary Manchester, and Marco Pavone.
\newblock {ElastiQP}: An always-feasible {QP} solver for constrained robot
  control.
\newblock \emph{arXiv preprint arXiv:2609.19080}, 2026.

\bibitem[M{\"u}ller et~al.(2026)M{\"u}ller, Serifi, Christen, Grandia, Knoop,
  and B{\"a}cher]{reactor}
David M{\"u}ller, Agon Serifi, Sammy Christen, Ruben Grandia, Espen Knoop, and
  Moritz B{\"a}cher.
\newblock {ReActor}: Reinforcement learning for physics-aware motion
  retargeting.
\newblock \emph{ACM Transactions on Graphics (TOG)}, 45\penalty0 (4):\penalty0
  1--11, 2026.

\bibitem[Nocedal and Wright(2006)]{nocedal}
Jorge Nocedal and Stephen~J. Wright.
\newblock \emph{Numerical Optimization}.
\newblock Springer, 2nd edition, 2006.

\bibitem[{NVIDIA}(2026)]{somaretargeter}
{NVIDIA}.
\newblock {SOMA} retargeter.
\newblock \url{https://github.com/NVIDIA/soma-retargeter}, 2026.

\bibitem[Pan et~al.(2026)Pan, Wang, Qi, Urain, Liu, Bharadhwaj, Sharma, Wu,
  Shi, Malik, and Hogan]{spider}
Chaoyi Pan, Changhao Wang, Haozhi Qi, Julen Urain, Zixi Liu, Homanga
  Bharadhwaj, Akash Sharma, Tingfan Wu, Guanya Shi, Jitendra Malik, and
  Francois Hogan.
\newblock {SPIDER}: Scalable physics-informed dexterous retargeting.
\newblock In \emph{IROS}, 2026.

\bibitem[Pavlakos et~al.(2019)Pavlakos, Choutas, Ghorbani, Bolkart, Osman,
  Tzionas, and Black]{smplx}
Georgios Pavlakos, Vasileios Choutas, Nima Ghorbani, Timo Bolkart, Ahmed~A.
  Osman, Dimitrios Tzionas, and Michael~J. Black.
\newblock Expressive body capture: {3D} hands, face, and body from a single
  image.
\newblock In \emph{CVPR}, pages 10967--10977, 2019.

\bibitem[Peng et~al.(2018)Peng, Abbeel, Levine, and van~de Panne]{deepmimic}
Xue~Bin Peng, Pieter Abbeel, Sergey Levine, and Michiel van~de Panne.
\newblock {DeepMimic}: Example-guided deep reinforcement learning of
  physics-based character skills.
\newblock \emph{ACM Transactions on Graphics (TOG)}, 37\penalty0 (4):\penalty0
  1--14, 2018.

\bibitem[Qin et~al.(2022)Qin, Wu, Liu, Jiang, Yang, Fu, and Wang]{dexmv}
Yuzhe Qin, Yueh-Hua Wu, Shaowei Liu, Hanwen Jiang, Ruihan Yang, Yang Fu, and
  Xiaolong Wang.
\newblock {DexMV}: Imitation learning for dexterous manipulation from human
  videos.
\newblock In \emph{ECCV}, pages 570--587, 2022.

\bibitem[Qin et~al.(2023)Qin, Yang, Huang, Van~Wyk, Su, Wang, Chao, and
  Fox]{anyteleop}
Yuzhe Qin, Wei Yang, Binghao Huang, Karl Van~Wyk, Hao Su, Xiaolong Wang, Yu-Wei
  Chao, and Dieter Fox.
\newblock {AnyTeleop}: A general vision-based dexterous robot arm-hand
  teleoperation system.
\newblock In \emph{RSS}, 2023.

\bibitem[Romero et~al.(2017)Romero, Tzionas, and Black]{mano}
Javier Romero, Dimitrios Tzionas, and Michael~J. Black.
\newblock Embodied hands: Modeling and capturing hands and bodies together.
\newblock \emph{ACM Transactions on Graphics (TOG)}, 36\penalty0 (6):\penalty0
  245:1--245:17, 2017.

\bibitem[Sadjadpour et~al.(2026)Sadjadpour, He, Wolfe, Qi, Wilken, Sastry,
  Tomlin, and Malik]{morphometric}
Tara Sadjadpour, Siming He, C.~K. Wolfe, Haozhi Qi, Lea Wilken, S.~Shankar
  Sastry, Claire Tomlin, and Jitendra Malik.
\newblock Morphometric imitation: From morphology and contact aware hand
  retargeting to sim-to-real visuomotor policy.
\newblock \emph{arXiv preprint arXiv:2609.28660}, 2026.

\bibitem[Saito et~al.(2026)Saito, Li, de~Ruyter, Guerrero, Lim, Hassani,
  {Blanco Ribera}, Moon, Dadela, Di~Lucca, Wang, Li, Kautz, Yuen, and
  Iqbal]{soma}
Jun Saito, Jiefeng Li, Michael de~Ruyter, Miguel Guerrero, Edy Lim, Ehsan
  Hassani, Roger {Blanco Ribera}, Hyejin Moon, Magdalena Dadela, Marco
  Di~Lucca, Qiao Wang, Xueting Li, Jan Kautz, Simon Yuen, and Umar Iqbal.
\newblock {SOMA}: Unifying parametric human body models.
\newblock \emph{arXiv preprint arXiv:2603.16858}, 2026.

\bibitem[Savitzky and Golay(1964)]{savgol}
Abraham Savitzky and M.~J.~E. Golay.
\newblock Smoothing and differentiation of data by simplified least squares
  procedures.
\newblock \emph{Analytical Chemistry}, 36\penalty0 (8):\penalty0 1627--1639,
  1964.

\bibitem[Shin et~al.(2026)Shin, {L{\'o}pez Escoriza}, He, Heyrman, and
  Hutter]{hoiretarget}
Jihwan Shin, Adri{\`a} {L{\'o}pez Escoriza}, Junzhe He, Matthias Heyrman, and
  Marco Hutter.
\newblock {HOI-Retarget}: Contact-centric retargeting for human-object
  interaction.
\newblock \emph{arXiv preprint arXiv:2609.34674}, 2026.

\bibitem[Stellato et~al.(2020)Stellato, Banjac, Goulart, Bemporad, and
  Boyd]{osqp}
Bartolomeo Stellato, Goran Banjac, Paul Goulart, Alberto Bemporad, and Stephen
  Boyd.
\newblock {OSQP}: An operator splitting solver for quadratic programs.
\newblock \emph{Mathematical Programming Computation}, 12\penalty0
  (4):\penalty0 637--672, 2020.

\bibitem[Sun et~al.(2026)Sun, Shen, Zhang, Feng, Wang, Xiangli, Jin, and
  Liu]{dexweave}
Naichuan Sun, Haotian Shen, Yizhang Zhang, Luying Feng, Haoze Wang, Yuanbo
  Xiangli, Yaochu Jin, and Peidong Liu.
\newblock {DexWeave}: Learning dexterous humanoid loco-manipulation from human
  demonstrations.
\newblock \emph{arXiv preprint arXiv:2609.34724}, 2026.

\bibitem[Taheri et~al.(2020)Taheri, Ghorbani, Black, and Tzionas]{grab}
Omid Taheri, Nima Ghorbani, Michael~J. Black, and Dimitrios Tzionas.
\newblock {GRAB}: A dataset of whole-body human grasping of objects.
\newblock In \emph{ECCV}, pages 581--600, 2020.

\bibitem[Tessler et~al.(2024)Tessler, Guo, Nabati, Chechik, and
  Peng]{maskedmimic}
Chen Tessler, Yunrong Guo, Ofir Nabati, Gal Chechik, and Xue~Bin Peng.
\newblock {MaskedMimic}: Unified physics-based character control through masked
  motion inpainting.
\newblock \emph{ACM Transactions on Graphics (TOG)}, 43\penalty0 (6):\penalty0
  1--21, 2024.

\bibitem[Tessler et~al.(2025)Tessler, Jiang, Peng, Coumans, Shi, Zhang, Rempe,
  Chechik, and Fidler]{protomotions}
Chen Tessler, Yifeng Jiang, Xue~Bin Peng, Erwin Coumans, Yi~Shi, Haotian Zhang,
  Davis Rempe, Gal Chechik, and Sanja Fidler.
\newblock {ProtoMotions3}: An open-source framework for humanoid simulation and
  control.
\newblock \url{https://github.com/NVlabs/ProtoMotions}, 2025.

\bibitem[Todorov et~al.(2012)Todorov, Erez, and Tassa]{mujoco}
Emanuel Todorov, Tom Erez, and Yuval Tassa.
\newblock {MuJoCo}: A physics engine for model-based control.
\newblock In \emph{IROS}, pages 5026--5033, 2012.

\bibitem[Villegas et~al.(2018)Villegas, Yang, Ceylan, and Lee]{villegas2018}
Ruben Villegas, Jimei Yang, Duygu Ceylan, and Honglak Lee.
\newblock Neural kinematic networks for unsupervised motion retargetting.
\newblock In \emph{CVPR}, pages 8639--8648, 2018.

\bibitem[Villegas et~al.(2021)Villegas, Ceylan, Hertzmann, Yang, and
  Saito]{villegas2021}
Ruben Villegas, Duygu Ceylan, Aaron Hertzmann, Jimei Yang, and Jun Saito.
\newblock Contact-aware retargeting of skinned motion.
\newblock In \emph{ICCV}, pages 9700--9709, 2021.

\bibitem[Wang et~al.(2023)Wang, Mao, and Li]{deepsimho}
Rong Wang, Wei Mao, and Hongdong Li.
\newblock {DeepSimHO}: Stable pose estimation for hand-object interaction via
  physics simulation.
\newblock In \emph{NeurIPS}, pages 79685--79697, 2023.

\bibitem[Wei et~al.(2022)Wei, Liu, Ling, and Su]{coacd}
Xinyue Wei, Minghua Liu, Zhan Ling, and Hao Su.
\newblock Approximate convex decomposition for {3D} meshes with collision-aware
  concavity and tree search.
\newblock \emph{ACM Transactions on Graphics (TOG)}, 41\penalty0 (4):\penalty0
  42:1--42:18, 2022.

\bibitem[Wu et~al.(2026{\natexlab{a}})Wu, Xu, Fan, Li, and Huang]{teleopit}
Bingqian Wu, Zicheng Xu, Xianghui Fan, Dayu Li, and Xiangru Huang.
\newblock Teleopit: A full-embodiment humanoid teleoperation system.
\newblock \emph{arXiv preprint arXiv:2608.01834}, 2026{\natexlab{a}}.

\bibitem[Wu et~al.(2026{\natexlab{b}})Wu, Yao, He, Liu, Zeng, Jiang, Yang,
  Zhang, and Zhao]{toporetarget}
Jielin Wu, Shenzhe Yao, Guanqi He, Xiaohan Liu, Zhaoqing Zeng, Xiangrui Jiang,
  Han Yang, Wentao Zhang, and Hang Zhao.
\newblock {TopoRetarget}: Interaction-preserving retargeting for dexterous
  manipulation.
\newblock In \emph{CoRL}, 2026{\natexlab{b}}.

\bibitem[Xin et~al.(2026)Xin, Yu, Jiang, Zhang, and Li]{keyobjectives}
Chendong Xin, Mingrui Yu, Yongpeng Jiang, Zhefeng Zhang, and Xiang Li.
\newblock Analyzing key objectives in human-to-robot retargeting for dexterous
  manipulation.
\newblock \emph{IEEE Robotics and Automation Practice}, 1:\penalty0 29--34,
  2026.

\bibitem[Xu et~al.(2025)Xu, Ling, Wang, and Gui]{intermimic}
Sirui Xu, Hung~Yu Ling, Yu-Xiong Wang, and Liang-Yan Gui.
\newblock {InterMimic}: Towards universal whole-body control for physics-based
  human-object interactions.
\newblock In \emph{CVPR}, pages 12266--12277, 2025.

\bibitem[Yang et~al.(2022)Yang, Li, Zhan, Wu, Xu, Liu, and Lu]{oakink}
Lixin Yang, Kailin Li, Xinyu Zhan, Fei Wu, Anran Xu, Liu Liu, and Cewu Lu.
\newblock {OakInk}: A large-scale knowledge repository for understanding
  hand-object interaction.
\newblock In \emph{CVPR}, pages 20953--20962, 2022.

\bibitem[Yang et~al.(2026)Yang, Huang, Wu, Kanazawa, Abbeel, Sferrazza, Liu,
  Duan, and Shi]{omniretarget}
Lujie Yang, Xiaoyu Huang, Zhen Wu, Angjoo Kanazawa, Pieter Abbeel, Carmelo
  Sferrazza, C.~Karen Liu, Rocky Duan, and Guanya Shi.
\newblock {OmniRetarget}: Interaction-preserving data generation for humanoid
  whole-body loco-manipulation and scene interaction.
\newblock In \emph{ICRA}, pages 11691--11698, 2026.

\bibitem[Ye et~al.(2026)Ye, Peng, Mc~Gartoll, Jing, Wei, Chen, Zou, and
  Wang]{robokit}
Jianglong Ye, Xuanbin Peng, Conor Mc~Gartoll, Changwei Jing, Lai Wei, Jiali
  Chen, Xueyan Zou, and Xiaolong Wang.
\newblock {RoboKit}: Accelerating parallel differentiable optimization for
  robot learning.
\newblock In \emph{CoRL}, 2026.

\bibitem[Yin et~al.(2025)Yin, Wang, Pineda, Bodduluri, Wu, Abbeel, and
  Mukadam]{geort}
Zhao-Heng Yin, Changhao Wang, Luis Pineda, Krishna Bodduluri, Tingfan Wu,
  Pieter Abbeel, and Mustafa Mukadam.
\newblock Geometric retargeting: A principled, ultrafast neural hand
  retargeting algorithm.
\newblock In \emph{IROS}, pages 17376--17382, 2025.

\bibitem[Zakka(2026)]{mink}
Kevin Zakka.
\newblock {Mink}: {Python} inverse kinematics based on {MuJoCo}.
\newblock \url{https://github.com/kevinzakka/mink}, 2026.

\bibitem[Ze et~al.(2025)Ze, Chen, Ara{\'u}jo, Cao, Peng, Wu, and Liu]{twist}
Yanjie Ze, Zixuan Chen, Jo{\~a}o~Pedro Ara{\'u}jo, Zi-ang Cao, Xue~Bin Peng,
  Jiajun Wu, and C.~Karen Liu.
\newblock {TWIST}: Teleoperated whole-body imitation system.
\newblock In \emph{CoRL}, pages 2143--2154, 2025.

\bibitem[Zhan et~al.(2024)Zhan, Yang, Zhao, Mao, Xu, Lin, Li, and Lu]{oakink2}
Xinyu Zhan, Lixin Yang, Yifei Zhao, Kangrui Mao, Hanlin Xu, Zenan Lin, Kailin
  Li, and Cewu Lu.
\newblock {OakInk2}: A dataset of bimanual hands-object manipulation in complex
  task completion.
\newblock In \emph{CVPR}, pages 445--456, 2024.

\bibitem[Zhang et~al.(2023)Zhang, Luo, Yang, Xu, Wu, Shi, Yu, Xu, and
  Wang]{neuraldome}
Juze Zhang, Haimin Luo, Hongdi Yang, Xinru Xu, Qianyang Wu, Ye~Shi, Jingyi Yu,
  Lan Xu, and Jingya Wang.
\newblock {NeuralDome}: A neural modeling pipeline on multi-view human-object
  interactions.
\newblock In \emph{CVPR}, pages 8834--8845, 2023.

\bibitem[Zhang et~al.(2024)Zhang, Zhang, Song, Shi, Zhao, Shi, Yu, Xu, and
  Wang]{hoim3}
Juze Zhang, Jingyan Zhang, Zining Song, Zhanhe Shi, Chengfeng Zhao, Ye~Shi,
  Jingyi Yu, Lan Xu, and Jingya Wang.
\newblock {HOI-M$^3$}: Capture multiple humans and objects interaction within
  contextual environment.
\newblock In \emph{CVPR}, pages 516--526, 2024.

\bibitem[Zhang et~al.(2025)Zhang, Lin, Zeng, Wu, Lu, Fu, Cai, Zhang, Wang, and
  Zhang]{motionxpp}
Yuhong Zhang, Jing Lin, Ailing Zeng, Guanlin Wu, Shunlin Lu, Yurong Fu, Yuanhao
  Cai, Ruimao Zhang, Haoqian Wang, and Lei Zhang.
\newblock {Motion-X++}: A large-scale multimodal {3D} whole-body human motion
  dataset.
\newblock \emph{arXiv preprint arXiv:2501.05098}, 2025.

\bibitem[Zhao et~al.(2024)Zhao, Zhang, Du, Shan, Wang, Yu, Wang, and Xu]{imhd}
Chengfeng Zhao, Juze Zhang, Jiashen Du, Ziwei Shan, Junye Wang, Jingyi Yu,
  Jingya Wang, and Lan Xu.
\newblock {I'M} {HOI}: Inertia-aware monocular capture of {3D} human-object
  interactions.
\newblock In \emph{CVPR}, pages 729--741, 2024.

\bibitem[Zhao et~al.(2026{\natexlab{a}})Zhao, Hou, Fox, Narang, Mandlekar, and
  Song]{dexmachina}
Mandi Zhao, Yifan Hou, Dieter Fox, Yashraj Narang, Ajay Mandlekar, and Shuran
  Song.
\newblock {DexMachina}: Functional retargeting for bimanual dexterous
  manipulation.
\newblock In \emph{ICML}, pages 86198--86213, 2026{\natexlab{a}}.

\bibitem[Zhao et~al.(2026{\natexlab{b}})Zhao, Yang, Wang, Zhao, Lu, Zhang,
  Shen, Long, and Cao]{nmr}
Qingrui Zhao, Kaiyue Yang, Xiyu Wang, Shiqi Zhao, Yi~Lu, Xinfang Zhang, Qiu
  Shen, Xiao-Xiao Long, and Xun Cao.
\newblock Make tracking easy: Neural motion retargeting for humanoid whole-body
  control.
\newblock \emph{arXiv preprint arXiv:2603.22201}, 2026{\natexlab{b}}.

\end{thebibliography}

\clearpage
\appendix
\section{Solver Hyperparameters and Implementation Details}
\label{app:params}

\Cref{tab:params,tab:params_dex,tab:params_hoi} list the solver hyperparameters for humanoid locomotion, dexterous
manipulation, and whole-body human-object interaction. One setting per robot is used across all clips and datasets; SOMA
configurations inherit the SMPL-X parameters directly, except the SMPL-X rest calibration (\cref{app:smplx_rest}). Reported weights multiply residuals prior to squaring in the
least-squares objective.

\begin{table}[!htbp]
  \centering
  \caption{Locomotion solver parameters (\cref{sec:loco}). Link weights are listed as position / rotation.}
  \label{tab:params}
  \footnotesize
  \renewcommand{\arraystretch}{0.96}
  \begin{tabular}{@{}l c c c@{}}
    \toprule
    Parameter & Symbol & G1 & H2 \\
    \midrule
    \multicolumn{4}{@{}l}{\textit{Targets}} \\
    Tracking gain & $\kappa$ & 30\,s$^{-1}$ & 30\,s$^{-1}$ \\
    Tracked links & -- & 14 & 16 \\
    Rotation smoothing & -- & 0.05\,s & 0.05\,s \\
    Weight: pelvis & $\mathbf W_i$ & 50 / 200 & 50 / 200 \\
    Weight: torso, shoulders & $\mathbf W_i$ & 0 / 50 & 0 / 50 \\
    Weight: hips, knees, elbows & $\mathbf W_i$ & 0 / 10 & 0 / 10 \\
    Weight: ankles & $\mathbf W_i$ & 100 / 10 & 50 / 0 \\
    Weight: toes & $\mathbf W_i$ & -- & 0 / 10 \\
    Weight: wrists & $\mathbf W_i$ & 10 / 10 & 10 / 10 \\
    Damping: default / shoulders & $\boldsymbol\Lambda_v$ & 10 / 1000 & 10 / 1000 \\
    Damping: wrists / ankles / hips & $\boldsymbol\Lambda_v$ & 100 / 300 / 10 & 100 / 300 / 300 \\
    Head pitch and yaw joints & -- & -- & locked at $0$ \\
    \midrule
    \multicolumn{4}{@{}l}{\textit{Foot contact and temporal regularization}} \\
    Contact height / speed & -- & 5\,cm / 0.45\,m/s & 5\,cm / 0.45\,m/s \\
    Min.\ contact / ramp (in, out) & -- & 3 / (4, 4) frames & 3 / (4, 4) frames \\
    Stance target lock (fade / settle) & -- & 8 / 5 frames & 8 / 5 frames \\
    No-slip weight / width & $w_\text{ns}$, $\sigma_\text{ns}$ & 200 / 1\,cm & 200 / 1\,cm \\
    No-slip points per foot & -- & 32 & 32 \\
    Plant weight / gain / width & $w_\text{pl}$, $\kappa_\text{pl}$, $\sigma_\text{pl}$ & 100 / 10\,s$^{-1}$ / 3\,cm & 100 / 10\,s$^{-1}$ / 3\,cm \\
    Root velocity weight & $w_\text{rv}$ & 30{,}000 & 30{,}000 \\
    SCA accel.\ weight / decay & $w_\text{sca}$ & 1{,}000 / 0.85 & 1{,}000 / 0.85 \\
    \midrule
    \multicolumn{4}{@{}l}{\textit{Constraints}} \\
    Barrier gain & $\gamma$ & 30\,s$^{-1}$ & 30\,s$^{-1}$ \\
    Floor rows (feet + non-foot links) & -- & $170 + 28\times 4$ & $191 + 30\times 4$ \\
    Floor margin / penalty & $\mu$, $\rho$ & 1\,mm / $10^6$ & 1\,mm / $10^6$ \\
    Self-collision rows (capsules) & $|\mathcal S|$ of $|\mathcal C|$ & 32 of 545 & 32 of 615 \\
    Self-collision margin / penalty & $\mu$, $\rho$ & 2\,mm / $10^8$ & 2\,mm / $10^6$ \\
    Joint-limit gain & -- & 10\,s$^{-1}$ & 10\,s$^{-1}$ \\
    Joint speed limit & -- & 14.9\,rad/s & 14.9\,rad/s \\
    \midrule
    \multicolumn{4}{@{}l}{\textit{Solver}} \\
    IK steps per frame & -- & 2 & 2 \\
    First-frame steps & -- & $\le300$ & $\le300$ \\
    QP tolerance & -- & $10^{-5}$ & $10^{-5}$ \\
    \bottomrule
  \end{tabular}
\end{table}

\begin{table}[!htbp]
  \centering
  \caption{Dexterous manipulation parameters (\cref{sec:dex}), shared across SHARPA Wave and Unitree Dex5-1 and across
  all benchmark sets (rigid- versus articulated-object polish smoothing is detailed below).}
  \label{tab:params_dex}
  \footnotesize
  \renewcommand{\arraystretch}{0.96}
  \begin{minipage}[t]{0.52\linewidth}
    \centering
    \begin{tabular}[t]{@{}l c c@{}}
      \toprule
      \multicolumn{3}{@{}l}{\textbf{Hand mesh + object mesh}} \\
      Parameter & Symbol & Value \\
      \midrule
      Contact weight & $w_c$ & 40 \\
      Push-direction weight & $\lambda$ & 2 \\
      Length scale & $\ell$ & 10\,mm \\
      Anchor-fix weight & $w_\text{fix}$ & 2.5 \\
      Style: tip / normal / bone & -- & 3 / 60 / 20 \\
      Smoothness: joints & $w_\theta$ & 1000 \\
      Smoothness: wrist pos.\ / rot. & $w_t$ / $w_\phi$ & 11.18 / 10 \\
      Finger self-collision & $w_\text{self}$ & 45 \\
      Object barrier & $w_\text{obj}$ & 14 \\
      Max.\ penetration & $\delta$ & 3\,mm \\
      Palm gap & -- & 6\,mm \\
      Step box: joints / wrist & -- & 0.25\,rad / 2\,cm \\
      Trust radius & -- & 0.5 \\
      SQP iterations & -- & $\le40$ \\
      Savitzky--Golay & -- & 15 / 3 \\
      \midrule
      \multicolumn{3}{@{}l}{\emph{Surface preset}} \\
      Keypoint-prior joint weight & -- & 150\,rad$^{-1}$ \\
      Anchor max.\ depth & -- & 1.0\,mm \\
      Object-frame filter window (rigid) & -- & 9 frames (contact) \\
      Surface polish: SDF grid & -- & 2\,mm \\
      Surface polish: iterations & -- & 4 \\
      Surface polish: skip distance & -- & 10\,mm \\
      Surface polish: wrist prior & $w^{\text{pol}}_t$ & 10 / 40 (artic.) \\
      Surface polish: smoothing & -- & 1{,}000 \\
      Min.\ trust radius & -- & 1/32 \\
      \bottomrule
    \end{tabular}
  \end{minipage}\hfill
  \begin{minipage}[t]{0.45\linewidth}
    \centering
    \begin{tabular}[t]{@{}l c c@{}}
      \toprule
      \multicolumn{3}{@{}l}{\textbf{Keypoints + object mesh}} \\
      Parameter & Symbol & Value \\
      \midrule
      Laplacian weight & -- & 500 \\
      Kernel & $w_{ij}$ & $e^{-30d}$ \\
      Bone direction & -- & 0.1 \\
      Smoothness & -- & 2.5 \\
      Wrist offset bound & -- & 5\,cm / 45$^\circ$ \\
      Object rows & -- & 96 \\
      Capsule rows & -- & 24 of 90 \\
      Capsule margin & $\mu$ & 2\,mm \\
      Penalty & $\rho$ & $10^4$ \\
      Iterations & -- & $\le10$ \\
      Stop & $\lVert\dq\rVert$ & $<2\cdot10^{-3}$ \\
      Savitzky--Golay & -- & 7 \\
      \bottomrule
    \end{tabular}
  \end{minipage}
\end{table}

\begin{table}[!htbp]
  \centering
  \caption{Whole-body HOI solver parameters (\cref{sec:hoi}), shared across all four robot configurations.}
  \label{tab:params_hoi}
  \footnotesize
  \renewcommand{\arraystretch}{0.95}
  \begin{minipage}[t]{0.48\linewidth}
    \centering
    \begin{tabular}[t]{@{}l c@{}}
      \toprule
      \multicolumn{2}{@{}l}{\textbf{Stages 1--2: Scene, object, floating hands}} \\
      Parameter & Value \\
      \midrule
      Interaction mesh object samples & 40 \\
      Topology decay $k$ / reg.\ & 5.0\,m$^{-1}$ / 0.005 \\
      Topology smooth / cap & 3\,fr / 25\,cm \\
      Topology lift ramp & 1--4\,cm \\
      Rest hold speed threshold & 1\,cm/s \\
      Head near / far ramp & 20 / 30\,cm \\
      Head slices / clearance & 6 slabs / 3\,mm \\
      Head shift cap / median skip & 8\,cm / 3\,cm \\
      Head re-solve rounds & 2 \\
      Floating-hand preset & KP (32 planes) \\
      Coupled hand-overlap threshold & 5\,mm \\
      Palm blend near / far / ramp & 5 / 25\,cm / 10\,fr \\
      Off-contact smooth (pos / rot / free) & 3 / 6 / 6\,fr \\
      \midrule
      \multicolumn{2}{@{}l}{\textbf{Stage 3a: Per-frame body QP passes}} \\
      Pass 1 / 2 / 3 IK steps & 1 / 3 / 2 \\
      Palm pos / rot / free scale & 300 / 100 / 0.1 \\
      Pelvis pos / torso rot weight & 300 / 200 \\
      Foot plant / no-slip weight & 1{,}000 / 5{,}000 \\
      Floor sphere rows / safe margin & 16 / 3\,cm \\
      SC broad / narrow / hand margin & 5 / 2\,cm / $-3$\,mm \\
      Pass 3 joint / pelvis track weight & 300 / 1{,}000 \\
      \bottomrule
    \end{tabular}
  \end{minipage}\hfill
  \begin{minipage}[t]{0.49\linewidth}
    \centering
    \begin{tabular}[t]{@{}l c@{}}
      \toprule
      \multicolumn{2}{@{}l}{\textbf{Stage 3b: Whole-clip Gauss--Newton smoothing}} \\
      Parameter & Value \\
      \midrule
      Base / elbow extra iterations & 4 / 2 \\
      Active-set rounds per iteration & 3 \\
      Levenberg--Marquardt damping & 30 \\
      Body joint / pelvis / base-rot acc.\ & 1.4 / 8.0 / 1.0 \\
      Palm pos / rot weight & 3\,mm$^{-1}$ / 3\,deg$^{-1}$ \\
      Stance / swing foot weight & 5\,mm$^{-1}$ / 0.3\,mm$^{-1}$ \\
      Joint prior (waist / base factor) & 5 ($\times 40$) \\
      Pelvis horizontal weight & 1\,mm$^{-1}$ \\
      Trunk orientation weight & 10\,deg$^{-1}$ \\
      Arm direction (held-arm factor) & 2\,cm$^{-1}$ ($\times 3$) \\
      Held-arm weight smoothing & 8\,fr \\
      Sagittal knee weight / smooth & 2\,deg$^{-1}$ / 2\,fr \\
      Elbow null-space weight / free scale & 5\,cm$^{-1}$ / 0.3 \\
      Floor / self-collision active weight & 30 / 1\,mm$^{-1}$ \\
      Head stillness velocity weight & 200\,(m/s)$^{-1}$ \\
      Head still / moving speed ramp & 0.05 / 0.10\,m/s \\
      Still-frame arm acc.\ factor & 1.1 \\
      \midrule
      \multicolumn{2}{@{}l}{\textbf{Stage 4: Rigid-grasp feedback}} \\
      Lifted single-part alignment & shift + rotation \\
      Other-hand hold criterion & contact ramp \\
      \bottomrule
    \end{tabular}
  \end{minipage}
\end{table}

\subsection{Notation}
\label{app:notation}
\Cref{tab:notation} summarizes the mathematical symbols used across \cref{sec:method} and the appendices. Evaluation
symbols specific to \cref{app:metrics} are defined locally in that appendix.

\begin{table}[!htbp]
  \centering
  \caption{Consolidated notation for the unified kinematic retargeting framework.}
  \label{tab:notation}
  \footnotesize
  \renewcommand{\arraystretch}{0.96}
  \setlength{\tabcolsep}{3pt}
  \begin{tabular}{@{}l l l@{}}
    \toprule
    Symbol & Meaning & Where \\
    \midrule
    $t,\ T,\ \Delta t$ & frame index ($1,\dots,T$), clip length, frame period ($1/30$\,s) & \cref{sec:problem} \\
    $\q,\ \q_\text{act}$ & configuration in $\mathrm{SE}(3)\times\mathbb R^n$ and $n$ actuated joint angles & \cref{sec:problem} \\
    $\dq,\ \mathbf v,\ \oplus,\ \ominus$ & tangent step ($\mathbb R^{n_v}$, $n_v=6+n$), velocity $\dq/\Delta t$, retraction/diff. & \cref{sec:problem,sec:loco} \\
    $\mathbf r_t(\q),\ f_t(\q),\ \mathcal Q_t$ & residual vector ($\mathbb R^{m_r}$), least-squares objective, joint-limit box & \cref{eq:retargeting} \\
    $\mathcal C,\ \mathcal S,\ \mathbf g(\q),\ \boldsymbol\mu$ & candidate/active row sets, signed clearances, safety margins & \cref{eq:retargeting,eq:qp} \\
    $\mathbf A,\ \mathbf y,\ \mathbf J_{\mathcal S},\ \boldsymbol\Lambda$ & residual Jacobian, $-\mathbf r_t(\q)$, active clearance Jacobian, damping & \cref{eq:qp} \\
    $\boldsymbol\xi,\ \boldsymbol\rho,\ \mathbf l,\ \mathbf u$ & non-negative slack vector, $\ell_1$ penalties, tangent box bounds & \cref{eq:qp}, \cref{app:qp} \\
    \addlinespace[2pt]
    $\mathcal V,\ \mathcal P,\ \mathbf d,\ \varepsilon$ & hull vertices ($\tilde{\mathbf v}\in\mathcal V$), floor support points, downward normal, tolerance & \cref{eq:support}, \cref{app:proxies} \\
    $\mathcal I_a,\ [\mathbf p_i^0,\mathbf p_i^1],\ r_i,\ \mathbf x_{ij},\ g^{\text{self}}_{ab}$ & link capsule indices, segment endpoints, radius, closest point, clearance & \cref{eq:capsules}, \cref{app:proxies} \\
    $(\mathbf m_k,\beta_k),\ g^{\text{obj}}_P,\ N_\text{pl}$ & hull facet plane, part plane clearance, plane budget ($32$) & \cref{eq:planes}, \cref{app:proxies} \\
    $\delta\ (\Delta_{\max})$ & per-step bound on proxy surface displacement & \cref{sec:constraints}, \cref{app:qp} \\
    \addlinespace[2pt]
    $\mathbf J,\ \mathbf e_t,\ \mathbf W,\ \boldsymbol\Lambda_v,\ \kappa,\ \gamma$ & link Jacobian, $\mathrm{SE}(3)$ error, link/damping weights, tracking/CBF gains & \cref{eq:loco}, \cref{app:qp} \\
    $c_f(t),\ E_{\text{ns},f},\ E_{\text{pl},f}$ & stance weight, no-slip and sole-planting energies ($f\in\{\mathrm L,\mathrm R\}$) & \cref{eq:loco}, \cref{app:loco_obj} \\
    $w_\text{ns},\ w_\text{pl},\ \kappa_\text{pl},\ \eta_{\mathbf p}$ & stance weights, planting gain, height weights (widths $\sigma_\text{ns},\sigma_\text{pl}$) & \cref{app:loco_obj,tab:params} \\
    $f_{\text{reg}}^{\text{loco}},\ w_\text{rv},\ w_\text{sca}$ & locomotion temporal regularizer, root-velocity and SCA-accel.\ weights & \cref{eq:loco}, \cref{app:loco_obj} \\
    \addlinespace[2pt]
    $(\mathbf c_{r,t},\hat{\mathbf n}_{r,t}),\ (\mathbf s_r,\mathbf n_r)$ & human contact anchor and robot pad point/normal ($r\in\mathcal R_t$) & \cref{eq:hm}, \cref{app:dex_obj} \\
    $\omega_r,\ w_c,\ \lambda,\ \ell,\ w_\text{fix}$ & anchor priority, contact weight, normal weight, length scale, anti-slip & \cref{eq:hm,tab:params_dex} \\
    $d_n,\ d_0,\ \Delta\boldsymbol\phi$ & sample penetration depth, soft threshold, wrist rotation change & \cref{app:dex_obj} \\
    $\mathbf P,\ \hat{\mathbf P}_t,\ \mathbf L(\cdot),\ \mathcal N(i),\ w_{ij}$ & robot/human mesh vertices ($N_v\times 3$), Laplacian, 1-ring, edge weights & \cref{eq:lap,tab:params_dex} \\
    \addlinespace[2pt]
    $s,\ \mathbf B_t,\ \mathbf O_t,\ \mathbf t$ & uniform morphology scale, body/scene points, object samples, shift & \cref{eq:objplace}, \cref{app:loco_obj} \\
    $a_t,\ w^\text{lift}_t,\ w^\text{head}_t,\ w^\text{held}_t,\ \chi_t$ & palm-blend, lift, head-proximity, held-arm, and head-still weights & \cref{app:hoi_components} \\
    \bottomrule
  \end{tabular}
\end{table}

\subsection{Offline Geometry Proxies}
\label{app:proxies}
All proxies are built once per robot or object before retargeting and stored with the robot or object assets.

\paragraph{Foot and whole-body floor support points.}
Let $\mathcal V$ be the vertices of the convex hull of a foot's collision geometry (the visual foot mesh on the G1, the
collision foot mesh on the H2). The lowest point of the foot under rotation $\mathbf R\in\mathrm{SO}(3)$ depends only on
the downward direction $\mathbf d=-\mathbf R^{\top}\mathbf e_z$ in the foot frame (noting $\min_{\mathbf v\in\mathcal V}(\mathbf R\mathbf v)_z = -\max_{\mathbf v\in\mathcal V}\mathbf d^{\top}\mathbf v$), through the support function
$h_{\mathcal V}(\mathbf d)=\max_{\mathbf v\in\mathcal V}\mathbf d^{\top}\mathbf v$. Selection uses 50{,}000 unit
directions on a Fibonacci lattice. A vertex $\mathbf v$ covers direction $\mathbf d$ when
$\mathbf d^{\top}\mathbf v\ge h_{\mathcal V}(\mathbf d)-\varepsilon_\text{sel}$, with $\varepsilon_\text{sel}=0.9$\,mm
(below the 1\,mm floor margin). A greedy set cover repeatedly adds the vertex that covers the most uncovered directions
until every direction is covered; it has no size cap. The result is then checked on 400{,}000 directions from a second,
offset lattice by the largest gap $h_{\mathcal V}(\mathbf d)-h_{\mathcal P}(\mathbf d)$: 1.01 and 0.96\,mm on the G1
feet (85 points each, out of 1{,}235 and 1{,}248 hull vertices) and 0.94 and 0.95\,mm on the H2 feet (96 and 95 points
out of 782 and 783). This is a dense empirical check rather than a formal proof, so $\varepsilon$ in
\cref{sec:constraints} denotes a verified error of about 1\,mm. For whole-body ground contact in locomotion, the same
greedy construction is applied to the visual supplement mesh of every non-foot link, yielding 2{,}272 support points
across 28 non-foot links on G1 and 2{,}559 across 30 non-foot links on H2. At each step, applying only the $z$ row of
each link's rotation matrix and four masked $\argmin$ passes selects each link's 4 lowest points (112 rows on G1, 120
on H2), keeping unmodeled visual parts such as G1's rubber hands and H2's knee shells above the floor.

\paragraph{Link-pair bounding capsules.}
In default locomotion self-collision avoidance, each link's visual-supplement convex hull at the zero pose is enclosed
by one fitted bounding capsule, except the flat hands (\texttt{wrist\_yaw}) and feet (\texttt{ankle\_pitch},
\texttt{ankle\_roll}), which split into two capsules along the principal axis yielding the smallest total volume
(36 capsules across 30 links on G1; 38 capsules across 32 links on H2). Because exact bounding capsules exceed hull
volume (e.g.\ $1.7\times$ on feet and $1.2\times$ on wrists) and arrest fast close limb swings prematurely, every
capsule radius is shrunk by 5\,mm relative to the hull fit. Candidate link pairs start from all pairs separated by more
than two joints plus torso-to-shoulder-yaw pairs; pairs whose true evaluation meshes never overlap across 2{,}000
uniform random joint samples within limits (\texttt{exclude\_pairs}: 3 pairs on G1, 5 on H2) are dropped, leaving 545
candidate capsule pairs on G1 and 615 on H2. Pairs that already overlap slightly in the zero pose cap their target
margin at their zero-pose clearance. At each QP step, closed-form segment-to-segment distances evaluate all candidate
pairs in a few dozen flops per pair and \texttt{jax.lax.top\_k} retains the $|\mathcal S|=32$ smallest-clearance pairs.

\paragraph{Link spheres (whole-body HOI and sphere-SCA ablation).}
Whole-body HOI (whose rigs attach articulated hands) and the sphere-SCA baseline in \cref{tab:sca,tab:ablations_loco} use
fitted link spheres. Spheres and capsules in the MJCF model are kept (a capsule becomes a sphere chain), and remaining
link meshes are covered by greedy set cover over an 8\,mm interior grid (radius equal to hull depth plus 8\,mm
inflation, minimum 4\,mm) until 99\% of 8{,}000 surface samples lie within 6\,mm or the link reaches 16 spheres
(248 spheres across 30 G1 links). In the sphere-SCA ablation, 374 G1 link pairs span 24{,}967 sphere pairs, evaluated in
padded dense blocks to keep the 64 closest link pairs plus 3 extra sphere pairs on each of the 4 closest link pairs
(76 rows in total; identical layout in HOI Stage~3a with a $-3$\,mm hand-pair margin).

\paragraph{Plane-reduced convex parts.}
Objects are decomposed by CoACD \citep{coacd}. For each convex part, coplanar hull facets are merged, and the reduction
keeps a subset of at most $N_\text{pl}=32$ facet planes (the same budget for KP, HM, and the HOI floating hands). Because every
kept plane is a facet plane of the part's hull, the intersection of the kept half-spaces always contains the part. The
selection starts from $\max(8,N_\text{pl}/2)$ facets chosen by farthest-point sampling of the facet normals. It then repeatedly
computes the vertices of the current half-space intersection and adds the hull facet violated most at any of these
vertices, a minimax criterion on the outer error. It stops at $N_\text{pl}$ planes, at an error below $10^{-3}$\,mm, or when the
most violated facet is already kept. The outer error of a part is this largest violation; its median over the 51 GRAB
objects is 1.5\,mm. In KP, each hand link pairs with its 4 nearest convex parts and its 4 deepest samples per part to
prevent active-plane chattering, pruning to 96 of 288 object rows alongside 24 of 90 inter-finger capsule rows. In HM,
each frame keeps the 4 nearest convex parts and the 32 deepest hand samples.

\paragraph{Open containers and cavity fill.}
A thin-walled open container lets fingers pass through its wall between two samples and leaves its inside empty. The
object surface is voxelised at 1\,mm and hole-filled into a shell solid $S$. An outside voxel is a \emph{cavity} voxel
when at least five of its six axis-aligned rays hit $S$; handles and through-holes leave two rays free and stay empty.
An object is treated as an open container when its cavity volume is at least its shell volume. On GRAB this selects the
bowl, coffee mug, cup, frying pan, mug, teapot, and wine glass (ratios 1.7--3.9; every other object is at most 0.3). The
filled solid is $S$ plus the cavity, minus a pocket kept free for the human hand: human hand vertices of the clip (in the
object frame) that lie in cavity air at least 6\,mm from the wall seed the pocket, which is all cavity air within 10\,mm
of a seed. For the solver, the filled solid becomes extra convex parts: connected voxel components deeper than 3\,mm
(on a 2\,mm grid) are hulled and plane-reduced as above; a part whose planes would enclose empty grid nodes is split at
its median along its principal axis (6\,mm overlap), up to 8 parts, and pieces under 64 voxels are dropped. These parts
are added to the CoACD parts. The same filled solid is used by HM (surface preset, including its SDF polish and anchor
depth band), by KP standalone and as the HM prior, and by the HOI floating hands. Evaluation uses its own pocket rule,
computed from human data only (\cref{app:metrics}).

\subsection{Elastic QP, Barrier Steps, and Pruning}
\label{app:qp}

\paragraph{Per-row slack penalties.}
ElastiQP \citep{elastiqp} takes one penalty per inequality row, so the slack term of \cref{eq:qp} is
$\boldsymbol\rho^{\top}\boldsymbol\xi=\sum_j\rho_j\xi_j$. Objective weights multiply residuals before squaring, so the
quadratic term carries squared weights (e.g.\ $200^2$ for the locomotion no-slip row). \Cref{tab:rho} lists the
penalties. In locomotion and whole-body HOI the rows are in velocity form, so the solver's slack $\gamma\xi_j$ is in m/s ($\xi_j$ in m)
and $\rho_j$ is per m/s; in KP rows are in
meters, and in HM in millimeters. An exact $\ell_1$ penalty removes the slack only when $\rho_j$ exceeds the row's dual
multiplier \citep{nocedal}. We do not enforce this condition, and with large objective weights a row can keep a positive
slack; such residual violations are measured on full meshes and reported with the results and in \cref{app:failures}.

\begin{table}[!htbp]
  \centering
  \caption{Slack penalties $\rho_j$ by constraint family.}
  \label{tab:rho}
  \footnotesize
  \begin{tabular}{@{}l l c@{}}
    \toprule
    Task & Rows & $\rho_j$ \\
    \midrule
    Locomotion, HOI body passes & joint limits, floor spheres, foot support points & $10^6$ \\
     & self-collision: G1 / H2 & $10^8$ / $10^6$ \\
    Dexterous KP & object and capsule rows (per m) & $10^4$ \\
     & per-iteration step box & $10^7$ \\
    Dexterous HM & object-depth and palm-gap rows (per mm) & $10^9$ \\
     & trust-region and step box & $10^{12}$ \\
    \bottomrule
  \end{tabular}
\end{table}

\paragraph{Barrier steps in locomotion.}
Each frame runs two QP steps. Each step linearizes at the current iterate, solves for the velocity $\mathbf v$, and
integrates it over the full frame period $\Delta t=1/30$\,s, so the second step starts from the pose reached by the
first. A clearance row reads $\mathbf J_j\mathbf v\ge-\gamma(g_j-\mu_j)-\gamma\xi_j$ with $\gamma=30\,\text{s}^{-1}$, so
$\gamma\Delta t=1$: one step may close the whole remaining gap to the margin, and multiplying by $\Delta t$ recovers the first-order
linearization $g_j+\mathbf J_j\dq\ge\mu_j-\xi_j$ of \cref{eq:qp}. The second step re-linearizes and corrects the first step's linearization
error, which is why two steps remove single-step sole penetration (\cref{sec:ablation}). Tracking uses the same
form with $\kappa\Delta t=1$. Joint limits use $\dot q\le\min(\dot q_{\max},\,10\,\text{s}^{-1}(q_{\max}-q))$, i.e.\ a
third of the remaining range per step. The joint speed limit is halved per step (7.45\,rad/s) so that the two steps of
one frame stay within 14.9\,rad/s. The whole-body HOI body passes run three such steps with the same halved limit, so a
frame can move up to $1.5\times$ that speed. The clearances use the closest sphere pair of a link pair and the active
plane of a convex part, both re-selected at every iterate; these switches make $g_j$ piecewise smooth, and we do not
analyze chattering at the switches beyond the four-deepest-samples rule of KP.

\paragraph{Pruning bound.}
\Cref{eq:retargeting} bounds only the actuated joints. For self-collision this suffices, because a rigid motion of the whole
robot leaves link-pair distances unchanged: for a revolute joint $k$, a point $\mathbf x$ moves at most
$\lVert\partial\mathbf x/\partial q_k\rVert\,|\Delta q_k|$, where $\lVert\partial\mathbf x/\partial q_k\rVert$ is the
distance from $\mathbf x$ to the joint axis. With $r_{ik}$ the largest distance from axis $k$ to the spheres of link
$i$ (center distance plus radius, over the joint range), a link moves relative to the base by at most
\begin{equation}
  \Delta_i=\sum_{k\in\operatorname{anc}(i)} r_{ik}\,\bar{\dot q}_k\,\Delta t,
\end{equation}
where $\operatorname{anc}(i)$ are the actuated joints between the base and link $i$, $\bar{\dot q}_k$ is the per-step
speed limit of joint $k$ (half of $\dot q_{\max,k}$ in locomotion), and a pair clearance changes by
at most $\Delta_a+\Delta_b\le2\Delta_{\max}$ with $\Delta_{\max}=\max_i\Delta_i$. For floor and object rows, the
floating base or wrist moves the points as well, so the bound also needs a per-step bound on base or wrist motion. The
locomotion solver imposes none (the base only carries the damping $\boldsymbol\Lambda_v$); HM bounds the wrist translation
per frame by $\max(2\,\text{cm},\,1.2\times$ the initial wrist step$)$ but not its rotation; KP bounds each SQP iteration
to $\pm0.1$ (m or rad) per coordinate. For these rows the pruning is therefore justified empirically, not by a bound.

\paragraph{Measured pruning violations.}
The checks use saved trajectories rather than intermediate steps. On the 8-clip LAFAN1 stress subset (51{,}417 frames,
51{,}409 transitions, SOMA input) with default capsule SCA ($|\mathcal S|=32$ of 545 G1 and 615 H2 capsule pairs), the
first pruned pair (rank 33) maintains a minimum and median margin clearance $h_{(33)}$ of 41.4 and 107.9\,mm on G1 and
45.7 and 126.9\,mm on H2. Measuring the largest per-frame pelvis-relative displacement across all capsule segment
endpoints gives median / 99th-percentile / maximum values of 36.8 / 151.7 / 265.0\,mm on G1 and 54.5 / 231.6 /
478.6\,mm on H2. Rank 33 falls below one per-frame displacement (twice the per-step displacement) on 4.55\% (G1) and
9.82\% (H2) of transitions; across all 51{,}409 transitions, zero pruned pairs enter their 2\,mm margin on the next
frame on G1 and two pairs enter to at most $-0.4$\,mm on H2 (versus 2 and 16 entries, down to $-1.3$ and $-2.3$\,mm,
when over-pruned to $|\mathcal S|=8$, and 1 and 6 entries at $|\mathcal S|=16$; \cref{tab:ablations_loco}). Under the
denser 64-pair sphere proxy across all 40 LAFAN1 clips (264{,}705 frames), rank 65 has minimum/median clearances of
91.8/154.5\,mm on G1 and 94.1/191.4\,mm on H2 with zero next-frame margin entries. In KP dexterous retargeting, on the
10-clip GRAB ablation subset (2{,}418 frames) object rows are pruned on 75.1\% of frames with a 15.6\,mm median
first-pruned clearance and 0.00\% pruned penetrations (finger capsules prune on 0.66\% of frames, 16.8\,mm median gap,
0.00\% overlap); across all 100 GRAB clips (28{,}129 frames), the 96th object row has a 37.0\,mm median clearance and
penetrates on 0.20\% of frames (0.11\% beyond 1\,mm), refreshed at every SQP step. In HM mode, a fifth convex part
outside the four kept parts can be entered within one frame (\cref{tab:ablations_dex}).

\subsection{Task Objectives and Iteration}
\label{app:task_obj}

\paragraph{Locomotion targets and iteration.}\label{app:loco_obj}
Uniform scaling computes
$s=(L^{\text{rob}}_{\text{leg}}+L^{\text{rob}}_{\text{up}})/(L^{\text{hum}}_{\text{leg}}+L^{\text{hum}}_{\text{up}})$
from hip--knee--ankle and hip-center--shoulder--elbow--wrist chain lengths, shifting vertical targets by
$\Delta z=s\,h_{\text{ankle}}-h^{\text{rob}}_{\text{ankle}}$. Because a 1-DoF robot elbow hinge cannot absorb axial
twist distributed across a human shoulder and forearm, upper-arm and forearm orientations are reconstructed from bone
directions $\mathbf b_{\text{up}},\mathbf b_{\text{fore}}$ and the elbow-plane normal
$\mathbf b_{\text{up}}\times\mathbf b_{\text{fore}}$, blending smoothly into the shoulder hinge axis near full extension.
Foot stance labels activate when the human ankle or toe lies within 5\,cm of the clip floor height and moves slower than
0.45\,m/s (minimum 3 frames), with $c_f(t)\in[0,1]$ cosine-ramped over 4 frames at touch-down and 4 frames after
lift-off; during each stance segment, the ankle's horizontal position target holds the segment's mean horizontal
position (faded in and out over 8 frames around contact and settled over the first and last 5 contact frames for
continuous velocity). Denoting the sole support points of foot $f\in\{\mathrm L,\mathrm R\}$ by $\mathcal P_f$, their
world heights by $z_{\mathbf p}=(\mathbf x_{\mathbf p}(\q))_z$, and $z_{\min}=\min_{\mathbf p\in\mathcal P_f} z_{\mathbf p}$,
the stance terms in \cref{eq:loco} are
\begin{equation}
  E_{\text{ns},f}(\mathbf v) = w_{\text{ns}}^2\lVert\mathbf J_{\bar{\mathbf p}_f}^{xy}\mathbf v\rVert^2,
  \qquad
  E_{\text{pl},f}(\mathbf v) = w_{\text{pl}}^2\sum_{\mathbf p\in\mathcal P_f}
  \eta_{\mathbf p}\big(\mathbf J_{\mathbf p}^z\mathbf v + \kappa_{\text{pl}}(z_{\mathbf p}-\mu)\big)^2,
  \label{eq:stance_terms}
\end{equation}
where $\bar{\mathbf p}_f$ is the sole centroid weighted by $\exp(-(z_{\mathbf p}-z_{\min})/\sigma_{\text{ns}})$ across
32 sole points with horizontal translational Jacobian $\mathbf J_{\bar{\mathbf p}_f}^{xy}\in\mathbb R^{2\times n_v}$,
$\mathbf J_{\mathbf p}^z\in\mathbb R^{1\times n_v}$ is the vertical Jacobian of support point $\mathbf p$,
$\eta_{\mathbf p}\propto\exp(-(z_{\mathbf p}-z_{\min})/\sigma_{\text{pl}})$ are normalized height weights, $\mu=1$\,mm
is the floor margin, and $w_{\text{ns}},w_{\text{pl}},\kappa_{\text{pl}},\sigma_{\text{ns}},\sigma_{\text{pl}}$ are
listed in \cref{tab:params}. Temporal regularization $f_{\text{reg}}^{\text{loco}}(\mathbf v)$ adds two quadratic terms:
root linear-velocity matching $w_{\text{rv}}\lVert\mathbf v_{\text{root}}-\hat{\mathbf v}_{\text{root},t}\rVert^2$
($w_{\text{rv}}=30{,}000$), which suppresses pelvis jitter without amplifying body sway, and SCA-local joint
acceleration damping ($w_{\text{sca}}=1{,}000$) acting only on joints incident to any self-collision capsule pair within
1\,cm (decaying by $0.85$ per frame after separation). Elevated damping in $\boldsymbol\Lambda_v$ stabilizes
shoulders near singularities and suppresses ankle chatter. Per-step velocity bounds are halved across the two IK steps per
frame so their sum respects hardware speed limits, H2's untracked head pitch and yaw joints are locked at zero so
self-collision and floor rows displace the arms rather than twisting the head (unlocked in whole-body HOI), and frame~0
iterates to convergence before tracking begins.

\paragraph{SMPL-X rest calibration.}\label{app:smplx_rest}
Link rotation offsets map each human link frame to its robot link frame assuming that both rest in a T-pose. The SOMA
rest pose is a T-pose; the SMPL-X template is not: its upper arms hang 18$^\circ$ (left) and 9.5$^\circ$ (right) below
horizontal, the thighs point 8$^\circ$ outward, the shins 7$^\circ$ inward, and the upper chest leans 10$^\circ$ back.
Without correction, the robot arms sit too high by about these angles. For SMPL-X input, EMR therefore builds the
upper-arm and forearm offsets from the subject's own rest bone directions. Legs and trunk keep the T-pose offsets:
calibrating the legs raised the shank direction error, and calibrating the trunk raised LAFAN1 H2 MPJPE by
13--16\,mm, although it helped on 100STYLE and BONES-SEED, whose SMPL-X files come from our SOMA converters. SOMA input is unchanged. On
the locomotion tuning sets (28 LAFAN1 clips, 40 100STYLE windows and 20 BONES-SEED moves; without SCA), the calibration
lowers the upper-arm direction error from 18--20$^\circ$ to 5--7$^\circ$ and changes MPJPE and PHUMA fidelity from
60.0\,mm and 73\% to 52.4\,mm and 99\% on LAFAN1 G1, from 73.3\,mm and 39\% to 64.7\,mm and 98\% on LAFAN1 H2, from
85.1\,mm and 72\% to 72.7\,mm and 98\% on BONES-SEED G1, and from 103.9\,mm and 14\% to 87.3\,mm and 80\% on BONES-SEED
H2. Foot sliding, floor penetration and floating are unchanged.

\paragraph{Dexterous objective terms, SQP, and presets.}\label{app:dex_obj}
Following \citep{card}, each active pad $r$ selects its contact sample in the pad link frame via
$\mathbf s_r(\q)=\arg\min_{\mathbf s\in\mathcal S_r}\big(\lVert\mathbf s-\mathbf c_{r,t}\rVert^2+\alpha_r\lVert\mathbf s-\mathbf T_r(\q)\boldsymbol\psi_r(u_r)\rVert^2\big)$,
where $\boldsymbol\psi_r(u_r)$ is the palmar centerline point at human segment fraction $u_r$, $\alpha_r=0.15$ on middle
and distal pads ($0$ on proximal and palm pads), and force priority weights are
$\omega_r=1+0.5\,F_r/\max_{r'} F_{r'}\in[1,1.5]$. The four regularizers in \eqref{eq:hm} follow \citep{card} with
the weights in \cref{tab:params_dex} (positions in mm, angles in rad):
\begin{align}
  f_{\text{style}}(\q) &= w_{\text{tip}}^2\sum_{f=1}^{5}\lVert\mathbf a_f(\q)-\mathbf a_f^H\rVert^2
    + w_n^2\sum_{f=1}^{5}\big(1-\mathbf b_f(\q)^{\top}\mathbf n_f^H\big)
    + w_b^2\sum_{m=1}^{15}\big(1-\mathbf e_m(\q)^{\top}\mathbf e_m^H\big), \\
  f_{\text{smooth}}(\q) &= w_\theta^2\lVert\boldsymbol\theta-\boldsymbol\theta_{t-1}\rVert^2
    + w_t^2\lVert\mathbf t-\mathbf t_{t-1}\rVert^2
    + w_\phi^2\lVert\Delta\boldsymbol\phi(\q,\q_{t-1})\rVert^2, \\
  f_{\text{self}}(\q) &= w_{\text{self}}^2\sum_{p}\max\big(0,\,m-h_p(\q)\big)^2, \qquad
  f_{\text{obj}}(\q) = w_{\text{obj}}^2\sum_{n}\max\big(0,\,d_n(\q)-d_0\big)^2,
\end{align}
where $\mathbf a_f,\mathbf b_f$ are fingertip apex positions and palmar belly normals, $\mathbf e_m$ are the 15 finger
segment axes, $h_p$ are inter-finger capsule gaps ($m=6$\,mm), $d_n$ are positive object penetration depths of hand
surface samples $n$ ($d_0=2$\,mm), $\mathbf t$ is the wrist position, and $\Delta\boldsymbol\phi$ is the rotation vector of
the wrist rotation change from frame $t-1$. Contact anchors are extracted wherever the MANO mesh lies within 4.5\,mm of or inside
the object. Trust-region SQP accepts a Gauss--Newton step only when the merit $f+10^9\cdot(\text{violation in mm})$
decreases, doubling or quartering the trust radius accordingly and terminating once the trust radius drops below its
floor. The default \emph{surface} preset raises the trust-radius floor from $1/256$ to $1/32$ (terminating earlier on stalled frames)
and runs four stages:
\begin{enumerate}
  \item \emph{Keypoint warm-start and prior:} the keypoint mode initializes the anchor solve and supplies reference
        trajectories for $f_{\text{style}}$ and a contact-frame joint prior, with $f_{\text{smooth}}$ penalizing temporal
        changes in the deviation from this prior rather than raw joint velocity.
  \item \emph{Open-container filling:} thin-walled containers (cups, bowls, pans) are filled into solid volumes outside
        the human grasp cavity so fingers cannot pass through thin walls (\cref{app:fail_dex}); the keypoint mode uses the
        same filled geometry both standalone and as this prior.
  \item \emph{Anchor depth band:} anchors deeper than 1.0\,mm are projected outward to 1.0\,mm along the object SDF
        gradient (on both single-body rigid objects and multi-body articulated unions); shallower or hovering anchors
        are left in place.
  \item \emph{Surface polish:} wrist poses are filtered with the Savitzky--Golay filter \citep{savgol} from CARD
        \citep{card}; on single-body rigid objects the filter acts near contact in a window-9 denoised object frame, which
        falls back to the raw object pose where the human hand moves with the object, and articulated objects are
        filtered in the world frame. Frames within 10\,mm of the object are refined
        by 4 damped Gauss--Newton steps on a 2\,mm trilinear object SDF grid (one SDF grid per rigid part on articulated
        objects, taking the deepest body depth; open-cavity parts exclude the human-occupied pocket), using half of each
        link's hand-surface samples (all on fingertip links), minimizing softplus penetration residuals ($w_{\text{pen}}=300$,
        tolerance 1.0\,mm, softplus width 0.2\,mm on the 6 deepest samples per link), pad signed-distance residuals
        ($w_{\text{gap}}=40$ within 4\,mm reach), capsule self-clearance ($w_{\text{self}}=100$), and an incoming-pose
        prior ($w^{\text{pol}}_t=10$ on single-body rigid objects and $40$ on multi-body articulated objects,
        $w^{\text{pol}}_r=3{,}000$, $w^{\text{pol}}_j=1{,}000$), subject to joint limits, per-step bounds $\pm(2\,\text{mm}, 0.03\,\text{rad}, 0.06\,\text{rad})$,
        and total-pass bounds $\pm(3\,\text{mm}, 0.05\,\text{rad}, 0.15\,\text{rad})$. Because per-frame polish updates
        can flicker along unconstrained directions, the corrections $\mathbf x_t$ are smoothed across the clip by
        minimizing $\sum_t(\mathbf x_t-\mathbf d_t)^\top\mathbf H_t(\mathbf x_t-\mathbf d_t)
        +\lambda\sum_t\lVert\mathbf W(\mathbf x_{t-1}-2\mathbf x_t+\mathbf x_{t+1})\rVert^2$ ($\lambda=10^3$, one banded
        Cholesky solve per pass), where $\mathbf d_t$ and $\mathbf H_t$ are the per-frame correction and Gauss--Newton
        matrix and $\mathbf W$ stacks the prior weights.
\end{enumerate}
On bimanual clips, HM first solves each hand alone and then runs two alternating symmetric rounds: each hand is
re-solved against the other hand's previous-round capsules with soft inter-hand clearance rows (100 per mm, a 2\,mm
margin split equally between the hands), starting from the frames where the hands come within this margin (plus 1\,mm
slack and 2 padding frames) and continuing until the solution rejoins the previous round's (at most 32 frames, blended
over the last 8); the trajectory filter and the smoothing are then re-run over the whole clip, and the rounds stop early
once the hands stay apart. The \emph{fast} preset omits all four
stages and re-solves each frame once around its filtered pose. In the keypoint mode, 50 object surface points are sampled once per clip with higher
density near high-curvature regions and human fingertips.

\subsection{Whole-Body HOI Components}
\label{app:hoi_components}
This section defines the components of \cref{tab:params_hoi}. Every weighted row enters its least-squares cost as
$(w\,r)^2$; a weight given per mm, cm, or degree applies to the residual in that unit. Let $s$ be the uniform scale,
$a_t\in[0,1]$ the palm-target blend below, and $f_s=30$\,Hz.

\paragraph{Floating hands and object placement.}
Floating hands are re-solved jointly on frames where they overlap by more than 5\,mm. The \emph{lift weight}
$w^\text{lift}_t=\operatorname{clip}((g_t-1\,\text{cm})/3\,\text{cm},0,1)$, with $g_t$ the height of the human
object's lowest point above its support, gates body-relative placement (\cref{eq:objplace}) and the held-arm weight. The
interaction mesh of \cref{eq:objplace} joins the pelvis, torso, shoulders, elbows, hips, knees, ankles, ten head
landmarks (eyes, ears, nose, chin, crown, back of the head, jaw, and head joint), the four top table corners, and 40
object samples with weights $e^{-5\lVert\mathbf p_i-\mathbf p_j\rVert}$; without labeled robot head landmarks, the
SMPL-X head is fitted axis by axis to the robot head mesh. \emph{Rest hold}: wherever the human object moves slower than
1\,cm/s for at least two frames, the robot object keeps the mean position of that run, with a 4-frame ramp out.

\paragraph{Head-proximity placement.}
The head weight $w^\text{head}_t$ ramps (cosine) from 1 when the human object is within 20\,cm of the human head to 0 at 30\,cm. On
these frames the target object position is the robot eye point plus $s$ times the human object offset from the eye
midpoint, rotated from the human head frame into the robot torso frame. The change from scene placement is weighted by
$w^\text{head}_t$, capped at 8\,cm, and smoothed over 2 frames. Clearance then uses \emph{6 slabs}: the robot head mesh is cut along
the torso $z$ axis into six equal-height slabs with one convex hull each. For every frame, a separating-axis test between
each object convex part and each slab gives the smallest push that keeps 3\,mm clearance, searched over \emph{9
clearance directions} (head-to-object radial, torso $+x$, $\pm y$, $+z$, and the four diagonals $x\pm y$, $z\pm y$). The
push is smoothed (6 frames) and any remaining overlap is removed radially; it may add to the 8\,cm offset. If the largest
push exceeds 12\,cm or its median over frames with $w^\text{head}_t>0.5$ exceeds 3\,cm, the head relation is dropped and the object
keeps its scene or body-relative placement, cleared of the head. After the body solve, up to two \emph{head re-solve
rounds} recompute the radial push on the new pose; a push under 1\,mm stops, and a push of 10\,mm or more re-runs the
per-frame body pass.

\paragraph{Palm targets.}
The palm blend is $a_t=\max(c^\text{ramp}_t,\ b_t)$, where the \emph{contact ramp} $c^\text{ramp}_t$ is 1 on human
contact frames and falls (cosine) to 0 over 10 frames, and $b_t$ falls (cosine) from 1 at a human hand-object distance of
5\,cm to 0 at 25\,cm. The palm target interpolates between the object-relative floating palm (weight $a_t$) and the
scaled human palm (weight $1-a_t$), and its row weight is scaled by $0.1+0.9a_t$.

\paragraph{Whole-clip smoothing.}
The smoothing solves for velocity increments $\mathbf d_{1:T}$ of the 35 body coordinates by Gauss--Newton with
Levenberg--Marquardt damping 30 and a banded Cholesky solve, for 4 iterations plus 2 for the elbow rows. Its rows are:
\begin{itemize}
  \item \emph{Acceleration:} $w\,f_s^2(\mathbf y_{t-1}-2\mathbf y_t+\mathbf y_{t+1})$ with $w=1.4$ for joints, 8.0 for
        base position, and 1.0 for base rotation.
  \item \emph{Palm:} position and orientation error to the palm target, 3 per mm and 3 per degree, times $0.1+0.9a_t$.
  \item \emph{Stance foot:} the foot's position and rotation change within the step, $c_t\mathbf J_\text{foot}\mathbf d_t$,
        5 per mm and 5 per degree, with stance weight $c_t$ from the locomotion contact labels.
  \item \emph{Swing foot:} $(1-c_t)$ times the ankle position error to the per-frame solution, 0.3 per mm.
  \item \emph{Joint prior:} $\q_t\ominus\q^\text{ref}_t$ to the per-frame solution, 5 per rad, times 40 on the waist joints
        and base rotation.
  \item \emph{Pelvis horizontal:} horizontal position of the hip center (mean of the hip-pitch link origins) minus $s$
        times the human hip center, 1 per mm.
  \item \emph{Trunk orientation:} pelvis and torso orientation errors to a per-frame body solve without palm targets,
        10 per degree.
  \item \emph{Arm direction:} $\mathbf v-\lVert\mathbf v\rVert\mathbf u^H$ for the upper arm and forearm, where
        $\mathbf v$ is the robot segment and $\mathbf u^H$ the human bone direction, 2 per cm. The \emph{held-arm factor}
        multiplies it by $1+2w^\text{held}_t$, where $w^\text{held}_t$ is the dominant-hand blend minus the other hand's contact ramp
        (clipped to $[0,1]$), times $w^\text{lift}_t$, smoothed over 8 frames; $w^\text{held}_t=0$ for articulated objects.
  \item \emph{Sagittal knee:} $q_\text{knee}-\theta^H_t$, 2 per degree, where $\theta^H_t$ is the human knee flexion
        measured between thigh and shank projected onto the hip's sagittal plane, smoothed over 2 frames.
  \item \emph{Elbow null-space:} the upper-arm direction residual against the human upper arm expressed in the torso
        frame, 5 per cm times $1-0.7(1-a_t)$ (\emph{free scale} 0.3 away from contact). Its Jacobian is projected onto the
        null space of that arm's palm Jacobian, so to first order it only swivels the elbow and moves neither palm nor
        trunk. It is off on frames where self-collision rows bind, and the last two iterations hold the current
        direction.
  \item \emph{Head stillness velocity:} $f_s\big[(\mathbf p^\text{head}_{t+1}-\mathbf p^\text{head}_t)
        -s(\mathbf h_{t+1}-\mathbf h_t)\big]$, the robot head velocity minus the scaled velocity of the human head joint
        $\mathbf h_t$, weighted by $200\min(\chi_t,\chi_{t+1})$ per m/s, where $\chi_t$ ramps from 1 below 0.05\,m/s to 0 above 0.10\,m/s of
        scaled human head speed.
  \item \emph{Still-frame arm acceleration:} the acceleration weight of the arm joints is multiplied by $1+0.1\chi_t$, up
        to 1.1 while the head is still.
  \item \emph{Head pin:} on head frames, head position error to the per-frame solution, 10 per mm times $w^\text{head}_t$.
  \item \emph{Floor and self-collision:} one-sided rows on the foot support points (target 0.5\,mm, 30 per mm) and on the
        link pairs selected by the per-frame pass (1 per mm, linearized once per smoothing call).
\end{itemize}
The \emph{coordination rows} of \cref{tab:hoi_ablation_more} are the hip-center pelvis row, the swing-foot, knee, elbow,
and head stillness rows, and the still-frame arm factor; that ablation also reverts a first-frame foot setting (the
first frame converges with the stance feet locked), which accounts for part of its foot error. \emph{Active-set rounds}:
in each Gauss--Newton iteration the floor and self-collision rows start from those already violated; up to three times
the step is solved, the clearances are predicted, and rows predicted more than 0.1\,mm below target are added. Rows are
only added within an iteration, and the set restarts at the next iteration.

\paragraph{Rigid-grasp feedback.}
In kinematics nothing holds the object in the robot hand, so after the final body pass a lifted single-part object
follows the robot palm that the body solve actually achieved. An object is lifted with weight
$\operatorname{clip}((z_t-5\,\text{mm})/10\,\text{mm},0,1)$, where $z_t$ is the height of the placed object's lowest
point above the scaled table or floor. For each hand, $w=a_t\times$ lifted weight; the dominant hand is the one with the
larger $w$, and the follow factor is $r=\operatorname{clip}(w_\text{dom}-w_\text{oth},0,1)$, where $w_\text{oth}$ uses
the other hand's contact ramp (the \emph{other-hand hold criterion}), so an object held by both hands does not move. The
object is rotated by $\exp(r\log(\mathbf R^\text{ach}(\mathbf R^\text{tgt})^{\top}))$ about the target palm position
and translated by $r(\mathbf p^\text{ach}-\mathbf p^\text{tgt})$, where tgt is the object-relative palm target and ach
the achieved palm; at $r=1$ the floating-hand grasp is restored exactly on the robot palm. The corrected pose is the
output object trajectory, so the retargeted object follows the robot rather than the demonstration on these frames. On
the G1 + SHARPA Wave GRAB clips, the translation has a median of 1.0--3.5\,mm over held frames and a maximum of 3--6\,mm
on most clips (up to 13--25\,mm on the phone, eyeglasses, and wine glass); articulated ARCTIC objects receive no
feedback. Rest hold is applied after the feedback.

\paragraph{CPU row-selection kernels.}
Inside the compiled \texttt{lax.scan} loops, fixed-size QP row pruning (link-pair self-collision in locomotion,
hand-object depth selection in hand-mesh mode, and the 96 hand-object and 24 capsule rows in keypoint mode) uses
\texttt{jax.lax.top\_k}, with a sparse \texttt{nonzero} fast path in hand-mesh mode when fewer than $K$ samples
penetrate. For the small inner selections in keypoint mode ($k \le 4$: nearest convex parts per link, nearest sample
clusters, and deepest samples per link-part), EMR instead runs $k$ sequential masked $\argmin$ passes to avoid the
overhead of the general CPU top-$k$ routine in XLA.

\FloatBarrier
\section{Evaluation Metric Definitions}
\label{app:metrics}

All metrics are computed from saved trajectories using one evaluator per task across all methods. Each clip has $T$
frames at frame rate $f_s=30\,\text{FPS}$, $\mathbf 1[\cdot]$ denotes the indicator function,
$\operatorname{ang}(\mathbf R_1,\mathbf R_2)=\arccos\big((\operatorname{tr}(\mathbf R_1^\top\mathbf R_2)-1)/2\big)$ is
the geodesic rotation angle, and superscripts $H$ and $R$ denote human and robot quantities. Continuous per-frame
quantities are averaged within each clip and aggregated across clips by the mean (locomotion) or median (dexterous
manipulation), so isolated divergent baseline clips do not dominate dexterous summary statistics. Anchor contact rates
and penetration frame shares are pooled across all frames of a split.

\subsection{Humanoid Locomotion}

\paragraph{Keypoints and scale.} The set $\mathcal J$ comprises twelve limb keypoints (hips, knees, ankles, shoulders,
elbows, wrists): SMPL-X joint positions on the human and link-frame origins on the robot. Let
$\mathbf h_{t,j},\mathbf r_{t,j}\in\mathbb R^3$ denote keypoint $j$ at frame $t$, and $\mathbf h_{t,0},\mathbf r_{t,0}$
denote hip centers (midpoints of the two hip joints). The human skeleton is uniformly scaled to the robot per clip by
$s_\text{ev}=L^R/L^H$ with $L=L_\text{leg}+L_\text{arm}+L_\text{trunk}$, where $L_\text{leg}$ and $L_\text{arm}$ are
left--right averaged hip--knee--ankle and shoulder--elbow--wrist chain lengths (clip median over frames),
$L_\text{trunk}$ is the hip-center to shoulder-center distance (95th percentile over frames), and robot lengths are
measured in the zero pose ($s_\text{ev}$ is shared by all methods and differs from the solver scale $s$ of
\cref{sec:hoi,app:params}).

\paragraph{MPJPE, g-MPJPE (mm), and Pelvis (deg).} Letting $\bar{\mathbf h}_0,\bar{\mathbf r}_0$ denote the first-frame
hip centers projected onto $z=0$ (penalizing global root drift and mis-scaled stride lengths without further alignment),
and $\mathbf P^H_t,\mathbf P^R_t$ the aligned human and robot pelvis frames:
{\small
\begin{equation}
  \text{MPJPE}=\frac{1}{T|\mathcal J|}\sum_{t=1}^{T}\sum_{j\in\mathcal J}e^\text{loc}_{t,j},\;\;
  \text{g-MPJPE}=\frac{1}{T|\mathcal J|}\sum_{t=1}^{T}\sum_{j\in\mathcal J}
  \big\lVert s_\text{ev}(\mathbf h_{t,j}-\bar{\mathbf h}_0)+\bar{\mathbf r}_0-\mathbf r_{t,j}\big\rVert,\;\;
  E_\text{pel}=\frac1T\sum_{t=1}^{T}\operatorname{ang}(\mathbf P^H_t,\mathbf P^R_t),
\end{equation}}%
where $e^\text{loc}_{t,j}=\lVert s_\text{ev}(\mathbf h_{t,j}-\mathbf h_{t,0})-(\mathbf r_{t,j}-\mathbf r_{t,0})\rVert$.

\paragraph{Fidelity (\%).} PHUMA motion fidelity \citep{phuma}. For the nine limb segments $k=(a,b)$ (upper arms,
forearms, thighs, shanks, and hip-center to shoulder-center spine), let
$\hat{\mathbf d}_{t,k}=(\mathbf x_{t,b}-\mathbf x_{t,a})/\lVert\mathbf x_{t,b}-\mathbf x_{t,a}\rVert$,
$\varphi_{t,k}=\arccos(\hat{\mathbf d}^H_{t,k}\cdot\hat{\mathbf d}^R_{t,k})$ ($k\le 9$), and
$\varphi_{t,10}=\operatorname{ang}(\mathbf P^H_t,\mathbf P^R_t)$:
\begin{equation}
  \text{Fidelity}=\frac1T\sum_{t=1}^{T}\mathbf 1\Big[\frac{1}{|\mathcal J|}\sum_{j}e^\text{loc}_{t,j}<100\,\text{mm}\Big]\;
  \mathbf 1\Big[\frac{1}{10}\sum_{k=1}^{10}\varphi_{t,k}<10^\circ\Big].
\end{equation}

\paragraph{Human foot contact and robot foot height.} For foot $f\in\{\text{left},\text{right}\}$ and joint
$u\in\{\text{ankle},\text{toe}\}$ with height $z^H_{t,f,u}$, central-difference speed $v^H_{t,f,u}$, and 5th-percentile
reference floor height $\underline z_u$, stance contact is
$c_{t,f}=\bigvee_{u}\mathbf 1[z^H_{t,f,u}<\underline z_u+30\,\text{mm}]\,\mathbf 1[v^H_{t,f,u}<0.3\,\text{m/s}]$.
Sampling the sole of foot $f$ densely by points $\mathbf x_{t,p}$ with radii $r_p$ ($p\in\mathcal P_f$) on the true foot
mesh gives signed height $z_{t,f}=\min_{p\in\mathcal P_f}(x^z_{t,p}-r_p)$ and lowest sample
$p^\ast_{t,f}=\argmin_{p\in\mathcal P_f}(x^z_{t,p}-r_p)$.

\paragraph{Foot@2 (\%), Float (\%), and Slide (cm/s).} With $\Pi_{xy}$ denoting orthogonal floor-plane projection and
$v^R_{t,f}=f_s\lVert\Pi_{xy}(\mathbf x_{t+1,p^\ast_{t,f}}-\mathbf x_{t,p^\ast_{t,f}})\rVert$:
\begin{equation}
  \text{Foot@2}=\frac1T\sum_{t=1}^{T}\mathbf 1\Big[\max_{f}\max(0,-z_{t,f})>2\,\text{mm}\Big],\quad
  \text{Float}=\frac{\sum_{t,f}c_{t,f}\,\mathbf 1[z_{t,f}>30\,\text{mm}]}{\sum_{t,f}c_{t,f}},\quad
  \text{Slide}=\frac{\sum_{t,f}c_{t,f}\,v^R_{t,f}}{\sum_{t,f}c_{t,f}}.
\end{equation}

\paragraph{Self@10 (\%) and Jerk (rad/s$^3$).} Over link pairs $\mathcal L$ separated by more than two joints
\citep{reactor} with signed mesh distance $\operatorname{sd}(G_a,G_b)$ (MuJoCo collision or visual meshes), let
$d^\text{self}_t=\max_{(a,b)\in\mathcal L}\max(0,-\operatorname{sd}(G_a(\mathbf q_t),G_b(\mathbf q_t)))$, and let
$\dddot\theta_{t,i}=f_s^3(\theta_{t+3,i}-3\theta_{t+2,i}+3\theta_{t+1,i}-\theta_{t,i})$ across the $n$ actuated joints:
\begin{equation}
  \text{Self@10}=\frac1T\sum_{t=1}^{T}\mathbf 1\big[d^\text{self}_t>10\,\text{mm}\big],\qquad
  \text{Jerk}=\Big(\frac{1}{n(T-3)}\sum_{t=1}^{T-3}\sum_{i=1}^{n}\dddot\theta_{t,i}^{\,2}\Big)^{1/2}.
\end{equation}

\subsection{Dexterous Manipulation}

\paragraph{Keypoints, palm frame, and hand-shape errors.} Let $\mathbf k_m$ ($m=0,\dots,20$) denote the 21 MANO
keypoints and robot counterparts, with fingertip $\mathbf p_i$ and base joint $\mathbf b_i$ (thumb CMC and four MCPs)
for $i\in\{\text{th},\text{ix},\text{mi},\text{ri},\text{li}\}$. Keypoints 0, 5, and 9 define a local palm frame
$\mathbf R_t$, palm length $L_t=\lVert\mathbf k_{t,9}-\mathbf k_{t,0}\rVert$, and palm-frame coordinates
$\tilde{\mathbf x}_t=\mathbf R_t^\top(\mathbf x_t-\mathbf k_{t,0})$. With unit base-to-tip vectors
$\hat{\mathbf r}_{t,i}=(\tilde{\mathbf p}_{t,i}-\tilde{\mathbf b}_{t,i})/\lVert\tilde{\mathbf p}_{t,i}-\tilde{\mathbf b}_{t,i}\rVert$,
finger direction error $E_\text{dir}$ (deg), normalized fingertip error $E_\text{key}$ (\% palm), and unnormalized
pinch distance error $E_\text{dist}$ (mm) \citep[Eqs.~11--14]{teleopit} are
{\small
\begin{equation}
  E_\text{dir}=\frac{1}{5T}\sum_{t,i}\arccos(\hat{\mathbf r}^R_{t,i}\cdot\hat{\mathbf r}^H_{t,i}),\;\;
  E_\text{key}=\frac{1}{5T}\sum_{t,i}\Big\lVert\frac{\tilde{\mathbf p}^R_{t,i}}{L^R_t}-\frac{\tilde{\mathbf p}^H_{t,i}}{L^H_t}\Big\rVert,\;\;
  E_\text{dist}=\frac{1}{4T}\sum_{t}\sum_{j\ne\text{th}}
  \Big|\lVert\mathbf p^R_{t,\text{th}}-\mathbf p^R_{t,j}\rVert-\lVert\mathbf p^H_{t,\text{th}}-\mathbf p^H_{t,j}\rVert\Big|.
\end{equation}}%

\paragraph{Motion preservation (cosine) and wrist errors.} Adapted from GeoRT \citep{geort} over active palm-frame
displacements $\Omega=\{(t,i):\lVert\Delta\tilde{\mathbf p}^H_{t,i}\rVert>1\,\text{mm}\}$
($\Delta\tilde{\mathbf p}_{t,i}=\tilde{\mathbf p}_{t+1,i}-\tilde{\mathbf p}_{t,i}$), and letting $\mathbf m_t$ denote the
four-MCP centroid (5, 9, 13, 17):
{\small
\begin{equation}
  \text{MP}=\frac{1}{|\Omega|}\sum_{(t,i)\in\Omega}
  \frac{\Delta\tilde{\mathbf p}^R_{t,i}\cdot\Delta\tilde{\mathbf p}^H_{t,i}}
       {\max(\lVert\Delta\tilde{\mathbf p}^R_{t,i}\rVert,10^{-12})\,\lVert\Delta\tilde{\mathbf p}^H_{t,i}\rVert},\;\;
  E_\text{ori}=\frac1T\sum_{t=1}^{T}\operatorname{ang}(\mathbf R^H_t,\mathbf R^R_t),\;\;
  E_\text{pos}=\frac1T\sum_{t=1}^{T}\lVert\mathbf m^R_t-\mathbf m^H_t\rVert.
\end{equation}}%

\paragraph{Contact@2/P3, Contact@5/P2, and Contact F1@5 (\%).} Let $\mathcal A$ denote the set of anchor-frames
$a=(\mathbf c_a,t_a,f_a)$ with link surface mesh $M_{f_a}$, surface samples $S_{f_a}$ (palmar subset
$S^\text{pal}_{f_a}$), nearest sample $s^\ast_a\in S_{f_a}$ to $\mathbf c_a$, and watertight-object penetration depth
$\delta_{t,s}\ge 0$. Defining palmar reach
$\chi_a(\tau)=(\mathbf 1[\mathbf c_a\in M_{f_a}]\vee\mathbf 1[\operatorname{dist}(\mathbf c_a,\partial M_{f_a})\le\tau])\,\mathbf 1[s^\ast_a\in S^\text{pal}_{f_a}]$
extends CARD \citep[Eq.~15]{card} to penetration-gated contact recall:
{\small
\begin{equation}
  \text{C@2/P3}=\frac{1}{|\mathcal A|}\sum_{a\in\mathcal A}\chi_a(2\,\text{mm})\,
  \mathbf 1\Big[\max_{s\in S_{f_a}}\delta_{t_a,s}\le3\,\text{mm}\Big],\quad
  \text{C@5/P2}=\frac{1}{|\mathcal A|}\sum_{a\in\mathcal A}\chi_a(5\,\text{mm})\,
  \mathbf 1\Big[\max_{s\in S_{f_a}}\delta_{t_a,s}\le2\,\text{mm}\Big].
\end{equation}}%
For F1@5 \citep[Eq.~15]{morphometric}, each object vertex $v$ carries area weight $w_v$ (one-third of incident triangle
area); with $H_{t,k,v}=\mathbf 1[d^H_{t,v}\le 5\,\text{mm}]\,\mathbf 1[k^\ast_{t,v}=k]$ and
$B_{t,k,v}=\mathbf 1[d^R_{t,k,v}\le 5\,\text{mm}]$ across hand regions $k$,
$\text{F1@5}=2\,\text{TP}/(2\,\text{TP}+\text{FP}+\text{FN})$ (averaged over contact clips) with
$\text{TP}=\sum_{t,k,v}w_vH_{t,k,v}B_{t,k,v}$, $\text{FP}=\sum_{t,k,v}w_v(1-H_{t,k,v})B_{t,k,v}$, and
$\text{FN}=\sum_{t,k,v}w_vH_{t,k,v}(1-B_{t,k,v})$.

\paragraph{Penetration, self-overlap, and acceleration.} Maximum penetration \citep[App.~G]{card} is the clip median of
$\text{MaxPen}=\max_t\text{Pen}_t$ ($\text{Pen}_t=\max_n\delta_{t,n}$), and
$R_\text{pen}=|\mathcal T|^{-1}\sum_{t\in\mathcal T}\mathbf 1[\text{Pen}_t>2\,\text{mm}]$ pools frames across clips
\citep{toporetarget}. With finger samples $S_i$, finger convex-hull unions $C_{i'}(t)$, and bimanual capsule sets
$\mathcal K_\text{L},\mathcal K_\text{R}$, finger self-penetration and hand-hand overlap are
{\footnotesize
\begin{equation}
  R_\text{fs}=\frac1T\sum_{t=1}^{T}\mathbf 1\Big[\max_{i\ne i',\,n\in S_i}\operatorname{depth}\big(\mathbf x_{t,n},C_{i'}(t)\big)>2\,\text{mm}\Big],\;\;
  R_\text{hh}=\frac1T\sum_{t=1}^{T}\mathbf 1\big[\exists\,(\kappa,\kappa')\in\mathcal K_\text{L}\times\mathcal K_\text{R}:\kappa(t)\cap\kappa'(t)\ne\emptyset\big].
\end{equation}}%
With $\ddot\theta_{t,i}=f_s^2(\theta_{t+1,i}-2\theta_{t,i}+\theta_{t-1,i})$,
$\boldsymbol\nu_t=f_s\log(\mathbf R^\text{wr}_{t+1}(\mathbf R^\text{wr}_t)^\top)$, and
$\dot{\boldsymbol\nu}_t=f_s(\boldsymbol\nu_{t+1}-\boldsymbol\nu_t)$, joint and intrinsic wrist angular accelerations are
\begin{equation}
  A_\text{joint}=\Big(\frac{1}{n(T-2)}\sum_{t=2}^{T-1}\sum_{i=1}^{n}\ddot\theta_{t,i}^{\,2}\Big)^{1/2},\qquad
  A_\text{wrist}=\Big(\frac{1}{T-2}\sum_{t=1}^{T-2}\lVert\dot{\boldsymbol\nu}_t\rVert^2\Big)^{1/2}.
\end{equation}

\subsection{Whole-Body Human-Object Interaction}
Whole-body HOI evaluation reuses Contact@2/P3, Contact@5/P2, $R_\text{pen}$, and $\text{MaxPen}$ pooled over both hands,
locomotion limb direction error, and body joint acceleration $A_\text{joint}$, alongside hand--body self-penetration
and mean object drift relative to the scaled human object path. For open thin-walled containers (cups, mugs, bowls, wine
glasses), hand-object depth is evaluated against the cavity-filled solid minus the human-occupied interior pocket
(seeded by human hand vertices in cavity air at least 3\,mm from the wall, dilated by 10\,mm over the clip union;
computed purely from human data and shared across all methods). During development, EMR settings were checked against
internal per-clip tuning gates (hand within 10\,mm on contact frames, at most 5\,mm penetration, and body smoothness
cutoffs); these gates are not reported as a metric. The smoothness cutoffs (2.5\,rad/s$^2$ RMS, 10.3\,rad/s$^2$ 99th
percentile, and 0.64\,m/s$^2$ pelvis RMS) are fixed at $1.2\times$ the values of HOI-Retarget (released defaults,
including its object scale of 0.83) on GRAB-22 rather than fitted to EMR trajectories. GRAB-22 is a development set of
22 GRAB subject-1 clips (15 clips of an early prototype and 7 later head-height and in-air clips; it overlaps the 32
benchmark clips) used only to set these cutoffs.

\FloatBarrier
\section{Experimental Setup Details and Dataset Survey}
\label{app:datasets}

\subsection{Benchmark Splits, Baseline Configurations, and Timing Protocol}

\paragraph{Humanoid locomotion.}
Three flat-floor benchmarks are evaluated: LAFAN1 \citep{lafan1} uses all 40 sequences with published Unitree G1
references (Unitree-40, 264{,}705 frames); 100STYLE \citep{style100} takes the central 10\,s of each clip across 100
styles and 8 motion types (bench800); and BONES-SEED \citep{bonesseed} samples 1{,}200 moves stratified by category from
136{,}162 flat-floor recordings (bench1200, 267{,}521 frames). All three are retargeted at 30\,FPS: LAFAN1 is
recorded at 30\,FPS, and 100STYLE (60\,FPS) and BONES-SEED (120\,FPS) are downsampled by keeping every second and every
fourth frame. Clips involving elevated steps or boxes are excluded
because none of the evaluated methods models uneven terrain. EMR hyperparameters were tuned on dedicated LAFAN1 and 100STYLE tuning splits (7 of the 40 LAFAN1 Unitree-40 clips
overlapped with early LAFAN1 development tuning; 100STYLE bench800 and BONES-SEED bench1200 have zero overlap with any
tuning clips) and held fixed on BONES-SEED.

Baselines run unmodified from official releases with documented defaults (PHC via the 23-DoF G1 port in ASAP
\citep{phc,asap}; OmniRetarget via holosoma \citep{holosoma}); where no H2 configuration exists, we supply robot
parameters only. PyRoki \citep{pyroki} (\texttt{chungmin99/pyroki}, \texttt{388e43e1fc}) was evaluated and excluded
because its whole-clip trajectory solver runs out of GPU memory even on the shortest LAFAN1 sequence (3{,}066 frames)
and runs at roughly 1.4\,FPS on a single CPU thread (windowed solving would alter the method). Because OmniRetarget runs
at 2--5\,FPS, it is evaluated on every fourth clip of 100STYLE and BONES-SEED; we supply H2 kinematic parameters for
GMR (SMPL-X), ProtoMotions, and OmniRetarget (marked $^*$ in \cref{tab:loco_h2}), whereas PHC supports only the 23-DoF
G1 port.

\paragraph{Dexterous manipulation.}
The Unitree Dex5-1 uses a vendor-derived URDF augmented with fingertip frames, convex-hull collision meshes, and fingertip
caps. Six splits evaluated across SHARPA Wave and Dex5-1 form twelve benchmark sets: GRAB \citep{grab} uses the 100-clip
right-hand s1 test split from CARD plus all 89 bimanual s1 clips where both hands contact the object; ARCTIC
\citep{arctic} uses the 24 ``use'' sequences of subject s01 across 11 articulated objects, evaluated both bimanually and
on the right hand alone; and OakInk2 \citep{oakink2} uses 32 single-hand and 8 bimanual primitives. All methods solve
bimanual sequences by mirroring the left hand; {\shortname} (HM) then re-solves both hands in two alternating rounds
against each other's capsules where they come within 2\,mm, and {\shortname} uses identical parameters and the
3\,mm elastic penetration threshold across both hands and all twelve sets.

Only robot and scene configurations are supplied for baselines; unsupported robots or object types are omitted. DexPilot
adapts its Shadow Hand configuration to each robot; AnyTeleop-K uses a 1.25 hand scale; and GeoRT trains per robot on 98
non-test GRAB s1 sequences in 1.3--2\,h on one CPU core (excluded from solve FPS). DexPilot, AnyTeleop-K, and GeoRT mount
the robot wrist via a fixed transform, whereas AnyTeleop-P optimizes the 6-DoF wrist pose warm-started from that mount.
CARD is evaluated on GRAB (SHARPA Wave) via our reproduction from the paper. PyRoki \citep{pyroki} hand retargeting
was evaluated and excluded at 0.2--0.4\,FPS on one CPU core and $>20$\,GB memory on clips exceeding 700 frames.
TopoRetarget runs from its CLI at 50\,Hz and is resampled to 30\,FPS; OmniRetarget runs via the floating-hand port in
holosoma without finger self-collision pairs, omits articulated ARCTIC objects, and skips 2.4\% of SQP steps where its
inner QP is infeasible.

\begin{figure}[!htbp]
  \centering
  \includegraphics{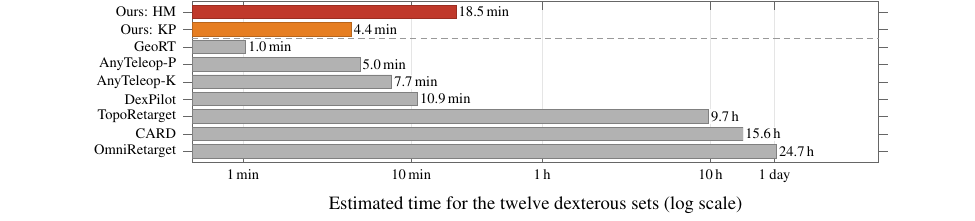}
  \caption{Estimated single-thread CPU solve time across all 12 dexterous sets; see \cref{tab:dex_time}. CARD on GPU
  and OmniRetarget without ARCTIC are extrapolated; one-time costs excluded.}
  \label{fig:dex_time}
\end{figure}

\Cref{tab:dex_time} and \cref{fig:dex_time} convert the solve frame rates (\cref{app:timing}) into total solve time
over all 189{,}760 trajectory frames (a two-hand time step is one frame).

\begin{table}[!htbp]
  \centering
  \caption{Compared dexterous retargeting methods, grouped by human input modality. \hardc{} explicit constraint,
  \softc{} soft penalty, \nonec{} not modeled. Wrist indicates whether the 6-DoF wrist pose is copied from the human
  via a fixed mount or optimized jointly.}
  \label{tab:dex_baselines}
  \footnotesize
  \renewcommand{\arraystretch}{0.96}
  \setlength{\tabcolsep}{4.3pt}
  \begin{tabular}{@{}ll l c c c l l@{}}
    \toprule
    Group & Method & Human input & Wrist & Object & \makecell{Finger\\ self-coll.} & Solver & Sets \\
    \midrule
    \multirow{4}{*}{Hand pose} & DexPilot \citep{dexpilot} & tip vectors & human & \nonec & \nonec &
      SLSQP & all \\
    & AnyTeleop-K \citep{anyteleop} & key vectors & human & \nonec & \nonec & SLSQP & all \\
    & AnyTeleop-P \citep{anyteleop} & tip positions & solved & \nonec & \nonec & SLSQP & all \\
    & GeoRT \citep{geort} & keypoints & human & \nonec & \nonec & learned MLP & all \\
    \addlinespace[4pt]
    Anchors & CARD \citep{card} & anchors (MANO mesh) & solved & \softc{} hull & \softc &
      CEM (GPU) & SHARPA, GRAB \\
    \addlinespace[4pt]
    \multirow{2}{*}{Object mesh} & TopoRetarget \citep{toporetarget} & keypoints + object & solved & \hardc & \hardc & QP per frame & all \\
    & OmniRetarget \citep{omniretarget} & keypoints + object & solved & \hardc & \nonec & SQP &
      no ARCTIC \\
    \midrule
    \rowcolor{emrrow} & HM & anchors (MANO mesh) & solved & \hardc & \softc &
      trust-region SQP & all \\
    \rowcolor{emrrow} \multirow{-2}{*}{EMR} & KP & keypoints + object & solved & \hardc &
      \hardc & elastic QP & all \\
    \bottomrule
  \end{tabular}
\end{table}

\begin{table}[!htbp]
  \centering
  \caption{Estimated single-thread CPU solve time across 189{,}760 dexterous trajectory frames, excluding I/O and one-time
  costs. CARD (GPU) and OmniRetarget (excluding ARCTIC) are extrapolated from measured FPS, a two-hand frame costing
  two one-hand frames.}
  \label{tab:dex_time}
  \small
  \begin{tabular}{@{}l c c c@{}}
    \toprule
    Method & SHARPA Wave (6 sets) & Unitree Dex5-1 (6 sets) & All 12 sets \\
    \midrule
        \rowcolor{emrrow} Ours: HM & 8.1\,min & 10.4\,min & 18.5\,min \\
\rowcolor{emrrow} Ours: KP & 2.3\,min & 2.1\,min & 4.4\,min \\
CARD & 7.8\,h & 7.8\,h & 15.6\,h \\
DexPilot & 5.3\,min & 5.6\,min & 10.9\,min \\
AnyTeleop-K & 4.0\,min & 3.7\,min & 7.7\,min \\
AnyTeleop-P & 2.5\,min & 2.4\,min & 5.0\,min \\
GeoRT & 0.5\,min & 0.5\,min & 1.0\,min \\
TopoRetarget & 2.5\,h & 7.3\,h & 9.7\,h \\
OmniRetarget & 12.7\,h & 12.0\,h & 24.7\,h \\
    \bottomrule
  \end{tabular}
\end{table}

\paragraph{Whole-body HOI.}
\label{app:hoi_setup}
GRAB clips are subsampled at every fourth frame of the 120\,FPS capture and include the 45\,$\times$\,54\,cm GRAB table
plate; ARCTIC clips are read at 30\,FPS. Contact anchors come from the dexterous anchor extractor. The 17 main clips are
partitioned into easy, medium, and hard thirds by per-clip difficulty. Objects remain at real physical size across
every run. Baselines run from their
public releases with robot and scene configurations supplied by us:
\begin{itemize}
  \item \emph{HOI-Retarget} (\texttt{leggedrobotics/hoi-retarget}, \texttt{b341dad}): CasADi/IPOPT trajectory
        optimization initialized by GMR with object-frame contact targets from GRAB labels, GMR finger scaling and arm
        weights, and palm-only contacts mapped to the palm pad; reported FPS measures IPOPT wall time.
  \item \emph{OmniRetarget} (\texttt{holosoma}, \texttt{79ba714}): per-frame SQP with a Laplacian interaction mesh in the
        object frame (including 30 SMPL-H finger joints) and linearized object and ground non-penetration using SHARPA
        meshes; object placement keeps the initial height and scales the horizontal path by 0.742.
  \item \emph{RoboKit} (\texttt{openrobokit/robokit}, \texttt{736f112}): default full-body recipe (hand pass, whole-body
        Levenberg--Marquardt with wrist targets, arm snap, contact refinement, moving averages) using its shipped SHARPA
        preset and our GRAB loader; the optional grasp-refinement pass is omitted as in the default recipe.
  \item \emph{OTRetarget (unofficial)} (\texttt{embodied-ai-nexus/Eden}, \texttt{787410a}): unmodified third-party
        per-frame trust-region SQP with optimal-transport surface probes, keeping the shipped Wuji preset parameters
        (interaction weight 512, joint-limit rule, and grasp options); outputs are stored in a world frame lifted by
        5--10\,mm.
\end{itemize}

Object placement (\cref{sec:hoi}) currently executes per frame in uncompiled Python and accounts for roughly half of
EMR solve time on GRAB (\cref{tab:hoi_speed}). Auxiliary baseline configuration variants appear in
\cref{tab:hoi_variants} (\cref{app:hoi_ablation_more}).

\paragraph{Scene height in the HOI comparison.}
Every method receives the same GRAB scene: the table plate and all objects at their recorded positions and real size.
Each method then maps the scene to the robot by its own released rule. EMR maps positions by its uniform scale $s$
(\cref{sec:hoi}) without changing sizes, so the table top is lowered with the robot. The OmniRetarget script keeps the
object height of frame~0 and scales only the horizontal path. Keeping the human table height is unfavourable for the
shorter G1, whose hands stay 0.1--0.2\,m below table-top objects, which explains its zero contact on G1
(\cref{tab:hoi}); the taller H2 reaches some objects. Because baselines run unmodified, we did not run a variant with the
table height scaled to the robot.

\paragraph{Timing protocol.}
\label{app:timing}
All frame rates are solve-only and come from one timing harness on a 20-core Intel Core Ultra 7 265K workstation. Each
job runs single-threaded (OpenMP, MKL, and OpenBLAS limited to one thread) and pinned to one performance core; six jobs
run at a time on performance cores 2--7 of an otherwise idle machine, and the one-minute load is logged for every job.
FPS divides the frames by the summed solve seconds of each method's own solve timer, which excludes process start-up,
loading, preprocessing, JIT compilation, and writing; dexterous FPS counts trajectory frames, so on two-hand sets both hands of a time step are one
frame (total trajectory frames over total solve time). The clips are the speed subsets of each benchmark: every fourth
LAFAN1 clip, 100 100STYLE clips, 120 BONES-SEED moves, one tenth of each dexterous split, and the 11 main GRAB clips for
whole-body HOI. The protocol deviates in five places:
\begin{itemize}
  \item OmniRetarget locomotion runs on a reduced subset: every eighth LAFAN1 clip and the 100STYLE and BONES-SEED speed
        clips that also lie in its evaluation subsets (25 and 30 clips).
  \item In whole-body HOI, OmniRetarget, RoboKit, and OTRetarget are timed on every second of the 11 GRAB clips
        (6 clips; OmniRetarget solves 2 of them on the H2).
  \item Two methods use a GPU: CARD solves on the GPU (marked in the tables), and UMR evaluates the SMPL-X surfaces
        and its correspondence on the GPU outside its timed CPU loop.
  \item OTRetarget is timed with its kernel-compilation thread pool limited to one thread; with the default pool, 20
        compilation threads shared its single core.
  \item The OmniRetarget HOI models of the Dex5-1 robots are built from the repository's robot assets outside the
        harness, and GMR on LAFAN1 G1 (SMPL-X input) runs with a 24\,GB memory cap because its loader evaluates the
        body model for a whole clip at once; neither changes the solve timing.
\end{itemize}
\paragraph{End-to-end throughput.}
Solve-only FPS leaves out per-run costs. \Cref{tab:e2e} adds them back for one set per task in a dedicated full-clip
end-to-end timing pass (measured prior to the final solver-weight polish, so its solve-only column reflects that
self-contained pass). End-to-end FPS divides the frames by the solve time plus JIT compilation, clip set-up, input loading,
process start-up, and writing (scoring excluded). {\shortname}'s offline preprocessing (zero-pose caches, HOI collision
spheres, SDF grids, cavity fills, convex parts, contact anchors, and thumb maps) is cached once per robot, hand, object,
or clip and reused across runs. We time it separately from an empty cache and amortize it over all frames of the
benchmark.
\begin{itemize}
  \item \emph{Locomotion.} With default capsule SCA, process start-up (21--35\,s) and compilation (2--21\,s) bring
        {\shortname} (SOMA) from 1{,}666 to 822\,FPS end to end on LAFAN1 G1 (1{,}511 to 777\,FPS on LAFAN1 H2) and
        from 1{,}102 to 324\,FPS on the 120 short BONES-SEED moves on G1 (826 to 282\,FPS on H2), while GMR drops from
        665 to 241\,FPS on LAFAN1 G1 (703 to 586\,FPS on BVH) and from 722 to 160\,FPS on BONES-SEED G1, ProtoMotions
        drops from 211 to 24\,FPS, and UMR drops from 143 to 14\,FPS. End to end, {\shortname} is the fastest method on
        all six robot-dataset pairs (including LAFAN1 H2 at 777\,FPS versus 599\,FPS for GMR on BVH).
  \item \emph{Dexterous.} Compilation of the HM solver (61\,s for 10 GRAB clips) and shared process start-up and anchor
        loading (50\,s) bring HM from 289 to 19.2\,FPS and KP from 964 to 39.9\,FPS end to end on GRAB SHARPA Wave. On
        the four GRAB robot-set pairs, HM (14.6--19.2\,FPS) and KP (17.8--40.3\,FPS) remain 1.5--20$\times$ faster end
        to end than the contact-aware baselines (1.8--10.2\,FPS), trailing only contact-agnostic pose trackers. On the
        small ARCTIC and OakInk2 timing subsets, shared start-up and cached anchor loading take 95--855\,s, bringing HM
        and KP to 2.2--9.5\,FPS; there, TopoRetarget is faster on the two SHARPA Wave subsets (6.3 and 20.5\,FPS) and
        slower or comparable on Dex5-1 (2.5 and 5.4\,FPS).
  \item \emph{Whole-body HOI.} Each clip runs in a fresh worker with its own compilation (91--97\,s in total for 11
        clips). {\shortname} reaches 9.5--10.2\,FPS end to end, roughly twice HOI-Retarget (4.4--5.0\,FPS) and well
        ahead of the remaining baselines (0.3--1.0\,FPS).
\end{itemize}
Because locomotion ships precomputed support-point and capsule YAMLs, cold cache initialization only computes zero-pose
kinematic caches in 2.5\,s per benchmark (0.04\,min, 0.01\,ms/frame); whole-body HOI takes 7.3\,min for the 11 GRAB
clips (172\,ms/frame, dominated by convex decomposition and sphere fitting). On the dexterous benchmarks, cold offline
preprocessing takes 46\,min on GRAB (99\,ms/frame), 57\,min on GRAB two-hand (123\,ms/frame), 2.1\,h on ARCTIC
(481\,ms/frame), and 4.7\,h on OakInk2 (2{,}112\,ms per trajectory frame), dominated by 2\,mm SDF grids and CoACD
convex parts (OakInk2 SDF grids take 3.8\,h); these dexterous totals are partly extrapolated from the measured objects
and clips.

\begin{table}[!htbp]
  \centering
  \caption{Solve-only versus end-to-end throughput on one thread (frames per second; dexterous: trajectory frames).
  End to end adds JIT compilation, clip set-up, loading, process start-up, and writing; a process shared by several
  methods (EMR's dexterous modes, the keypoint trackers) counts in full for each. Offline: EMR's cached preprocessing
  (every robot of the task), timed from an empty cache and amortised over all frames of the benchmark, in
  ms per frame; for baselines, only where measured (TopoRetarget runs the same convex decomposition; GeoRT trains once
  per robot); -- means none measured. HOI baselines other than HOI-Retarget are timed on 6 of the 11 clips
  (\cref{app:timing}).}
  \label{tab:e2e}
  \footnotesize
  \renewcommand{\arraystretch}{0.94}
  \setlength{\tabcolsep}{5pt}
  \begin{tabular}{@{}l r r r@{}}
    \toprule
    Method & Solve FPS & End-to-end FPS & Offline (ms/frame) \\
    \midrule
        \multicolumn{4}{@{}l}{\textit{Locomotion: LAFAN1 $\rightarrow$ G1 (10 clips)}} \\
\rowcolor{emrrow} {\shortname} (SOMA) & 1{,}666 & 822 &  \\
\rowcolor{emrrow} {\shortname} (SOMA, no SCA) & 2{,}349 & 673 & \multirow{-2}{*}{0.01} \\
GMR (BVH) & 703 & 586 & -- \\
GMR & 665 & 241 & -- \\
ProtoMotions & 312 & 220 & -- \\
UMR & 110 & 59.0 & -- \\
PHC & 48.9 & 48.5 & -- \\
SOMA-Retargeter & 37.0 & 35.2 & -- \\
OmniRetarget & 4.5 & 4.5 & -- \\
\midrule
\multicolumn{4}{@{}l}{\textit{Dexterous: GRAB 100 $\rightarrow$ SHARPA Wave (10 clips)}} \\
\rowcolor{emrrow} {\shortname} (HM) & 289 & 19.2 &  \\
\rowcolor{emrrow} {\shortname} (KP) & 964 & 39.9 & \multirow{-2}{*}{99} \\
GeoRT & 4{,}578 & 1{,}547 & 2.0\,h training \\
AnyTeleop-P & 860 & 423 & -- \\
AnyTeleop-K & 612 & 353 & -- \\
DexPilot & 431 & 284 & -- \\
TopoRetarget & 10.9 & 10.2 & 44 \\
CARD (GPU) & 5.0 & 3.9 & -- \\
OmniRetarget & 1.8 & 1.8 & -- \\
\midrule
\multicolumn{4}{@{}l}{\textit{Whole-body HOI: GRAB 11 clips $\rightarrow$ G1 + SHARPA Wave}} \\
\rowcolor{emrrow} {\shortname} & 100 & 10.2 & 172 \\
HOI-Retarget & 14.8 & 5.0 & -- \\
RoboKit & 2.2 & 0.88 & -- \\
OTRetarget & 0.88 & 0.55 & -- \\
OmniRetarget & 0.57 & 0.57 & -- \\
    \bottomrule
  \end{tabular}
\end{table}

\subsection{Scope, Subjects, and Tuning Overlaps}
\label{app:scope}

\paragraph{Kinematic scope.}
EMR is a kinematic retargeter: it produces joint trajectories that satisfy geometric constraints (joint limits, floor,
self-collision, and object non-penetration) and are scored on full meshes. It models no masses, contact forces,
friction, or actuator dynamics, so a near-contact grasp is not shown to hold an object under gravity. We did not run
physics validation for dexterous manipulation or whole-body HOI; the only physics experiment is the locomotion policy
study of \cref{sec:loco_downstream}. Physical execution is left to downstream tracking or physics-based refinement
\citep{maniptrans,dexmachina,spider}.

\paragraph{Subjects.}
The dexterous and HOI benchmarks use one human subject per dataset: GRAB subject~1 and ARCTIC subject~s01. OakInk2 and
the locomotion datasets cover more subjects (\cref{tab:data_loco,tab:data_dex}). For whole-body HOI, \cref{tab:hoi_unseen}
adds one clip from each further GRAB and ARCTIC subject and five HUMOTO clips; dexterous results on other subjects are
not measured.

\paragraph{Tuning overlaps.}
\Cref{tab:tuning_overlap} collects every overlap between data used to set EMR parameters and the reported sets. All other
reported clips were not used for tuning.

\begin{table}[!htbp]
  \centering
  \caption{Overlap between EMR tuning data and the reported benchmark sets.}
  \label{tab:tuning_overlap}
  \small
  \setlength{\tabcolsep}{4pt}
  \begin{tabular}{@{}l l l l@{}}
    \toprule
    Task & Reported set & Overlap with tuning & Details \\
    \midrule
    Locomotion & LAFAN1 Unitree-40 & 7 of 40 clips & \cref{app:datasets} \\
     & 100STYLE, BONES-SEED & none & \cref{app:datasets} \\
    Dexterous & ARCTIC (four sets) & 2 of 24 sequences (one KP parameter) & \cref{tab:dex_nophone} \\
    Whole-body HOI & 17-clip main set & all 17 (tuning set) & \cref{tab:hoi_split} \\
     & 32 GRAB clips (\cref{tab:hoi}) & 11 of 32 & \cref{tab:hoi_grab21,tab:hoi_grab11} \\
     & 24 held-out scale-set clips & none & \cref{tab:hoi_split} \\
     & 21 unseen-subject and HUMOTO clips & none & \cref{tab:hoi_unseen} \\
     & Tuning-gate smoothness cutoffs & set on GRAB-22 (overlaps GRAB clips) & \cref{app:metrics} \\
    \bottomrule
  \end{tabular}
\end{table}

\subsection{Dataset Survey}
\label{app:data_survey}
\Cref{tab:data_loco,tab:data_dex,tab:data_hoi} survey human motion datasets across all three task domains, marking
evaluated datasets with \cmark. Statistics follow the corresponding publication, project page, or official repository
(picking one source where revisions differ; for 100STYLE, sequence counts reflect released archive files; ``n/s'' denotes
values not stated).

\paragraph{Locomotion and whole-body motion.}
\label{app:data_loco}
\Cref{tab:data_loco} summarizes widely used optical, IMU, and multi-view locomotion benchmarks.

\begin{table}[!htbp]
  \centering
  \caption{Human motion-capture datasets for humanoid retargeting.}
  \label{tab:data_loco}
  \scriptsize
  \setlength{\tabcolsep}{2.5pt}
  \begin{tabular}{@{}l l l l r r r r l l c@{}}
    \toprule
    Dataset & Year & Capture & Release & Subj. & Seq. & Hours & FPS & Content & License & Used \\
    \midrule
    AMASS \citep{amass} & 2019 & optical (15 sets, MoSh++) & SMPL+H, SMPL-X & 346 & 11{,}451 & 41.5 & varies & mixed & non-comm. & \\
    CMU MoCap \citep{cmumocap} & n/s & optical, Vicon & ASF/AMC, C3D & n/s & 2{,}605 & n/s & 120 & mixed & research, free & \\
    KIT \citep{kitmotion} & 2015 & optical, Vicon & C3D, MMM & 238 & 2{,}972 & 41.6 & n/s & locomotion, manip. & n/s & \\
    Human3.6M \citep{human36m} & 2014 & optical + 4 videos & 32-joint skel. & 11 & n/s & n/s & 200 & 17 daily scenarios & academic & \\
    LAFAN1 \citep{lafan1} & 2020 & optical & BVH & 5 & 77 & 4.6 & 30 & locomotion, fight, falls & CC BY-NC-ND & \cmark \\
    100STYLE \citep{style100} & 2022 & IMU, Xsens & BVH & 1 & 810 & n/s & 60 & 100 locomotion styles & CC BY & \cmark \\
    AIST++ \citep{aistpp} & 2021 & 9-view video & SMPL & 30 & 1{,}408 & 5.2 & 60 & dance, 10 genres & CC BY & \\
    HumanML3D \citep{humanml3d} & 2022 & (AMASS + HumanAct12) & 22-joint SMPL & n/s & 14{,}616 & 28.6 & 20 & text-annotated & MIT & \\
    Motion-X \citep{motionx} & 2023 & mostly monocular video & SMPL-X & n/s & 81.1K & 144.2 & 30 & whole body, text & non-comm. & \\
    Motion-X++ \citep{motionxpp} & 2025 & mostly monocular video & SMPL-X & n/s & 120.5K & 180.9 & n/s & + video, audio & n/s & \\
    Nymeria \citep{nymeria} & 2024 & IMU, Xsens + Aria & Xsens, Momentum & 264 & 1{,}200 & 300 & 240 & daily, in the wild & CC BY-NC & \\
    PHUMA \citep{phuma} & 2026 & mocap + video (pooled) & G1, H1-2 joints & n/s & 76.0K & 73.0 & 30 & filtered humanoid & Apache-2.0 & \\
    BONES-SEED \citep{bonesseed} & 2026 & optical, Vicon & SOMA BVH, G1 & 522 & 142{,}220 & 288 & 120 & 20 categories & custom & \cmark \\
    \bottomrule
  \end{tabular}
\end{table}

\paragraph{Dexterous hand-object interaction.}
\label{app:data_dex}
\Cref{tab:data_dex} lists MANO hand-object datasets, and \cref{tab:data_dex_quality} groups them by capture modality.
Three annotation properties directly affect kinematic retargeting: (i)~ground-truth hand pose accuracy is rarely measured
(HO-3D and H2O report 8--9\,mm against manual annotations); (ii)~object mesh reconstruction error is unreported, though
3D-printed CAD models (GRAB, ContactPose) match their digital meshes by construction; and (iii)~ground-truth MANO hands
sink 1--3\,mm into objects because the rigid surface omits soft finger-pad deformation \citep{grab}. All three datasets
in our dexterous benchmark track both hands and objects with optical markers.

\begin{table}[!htbp]
  \centering
  \caption{Hand-object datasets with MANO hands and object meshes.}
  \label{tab:data_dex}
  \scriptsize
  \setlength{\tabcolsep}{2.5pt}
  \begin{tabular}{@{}l l l c r r r r l l c@{}}
    \toprule
    Dataset & Year & Capture & Hands & Subj. & Seq. & Frames & FPS & Objects (artic.) & License & Used \\
    \midrule
    GRAB \citep{grab} & 2020 & optical, Vicon & 2 & 10 & 1{,}334 & $>$1.6M & 120 & 51 (0) & non-comm. & \cmark \\
    ContactPose \citep{contactpose} & 2020 & 3 RGB-D + OptiTrack & 1--2 & 50 & 2{,}306 & $>$2.9M img. & n/s & 25 (0) & MIT & \\
    HO-3D \citep{ho3d,ho3dv3} & 2020 & 1--5 RGB-D & 1 & 10 & 68 & 103K & n/s & 10 (0) & academic & \\
    DexYCB \citep{dexycb} & 2021 & 8 RGB-D & 1 & 10 & 1{,}000 & 582K & 30 & 20 (0) & CC BY-NC & \\
    H2O \citep{h2ohands} & 2021 & 5 RGB-D & 2 & 4 & n/s & 572K & 30 & 8 (0) & academic & \\
    OakInk \citep{oakink} & 2022 & 4 RGB-D + OptiTrack & 1--2 & 12 & 792 & 230K & n/s & 100 (0) & CC BY-NC-SA & \\
    HOI4D \citep{hoi4d} & 2022 & egocentric RGB-D & 1 & 9 & $\sim$4{,}000 & 2.4M & 15 & 800 inst.\ (9 of 16 cat.) & CC BY-NC & \\
    ARCTIC \citep{arctic} & 2023 & optical, Vicon + 9 RGB & 2 & 10 & 339 & 2.1M img. & 30 & 11 (11) & non-comm. & \cmark \\
    OakInk2 \citep{oakink2} & 2024 & OptiTrack + 4 RGB & 2 & 9 & 627 & 4.0M img. & 30 & 75 (some) & CC BY-SA & \cmark \\
    TACO \citep{taco} & 2024 & 13 RGB + NOKOV & 2 & 14 & 2.5K & 5.2M & 30 & 196 (0) & CC BY & \\
    HOGraspNet \citep{hograspnet} & 2024 & 4 RGB-D & 1 & 99 & n/s & 1.5M & 30 & 30 (0) & academic & \\
    GigaHands \citep{gigahands} & 2025 & 51 RGB & 2 & 56 & 14K & 183M (34\,h) & 30 & 417 (n/s) & CC BY-NC & \\
    HOT3D \citep{hot3d} & 2025 & OptiTrack + Aria, Quest 3 & 2 & 19 & 425 & 3.7M img. & 30 & 33 (0) & CC BY-SA / NC-SA & \\
    \bottomrule
  \end{tabular}
\end{table}

\begin{table}[!htbp]
  \centering
  \caption{Capture and annotation characteristics of hand-object datasets. ``Views'' indicates camera count for hand
  fitting.}
  \label{tab:data_dex_quality}
  \footnotesize
  \renewcommand{\arraystretch}{0.95}
  \setlength{\tabcolsep}{4pt}
  \begin{tabular}{@{}l l c l l c c@{}}
    \toprule
    Dataset & Hand from & Hand error & Object mesh from & Object pose from & Articulated & GT penetration \\
    \midrule
    \multicolumn{7}{@{}l}{\textit{Markers on the hands and the objects}} \\
    GRAB \citep{grab} & markers & -- & CAD, 3D-printed & markers & & 3.3\,mm \\
    ARCTIC \citep{arctic} & markers & -- & scanner (Artec) & markers & \cmark & 0.9\,mm$^*$ \\
    OakInk2 \citep{oakink2} & markers & -- & scanner & markers & \cmark & 2.5\,mm \\
    HOT3D \citep{hot3d} & markers & -- & scanner & markers & & -- \\
    \midrule
    \multicolumn{7}{@{}l}{\textit{Markers on the objects only}} \\
    ContactPose \citep{contactpose} & 3 RGB-D views & -- & CAD, 3D-printed & markers & & 2.0\,mm \\
    OakInk \citep{oakink} & 4 RGB-D views & -- & scanner & markers & & 1.8\,mm \\
    TACO \citep{taco} & 12 RGB views & -- & scanner (EinScan) & markers & & -- \\
    HOGraspNet \citep{hograspnet} & 4 RGB-D views & -- & scanner & markers & & -- \\
    \midrule
    \multicolumn{7}{@{}l}{\textit{No markers}} \\
    HO-3D \citep{ho3d} & 1--5 RGB-D views & 8\,mm & YCB models & image fit & & 1.0--1.8\,mm \\
    DexYCB \citep{dexycb} & 8 RGB-D views & -- & YCB models & image fit & & 9.1\,mm$^*$ \\
    H2O \citep{h2ohands} & 5 RGB-D views & 9\,mm & Kinect scan & image fit & & -- \\
    HOI4D \citep{hoi4d} & 1 head-worn RGB-D & -- & photogrammetry & image fit & \cmark & 2.5\,mm$^*$ \\
    GigaHands \citep{gigahands} & 51 RGB views & -- & phone scan, generated & image fit & & -- \\
    \bottomrule
  \end{tabular}\\[3pt]
  \parbox{\linewidth}{\footnotesize --: not reported. GT penetration: mean depth of released ground-truth hand inside the
  object; $^*$\,per-frame maximum reported in \citep{geneoh,deepsimho}.}
\end{table}

\paragraph{Whole-body human-object interaction.}
\label{app:data_hoi}
\Cref{tab:data_hoi} summarizes whole-body HOI datasets providing parametric body models and object trajectories.

\begin{table}[!htbp]
  \centering
  \caption{Whole-body human-object interaction datasets with body models and object poses. In \cref{sec:exp_hoi}, GRAB
  and ARCTIC supply the 17-clip main set (11 GRAB, 6 ARCTIC), 32-clip baseline comparison (GRAB), and 41-clip scale set.}
  \label{tab:data_hoi}
  \scriptsize
  \setlength{\tabcolsep}{2.2pt}
  \begin{tabular}{@{}l l l l c r r r r l c l c@{}}
    \toprule
    Dataset & Year & Capture & Body & Hands & Subj. & Seq. & Size & FPS & Objects (artic.) & Multi & License & Used \\
    \midrule
    GRAB \citep{grab} & 2020 & optical, Vicon & SMPL-X & \cmark & 10 & 1{,}334 & 1.6M fr. & 120 & 51 (0) & & non-comm. & \cmark \\
    BEHAVE \citep{behave} & 2022 & 4 RGB-D & SMPL-H & n/s & 8 & 321 & 15.2K fr. & 30 & 20 (0) & & non-comm. & \\
    InterCap \citep{intercap} & 2024 & 6 RGB-D & SMPL-X & \cmark & 10 & 223 & 67K fr. & n/s & 10 (0) & & non-comm. & \\
    OMOMO \citep{omomo} & 2023 & optical, Vicon & SMPL-X & limited & 17 & n/s & 10\,h & 120 & 15 (n/s) & & n/s & \\
    CHAIRS \citep{chairs} & 2023 & IMU-optical + 4 RGB-D & SMPL-X & \cmark & 46 & 1{,}390 & 17.3\,h & 30 & 81 (28) & & n/s & \\
    HODome \citep{neuraldome} & 2023 & 76 RGB + OptiTrack & SMPL-X & \cmark & 10 & 274 & 71M fr. & 60 & 23 (0) & & n/s & \\
    ARCTIC \citep{arctic} & 2023 & optical, Vicon + 9 RGB & SMPL-X & \cmark & 10 & 339 & 2.1M img. & 30 & 11 (11) & & non-comm. & \cmark \\
    HOI-M3 \citep{hoim3} & 2024 & 42 RGB + object IMUs & SMPL & n/s & 31--46 & 199 & $>$20\,h & 60 & 90 (0) & \cmark & n/s & \\
    IMHD \citep{imhd} & 2024 & 32 RGB + object IMU & SMPL-H & \cmark & 15 & 295 & 892K fr. & 60 & 10 (0) & & CC BY-NC-SA & \\
    TRUMANS \citep{trumans} & 2024 & optical, Vicon & SMPL-X & \cmark & 7 & n/s & 15\,h & 30 & 20 types (yes) & & n/s & \\
    HIMO \citep{himo} & 2024 & OptiTrack + IMU gloves & SMPL-X & \cmark & 34 & 3{,}376 & 9.4\,h & 120 & 53 (0) & & non-comm. & \\
    CORE4D \citep{core4d} & 2025 & IMU-optical + RGB-D & SMPL-X & \cmark & 31 & 1.0K & n/s & 15 & 37 (0) & \cmark & CC BY & \\
    ParaHome \citep{parahome} & 2025 & 70 RGB + Xsens + gloves & SMPL-X & \cmark & 38 & 207 & 8.1\,h & 30 / 60 & 22 (8) & & CC BY-NC-SA & \\
    \bottomrule
  \end{tabular}
\end{table}

\FloatBarrier
\section{Additional Quantitative Results}
\label{app:further}
\renewcommand{\topfraction}{0.95}\renewcommand{\bottomfraction}{0.9}\renewcommand{\textfraction}{0.03}
\renewcommand{\floatpagefraction}{0.88}\setcounter{totalnumber}{6}

\subsection{Humanoid Locomotion}
\label{app:loco}
\begin{figure}[!htbp]
  \centering
  \includegraphics{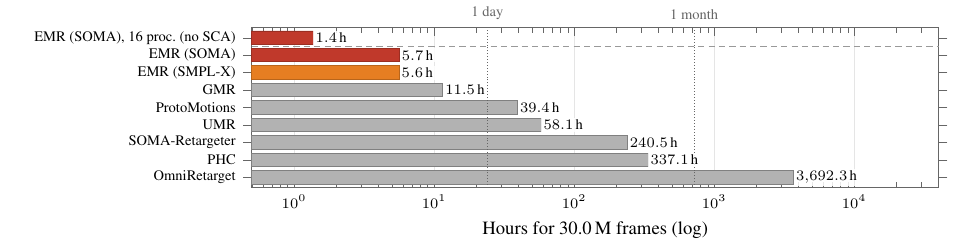}
  \caption{Solve time for the 30.0\,M-frame BONES-SEED dataset on G1. Single-process bars extrapolate bench1200 FPS
  ({\shortname} with default capsule SCA); the top bar is measured across 16 CPU processes without SCA.}
  \label{fig:hours}
\end{figure}

\begin{figure}[!htbp]
  \centering
  \includegraphics{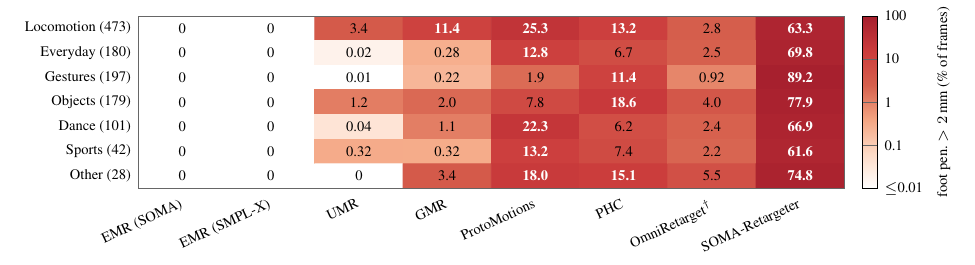}
  \caption{Frames exceeding 2\,mm foot penetration by motion category on BONES-SEED bench1200 for G1, with clip counts
  shown.}
  \label{fig:heat}
\end{figure}

\begin{figure}[!htbp]
  \centering
  \includegraphics{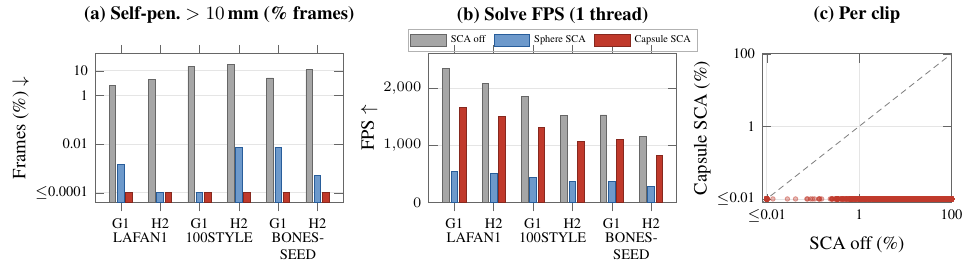}
  \caption{Self-collision avoidance comparison for {\shortname} (SOMA input): (a)~Self@10 frame share across SCA off,
  sphere SCA, and capsule SCA, (b)~single-thread solve FPS under the matched 6-lane speed harness, and (c)~per-clip
  scatter across all 4{,}080 benchmark clips.}
  \label{fig:sca}
\end{figure}

\Cref{tab:loco_supp_g1,tab:loco_supp_h2} report supplementary metrics relevant to downstream policy tracking across the
same blocks as \cref{tab:loco_g1,tab:loco_h2} (best per block in bold):
\emph{Tracking} reports mean angular error over nine limb segments (\emph{Limb dir.}) and heading-aligned wrist/ankle
position error (\emph{End-eff.});
\emph{Floor} reports whole-body floor penetration above 10\,mm (\emph{Body@10} \citep{reactor}) and worst-case foot
penetration across each split (\emph{Foot max});
\emph{Joint feasibility} reports single-step jumps above 0.5\,rad (\emph{Jumps} \citep{nmr}), frames within 98\% of both
position and velocity bounds (\emph{Feasible} \citep{phuma}), and hardware limit violation rates (\emph{Pos.\ limit},
\emph{Vel.\ limit}).
Across both robots and all three datasets, {\shortname} keeps worst-case foot penetration within 0.0--0.6\,mm under SOMA
input and 0.0--1.4\,mm under SMPL-X, holds whole-body floor penetration Body@10 at 0\% on ten of twelve rows
(${<}0.01\%$ on LAFAN1 and BONES-SEED H2 SOMA), eliminates joint jumps and hardware position- and velocity-limit
violations completely (0\% across all twelve {\shortname} rows), and achieves the lowest limb-direction error in every
block, whereas unconstrained baselines penetrate up to 268.8\,mm on G1 and 454.6\,mm on H2. Note that PHUMA
\emph{Feasible} counts frames staying strictly within the inner 98\% of position and velocity ranges; {\shortname}
reaches 50.1--83.0\% on this interior-margin metric because accurate tracking legitimately operates near joint bounds
(for example waist pitch and elbows during deep bends) while keeping actual limit violations at zero, whereas
ProtoMotions achieves 75.0--95.8\% by under-tracking extreme poses (0.1--46.1\% PHUMA fidelity).
\Cref{fig:hours,fig:heat,fig:sca} further illustrate 30.0\,M-frame BONES-SEED solve times, per-category foot penetration
across bench1200, and self-collision proxy comparisons across all 4{,}080 benchmark clips.

\begin{table}[!htbp]
  \centering
  \caption{Supplementary locomotion metrics on the \textbf{Unitree G1}; rows, blocks, and input-modality labels follow
  \cref{tab:loco_g1}.}
  \label{tab:loco_supp_g1}
  \small
  \renewcommand{\arraystretch}{0.92}
  \setlength{\tabcolsep}{1.5pt}
  \begin{tabular}{@{}l *{8}{C{1.38cm}}@{}}
    \toprule
    & \multicolumn{2}{c}{Tracking} & \multicolumn{2}{c}{Floor} & \multicolumn{4}{c}{Joint feasibility} \\
    \cmidrule(lr){2-3}\cmidrule(lr){4-5}\cmidrule(lr){6-9}
    Method & \hd{Limb dir.}{(deg) $\downarrow$} & \hd{End-eff.}{(mm) $\downarrow$} & \hd{Body@10}{(\%) $\downarrow$} &
      \hd{Foot max}{(mm) $\downarrow$} & \hd{Jumps}{(\%) $\downarrow$} & \hd{Feasible}{(\%) $\uparrow$} &
      \hd{Pos.\ limit}{(\%) $\downarrow$} & \hd{Vel.\ limit}{(\%) $\downarrow$} \\
    \midrule
\multicolumn{9}{l}{\textit{LAFAN1 (Unitree-40, 40 clips, 0.26\,M frames)}} \\
\rowcolor{emrrow} {\shortname} (SOMA) & 9.11 & 64.9 & \textbf{0} & \textbf{0.5} & \textbf{0} & 58.7 & \textbf{0} & \textbf{0} \\
\rowcolor{emrrow} {\shortname} (SMPL-X) & \textbf{6.57} & \textbf{45.5} & \textbf{0} & 0.9 & \textbf{0} & 54.1 & \textbf{0} & \textbf{0} \\
GMR (BVH) & 11.1 & 75.2 & 9.02 & 211.7 & 1.91 & 42.3 & \textbf{0} & 0.13 \\
GMR & 13.6 & 115.0 & 15.8 & 144.9 & 1.50 & 51.0 & \textbf{0} & 0.07 \\
UMR & 10.8 & 61.7 & ${<}0.01$ & 15.2 & \textbf{0} & 49.8 & \textbf{0} & \textbf{0} \\
ProtoMotions & 12.6 & 95.0 & 24.4 & 198.6 & \textbf{0} & \textbf{95.8} & \textbf{0} & \textbf{0} \\
PHC (SMPL) & 23.9 & 162.1 & ${<}0.01$ & 27.9 & \textbf{0} & 78.9 & \textbf{0} & \textbf{0} \\
OmniRetarget (BVH) & 11.9 & 58.9 & 0.04 & 5.6 & 0.18 & 1.9 & \textbf{0} & ${<}0.01$ \\
SOMA-Retargeter (SOMA) & 9.17 & 51.5 & 49.9 & 97.7 & 1.61 & 59.4 & \textbf{0} & 0.22 \\
\midrule
\multicolumn{9}{l}{\textit{100STYLE (bench800, 800 clips, 0.24\,M frames)}} \\
\rowcolor{emrrow} {\shortname} (SOMA) & \textbf{4.42} & 63.5 & \textbf{0} & \textbf{0.0} & \textbf{0} & 71.9 & \textbf{0} & \textbf{0} \\
\rowcolor{emrrow} {\shortname} (SMPL-X) & 6.19 & \textbf{56.4} & \textbf{0} & 0.2 & \textbf{0} & 50.1 & \textbf{0} & \textbf{0} \\
GMR & 11.6 & 105.6 & ${<}0.01$ & 50.5 & 0.41 & 65.2 & \textbf{0} & 0.01 \\
UMR & 8.38 & 72.8 & \textbf{0} & 4.1 & \textbf{0} & 74.9 & \textbf{0} & \textbf{0} \\
ProtoMotions & 13.8 & 98.8 & 0.46 & 52.9 & \textbf{0} & \textbf{95.6} & \textbf{0} & \textbf{0} \\
PHC (SMPL) & 8.92 & 81.8 & 7.44 & 56.1 & \textbf{0} & 87.6 & \textbf{0} & \textbf{0} \\
OmniRetarget$^{\dagger}$ & 8.52 & 64.5 & \textbf{0} & 4.7 & 0.01 & 5.3 & \textbf{0} & \textbf{0} \\
SOMA-Retargeter (SOMA) & 5.63 & 67.9 & 2.56 & 127.3 & 0.05 & 57.8 & \textbf{0} & ${<}0.01$ \\
\midrule
\multicolumn{9}{l}{\textit{BONES-SEED (bench1200, 1{,}200 moves, 0.27\,M frames)}} \\
\rowcolor{emrrow} {\shortname} (SOMA) & \textbf{5.43} & 68.0 & \textbf{0} & 0.6 & \textbf{0} & 83.0 & \textbf{0} & \textbf{0} \\
\rowcolor{emrrow} {\shortname} (SMPL-X) & 6.63 & 67.3 & \textbf{0} & \textbf{0.0} & \textbf{0} & 78.1 & \textbf{0} & \textbf{0} \\
GMR & 9.30 & 107.6 & 6.25 & 268.8 & 0.61 & 77.0 & \textbf{0} & 0.05 \\
UMR & 8.04 & 77.2 & 0.44 & 9.2 & \textbf{0} & 88.1 & \textbf{0} & \textbf{0} \\
ProtoMotions & 13.3 & 93.1 & 13.0 & 211.4 & ${<}0.01$ & \textbf{90.1} & \textbf{0} & \textbf{0} \\
PHC (SMPL) & 8.99 & 79.8 & 5.33 & 78.2 & \textbf{0} & 59.5 & \textbf{0} & \textbf{0} \\
OmniRetarget$^{\dagger}$ & 11.2 & 96.4 & \textbf{0} & 4.6 & 0.13 & 13.3 & \textbf{0} & 0.02 \\
SOMA-Retargeter (SOMA) & 6.65 & \textbf{67.2} & 14.2 & 70.9 & 0.59 & 77.8 & \textbf{0} & 0.04 \\
    \bottomrule
  \end{tabular}
\end{table}

\begin{table}[!htbp]
  \centering
  \caption{Supplementary locomotion metrics on the \textbf{Unitree H2}; rows, blocks, and input-modality labels follow
  \cref{tab:loco_h2}.}
  \label{tab:loco_supp_h2}
  \small
  \renewcommand{\arraystretch}{0.92}
  \setlength{\tabcolsep}{1.5pt}
  \begin{tabular}{@{}l *{8}{C{1.38cm}}@{}}
    \toprule
    & \multicolumn{2}{c}{Tracking} & \multicolumn{2}{c}{Floor} & \multicolumn{4}{c}{Joint feasibility} \\
    \cmidrule(lr){2-3}\cmidrule(lr){4-5}\cmidrule(lr){6-9}
    Method & \hd{Limb dir.}{(deg) $\downarrow$} & \hd{End-eff.}{(mm) $\downarrow$} & \hd{Body@10}{(\%) $\downarrow$} &
      \hd{Foot max}{(mm) $\downarrow$} & \hd{Jumps}{(\%) $\downarrow$} & \hd{Feasible}{(\%) $\uparrow$} &
      \hd{Pos.\ limit}{(\%) $\downarrow$} & \hd{Vel.\ limit}{(\%) $\downarrow$} \\
    \midrule
\multicolumn{9}{l}{\textit{LAFAN1 (Unitree-40, 40 clips, 0.26\,M frames)}} \\
\rowcolor{emrrow} {\shortname} (SOMA) & 10.1 & 77.1 & ${<}0.01$ & \textbf{0.2} & \textbf{0} & 61.1 & \textbf{0} & \textbf{0} \\
\rowcolor{emrrow} {\shortname} (SMPL-X) & \textbf{7.31} & \textbf{66.7} & \textbf{0} & 1.4 & \textbf{0} & 56.3 & \textbf{0} & \textbf{0} \\
GMR (BVH) & 12.6 & 108.5 & 58.2 & 184.0 & 1.78 & 60.2 & 5.70 & 0.62 \\
GMR$^{*}$ & 15.9 & 130.5 & 36.5 & 195.0 & 1.64 & 61.5 & 5.56 & 0.47 \\
UMR & 17.3 & 123.4 & 0.08 & 33.5 & \textbf{0} & 17.1 & \textbf{0} & \textbf{0} \\
ProtoMotions$^{*}$ & 10.3 & 108.9 & 51.1 & 257.8 & ${<}0.01$ & \textbf{78.8} & \textbf{0} & \textbf{0} \\
OmniRetarget (BVH)$^{*}$ & 12.1 & 93.1 & 1.28 & 8.3 & 0.25 & 5.6 & \textbf{0} & 0.03 \\
SOMA-Retargeter (SOMA) & 13.4 & 99.2 & 54.0 & 454.6 & 2.14 & 55.7 & 3.48 & 0.51 \\
\midrule
\multicolumn{9}{l}{\textit{100STYLE (bench800, 800 clips, 0.24\,M frames)}} \\
\rowcolor{emrrow} {\shortname} (SOMA) & \textbf{5.98} & 92.0 & \textbf{0} & \textbf{0.0} & \textbf{0} & 72.8 & \textbf{0} & \textbf{0} \\
\rowcolor{emrrow} {\shortname} (SMPL-X) & 7.06 & \textbf{77.9} & \textbf{0} & 0.5 & \textbf{0} & 51.7 & \textbf{0} & \textbf{0} \\
GMR$^{*}$ & 11.6 & 115.8 & 0.03 & 73.3 & 0.40 & 78.5 & 2.96 & 0.08 \\
UMR & 10.5 & 98.4 & \textbf{0} & 7.1 & \textbf{0} & 48.5 & \textbf{0} & \textbf{0} \\
ProtoMotions$^{*}$ & 9.75 & 94.4 & 4.24 & 61.0 & \textbf{0} & \textbf{82.6} & \textbf{0} & \textbf{0} \\
OmniRetarget$^{\dagger*}$ & 7.69 & 92.6 & \textbf{0} & 4.1 & 0.01 & 12.4 & \textbf{0} & ${<}0.01$ \\
SOMA-Retargeter (SOMA) & 8.84 & 101.1 & 3.73 & 129.0 & 0.09 & 29.5 & 3.43 & 0.01 \\
\midrule
\multicolumn{9}{l}{\textit{BONES-SEED (bench1200, 1{,}200 moves, 0.27\,M frames)}} \\
\rowcolor{emrrow} {\shortname} (SOMA) & \textbf{6.67} & 98.8 & ${<}0.01$ & \textbf{0.0} & \textbf{0} & \textbf{82.5} & \textbf{0} & \textbf{0} \\
\rowcolor{emrrow} {\shortname} (SMPL-X) & 7.03 & \textbf{89.3} & \textbf{0} & 0.4 & \textbf{0} & 77.4 & \textbf{0} & \textbf{0} \\
GMR$^{*}$ & 8.35 & 105.9 & 6.40 & 259.9 & 0.56 & 82.0 & 3.12 & 0.24 \\
UMR & 10.4 & 102.9 & 0.09 & 49.3 & \textbf{0} & 63.1 & \textbf{0} & ${<}0.01$ \\
ProtoMotions$^{*}$ & 10.4 & 115.0 & 25.4 & 228.9 & ${<}0.01$ & 75.0 & \textbf{0} & \textbf{0} \\
OmniRetarget$^{\dagger*}$ & 11.4 & 157.5 & 0.72 & 8.8 & 0.24 & 13.9 & \textbf{0} & 0.10 \\
SOMA-Retargeter (SOMA) & 8.12 & 104.8 & 65.8 & 433.5 & 0.73 & 69.3 & 2.50 & 0.28 \\
    \bottomrule
  \end{tabular}
\end{table}

\subsection{Dexterous Manipulation}
\label{app:dex}
\Cref{tab:dex_single_sharpa,tab:dex_single_dex5} report the three single-hand splits per robot matching the layout of
\cref{tab:dex_sharpa,tab:dex_dex5}, and \cref{tab:dex_supp_sharpa,tab:dex_supp_dex5} report supplementary metrics across
all twelve sets (pinch distance error $E_\text{dist}$, fingertip motion preservation, wrist orientation/position error
and angular acceleration, and bimanual hand overlap). Because two ARCTIC sequences (``s01\_phone\_use\_01'' and
``s01\_phone\_use\_02'') were inspected while diagnosing a KP parameter, \cref{tab:dex_nophone} re-evaluates all four
ARCTIC sets with those clips excluded: HM shifts by 0.0--0.9 percentage points on Contact@2/P3 and 0.1--0.8 points on
F1@5, retaining first place on every contact metric.

\begin{table}[!htbp]
  \centering
  \caption{Re-evaluation of the four ARCTIC sets excluding the two phone sequences; columns follow \cref{tab:dex_sharpa}
  without the contact-aware mark and speed.}
  \label{tab:dex_nophone}
  \small
  \renewcommand{\arraystretch}{0.88}
  \setlength{\tabcolsep}{1.2pt}
  \begin{tabular}{@{}l *{9}{C{1.42cm}}@{}}
    \toprule
    & \multicolumn{2}{c}{Hand shape} & \multicolumn{3}{c}{Contact} & \multicolumn{3}{c}{Penetration} & Motion \\
    \cmidrule(lr){2-3}\cmidrule(lr){4-6}\cmidrule(lr){7-9}\cmidrule(lr){10-10}
    Method & \hd{$E_\text{dir}$}{(deg) $\downarrow$} & \hd{$E_\text{key}$}{(\%) $\downarrow$} &
      \hd{C@2/P3}{(\%) $\uparrow$} & \hd{C@5/P2}{(\%) $\uparrow$} & \hd{F1@5}{(\%) $\uparrow$} &
      \hd{Max pen.}{(mm) $\downarrow$} & \hd{Pen@2}{(\%) $\downarrow$} & \hd{Self@2}{(\%) $\downarrow$} &
      \hd{Joint acc.}{(rad/s$^2$)$\downarrow$} \\
    \midrule
\multicolumn{10}{l}{\textit{SHARPA Wave, bimanual (22 sequences, 14{,}199 frames)}} \\
\rowcolor{emrrow} {\shortname} (HM) & 15.6 & 36.4 & \textbf{23.7} & \textbf{44.1} & \textbf{56.7} & 5.5 & 13.8 & 4.7 & 4.5 \\
\rowcolor{emrrow} {\shortname} (KP) & 13.7 & 35.9 & 7.1 & 29.2 & 37.1 & 3.6 & 1.6 & 4.2 & 3.8 \\
DexPilot & \textbf{9.3} & 19.2 & 0.6 & 0.6 & 19.2 & 17.8 & 63.1 & 20.5 & 23.0 \\
AnyTeleop-K & 10.2 & 19.6 & 0.8 & 0.8 & 18.8 & 16.7 & 61.0 & 9.7 & 13.7 \\
AnyTeleop-P & 20.1 & 40.4 & 11.4 & 26.2 & 37.5 & 11.7 & 57.3 & 37.0 & 16.6 \\
GeoRT & 12.6 & \textbf{18.0} & 0.7 & 0.8 & 17.3 & 17.2 & 67.3 & 42.7 & 17.4 \\
TopoRetarget & 11.3 & 30.6 & 4.1 & 17.5 & 30.8 & \textbf{1.7} & \textbf{0.9} & \textbf{0.0} & 8.3 \\
\midrule
\multicolumn{10}{l}{\textit{SHARPA Wave, right hand (22 hand clips, 14{,}199 frames)}} \\
\rowcolor{emrrow} {\shortname} (HM) & 15.7 & 36.0 & \textbf{25.6} & \textbf{46.0} & \textbf{59.1} & 5.9 & 17.3 & 4.3 & 4.7 \\
\rowcolor{emrrow} {\shortname} (KP) & 14.3 & 36.0 & 7.1 & 30.2 & 38.5 & 4.4 & 1.6 & 3.5 & 4.2 \\
DexPilot & \textbf{8.3} & \textbf{14.8} & 0.4 & 0.5 & 16.3 & 17.2 & 65.3 & 20.5 & 28.0 \\
AnyTeleop-K & 9.4 & 15.0 & 0.5 & 0.6 & 16.5 & 16.6 & 63.3 & 8.1 & 16.5 \\
AnyTeleop-P & 21.1 & 41.4 & 10.8 & 25.2 & 39.1 & 12.3 & 56.1 & 35.5 & 17.4 \\
GeoRT & 12.8 & 18.1 & 0.5 & 0.6 & 14.7 & 16.2 & 69.5 & 41.3 & 20.6 \\
TopoRetarget & 11.6 & 29.8 & 4.8 & 18.3 & 32.8 & \textbf{1.8} & \textbf{0.8} & \textbf{0.1} & 9.4 \\
\midrule
\multicolumn{10}{l}{\textit{Unitree Dex5-1, bimanual (22 sequences, 14{,}199 frames)}} \\
\rowcolor{emrrow} {\shortname} (HM) & 16.0 & 38.9 & \textbf{23.5} & \textbf{41.7} & \textbf{54.5} & 5.9 & 14.6 & 11.9 & 4.9 \\
\rowcolor{emrrow} {\shortname} (KP) & 15.3 & 38.6 & 8.3 & 31.3 & 42.6 & 4.2 & 3.2 & 12.6 & 3.9 \\
DexPilot & \textbf{11.8} & \textbf{25.7} & 3.2 & 6.6 & 23.2 & 12.6 & 59.6 & 40.4 & 26.3 \\
AnyTeleop-K & 13.1 & 26.0 & 4.2 & 10.6 & 25.7 & 12.1 & 58.6 & 39.8 & 13.9 \\
AnyTeleop-P & 20.6 & 43.5 & 13.1 & 24.0 & 45.0 & 12.4 & 66.1 & 21.8 & 19.6 \\
GeoRT & 18.5 & 34.9 & 1.4 & 3.2 & 18.1 & 17.1 & 78.1 & 25.0 & 21.2 \\
TopoRetarget & 17.3 & 42.2 & 3.8 & 17.4 & 30.9 & \textbf{1.3} & \textbf{0.7} & \textbf{0.0} & 7.8 \\
\midrule
\multicolumn{10}{l}{\textit{Unitree Dex5-1, right hand (22 hand clips, 14{,}199 frames)}} \\
\rowcolor{emrrow} {\shortname} (HM) & 16.7 & 38.8 & \textbf{23.4} & \textbf{40.6} & \textbf{56.1} & 5.9 & 18.9 & 11.8 & 5.8 \\
\rowcolor{emrrow} {\shortname} (KP) & 16.2 & 38.8 & 7.9 & 30.0 & 44.0 & 5.0 & 3.8 & 14.3 & 4.4 \\
DexPilot & \textbf{11.9} & \textbf{21.3} & 2.4 & 5.9 & 21.9 & 14.9 & 62.8 & 39.1 & 31.8 \\
AnyTeleop-K & 13.5 & 22.0 & 2.9 & 9.3 & 24.1 & 13.7 & 62.0 & 37.6 & 16.5 \\
AnyTeleop-P & 20.9 & 42.7 & 12.5 & 24.6 & 47.6 & 13.9 & 66.7 & 18.4 & 20.5 \\
GeoRT & 18.0 & 34.1 & 1.3 & 2.8 & 16.5 & 20.6 & 79.2 & 24.6 & 24.2 \\
TopoRetarget & 17.2 & 40.2 & 4.3 & 17.7 & 32.1 & \textbf{1.9} & \textbf{0.8} & \textbf{0.0} & 8.6 \\
    \bottomrule
  \end{tabular}
\end{table}

\begin{table}[!htbp]
  \centering
  \caption{Single-hand dexterous retargeting on the \textbf{SHARPA Wave}: GRAB, right hand of ARCTIC, and single-hand
  OakInk2; layout follows \cref{tab:dex_sharpa}.}
  \label{tab:dex_single_sharpa}
  \small
  \renewcommand{\arraystretch}{0.88}
  \setlength{\tabcolsep}{0.9pt}
  \begin{tabular}{@{}l c *{10}{C{1.25cm}}@{}}
    \toprule
    & & \multicolumn{2}{c}{Hand shape} & \multicolumn{3}{c}{Contact} & \multicolumn{3}{c}{Penetration} & Motion & \\
    \cmidrule(lr){3-4}\cmidrule(lr){5-7}\cmidrule(lr){8-10}\cmidrule(lr){11-11}
    Method & \hd{Contact}{aware} & \hd{$E_\text{dir}$}{(deg) $\downarrow$} & \hd{$E_\text{key}$}{(\%) $\downarrow$} &
      \hd{C@2/P3}{(\%) $\uparrow$} & \hd{C@5/P2}{(\%) $\uparrow$} & \hd{F1@5}{(\%) $\uparrow$} &
      \hd{Max pen.}{(mm) $\downarrow$} & \hd{Pen@2}{(\%) $\downarrow$} & \hd{Self@2}{(\%) $\downarrow$} &
      \hd{Joint acc.}{(rad/s$^2$)$\downarrow$} & \hd{FPS}{$\uparrow$} \\
    \midrule
\multicolumn{12}{l}{\textit{GRAB (100 hand clips, 28{,}129 frames)}} \\
\rowcolor{emrrow} {\shortname} (HM) & \yes & 12.7 & 32.3 & \textbf{31.7} & \textbf{57.0} & \textbf{67.8} & 2.4 & 7.7 & 4.4 & 2.5 & 330 \\
\rowcolor{emrrow} {\shortname} (KP) & \yes & 12.7 & 32.9 & 16.7 & 51.0 & 58.3 & 1.8 & 1.1 & 3.1 & 2.4 & 993 \\
CARD & \yes & 19.0 & 36.5 & 24.0 & 28.3 & 62.4 & 16.5 & 67.3 & 51.6 & 13.3 & 5 \\
DexPilot & \no & 9.7 & 25.6 & 0.8 & 1.1 & 20.2 & 12.0 & 52.7 & 43.5 & 18.2 & 431 \\
AnyTeleop-K & \no & 11.0 & 25.5 & 0.7 & 1.1 & 13.3 & 9.1 & 40.3 & 17.4 & 10.9 & 612 \\
AnyTeleop-P & \no & 16.8 & 34.2 & 14.2 & 31.9 & 53.3 & 11.8 & 61.1 & 44.2 & 12.8 & 860 \\
GeoRT & \no & \textbf{9.2} & \textbf{20.2} & 0.7 & 1.1 & 20.1 & 13.1 & 60.1 & 49.3 & 14.9 & \textbf{4{,}578} \\
TopoRetarget & \yes & 11.0 & 28.3 & 7.7 & 26.8 & 46.1 & \textbf{1.3} & \textbf{0.6} & \textbf{0.1} & 5.7 & 11 \\
OmniRetarget & \yes & 14.0 & 33.1 & 14.0 & 42.9 & 50.3 & 4.4 & 2.6 & 43.7 & 16.5 & 2 \\
\midrule
\multicolumn{12}{l}{\textit{ARCTIC, right hand (24 hand clips, 15{,}506 frames)}} \\
\rowcolor{emrrow} {\shortname} (HM) & \yes & 15.6 & 35.8 & \textbf{26.5} & \textbf{46.8} & \textbf{59.7} & 5.6 & 17.5 & 4.3 & 4.6 & 198 \\
\rowcolor{emrrow} {\shortname} (KP) & \yes & 14.2 & 35.9 & 8.2 & 32.0 & 39.9 & 4.4 & 3.3 & 3.5 & 4.2 & 882 \\
DexPilot & \no & \textbf{8.4} & \textbf{14.6} & 0.4 & 0.5 & 16.0 & 16.4 & 64.7 & 23.8 & 28.0 & 337 \\
AnyTeleop-K & \no & 9.4 & 14.9 & 0.5 & 0.5 & 16.4 & 16.1 & 62.1 & 9.6 & 16.1 & 456 \\
AnyTeleop-P & \no & 21.1 & 41.4 & 11.0 & 25.8 & 38.8 & 12.3 & 55.2 & 37.1 & 17.4 & 862 \\
GeoRT & \no & 12.8 & 18.1 & 0.5 & 0.7 & 14.6 & 15.3 & 69.0 & 43.7 & 20.6 & \textbf{4{,}556} \\
TopoRetarget & \yes & 11.2 & 29.6 & 5.1 & 19.2 & 33.4 & \textbf{1.9} & \textbf{0.8} & \textbf{0.1} & 9.3 & 16 \\
\midrule
\multicolumn{12}{l}{\textit{OakInk2 (32 hand clips, 6{,}353 frames)}} \\
\rowcolor{emrrow} {\shortname} (HM) & \yes & 12.7 & 31.5 & \textbf{49.3} & \textbf{65.5} & \textbf{72.5} & 1.9 & 6.9 & 4.5 & 2.0 & 373 \\
\rowcolor{emrrow} {\shortname} (KP) & \yes & 10.9 & 32.3 & 18.7 & 62.4 & 51.6 & 1.1 & 2.5 & \textbf{0.0} & 1.4 & 1{,}282 \\
DexPilot & \no & 10.3 & 28.7 & 2.3 & 2.2 & 20.0 & 5.2 & 36.1 & 39.7 & 7.4 & 621 \\
AnyTeleop-K & \no & 10.1 & 28.3 & 2.7 & 2.6 & 12.3 & 5.2 & 35.3 & 10.2 & 6.1 & 864 \\
AnyTeleop-P & \no & 14.5 & 30.3 & 19.8 & 43.3 & 44.8 & 5.3 & 49.7 & 35.5 & 9.9 & 1{,}323 \\
GeoRT & \no & \textbf{9.6} & \textbf{22.2} & 2.3 & 2.8 & 13.5 & 5.5 & 41.3 & 62.5 & 6.8 & \textbf{4{,}577} \\
TopoRetarget & \yes & 11.3 & 28.4 & 11.8 & 32.0 & 39.0 & \textbf{0.8} & 4.7 & \textbf{0.0} & 3.6 & 32 \\
OmniRetarget & \yes & 11.4 & 30.1 & 16.6 & 54.9 & 44.2 & 0.9 & \textbf{2.2} & 35.1 & 2.2 & 6 \\
    \bottomrule
  \end{tabular}
\end{table}

\begin{table}[!htbp]
  \centering
  \caption{Single-hand dexterous retargeting on the \textbf{Unitree Dex5-1}: GRAB, right hand of ARCTIC, and
  single-hand OakInk2; layout follows \cref{tab:dex_sharpa}.}
  \label{tab:dex_single_dex5}
  \small
  \renewcommand{\arraystretch}{0.88}
  \setlength{\tabcolsep}{0.9pt}
  \begin{tabular}{@{}l c *{10}{C{1.25cm}}@{}}
    \toprule
    & & \multicolumn{2}{c}{Hand shape} & \multicolumn{3}{c}{Contact} & \multicolumn{3}{c}{Penetration} & Motion & \\
    \cmidrule(lr){3-4}\cmidrule(lr){5-7}\cmidrule(lr){8-10}\cmidrule(lr){11-11}
    Method & \hd{Contact}{aware} & \hd{$E_\text{dir}$}{(deg) $\downarrow$} & \hd{$E_\text{key}$}{(\%) $\downarrow$} &
      \hd{C@2/P3}{(\%) $\uparrow$} & \hd{C@5/P2}{(\%) $\uparrow$} & \hd{F1@5}{(\%) $\uparrow$} &
      \hd{Max pen.}{(mm) $\downarrow$} & \hd{Pen@2}{(\%) $\downarrow$} & \hd{Self@2}{(\%) $\downarrow$} &
      \hd{Joint acc.}{(rad/s$^2$)$\downarrow$} & \hd{FPS}{$\uparrow$} \\
    \midrule
\multicolumn{12}{l}{\textit{GRAB (100 hand clips, 28{,}129 frames)}} \\
\rowcolor{emrrow} {\shortname} (HM) & \yes & 14.7 & 37.0 & \textbf{27.6} & \textbf{52.2} & \textbf{66.1} & 2.6 & 9.1 & 6.5 & 2.8 & 278 \\
\rowcolor{emrrow} {\shortname} (KP) & \yes & 15.2 & 36.9 & 14.6 & 43.2 & 58.9 & 2.2 & 5.9 & 9.7 & 2.8 & 1{,}054 \\
DexPilot & \no & \textbf{11.1} & \textbf{31.2} & 10.9 & 18.0 & 52.7 & 12.4 & 70.7 & 61.0 & 21.1 & 416 \\
AnyTeleop-K & \no & 12.5 & 31.5 & 13.0 & 30.4 & 57.4 & 10.6 & 66.3 & 32.2 & 11.8 & 689 \\
AnyTeleop-P & \no & 19.1 & 39.8 & 10.8 & 22.8 & 53.8 & 13.8 & 66.6 & 17.0 & 14.6 & 911 \\
GeoRT & \no & 13.8 & 35.0 & 2.5 & 4.4 & 30.3 & 18.1 & 75.0 & 26.1 & 13.6 & \textbf{4{,}434} \\
TopoRetarget & \yes & 17.5 & 38.6 & 7.5 & 21.5 & 42.5 & \textbf{1.4} & \textbf{0.9} & \textbf{0.0} & 5.7 & 4 \\
OmniRetarget & \yes & 16.7 & 39.1 & 12.7 & 38.7 & 49.4 & 5.5 & 3.3 & 39.1 & 12.6 & 2 \\
\midrule
\multicolumn{12}{l}{\textit{ARCTIC, right hand (24 hand clips, 15{,}506 frames)}} \\
\rowcolor{emrrow} {\shortname} (HM) & \yes & 16.7 & 38.8 & \textbf{23.6} & \textbf{40.9} & \textbf{56.2} & 5.9 & 20.2 & 12.7 & 5.8 & 147 \\
\rowcolor{emrrow} {\shortname} (KP) & \yes & 16.2 & 38.4 & 8.9 & 31.2 & 44.8 & 5.3 & 5.9 & 15.5 & 4.4 & 947 \\
DexPilot & \no & \textbf{11.9} & \textbf{21.3} & 2.4 & 6.0 & 21.8 & 14.6 & 62.4 & 42.2 & 31.9 & 330 \\
AnyTeleop-K & \no & 13.5 & 22.0 & 2.8 & 9.5 & 24.2 & 12.4 & 60.4 & 39.4 & 15.9 & 490 \\
AnyTeleop-P & \no & 20.6 & 42.6 & 12.8 & 24.8 & 47.2 & 12.5 & 67.1 & 19.9 & 20.3 & 898 \\
GeoRT & \no & 17.9 & 33.9 & 1.3 & 2.8 & 16.8 & 17.4 & 79.8 & 25.1 & 24.1 & \textbf{4{,}538} \\
TopoRetarget & \yes & 17.2 & 40.2 & 4.6 & 18.3 & 32.1 & \textbf{2.1} & \textbf{0.7} & \textbf{0.0} & 8.5 & 5 \\
\midrule
\multicolumn{12}{l}{\textit{OakInk2 (32 hand clips, 6{,}353 frames)}} \\
\rowcolor{emrrow} {\shortname} (HM) & \yes & 13.6 & 33.8 & \textbf{47.8} & \textbf{66.8} & \textbf{72.0} & 2.0 & 6.2 & 2.0 & 2.1 & 327 \\
\rowcolor{emrrow} {\shortname} (KP) & \yes & 12.8 & 35.9 & 22.3 & 56.6 & 58.3 & 1.8 & 4.2 & 1.0 & 2.1 & 1{,}342 \\
DexPilot & \no & \textbf{10.8} & 31.9 & 20.5 & 30.6 & 51.1 & 5.4 & 62.1 & 50.6 & 8.0 & 607 \\
AnyTeleop-K & \no & 11.8 & \textbf{31.5} & 13.8 & 42.1 & 54.0 & 5.0 & 51.2 & 13.9 & 8.1 & 1{,}002 \\
AnyTeleop-P & \no & 17.5 & 37.0 & 23.1 & 37.0 & 52.6 & 6.0 & 57.5 & 21.9 & 9.5 & 1{,}450 \\
GeoRT & \no & 13.0 & 34.7 & 2.3 & 3.3 & 21.3 & 6.9 & 75.3 & 41.0 & 6.5 & \textbf{4{,}457} \\
TopoRetarget & \yes & 14.8 & 36.3 & 11.1 & 27.7 & 41.7 & \textbf{0.9} & 8.1 & \textbf{0.0} & 3.7 & 6 \\
OmniRetarget & \yes & 15.8 & 37.7 & 21.4 & 54.9 & 51.7 & 1.0 & \textbf{2.3} & 33.4 & 3.4 & 6 \\
    \bottomrule
  \end{tabular}
\end{table}

\begin{table}[!htbp]
  \centering
  \caption{Supplementary dexterous metrics on the \textbf{SHARPA Wave} across all six single-hand and bimanual sets.}
  \label{tab:dex_supp_sharpa}
  \small
  \renewcommand{\arraystretch}{0.86}
  \setlength{\tabcolsep}{3pt}
  \begin{tabular}{@{}l *{6}{C{1.9cm}}@{}}
    \toprule
    & \multicolumn{2}{c}{Hand shape} & \multicolumn{3}{c}{Wrist} & Penetration \\
    \cmidrule(lr){2-3}\cmidrule(lr){4-6}\cmidrule(lr){7-7}
    Method & \hd{$E_\text{dist}$}{(mm) $\downarrow$} & \hd{Motion pres.}{(cos) $\uparrow$} &
      \hd{Rotation}{(deg) $\downarrow$} & \hd{Position}{(mm) $\downarrow$} & \hd{Ang.\ acc.}{(rad/s$^2$)$\downarrow$} &
      \hd{Hand overlap}{(\%) $\downarrow$} \\
    \midrule
\multicolumn{7}{l}{\textit{GRAB (100 hand clips, 28{,}129 frames)}} \\
\rowcolor{emrrow} {\shortname} (HM) & 8.5 & 0.48 & 7.8 & 28.1 & \textbf{12.5} & \na \\
\rowcolor{emrrow} {\shortname} (KP) & 7.0 & 0.52 & 7.7 & 25.2 & 13.9 & \na \\
CARD & 11.4 & 0.30 & 10.4 & 44.1 & 15.5 & \na \\
DexPilot & 18.1 & 0.95 & 6.8 & \textbf{10.6} & 16.3 & \na \\
AnyTeleop-K & 19.4 & 0.93 & 6.8 & \textbf{10.6} & 16.3 & \na \\
AnyTeleop-P & 5.5 & 0.33 & 15.8 & 25.7 & 64.3 & \na \\
GeoRT & \textbf{5.0} & \textbf{0.98} & 6.8 & \textbf{10.6} & 16.3 & \na \\
TopoRetarget & 10.7 & 0.66 & \textbf{6.0} & 22.1 & 17.7 & \na \\
OmniRetarget & 8.0 & 0.46 & 11.0 & 23.4 & 55.3 & \na \\
\midrule
\multicolumn{7}{l}{\textit{GRAB, bimanual (89 sequences, 27{,}804 frames)}} \\
\rowcolor{emrrow} {\shortname} (HM) & 8.4 & 0.51 & 7.7 & 24.6 & \textbf{11.3} & \textbf{1.0} \\
\rowcolor{emrrow} {\shortname} (KP) & 6.7 & 0.57 & 7.7 & 22.4 & 12.6 & 1.6 \\
DexPilot & 19.3 & 0.94 & 6.5 & \textbf{10.3} & 14.7 & 11.3 \\
AnyTeleop-K & 20.3 & 0.93 & 6.5 & \textbf{10.3} & 14.7 & 10.2 \\
AnyTeleop-P & 5.2 & 0.35 & 16.9 & 25.0 & 60.6 & 1.7 \\
GeoRT & \textbf{5.1} & \textbf{0.98} & 6.5 & \textbf{10.3} & 14.7 & 8.3 \\
TopoRetarget & 11.4 & 0.70 & \textbf{6.3} & 20.1 & 15.7 & 2.6 \\
OmniRetarget & 7.0 & 0.52 & 10.9 & 21.8 & 22.2 & 2.2 \\
\midrule
\multicolumn{7}{l}{\textit{ARCTIC, right hand (24 hand clips, 15{,}506 frames)}} \\
\rowcolor{emrrow} {\shortname} (HM) & 8.6 & 0.48 & 9.5 & 30.2 & \textbf{12.6} & \na \\
\rowcolor{emrrow} {\shortname} (KP) & 8.8 & 0.56 & 8.8 & 27.9 & 19.8 & \na \\
DexPilot & 19.7 & 0.92 & 7.7 & \textbf{20.2} & 26.7 & \na \\
AnyTeleop-K & 19.3 & 0.91 & 7.7 & \textbf{20.2} & 26.7 & \na \\
AnyTeleop-P & \textbf{7.3} & 0.46 & 16.4 & 28.2 & 78.3 & \na \\
GeoRT & \textbf{7.3} & \textbf{0.94} & 7.7 & \textbf{20.2} & 26.7 & \na \\
TopoRetarget & 12.5 & 0.69 & \textbf{7.1} & 25.7 & 26.3 & \na \\
\midrule
\multicolumn{7}{l}{\textit{ARCTIC, bimanual (24 sequences, 15{,}506 frames)}} \\
\rowcolor{emrrow} {\shortname} (HM) & 8.9 & 0.48 & 8.8 & 30.1 & \textbf{11.9} & \textbf{2.1} \\
\rowcolor{emrrow} {\shortname} (KP) & 8.7 & 0.57 & 8.5 & 27.5 & 17.8 & 3.9 \\
DexPilot & 21.2 & 0.92 & 8.6 & \textbf{18.6} & 24.3 & 9.8 \\
AnyTeleop-K & 21.1 & 0.91 & 8.6 & \textbf{18.6} & 24.3 & 10.5 \\
AnyTeleop-P & \textbf{7.1} & 0.45 & 16.5 & 28.4 & 74.4 & 3.7 \\
GeoRT & 7.5 & \textbf{0.94} & 8.6 & \textbf{18.6} & 24.3 & 8.4 \\
TopoRetarget & 13.1 & 0.69 & \textbf{6.8} & 25.5 & 25.5 & 5.1 \\
\midrule
\multicolumn{7}{l}{\textit{OakInk2 (32 hand clips, 6{,}353 frames)}} \\
\rowcolor{emrrow} {\shortname} (HM) & 7.7 & 0.52 & 6.1 & 27.6 & 7.2 & \na \\
\rowcolor{emrrow} {\shortname} (KP) & 6.5 & 0.64 & 6.2 & 24.2 & \textbf{5.4} & \na \\
DexPilot & 16.2 & 0.96 & 8.8 & \textbf{9.3} & 8.2 & \na \\
AnyTeleop-K & 15.3 & 0.96 & 8.8 & \textbf{9.3} & 8.2 & \na \\
AnyTeleop-P & 7.2 & 0.44 & 13.5 & 24.0 & 33.4 & \na \\
GeoRT & 7.0 & \textbf{0.97} & 8.8 & \textbf{9.3} & 8.2 & \na \\
TopoRetarget & 12.9 & 0.72 & \textbf{5.3} & 21.4 & 8.6 & \na \\
OmniRetarget & \textbf{6.3} & 0.68 & 7.7 & 18.2 & 10.5 & \na \\
\midrule
\multicolumn{7}{l}{\textit{OakInk2, bimanual (8 sequences, 1{,}582 frames)}} \\
\rowcolor{emrrow} {\shortname} (HM) & 7.8 & 0.50 & 6.2 & 27.1 & \textbf{5.0} & \textbf{17.9} \\
\rowcolor{emrrow} {\shortname} (KP) & 6.6 & 0.59 & \textbf{5.8} & 23.5 & 6.7 & 22.0 \\
DexPilot & 20.4 & 0.96 & 8.8 & \textbf{10.0} & 9.5 & 31.5 \\
AnyTeleop-K & 19.5 & 0.96 & 8.8 & \textbf{10.0} & 9.5 & 35.8 \\
AnyTeleop-P & 8.0 & 0.40 & 16.9 & 23.9 & 41.6 & 24.4 \\
GeoRT & \textbf{5.6} & \textbf{0.97} & 8.8 & \textbf{10.0} & 9.5 & 26.9 \\
TopoRetarget & 12.4 & 0.74 & \textbf{5.8} & 22.4 & 12.6 & 22.8 \\
OmniRetarget & 6.6 & 0.58 & 7.9 & 18.5 & 11.7 & 22.8 \\
    \bottomrule
  \end{tabular}
\end{table}

\begin{table}[!htbp]
  \centering
  \caption{Supplementary dexterous metrics on the \textbf{Unitree Dex5-1} across all six single-hand and bimanual sets.}
  \label{tab:dex_supp_dex5}
  \small
  \renewcommand{\arraystretch}{0.86}
  \setlength{\tabcolsep}{3pt}
  \begin{tabular}{@{}l *{6}{C{1.9cm}}@{}}
    \toprule
    & \multicolumn{2}{c}{Hand shape} & \multicolumn{3}{c}{Wrist} & Penetration \\
    \cmidrule(lr){2-3}\cmidrule(lr){4-6}\cmidrule(lr){7-7}
    Method & \hd{$E_\text{dist}$}{(mm) $\downarrow$} & \hd{Motion pres.}{(cos) $\uparrow$} &
      \hd{Rotation}{(deg) $\downarrow$} & \hd{Position}{(mm) $\downarrow$} & \hd{Ang.\ acc.}{(rad/s$^2$)$\downarrow$} &
      \hd{Hand overlap}{(\%) $\downarrow$} \\
    \midrule
\multicolumn{7}{l}{\textit{GRAB (100 hand clips, 28{,}129 frames)}} \\
\rowcolor{emrrow} {\shortname} (HM) & 10.7 & 0.41 & 13.3 & 14.5 & \textbf{13.3} & \na \\
\rowcolor{emrrow} {\shortname} (KP) & 10.9 & 0.45 & 12.9 & 13.0 & 13.8 & \na \\
DexPilot & \textbf{5.0} & 0.87 & \textbf{12.2} & 4.2 & 16.3 & \na \\
AnyTeleop-K & 5.7 & 0.85 & \textbf{12.2} & 4.2 & 16.3 & \na \\
AnyTeleop-P & 7.0 & 0.29 & 32.2 & 17.9 & 72.9 & \na \\
GeoRT & 9.6 & \textbf{0.97} & \textbf{12.2} & \textbf{4.0} & 16.3 & \na \\
TopoRetarget & 18.0 & 0.62 & 17.0 & 16.2 & 18.3 & \na \\
OmniRetarget & 11.9 & 0.40 & 19.6 & 13.3 & 46.6 & \na \\
\midrule
\multicolumn{7}{l}{\textit{GRAB, bimanual (89 sequences, 27{,}804 frames)}} \\
\rowcolor{emrrow} {\shortname} (HM) & 10.1 & 0.45 & 12.3 & 14.4 & \textbf{12.1} & \textbf{1.1} \\
\rowcolor{emrrow} {\shortname} (KP) & 9.2 & 0.50 & 12.0 & 13.2 & 12.7 & 2.6 \\
DexPilot & \textbf{4.6} & 0.87 & \textbf{11.8} & 4.4 & 14.7 & 2.2 \\
AnyTeleop-K & 5.2 & 0.86 & \textbf{11.8} & 4.4 & 14.7 & 2.6 \\
AnyTeleop-P & 6.6 & 0.30 & 30.0 & 17.4 & 66.9 & 2.6 \\
GeoRT & 10.2 & \textbf{0.96} & \textbf{11.8} & \textbf{4.3} & 14.7 & 2.5 \\
TopoRetarget & 17.3 & 0.63 & 15.2 & 16.3 & 16.8 & 3.2 \\
OmniRetarget & 10.5 & 0.45 & 18.8 & 12.4 & 20.8 & 3.5 \\
\midrule
\multicolumn{7}{l}{\textit{ARCTIC, right hand (24 hand clips, 15{,}506 frames)}} \\
\rowcolor{emrrow} {\shortname} (HM) & 10.6 & 0.44 & 13.6 & 18.6 & \textbf{13.6} & \na \\
\rowcolor{emrrow} {\shortname} (KP) & 10.5 & 0.51 & \textbf{12.8} & 18.0 & 19.7 & \na \\
DexPilot & 7.0 & 0.82 & 13.0 & 7.9 & 26.7 & \na \\
AnyTeleop-K & \textbf{6.6} & 0.80 & 13.0 & 7.9 & 26.7 & \na \\
AnyTeleop-P & 9.3 & 0.35 & 32.5 & 21.1 & 80.9 & \na \\
GeoRT & 12.8 & \textbf{0.92} & 13.0 & \textbf{7.7} & 26.7 & \na \\
TopoRetarget & 18.7 & 0.62 & 16.3 & 20.3 & 28.2 & \na \\
\midrule
\multicolumn{7}{l}{\textit{ARCTIC, bimanual (24 sequences, 15{,}506 frames)}} \\
\rowcolor{emrrow} {\shortname} (HM) & 11.5 & 0.45 & 13.8 & 18.1 & \textbf{13.0} & \textbf{3.6} \\
\rowcolor{emrrow} {\shortname} (KP) & 10.7 & 0.52 & \textbf{13.0} & 17.8 & 18.7 & 4.2 \\
DexPilot & 7.0 & 0.82 & 13.9 & 6.8 & 24.3 & 5.4 \\
AnyTeleop-K & \textbf{6.6} & 0.81 & 13.9 & 6.8 & 24.3 & 5.9 \\
AnyTeleop-P & 9.1 & 0.35 & 32.6 & 21.3 & 75.3 & 4.5 \\
GeoRT & 13.1 & \textbf{0.91} & 13.9 & \textbf{6.6} & 24.3 & 5.6 \\
TopoRetarget & 18.6 & 0.63 & 18.1 & 20.3 & 26.9 & 5.9 \\
\midrule
\multicolumn{7}{l}{\textit{OakInk2 (32 hand clips, 6{,}353 frames)}} \\
\rowcolor{emrrow} {\shortname} (HM) & 7.9 & 0.53 & 12.2 & 16.5 & 7.7 & \na \\
\rowcolor{emrrow} {\shortname} (KP) & 9.6 & 0.58 & \textbf{11.9} & 12.8 & \textbf{5.7} & \na \\
DexPilot & 5.0 & 0.90 & 14.1 & 5.6 & 8.2 & \na \\
AnyTeleop-K & \textbf{3.6} & 0.90 & 14.1 & 5.6 & 8.2 & \na \\
AnyTeleop-P & 7.1 & 0.37 & 27.0 & 17.9 & 35.8 & \na \\
GeoRT & 12.9 & \textbf{0.96} & 14.1 & \textbf{5.4} & 8.2 & \na \\
TopoRetarget & 18.2 & 0.69 & 14.8 & 17.8 & 11.0 & \na \\
OmniRetarget & 10.4 & 0.62 & 17.3 & 11.9 & 11.5 & \na \\
\midrule
\multicolumn{7}{l}{\textit{OakInk2, bimanual (8 sequences, 1{,}582 frames)}} \\
\rowcolor{emrrow} {\shortname} (HM) & 10.7 & 0.49 & 11.6 & 15.5 & \textbf{6.0} & \textbf{3.7} \\
\rowcolor{emrrow} {\shortname} (KP) & 8.7 & 0.55 & \textbf{11.5} & 14.1 & 7.6 & 22.3 \\
DexPilot & 3.6 & 0.90 & 14.1 & 5.1 & 9.5 & 22.4 \\
AnyTeleop-K & \textbf{3.1} & 0.90 & 14.1 & 5.1 & 9.5 & 22.5 \\
AnyTeleop-P & 8.2 & 0.33 & 28.0 & 19.1 & 48.4 & 22.7 \\
GeoRT & 12.6 & \textbf{0.94} & 14.1 & \textbf{4.8} & 9.5 & 22.6 \\
TopoRetarget & 17.3 & 0.69 & 15.8 & 18.6 & 13.8 & 19.6 \\
OmniRetarget & 9.4 & 0.56 & 18.1 & 12.4 & 12.6 & 22.7 \\
    \bottomrule
  \end{tabular}
\end{table}

\FloatBarrier
\subsection{Whole-Body Human-Object Interaction}
\label{app:hoi_ablation_more}
\Cref{tab:hoi_grab21,tab:hoi_grab11} separate the 32 GRAB clips of \cref{tab:hoi} into the 21 strictly unseen clips
(4{,}738 frames, zero overlap with tuning) and the 11 clips of the main tuning subset (2{,}556 frames); the ranking of
\cref{tab:hoi} holds on both. \Cref{tab:hoi_unseen} goes further from the tuning data: one clip from each of the GRAB
subjects s2--s10 (tasks of the 32 GRAB s1 clips), one from each of the ARCTIC subjects s04--s10, and five HUMOTO
\citep{humoto} clips, none of whose clips, subjects, or (for HUMOTO) objects were used for tuning (G1 + SHARPA Wave,
default clip windows). Contact on unseen GRAB and ARCTIC clips equals or exceeds that of the tuning clips, and the
deepest penetration (6.6\,mm) is shallower than on the tuning clips (12.6\,mm). HUMOTO clips, which walk while carrying,
have more frames beyond 2\,mm (26.2\%), rougher body motion, and the 9.0\,mm self-penetration of one clip; body motion
is also rougher on the short unseen GRAB clips.
\Cref{tab:hoi_variants} evaluates three alternative baseline settings: custom HOI-Retarget finger weights still leave
68.1\% Pen@2, specification-derived RoboKit hand axes cut acceleration from 76 to 14.1\,rad/s$^2$ but leave 70.6\%
Pen@2, and fixing the object to the human path in OTRetarget raises worst-case penetration to 29.7\,mm; none reaches the
contact and penetration balance of EMR.

\begin{table}[!htbp]
  \centering
  \caption{Auxiliary baseline configuration variants on the 11 GRAB clips (G1 + SHARPA Wave); columns follow
  \cref{tab:hoi} (the variants were not timed).}
  \label{tab:hoi_variants}
  \providecommand{\hh}[1]{\makecell{\footnotesize #1}}
  \footnotesize
  \renewcommand{\arraystretch}{0.86}
  \setlength{\tabcolsep}{2.6pt}
  \begin{tabular}{@{}l *{8}{c}@{}}
    \toprule
     & \multicolumn{2}{c}{Hand contact} & \multicolumn{2}{c}{Hand penetration} & \multicolumn{3}{c}{Body pose and motion} & Object \\
    \cmidrule(lr){2-3}\cmidrule(lr){4-5}\cmidrule(lr){6-8}\cmidrule(lr){9-9}
    Variant &
      \hh{C@2/P3\\(\%) $\uparrow$} &
      \hh{C@5/P2\\(\%) $\uparrow$} &
      \hh{Pen@2\\(\%) $\downarrow$} &
      \hh{Max pen.\\(mm) $\downarrow$} &
      \hh{Self pen.\\(mm) $\downarrow$} &
      \hh{Joint acc.\\(rad/s$^2$)\\$\downarrow$} &
      \hh{Limb dir.\\(deg) $\downarrow$} &
      \hh{Obj.\ drift\\(mm) $\downarrow$} \\
    \midrule
    HOI-Retarget, our weights & 17.8 & 26.9 & 68.1 & 28.4 & 48.6 & 2.32 & 10.5 & 75 \\
    RoboKit, spec.\ axes & 4.5 & 11.2 & 70.6 & 25.9 & 60.2 & 14.12 & 13.0 & 67 \\
    OTRetarget, fixed object & 14.0 & 30.1 & 26.8 & 29.7 & 4.3 & 51.18 & 14.3 & 334 \\
    \bottomrule
  \end{tabular}
\end{table}

\Cref{tab:hoi_ablation_more} summarizes seven additional ablations on the 17-clip main set (G1 + SHARPA Wave) beyond
\cref{tab:hoi_ablation}, revealing three consistent patterns:
\begin{itemize}
  \item \emph{Hand solver and coupling:} switching floating hands from KP to the hand-mesh (\emph{surface}) mode raises
        Contact@5/P2 to 51.5\%, but nearly quadruples Pen@2 frames (3.7\% $\to$ 13.7\%) and lowers speed from 100 to
        72\,FPS on the GRAB timing clips (G1 + SHARPA Wave, shared protocol), confirming KP as the default. Solving body and hands independently leaves the hands off the object
        (0\% contact) with 1{,}019 frames beyond 5\,mm.
  \item \emph{Object placement terms:} omitting body-relative object placement (\cref{eq:objplace}) raises hand
        penetration on the phone to 5.0\,mm and drops contact reach to 44\% on ``spheresmall\_lift'', while
        omitting the fitted head raises penetration on the phone to 6.2\,mm and drops the glasses lower on the face
        (\cref{fig:hoi_ablation_new}).
  \item \emph{Posture regularizers:} removing the coordination rows, held-arm weighting, or trunk orientation rows leaves
        contact and penetration nearly unchanged, showing that these terms govern posture fidelity rather than
        feasibility. Without coordination rows (defined in \cref{app:hoi_components}), foot position error more than
        doubles and upper-arm error increases; without held-arm weighting, arm alignment relaxes; and without trunk
        rows, palm targets twist the waist (median chest error rising from 0.4--0.6$^\circ$ to 2.3--4.1$^\circ$ for a
        1.5$^\circ$ upper-arm trade-off) and raise hand overlap on the ketchup clip from 4.5 to 7.3\,mm.
\end{itemize}

\Cref{fig:hoi_time} converts the shared-protocol FPS of \cref{tab:hoi} into estimated single-thread solve time across
the 32 GRAB clips and four robot configurations (3.8\,min for EMR versus 38.8\,min for HOI-Retarget and 3.9--15.9\,h for
RoboKit, OTRetarget, and OmniRetarget). On the 11 GRAB clips, EMR runs at 120--141\,FPS under the shared protocol,
8.4--317$\times$ faster than the baselines (0.4--14.8\,FPS). In the stage profile of \cref{tab:hoi_speed} (a separate profiling run, 16.9\,ms/frame
excluding warm-cache JIT; \cref{app:hoi_setup}), uncompiled Python object-and-head placement takes half of total runtime (16.0\,ms/frame on
the four head clips versus 1.7\,ms/frame on the other seven), while compiled floating-hand solves and
trajectory smoothing take 2.2 and 2.1\,ms/frame.

\begin{table}[!htbp]
  \centering
  \caption{Whole-body HOI on the 21 unseen GRAB clips outside the main set (4{,}738 frames), matching the layout of
  \cref{tab:hoi}. OmniRetarget solves 14 and 15 of the 21 clips on the two H2 configurations; OTRetarget solves 20 of
  21.}
  \label{tab:hoi_grab21}
  \providecommand{\hh}[1]{\makecell{\footnotesize #1}}
  \footnotesize
  \renewcommand{\arraystretch}{0.84}
  \setlength{\tabcolsep}{2.6pt}
  \begin{tabular}{@{}l *{9}{c}@{}}
    \toprule
     & \multicolumn{2}{c}{Hand contact} & \multicolumn{2}{c}{Hand penetration} & \multicolumn{3}{c}{Body pose and motion} & Object & Speed \\
    \cmidrule(lr){2-3}\cmidrule(lr){4-5}\cmidrule(lr){6-8}\cmidrule(lr){9-9}\cmidrule(lr){10-10}
    Method &
      \hh{C@2/P3\\(\%) $\uparrow$} &
      \hh{C@5/P2\\(\%) $\uparrow$} &
      \hh{Pen@2\\(\%) $\downarrow$} &
      \hh{Max pen.\\(mm) $\downarrow$} &
      \hh{Self pen.\\(mm) $\downarrow$} &
      \hh{Joint acc.\\(rad/s$^2$)\\$\downarrow$} &
      \hh{Limb dir.\\(deg) $\downarrow$} &
      \hh{Obj.\ drift\\(mm) $\downarrow$} &
      \hh{FPS\\$\uparrow$} \\
    \midrule
        \multicolumn{10}{@{}l}{\textit{G1 + SHARPA Wave}} \\
    HOI-Retarget & 17.1 & 24.8 & 72.7 & 36.3 & 52.1 & 2.27 & 10.8 & 79 & 14.8 \\
    OmniRetarget & 0.0 & 0.0 & 0.0 & 0.0 & 43.6 & 6.02 & 8.9 & 206 & 0.6 \\
    RoboKit & 11.2 & 14.2 & 73.7 & 36.2 & 66.3 & 74.35 & 12.9 & 65 & 2.2 \\
    OTRetarget (unofficial) & \textbf{22.3} & 42.3 & 20.5 & \textbf{7.0} & 7.1 & 27.23 & 10.8 & 239 & 0.9 \\
    \rowcolor{emrrow} EMR & 15.2 & \textbf{48.5} & \textbf{4.9} & 11.0 & \textbf{1.3} & 1.65 & \textbf{6.4} & \textbf{53} & \textbf{124} \\
    \midrule
    \multicolumn{10}{@{}l}{\textit{G1 + Unitree Dex5-1}} \\
    HOI-Retarget & 10.7 & 13.3 & 79.1 & 31.7 & 51.9 & 2.32 & 11.1 & 80 & 13.9 \\
    OmniRetarget & 0.0 & 0.0 & 0.0 & 0.0 & 36.2 & 6.08 & 9.0 & 206 & 0.4 \\
    RoboKit & 6.2 & 8.4 & 76.0 & 23.1 & 63.9 & 16.67 & 13.6 & 73 & 1.9 \\
    OTRetarget (unofficial) & \textbf{15.3} & 38.3 & 13.4 & \textbf{7.9} & 8.5 & 25.19 & 10.7 & 232 & 0.9 \\
    \rowcolor{emrrow} EMR & 15.1 & \textbf{40.9} & \textbf{5.3} & 11.1 & \textbf{0.0} & 1.68 & \textbf{8.0} & \textbf{54} & \textbf{120} \\
    \midrule
    \multicolumn{10}{@{}l}{\textit{H2 + SHARPA Wave}} \\
    HOI-Retarget & 17.6 & 30.2 & 60.3 & 21.0 & 62.9 & 2.13 & 12.1 & \textbf{56} & 13.2 \\
    OmniRetarget (14 of 21 solved) & 0.7 & 3.2 & 0.8 & 4.7 & 0.0 & 6.78 & 7.5 & 148 & 0.6 \\
    RoboKit & 10.5 & 13.4 & 74.4 & 36.6 & 72.1 & 77.29 & 13.8 & 93 & 2.5 \\
    OTRetarget (unofficial) & \textbf{23.8} & 44.1 & 34.1 & \textbf{9.8} & 1.8 & 6.47 & 12.4 & 102 & 0.9 \\
    \rowcolor{emrrow} EMR & 15.0 & \textbf{47.9} & \textbf{7.6} & 27.6 & \textbf{0.0} & 1.84 & \textbf{5.5} & 68 & \textbf{130} \\
    \midrule
    \multicolumn{10}{@{}l}{\textit{H2 + Unitree Dex5-1}} \\
    HOI-Retarget & 16.3 & 25.4 & 71.4 & 22.5 & 63.8 & 2.52 & 12.4 & \textbf{56} & 9.6 \\
    OmniRetarget (15 of 21 solved) & 0.4 & 2.1 & 0.0 & 1.7 & 13.0 & 6.50 & 7.0 & 145 & 0.4 \\
    RoboKit & 6.3 & 8.4 & 76.7 & 21.5 & 68.0 & 18.39 & 14.1 & 94 & 1.9 \\
    OTRetarget (unofficial) & \textbf{16.6} & \textbf{39.9} & 10.9 & \textbf{9.8} & \textbf{0.0} & 7.24 & 12.6 & 95 & 0.9 \\
    \rowcolor{emrrow} EMR & 13.7 & 39.8 & \textbf{7.4} & 22.5 & \textbf{0.0} & 1.84 & \textbf{6.1} & 69 & \textbf{141} \\
    \bottomrule
  \end{tabular}
\end{table}

\begin{table}[!htbp]
  \centering
  \caption{Whole-body HOI on the 11 GRAB clips of the main set (2{,}556 frames), matching the layout of \cref{tab:hoi}.
  OmniRetarget solves 6 and 5 of the 11 clips on the two H2 configurations.}
  \label{tab:hoi_grab11}
  \footnotesize
  \renewcommand{\arraystretch}{0.84}
  \setlength{\tabcolsep}{2.6pt}
  \begin{tabular}{@{}l *{9}{c}@{}}
    \toprule
     & \multicolumn{2}{c}{Hand contact} & \multicolumn{2}{c}{Hand penetration} & \multicolumn{3}{c}{Body pose and motion} & Object & Speed \\
    \cmidrule(lr){2-3}\cmidrule(lr){4-5}\cmidrule(lr){6-8}\cmidrule(lr){9-9}\cmidrule(lr){10-10}
    Method &
      \hh{C@2/P3\\(\%) $\uparrow$} &
      \hh{C@5/P2\\(\%) $\uparrow$} &
      \hh{Pen@2\\(\%) $\downarrow$} &
      \hh{Max pen.\\(mm) $\downarrow$} &
      \hh{Self pen.\\(mm) $\downarrow$} &
      \hh{Joint acc.\\(rad/s$^2$)\\$\downarrow$} &
      \hh{Limb dir.\\(deg) $\downarrow$} &
      \hh{Obj.\ drift\\(mm) $\downarrow$} &
      \hh{FPS\\$\uparrow$} \\
    \midrule
        \multicolumn{10}{@{}l}{\textit{G1 + SHARPA Wave}} \\
    HOI-Retarget & 12.6 & 22.8 & 76.7 & 30.8 & 47.8 & 2.43 & 11.0 & 76 & 14.8 \\
    OmniRetarget & 0.0 & 0.0 & 0.0 & 0.0 & 49.4 & 6.11 & 8.4 & 189 & 0.6 \\
    RoboKit & 4.9 & 9.6 & 70.8 & 26.4 & 65.6 & 78.22 & 13.2 & 68 & 2.2 \\
    OTRetarget (unofficial) & \textbf{19.6} & 42.0 & 27.6 & \textbf{3.7} & 8.1 & 34.86 & 11.6 & 215 & 0.9 \\
    \rowcolor{emrrow} EMR & 18.7 & \textbf{49.0} & \textbf{3.8} & 12.5 & \textbf{0.0} & 1.74 & \textbf{6.5} & \textbf{49} & \textbf{124} \\
    \midrule
    \multicolumn{10}{@{}l}{\textit{G1 + Unitree Dex5-1}} \\
    HOI-Retarget & 5.5 & 11.9 & 79.1 & 28.3 & 58.7 & 2.47 & 11.4 & 77 & 13.9 \\
    OmniRetarget & 0.0 & 0.0 & 0.0 & 0.0 & 63.4 & 6.20 & 8.7 & 189 & 0.4 \\
    RoboKit & 2.9 & 7.1 & 74.9 & 22.7 & 61.3 & 18.67 & 14.7 & 77 & 1.9 \\
    OTRetarget (unofficial) & 15.8 & 37.9 & 16.4 & \textbf{4.8} & 10.0 & 33.57 & 11.3 & 217 & 0.9 \\
    \rowcolor{emrrow} EMR & \textbf{16.4} & \textbf{44.6} & \textbf{6.7} & 10.5 & \textbf{0.0} & 1.76 & \textbf{8.1} & \textbf{51} & \textbf{120} \\
    \midrule
    \multicolumn{10}{@{}l}{\textit{H2 + SHARPA Wave}} \\
    HOI-Retarget & 13.2 & 26.5 & 68.8 & 23.4 & 18.1 & 2.27 & 12.2 & \textbf{61} & 13.2 \\
    OmniRetarget (6 of 11 solved) & 2.7 & 7.9 & 0.0 & 1.3 & 0.0 & 5.96 & 7.0 & 134 & 0.6 \\
    RoboKit & 4.7 & 9.2 & 72.1 & 26.4 & 52.7 & 81.95 & 14.5 & 94 & 2.5 \\
    OTRetarget (unofficial) & \textbf{22.3} & 40.8 & 37.0 & \textbf{4.2} & 6.7 & 8.80 & 12.3 & 99 & 0.9 \\
    \rowcolor{emrrow} EMR & 19.3 & \textbf{48.6} & \textbf{3.7} & 15.1 & \textbf{0.0} & 1.90 & \textbf{5.7} & \textbf{61} & \textbf{130} \\
    \midrule
    \multicolumn{10}{@{}l}{\textit{H2 + Unitree Dex5-1}} \\
    HOI-Retarget & 14.4 & 22.0 & 73.9 & 23.8 & 26.9 & 2.27 & 12.7 & \textbf{60} & 9.6 \\
    OmniRetarget (5 of 11 solved) & 1.9 & 6.2 & 0.0 & 1.3 & 0.0 & 5.68 & 7.1 & 133 & 0.4 \\
    RoboKit & 2.9 & 7.2 & 75.3 & 27.4 & 36.6 & 19.84 & 15.3 & 93 & 1.9 \\
    OTRetarget (unofficial) & 16.1 & 39.4 & 18.9 & \textbf{8.4} & 15.2 & 11.04 & 12.5 & 95 & 0.9 \\
    \rowcolor{emrrow} EMR & \textbf{16.5} & \textbf{44.0} & \textbf{7.1} & 15.1 & \textbf{0.0} & 1.90 & \textbf{6.1} & 64 & \textbf{141} \\
    \bottomrule
  \end{tabular}
\end{table}

\begin{table}[!htbp]
  \centering
  \caption{EMR on tuning (seen) and unseen clips, G1 + SHARPA Wave, unchanged settings. Unseen: one clip from each of
  the GRAB subjects s2--s10 and ARCTIC subjects s04--s10, and five HUMOTO clips \citep{humoto}. Contact is pooled
  over anchor frames; maxima are the worst clip; the rest are clip means.}
  \label{tab:hoi_unseen}
  \footnotesize
  \renewcommand{\arraystretch}{0.92}
  \setlength{\tabcolsep}{4pt}
  \begin{tabular}{@{}l ccc cccc@{}}
    \toprule
     & \multicolumn{3}{c}{Seen (tuning clips)} & \multicolumn{4}{c}{Unseen} \\
    \cmidrule(lr){2-4}\cmidrule(lr){5-8}
    Metric & GRAB & ARCTIC & All & GRAB & ARCTIC & HUMOTO & All \\
    \midrule
    Clips (frames) & 11 (2{,}556) & 6 (3{,}876) & 17 (6{,}432) & 9 (1{,}253) & 7 (5{,}073) & 5 (1{,}706) & 21 (8{,}032) \\
    C@2/P3 (\%) $\uparrow$ & 19.4 & 7.5 & 10.6 & 18.6 & 7.8 & 7.1 & 8.6 \\
    C@5/P2 (\%) $\uparrow$ & 48.7 & 30.8 & 35.5 & 51.4 & 34.6 & 25.1 & 33.8 \\
    Pen@2 (\%) $\downarrow$ & 4.0 & 3.2 & 3.7 & 6.4 & 1.4 & 26.2 & 9.4 \\
    Frames $>$5\,mm inside (\%) $\downarrow$ & 0.47 & 0.92 & 0.63 & 0.39 & 0.00 & 0.11 & 0.19 \\
    Max pen.\ (mm) $\downarrow$ & 12.6 & 10.3 & 12.6 & 6.6 & 4.7 & 6.3 & 6.6 \\
    Hand--hand overlap, max (mm) $\downarrow$ & 0.0 & 6.9 & 6.9 & 0.0 & 5.9 & 3.7 & 5.9 \\
    Body--object pen., max (mm) $\downarrow$ & 3.1 & 1.1 & 3.1 & 5.8 & 0.9 & 5.8 & 5.8 \\
    Self pen.\ (body, hand--body), max (mm) $\downarrow$ & 0.0 & 0.0 & 0.0 & 1.1 & 0.0 & 9.0 & 9.0 \\
    Joint acc.\ (rad/s$^2$) $\downarrow$ & 1.73 & 1.93 & 1.80 & 2.50 & 2.07 & 3.47 & 2.59 \\
    Joint acc.\ p99 (rad/s$^2$) $\downarrow$ & 7.0 & 7.8 & 7.3 & 10.8 & 8.4 & 14.1 & 10.8 \\
    Pelvis acc.\ (m/s$^2$) $\downarrow$ & 0.32 & 0.15 & 0.26 & 0.36 & 0.16 & 0.75 & 0.39 \\
    Finger acc.\ (rad/s$^2$) $\downarrow$ & 2.0 & 2.9 & 2.3 & 2.8 & 3.2 & 2.0 & 2.7 \\
    Limb dir.\ (deg) $\downarrow$ & 6.6 & 7.9 & 7.1 & 7.5 & 8.8 & 7.6 & 7.9 \\
    \bottomrule
  \end{tabular}
\end{table}

\begin{table}[!htbp]
  \centering
  \caption{Additional HOI ablations on the 17-clip main set (G1 + SHARPA Wave); columns follow \cref{tab:hoi_ablation}.
  The bottom row solves the body and the two hands as independent problems without coupling rows.}
  \label{tab:hoi_ablation_more}
  \providecommand{\hh}[1]{\makecell{\footnotesize #1}}
  \footnotesize
  \renewcommand{\arraystretch}{0.90}
  \setlength{\tabcolsep}{2.6pt}
  \begin{tabular}{@{}l *{9}{c}@{}}
    \toprule
     & \multicolumn{2}{c}{Hand contact} & \multicolumn{2}{c}{Hand penetration} & \multicolumn{3}{c}{Body pose and motion} & Object & Speed \\
    \cmidrule(lr){2-3}\cmidrule(lr){4-5}\cmidrule(lr){6-8}\cmidrule(lr){9-9}\cmidrule(lr){10-10}
    Variant &
      \hh{C@2/P3\\(\%) $\uparrow$} &
      \hh{C@5/P2\\(\%) $\uparrow$} &
      \hh{Pen@2\\(\%) $\downarrow$} &
      \hh{Pen@5\\(frames) $\downarrow$} &
      \hh{Joint acc.\\(rad/s$^2$)\\$\downarrow$} &
      \hh{Upper-arm\\dir. (deg)\\$\downarrow$} &
      \hh{Foot pos.\\(mm) $\downarrow$} &
      \hh{Head\\offset\\(mm)} &
      \hh{FPS\\$\uparrow$} \\
    \midrule
    \rowcolor{emrrow} EMR & 10.6 & 35.5 & 3.7 & 51 & 1.80 & 7.4 & 19.3 & 24 & 82 \\
    Surface hands & 32.8 & 51.5 & 13.7 & 155 & 1.81 & 8.2 & 19.3 & 27 & 49 \\
    No coordination rows & 10.3 & 35.1 & 3.0 & 48 & 1.79 & 11.6 & 46.4 & 26 & 87 \\
    No object on the body & 10.6 & 35.2 & 3.6 & 51 & 1.81 & 8.6 & 19.4 & 24 & 90 \\
    No fitted head & 10.6 & 35.6 & 3.6 & 53 & 1.75 & 7.4 & 19.1 & 24 & 94 \\
    No held-arm weight & 10.6 & 35.5 & 3.4 & 51 & 1.79 & 8.9 & 19.4 & 19 & 84 \\
    No trunk rows & 10.7 & 35.8 & 3.3 & 47 & 1.84 & 5.9 & 19.6 & 34 & 82 \\
    \midrule
    Independent body and hands & 0.0 & 0.0 & 22.0 & 1{,}019 & 3.69 & 17.7 & 13.3 & 14 & 83 \\
    \bottomrule
  \end{tabular}
\end{table}

\begin{table}[!htbp]
  \centering
  \begin{minipage}[t]{0.45\linewidth}
    \centering
    \vspace{0pt}
    \includegraphics{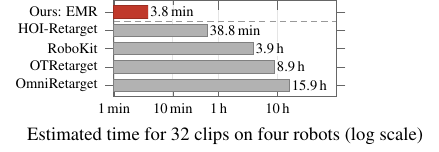}
    \captionsetup{hypcap=false}
    \captionof{figure}{Estimated single-thread solve time for 32 GRAB clips across four configurations (29{,}176 frames;
    \cref{tab:hoi,app:timing}); one-time costs excluded.}
    \label{fig:hoi_time}
  \end{minipage}\hfill
  \begin{minipage}[t]{0.52\linewidth}
    \centering
    \vspace{0pt}
    \caption{Per-frame EMR solve time by stage on the 11 GRAB clips (2{,}556 frames, G1 + SHARPA Wave, one thread),
    measured twice; excludes warm-cache JIT (8.4\,s), setup (6.2\,s), and loading (0.9\,s).}
    \label{tab:hoi_speed}
    \footnotesize
    \renewcommand{\arraystretch}{0.86}
    \setlength{\tabcolsep}{2.2pt}
    \begin{tabular}{@{}l c c@{}}
      \toprule
      Stage & Run 1 (ms) & Run 2 (ms) \\
      \midrule
      Scene and object placement & 0.10 & 0.10 \\
      Two floating hands & 2.16 & 2.17 \\
      Palm, body-object, head placement & 8.48 & 8.46 \\
      Body solve without palm (\cref{eq:objplace}) & 0.70 & 0.71 \\
      Whole body, pass 1 & 0.51 & 0.51 \\
      Self-collision pair selection & 0.11 & 0.11 \\
      Whole body, pass 2 & 0.76 & 0.77 \\
      Head re-solves & 0.89 & 0.89 \\
      Trajectory smoothing & 2.13 & 2.01 \\
      Whole body, pass 3 & 1.07 & 1.07 \\
      Object feedback & 0.03 & 0.03 \\
      \midrule
      \textbf{Total (ms) / FPS} & \textbf{16.94 / 59.0} & \textbf{16.82 / 59.4} \\
      \bottomrule
    \end{tabular}
  \end{minipage}
\end{table}

\FloatBarrier
\section{Additional Qualitative Comparisons}
\label{app:qual}

This section presents additional visual comparisons across all three domains, illustrating contact and collision
artefacts in baselines that EMR avoids.

\subsection{Humanoid Locomotion}
\label{app:qual_loco}
\begin{figure}[!htbp]
  \centering
  \raisebox{-188.67902pt}{\includegraphics{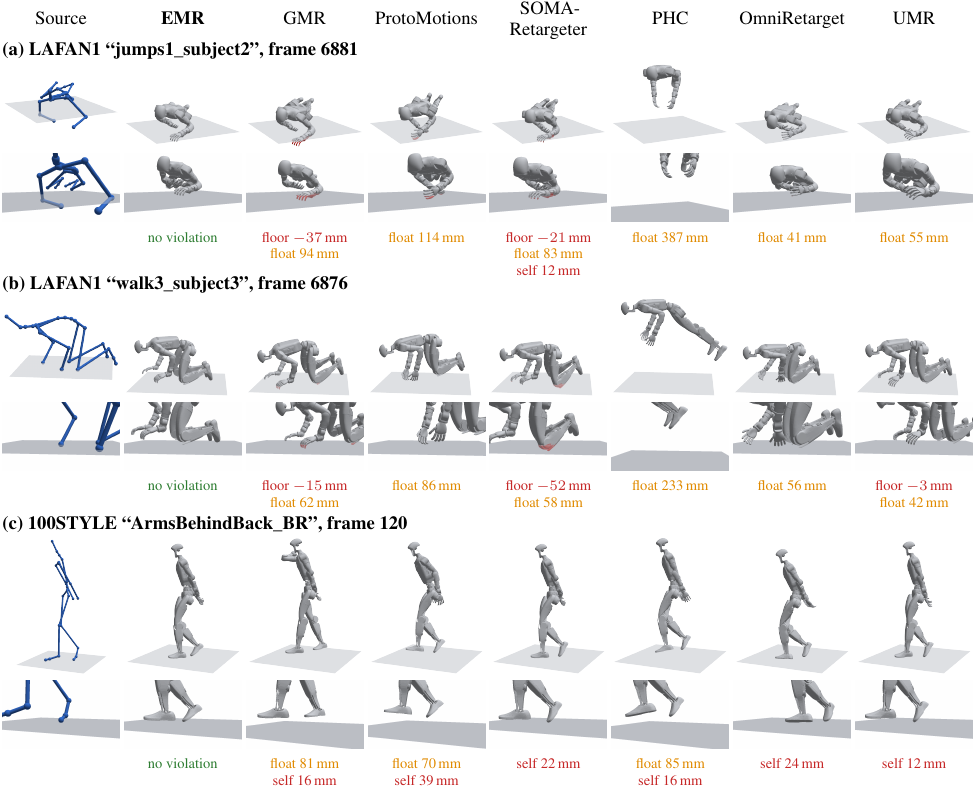}}
  \caption{Additional locomotion failure cases, part 1 of 2 (formatted as in \cref{fig:badcases}): crawling and
  arms-behind-back clips.}
  \label{fig:badcases_app1}
\end{figure}

\begin{figure}[!htbp]
  \centering
  \raisebox{-195.44034pt}{\includegraphics{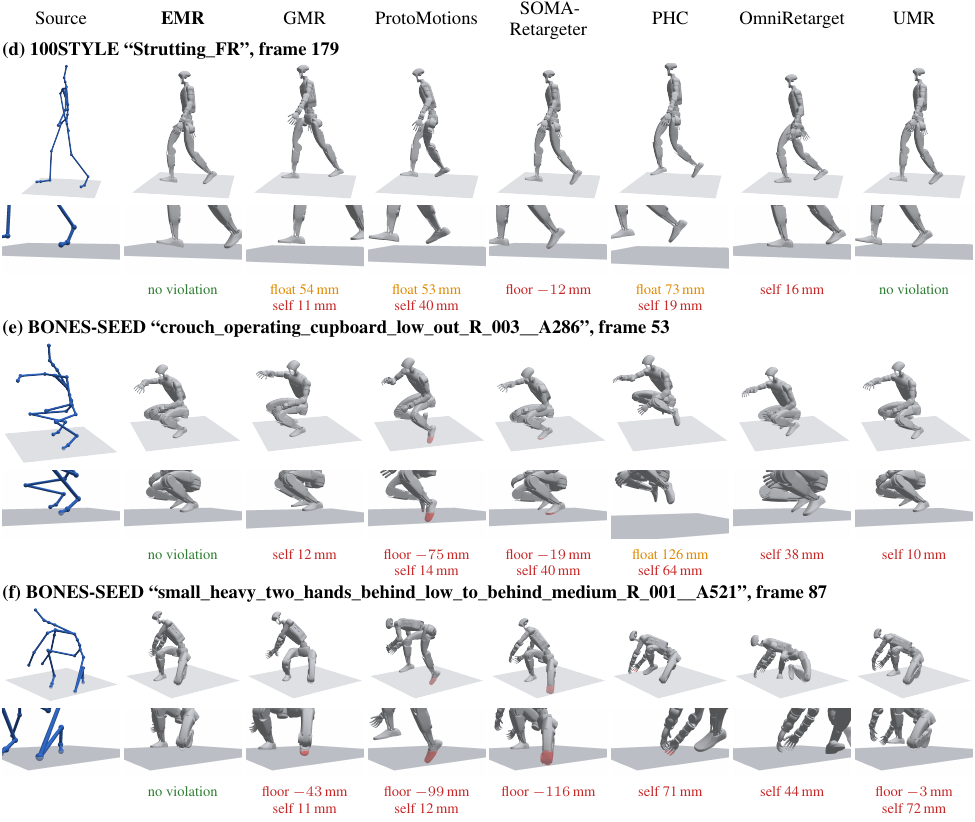}}
  \caption{Additional locomotion failure cases, part 2 of 2 (formatted as in \cref{fig:badcases}): strutting, crouching,
  and carrying.}
  \label{fig:badcases_app2}
\end{figure}

\Cref{fig:badcases_app1,fig:badcases_app2} show six additional Unitree G1 cases (two per dataset), selected and rendered
using the protocol of \cref{fig:badcases} (peak baseline violations where EMR incurs none).

\subsection{Dexterous Manipulation}
\label{app:qual_dex}
\begin{figure}[!htbp]
  \centering
  \captionsetup[subfigure]{aboveskip=1pt,belowskip=0pt}
  \begin{subfigure}{\linewidth}\centering
    \includegraphics[page=1]{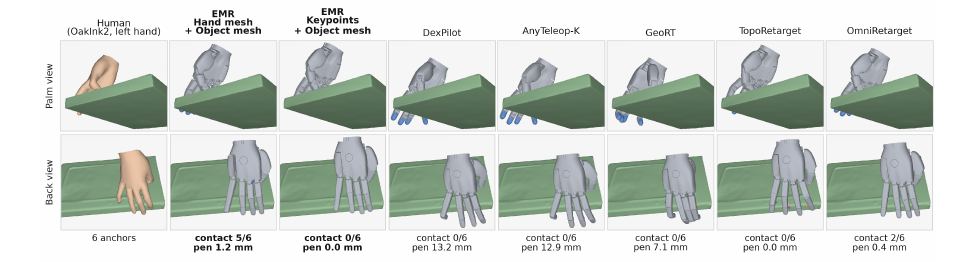}
    \caption{OakInk2 ``close\_gate\_left'', mirrored left SHARPA, $t=0.40$\,s.}
  \end{subfigure}\\[0pt]
  \begin{subfigure}{\linewidth}\centering
    \includegraphics[page=2]{figures/appendix/fig_dex_qual_app.pdf}
    \caption{OakInk2 ``place\_inside'', bimanual Dex5-1, $t=2.23$\,s.}
  \end{subfigure}\\[0pt]
  \begin{subfigure}{\linewidth}\centering
    \includegraphics[page=3]{figures/appendix/fig_dex_qual_app.pdf}
    \caption{GRAB ``piggybank\_offhand'', bimanual Dex5-1, $t=2.13$\,s.}
  \end{subfigure}\\[0pt]
  \begin{subfigure}{\linewidth}\centering
    \includegraphics[page=4]{figures/appendix/fig_dex_qual_app.pdf}
    \caption{ARCTIC ``ketchup\_use'', bimanual Dex5-1, $t=1.10$\,s; OmniRetarget omitted.}
  \end{subfigure}
  \caption{Additional dexterous comparisons on contrast frames, formatted as in \cref{fig:dex_qual} (EMR HM in its default
  surface preset); labels report Contact@2 anchors and maximum penetration.}
  \label{fig:dex_qual_app}
\end{figure}

\Cref{fig:dex_qual_app} adds four examples covering splits omitted from \cref{fig:dex_qual} (OakInk2, bimanual grasps,
and three Unitree Dex5-1 sequences). The same two baseline failure modes recur across
hands: contact-agnostic pose methods (DexPilot, AnyTeleop, GeoRT) either close inside the object (4--38\,mm in (a)--(c))
or hover off the surface (DexPilot and AnyTeleop-K reach 0 of 19 anchors in (d)), whereas object-aware keypoint methods (TopoRetarget, OmniRetarget)
stay within 1.0\,mm of the surface yet reach at most 4 anchors. Across all four cases, HM reaches 52--83\% of anchors
with 1.1--1.9\,mm penetration, whereas KP caps penetration at 1.0\,mm while reaching 0--5 anchors,
mirroring the contact--penetration trade-off in \cref{fig:dex_analysis}.

\subsection{Whole-Body Human-Object Interaction}
\label{app:qual_hoi}
\begin{figure}[!htbp]
  \centering
  \setlength{\tabcolsep}{1pt}
  
  \raisebox{-2.97499pt}{\includegraphics[page=1]{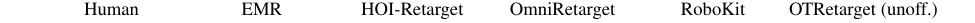}}\\[1pt]
  \begin{subfigure}{\linewidth}\centering
    \raisebox{-51.60703pt}{\includegraphics[page=2]{figures/appendix/fig_hoi_cmp_a.pdf}}
    \caption{GRAB ``cup\_drink\_1'', single hand, $t=2.83$ and 4.83\,s: RoboKit penetrates 10\,mm into the cup at 4.83\,s.}
  \end{subfigure}
  \\[3pt]
  \begin{subfigure}{\linewidth}\centering
    \raisebox{-51.95932pt}{\includegraphics[page=3]{figures/appendix/fig_hoi_cmp_a.pdf}}
    \caption{GRAB ``mug\_pass\_1'', single hand, $t=2.13$ and 3.57\,s: HOI-Retarget pushes fingers over the rim into the mug at 3.57\,s.}
  \end{subfigure}
  \\[3pt]
  \begin{subfigure}{\linewidth}\centering
    \raisebox{-55.01074pt}{\includegraphics[page=4]{figures/appendix/fig_hoi_cmp_a.pdf}}
    \caption{GRAB ``camera\_pass\_1'', single hand, $t=1.73$ and 2.80\,s: methods that reach the camera hold it from below.}
  \end{subfigure}
  \\[2pt]
  \begin{subfigure}{\linewidth}\centering
    \raisebox{-69.45497pt}{\includegraphics[page=5]{figures/appendix/fig_hoi_cmp_a.pdf}}
    \caption{GRAB ``toothpaste\_squeeze\_1'', bimanual, $t=3.23$ and 5.83\,s (EMR penetrates the tube on frames 79--94, \cref{app:fail_hoi}): RoboKit closes its right hand into the tube.}
  \end{subfigure}
  \caption{Whole-body HOI on G1 with SHARPA Wave hands at one third and two thirds of the contact span, part 1 of 2.
  Numbers give signed hand-to-object distance in mm (R / L for bimanual clips; negative inside). Objects are shaded red
  when a hand penetrates beyond 5\,mm and yellow when the hand hovers away.}
  \label{fig:hoi_cmp_a}
\end{figure}

\begin{figure}[!htbp]
  \centering
  \setlength{\tabcolsep}{1pt}
  
  \raisebox{-2.97499pt}{\includegraphics[page=1]{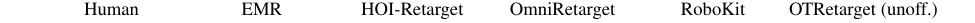}}\\[1pt]
  \begin{subfigure}{\linewidth}\centering
    \raisebox{-54.95386pt}{\includegraphics[page=2]{figures/appendix/fig_hoi_cmp_b.pdf}}
    \caption{GRAB ``eyeglasses\_wear\_1'', bimanual, $t=3.47$ and 6.17\,s: after release at 6.17\,s, the glasses in OTRetarget pass through the robot head.}
  \end{subfigure}
  \\[3pt]
  \begin{subfigure}{\linewidth}\centering
    \raisebox{-49.66939pt}{\includegraphics[page=3]{figures/appendix/fig_hoi_cmp_b.pdf}}
    \caption{GRAB ``phone\_call\_1'', single hand, $t=5.00$ and 9.40\,s: EMR holds the phone beside the head, whereas RoboKit presses it into the head.}
  \end{subfigure}
  \caption{Whole-body HOI on G1 with SHARPA Wave hands, part 2 of 2 (formatted as in \cref{fig:hoi_cmp_a}).}
  \label{fig:hoi_cmp_b}
\end{figure}

\begin{figure}[!htbp]
  \centering
  \setlength{\tabcolsep}{1pt}
  
  \begin{subfigure}{\linewidth}\centering
    \raisebox{-38.3966pt}{\includegraphics[page=1]{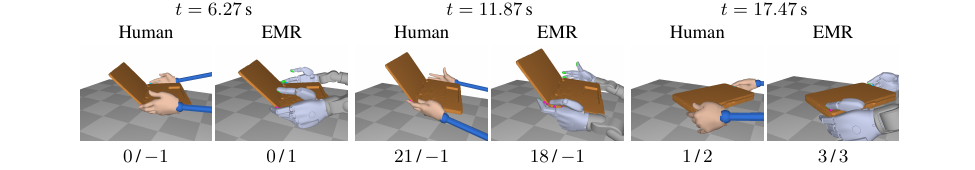}}
    \caption{ARCTIC ``laptop\_use\_03'': the left hand supports the base while the right hand types, preserving the
    human lid angle.}
  \end{subfigure}\\[4pt]
  \begin{subfigure}{\linewidth}\centering
    \raisebox{-31.10396pt}{\includegraphics[page=2]{figures/appendix/fig_hoi_arctic.pdf}}
    \caption{ARCTIC ``espressomachine\_use\_02'': the left hand steadies the body while the right hand operates the
    top lever, ending slightly closer to the machine than the human (37 versus 73\,mm).}
  \end{subfigure}
  \caption{Bimanual interaction with articulated objects (G1 + SHARPA Wave) at one quarter, one half, and three quarters
  of the contact span. Numbers report R / L hand-to-object distance (mm).}
  \label{fig:hoi_arctic}
\end{figure}

\begin{figure}[!htbp]
  \centering
  \setlength{\tabcolsep}{1pt}
  \begin{subfigure}{\linewidth}\centering
    
    \raisebox{-61.84555pt}{\includegraphics[page=1]{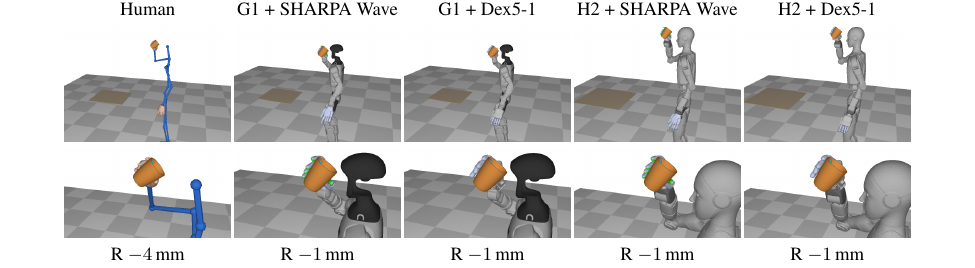}}
    \caption{Identical EMR parameters across four robots: all maintain the same grasp, placing the cup at visor mouth
    height on the G1 and in front of the face on the taller H2.}
    \label{fig:hoi_robots_sub}
  \end{subfigure}\\[4pt]
  \begin{subfigure}{\linewidth}\centering
    
    \raisebox{-37.02917pt}{\includegraphics[page=2]{figures/appendix/fig_hoi_robots.pdf}}
    \caption{Ablations from \cref{tab:hoi_ablation} (G1 + SHARPA Wave): omitting head placement drives the cup rim
    17.4\,mm into the robot visor, and omitting smoothing shifts the cup upward relative to the head.}
    \label{fig:hoi_ablation}
  \end{subfigure}
  \caption{EMR on GRAB ``cup\_drink\_1'' ($t=4.83$\,s): (a)~cross-robot transfer and (b)~component ablations.
  Numbers report right-hand distance to the cup.}
  \label{fig:hoi_robots}
\end{figure}

\begin{figure}[!htbp]
  \centering
  \setlength{\tabcolsep}{1pt}
  \begin{subfigure}{\linewidth}\centering
    
    \raisebox{-35.49979pt}{\includegraphics[page=1]{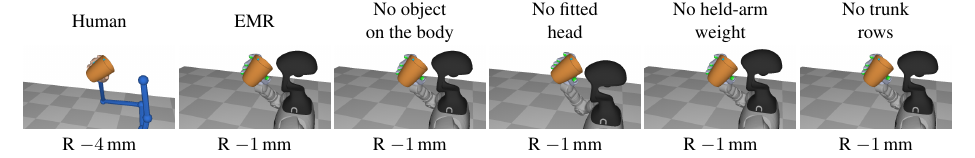}}
    \caption{GRAB ``cup\_drink\_1'', $t=4.83$\,s: omitting the fitted head lowers the cup against the visor, while
    the other three variants closely match EMR.}
  \end{subfigure}\\[4pt]
  \begin{subfigure}{\linewidth}\centering
    
    \raisebox{-35.31776pt}{\includegraphics[page=2]{figures/appendix/fig_hoi_ablation_new.pdf}}
    \caption{GRAB ``eyeglasses\_wear\_1'', $t=6.17$\,s (post-release): the fitted head aligns the glasses at the
    visor with temples along the sides, whereas omitting it drops them lower on the face.}
  \end{subfigure}
  \caption{Visual effect of four supplementary ablations (\cref{tab:hoi_ablation_more}, G1 + SHARPA Wave). Numbers report
  signed hand-to-object distance in mm (R / L for glasses).}
  \label{fig:hoi_ablation_new}
\end{figure}

\renewcommand{\topfraction}{0.95}\renewcommand{\bottomfraction}{0.6}\renewcommand{\textfraction}{0.05}\renewcommand{\floatpagefraction}{0.8}
All HOI frames are rendered with each method placed at its own saved object pose, sampled at fixed fractions of the hand
contact span. Cyan and magenta dots mark right- and left-hand human contact anchors mapped onto the object, and green
markers highlight robot finger pads; numbers below each panel report signed hand-to-object distance (R / L in mm,
negative inside the surface). \Cref{fig:hoi_cmp_a,fig:hoi_cmp_b} compare all methods on six GRAB clips spanning
single-hand, bimanual, and head-level tasks; \cref{fig:hoi_robots,fig:hoi_ablation_new,fig:hoi_arctic} illustrate
cross-robot transfer, ablation effects, and articulated ARCTIC interactions.

\FloatBarrier

\section{Failure Mode Analysis}
\label{app:failures}

This section examines the worst failure cases of EMR across all three domains, attributing each to uncovered constraint
geometry, competing elastic rows, or embodiment limits of the target robot.

\subsection{Humanoid Locomotion}
\label{app:fail_loco}
\begin{figure}[!htbp]
  \centering
  \setlength{\tabcolsep}{2pt}
  \raisebox{-153.3632pt}{\includegraphics{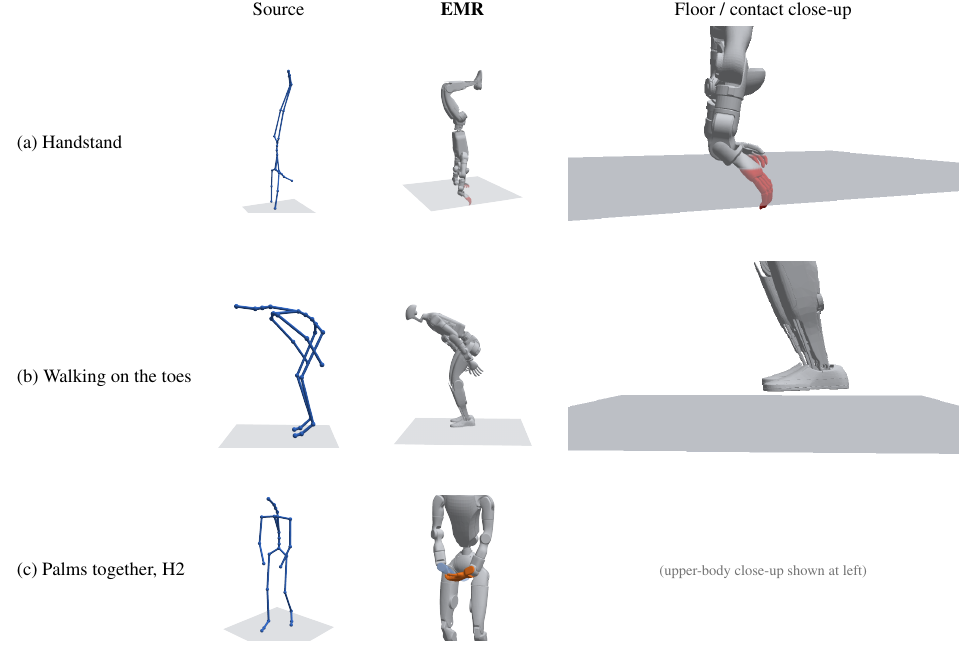}}
  \caption{{\shortname} locomotion failure modes: (a)~handstand finger dip when non-foot floor rows use fitted spheres
  instead of visual-mesh support points, (b)~tiptoe sole float, and (c)~hand overlap when sphere SCA keeps a single row
  per link pair instead of two-capsule hands and multi-pair rows.}
  \label{fig:emr_failures}
\end{figure}

\Cref{fig:emr_failures} shows the worst-scoring EMR frames for one locomotion failure mode of the default solver and
for two design alternatives that expose uncovered geometry (selecting the worst frame of the worst clip for each
metric), rendered as in \cref{fig:badcases} with penetration beyond 2\,mm shaded in red.

\paragraph{(a) Uncovered hand geometry during handstands (sphere-only body floor rows).}
If non-foot floor constraints use only fitted collision spheres, G1 wrist spheres cover the palm rather than the
rigid rubber fingers, allowing the visual fingers to dip \FailHandstandVisual\,mm below $z=0$ on this frame (125--127\,mm
worst case across benchmarks, and 31--32\,mm on H2 visual knee shells) while Body@10 misses the dip because the URDF
collision model omits finger meshes. Using the 4 lowest visual-mesh support points per non-foot link instead
(\cref{sec:constraints,app:proxies}), as {\shortname} does, reduces worst-case visual floor penetration across all
benchmarks to $\le 2.8$\,mm on G1 hands ($\le 1.6$\,mm under SMPL-X) and 0\,mm on H2 knees without slowing the solve.
The clip also exposes a Float evaluation edge case: estimating reference floor height from the 5th-percentile toe
height places the reference mid-air during a sustained handstand, misclassifying airborne frames as floating.

\paragraph{(b) Missing toe joint (tiptoe locomotion).}
Neither the G1 nor the H2 has an articulated toe joint. When the human walks on tiptoe, the elevated ankle target lifts
the flat robot sole \FailTiptoeGap\,mm off the floor against the soft foot-plant objective, leaving 53\% of human-contact
foot-frames above the 30\,mm floating threshold. Shifting stance targets toward the ball of the foot would preserve ground
contact at the expense of ankle height tracking.

\paragraph{(c) Overlapping hands, H2 (single-row SCA).}
When the human presses both palms together, keeping only a single sphere-pair or single-capsule row between the two flat
H2 hands allows the hands to trade their deepest contact point from step to step and overlap by up to
\FailScaselfDepth\,mm (35\% of frames above 10\,mm under single-pair spheres). Enclosing each hand and foot with two
split capsules, as in the default capsule SCA (\cref{app:proxies}), or retaining 4 sphere pairs on the 4 closest link
pairs in sphere SCA, eliminates this alternation, yielding 0\% of frames above 10\,mm on this clip.

\subsection{Dexterous Manipulation}
\label{app:fail_dex}
\begin{figure}[!htbp]
  \centering
  \captionsetup[subfigure]{aboveskip=1pt,belowskip=0pt}
  \begin{subfigure}{\linewidth}\centering
    \includegraphics[page=1]{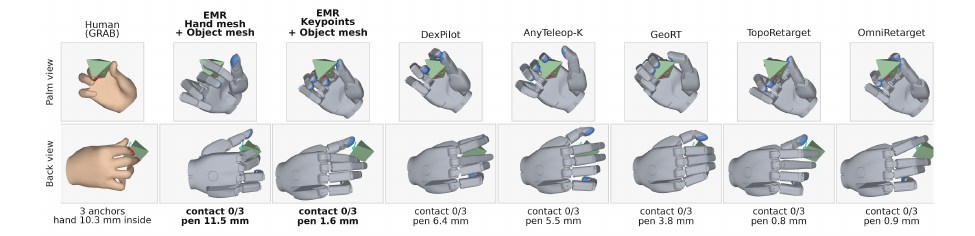}
    \caption{GRAB ``pyramidsmall\_pass'', SHARPA, $t=4.50$\,s: HM object penetration.}
  \end{subfigure}\\[1pt]
  \begin{subfigure}{\linewidth}\centering
    \includegraphics[page=2]{figures/appendix/fig_dex_fail.pdf}
    \caption{GRAB ``stanfordbunny\_offhand'', SHARPA, $t=2.27$\,s: HM finger-direction deviation.}
  \end{subfigure}\\[1pt]
  \begin{subfigure}{\linewidth}\centering
    \includegraphics[page=3]{figures/appendix/fig_dex_fail.pdf}
    \caption{ARCTIC ``mixer\_use'', Dex5-1 right hand, $t=17.93$\,s: anchors missed by both EMR modes.}
  \end{subfigure}
  \caption{EMR failure cases in dexterous manipulation, formatted and annotated as in \cref{fig:dex_qual_app}.}
  \label{fig:dex_fail}
\end{figure}

\begin{figure}[!htbp]
  \centering
  \includegraphics{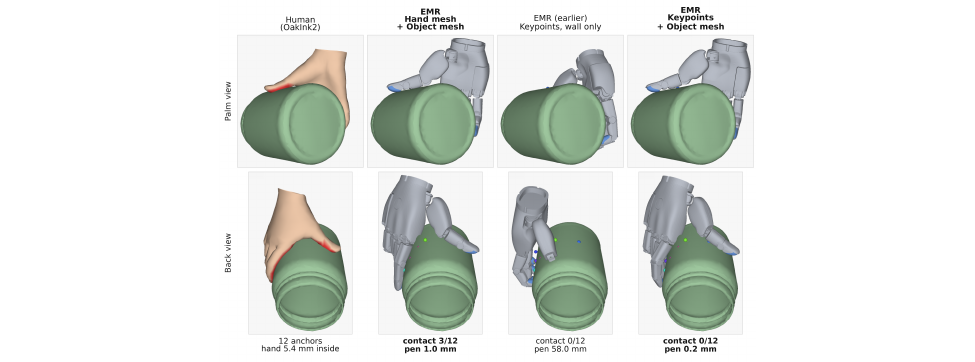}
  \caption{Thin-wall failure on OakInk2 ``pour'', left SHARPA, $t=11.0$\,s: wall-only KP pierces the jar, whereas
  filling the cavity outside the human grasp keeps KP outside.}
  \label{fig:dex_fail_jar}
\end{figure}

\Cref{fig:dex_fail} illustrates three representative failure mechanisms in dexterous manipulation (HM surface preset,
formatted as in \cref{fig:dex_qual_app}; case (a) uses an earlier HM version, see below): a genuine HM object penetration, largest HM finger-direction
error under maintained contact, and largest baseline anchor lead over both EMR modes. \Cref{fig:dex_fail_jar} illustrates
thin-wall container penetration and its resolution.

\paragraph{(a) Object-frame filtering during fast object motion (earlier filter).}
This frame comes from an earlier HM version that filtered the wrist in the raw object pose on every frame; the released
default does not reproduce it. Here HM sinks the index proximal phalanx 11.5\,mm into the raw mesh, while the human hand itself sits 10.3\,mm inside
and the other methods stay within 0.8--6.4\,mm. Neither the anchor solve nor the polish causes the depth: the keypoint
prior reaches 1.6\,mm and the solve 2.7\,mm. It comes from the output filter, which smooths wrist poses in the object
frame (\cref{app:params}, stage~4): while the object is passed (11--47\,mm per frame), mapping the filtered pose back to
the world moves the wrist 3--14\,cm off the solved path. Without the SDF polish the depth stays at 10.8\,mm, whereas
filtering in the world frame halves it to 5.2\,mm; the released preset therefore filters in a denoised object pose near
contact only and takes the raw pose back where the human hand moves with the object (\cref{app:dex_obj}), which lowers
the peak on this clip to 7.4\,mm; a penetration check after the filter would close the remaining gap.

\paragraph{(b) Contact prioritized over finger direction.}
To land the pads on the anchors, the anchor solve shifts the palm by about 12\,mm and straightens the contact fingers:
the mean finger-direction error rises from 12.8$^\circ$ in the keypoint prior to 19.7$^\circ$ after the solve
(20.0$^\circ$ final), and the established middle and ring fingers end about 25$^\circ$ straighter than the human's, while
the palm rotation error stays below 9$^\circ$. At the default weights (\cref{tab:params_dex}), style terms yield to
contact terms, which explains the lower motion preservation of HM in \cref{tab:dex_supp_sharpa,tab:dex_supp_dex5}.
Increasing style weights would recover finger shape at some cost in contact reach.

\paragraph{(c) Outer-approximation standoff.}
Reducing convex parts to at most 32 planes makes them bulge past the mesh, here by a median of 4.8\,mm
(1.0--11.3\,mm) at the anchors. The active anchor points lie 2.3\,mm outside the raw mesh but 3.1\,mm inside the part
union (medians), so the non-penetration rows stop the pads 2.9--20.7\,mm short (median 6.3\,mm) and HM establishes none of
the 15 anchors while penetrating only 2.5\,mm. The SDF polish cannot close the gap, as its anchor term acts only on pads
within 4\,mm of their anchors and 11 of the 15 are farther. AnyTeleop-P ignores the object and follows the human hand,
which is 5.8\,mm inside, establishing 9 anchors at 5.3\,mm penetration. Finer decompositions or more facet planes near
anchors, or a longer polish reach, would reduce this standoff.

\paragraph{Thin-wall cavities and watertight evaluation.}
Convex decompositions of thin-walled open containers cover only the wall shell; without interior volume, a finger can
step across the wall in one iteration and remain trapped inside with no outward gradient. Without cavity filling, both
wall-only KP (52.1\,mm median depth across all 389 frames of ``pour'', driving 12.2 of 13.7\% Pen@2 frames on the
split) and TopoRetarget (63.0\,mm) pierce the jar even though the human hand stays outside the cavity (at most 6.0\,mm).
Filling open containers outside the human grasp volume (\cref{app:params}, stage~2) keeps KP outside (0.2\,mm) and drops
OakInk2 Pen@2 from 13.7\% to 1.5\% while changing other splits by at most 0.2 points.

Conversely, evaluating penetration on fully filled watertight meshes (following CARD \citep[App.~G]{card}) introduces a
measurement artefact whenever fingers intentionally grip inside an open rim. On GRAB ``cup\_pass'' ($t=2.17$\,s,
SHARPA Wave), HM penetrates only 1.7\,mm against the true thin-walled mesh yet scores 23.5\,mm against the filled volume
(where ground-truth MANO itself scores 7.8\,mm); GRAB ``wineglass\_pass'' behaves similarly (0.9\,mm raw versus
27.9\,mm filled), as does the deepest filled-volume HM frame on single-hand SHARPA OakInk2 (``place\_onto'',
13.2\,mm filled versus 1.2\,mm raw), where the thumb tip follows the human thumb into the object's opening.

\subsection{Whole-Body Human-Object Interaction}
\label{app:fail_hoi}
\begin{figure}[!htbp]
  \centering
  \setlength{\tabcolsep}{1pt}
  
  \begin{subfigure}[t]{0.325\linewidth}\centering
    \raisebox{-67.03957pt}{\includegraphics[page=1]{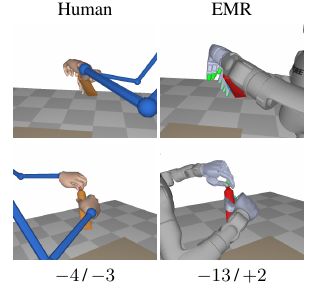}}
    \caption{GRAB toothpaste, $t=2.97$\,s.}
  \end{subfigure}\hfill
  \begin{subfigure}[t]{0.325\linewidth}\centering
    \raisebox{-67.03957pt}{\includegraphics[page=2]{figures/appendix/fig_hoi_fail.pdf}}
    \caption{ARCTIC ketchup, $t=14.63$\,s.}
  \end{subfigure}\hfill
  \begin{subfigure}[t]{0.325\linewidth}\centering
    \raisebox{-67.03957pt}{\includegraphics[page=3]{figures/appendix/fig_hoi_fail.pdf}}
    \caption{ARCTIC microwave, $t=13.87$\,s.}
  \end{subfigure}\\[6pt]
  \begin{subfigure}{\linewidth}\centering
    \includegraphics[page=4]{figures/appendix/fig_hoi_fail.pdf}
    \caption{Per-frame RMS acceleration of the 29 body joints on ``microwave\_use\_01'' (clip RMS 2.69\,rad/s$^2$
    versus the 2.5\,rad/s$^2$ limit in red; peak at frame 416 matches (c)).}
  \end{subfigure}
  \caption{The three HOI clips of the main set beyond 5\,mm penetration or the smoothness cutoffs (GRAB ``toothpaste\_squeeze\_1'', ARCTIC
  ``ketchup\_use\_02'', and ``microwave\_use\_01'') on G1 with SHARPA Wave hands. Numbers report signed R / L
  hand-to-object distance (mm).}
  \label{fig:hoi_fail}
\end{figure}

Three of the 17 main clips exceed 5\,mm hand penetration or the body smoothness cutoffs of \cref{app:metrics} on the G1
with SHARPA Wave hands (\cref{fig:hoi_fail},
annotated as in \cref{app:qual_hoi}, showing the peak penetration frame for (a)--(b) and peak body acceleration frame for
(c)).

\paragraph{(a) Palm lag relative to the floating target.}
On frames 79--94 of ``toothpaste\_squeeze\_1'', whole-body tracking lags the floating-hand palm target by up to
11\,mm while fingers retain the floating pose, pushing right SHARPA fingers up to 12.6\,mm into the tube (14 frames above
5\,mm; human penetration 4\,mm). Raising palm tracking weight removes this penetration but pushes body acceleration to
2.7--6.4\,rad/s$^2$, beyond the smoothness cutoff instead.

\paragraph{(b) Bimanual handover on a thin bottle.}
During the ``ketchup\_use\_02'' handover, the right hand reaches 9.9\,mm inside the bottle (frame 439) and the left
hand 8.9\,mm (frame 659; 37 frames above 5\,mm total), where the human hand itself sits 6\,mm inside the mesh near frame
656. Hand overlap (4.5\,mm) and body acceleration stay below the cutoffs (2.41\,rad/s$^2$ RMS;
10.24\,rad/s$^2$ 99th percentile).

\paragraph{(c) Shoulder acceleration spike.}
``microwave\_use\_01'' exceeds the smoothness limits (2.69\,rad/s$^2$ RMS and 10.59\,rad/s$^2$ 99th percentile
versus 2.5 and 10.3), driven by a right shoulder-roll spike at frame 416; the right hand also stays within 5\,mm of the
microwave on 6 of 45 non-contact frames (13.3\%).

\paragraph{Breakdown on the 41-clip scale set.}
Eleven of the 41 scale-set clips exceed 5\,mm hand penetration or a smoothness cutoff, or touch the object while the
human hand is away, grouping into three causes:
\begin{itemize}
  \item \emph{Hand penetration (6 clips):} the toothpaste and ketchup clips above plus four small- or fixed-object GRAB
        clips (``cubesmall\_lift'', ``cylindermedium\_pass\_1'', ``doorknob\_use\_1'', and
        ``spheresmall\_offhand\_1''), with peaks of 6.0--11.0\,mm over 2--9 frames (and 2.65\,rad/s$^2$ RMS on
        ``spheresmall\_offhand\_1''); holding the resting doorknob fixed causes penetration on all four robots.
  \item \emph{Body acceleration (4 clips):} ARCTIC ``microwave\_use\_01'', ``box\_use\_01'' (2.57\,rad/s$^2$
        RMS), and ``laptop\_use\_01'' (3.18\,rad/s$^2$ RMS and 6.2\,mm hand overlap), plus a marginal 99th-percentile
        overshoot on GRAB ``cylindersmall\_pass\_1'' (10.41 versus 10.3\,rad/s$^2$).
  \item \emph{Non-contact proximity (1 clip):} GRAB ``flute\_play\_1'' stays within 5\,mm of the flute on 11.1\% of
        non-contact frames.
\end{itemize}

\paragraph{Embodiment limits on the H2.}
Two edge cases stem from H2 hardware geometry rather than the solver. First, the H2 head is wider than the gap between
the temples of the real-size GRAB glasses, so head placement drops the head turn and stops at its 8\,cm cap (126\,mm from
the head versus 55\,mm for the scaled human; the evaluation does not check how the glasses sit on the head). Second,
on the teapot clip, preserving human teapot orientation against the $\pm33^\circ$ H2 wrist pitch limit shifts extra
rotation onto the elbow and shoulder, producing a less human-like arm pose.

\end{document}